\documentclass{article}

\usepackage{iclr2027/iclr2027_conference}
\usepackage{times}

\usepackage{amsmath,amsfonts,bm}

\def\Secref#1{Section~\ref{#1}}

\def\eqref#1{equation~\ref{#1}}

\def\1{\bm{1}}

\def\vzero{{\bm{0}}}

\def\vb{{\bm{b}}}

\def\vg{{\bm{g}}}

\def\vv{{\bm{v}}}

\def\vx{{\bm{x}}}

\def\mI{{\bm{I}}}

\DeclareMathAlphabet{\mathsfit}{\encodingdefault}{\sfdefault}{m}{sl}
\SetMathAlphabet{\mathsfit}{bold}{\encodingdefault}{\sfdefault}{bx}{n}
\newcommand{\tens}[1]{\mathbf{#1}}
\def\tA{{\tens{A}}}

\def\tH{{\tens{H}}}

\def\tM{{\tens{M}}}

\def\tO{{\tens{O}}}

\def\tS{{\tens{S}}}

\def\tV{{\tens{V}}}
\def\tW{{\tens{W}}}
\def\tX{{\tens{X}}}
\def\tY{{\tens{Y}}}

\usepackage[utf8]{inputenc}
\usepackage[T1]{fontenc}
\usepackage{amsmath, amssymb, amsthm, amsfonts} %
\usepackage{graphicx} %
\usepackage{booktabs} %
\usepackage{hyperref} %
\usepackage{url}
\usepackage{tikz} %
\usetikzlibrary{shapes,arrows,positioning,calc,shadows,fit}
\usepackage{algorithm}
\usepackage{algorithmicx}
\usepackage{algpseudocode}
\usepackage{enumitem}
\makeatletter
\renewcommand{\theHALG@line}{\thealgorithm.\arabic{ALG@line}}

\makeatother
\usepackage{cleveref} %
\usepackage{subcaption}
\usepackage{multirow}
\usepackage{longtable}
\usepackage{placeins}
\usepackage{wrapfig}
\usepackage{xcolor}
\usepackage{colortbl}
\usepackage{pifont}
\usepackage{setspace}
\usepackage{natbib}
\usepackage[misc]{ifsym}

\theoremstyle{plain}
\newtheorem{theorem}{Theorem}[section]
\newtheorem{lemma}[theorem]{Lemma}
\newtheorem{corollary}[theorem]{Corollary}
\newtheorem{proposition}[theorem]{Proposition}

\theoremstyle{definition}
\newtheorem{definition}{Definition}[section]

\newtheorem{assumption}{Assumption}[section]

\usepackage[most]{tcolorbox}
\definecolor{bboxcolor}{HTML}{002060}
\newtcbtheorem[use counter*=definition]{bboxdef}{Definition}{
    enhanced,
    colback=white,
    colframe=bboxcolor,
    colbacktitle=bboxcolor,
    coltitle=white,
    fonttitle=\bfseries,
    boxrule=0.8pt,
    arc=4pt,
    left=6pt, right=6pt, top=6pt, bottom=6pt
}{def}

\theoremstyle{remark}

\newif\ifshowrevisions
\showrevisionsfalse
\newif\ifrevisionactive
\AddToHook{env/table/begin}{\ifrevisionactive\color{blue}\fi}
\AddToHook{env/table*/begin}{\ifrevisionactive\color{blue}\fi}
\DeclareRobustCommand{\rev}[1]{{%
  \ifshowrevisions
    \revisionactivetrue
    \color{blue}%
  \fi
  #1%
}}

\title{Attribution Vergence: \\ A Mechanistic Indicator across Grokking \\ and Adversarial Transfer}

\author{
Jin Hu$^{1,2}$, Jiakai Wang$^{1}$\textsuperscript{\Letter}, Ke Xu$^{1,2}$, Xianglong Liu$^{1,2}$\textsuperscript{\Letter}\\
$^{1}$ Zhongguancun Laboratory ; $^{2}$ Beihang University\\
\texttt{\{hujin, kexu, xlliu\}@buaa.edu.cn, wangjk@mail.zgclab.edu.cn}\\
}

\iclrfinalcopy %

\begin{document}

\maketitle

\begin{abstract}
Connecting internal computational mechanisms to macroscopic model behaviors, such as grokking and adversarial transfer, is one of the central goals of mechanistic interpretation. However, while existing methods analyze isolated components or global representations, whether the structure of attributed contributions supporting model decisions admits a general macroscopic observable remains fundamentally open. We introduce \textbf{Attribution Vergence}, a measure that quantifies this structural reorganization across feature aggregation by measuring the change in R\'enyi-2 effective dimensionality.
Under a unified \textit{Aggregation Node} formulation encompassing attention and convolution, we ground the measurement via attribution preservation, axiomatic attribution compatibility conditions, an information-theoretic interpretation, and analysis on invariance, bounds, stability and computation.
Experiments on grokking and generative adversarial transfer show stronger behavioral responses than prior analysis tools and additional gains from the formulation. \rev{The profiles reveal source-model indicators shared across transfer targets and help formulate intervention-validated hypotheses about underlying computational mechanisms in grokking.} Together, these results establish a principled measurement linking attribution organization to \rev{computational mechanisms} and macroscopic behaviors, as a step toward a scientific understanding of AI models.
\end{abstract}

\section{Introduction}
\label{sec:intro}

Deep neural networks are empirically powerful but mechanistically opaque, leaving scaling behavior, safety, and trustworthiness largely characterized by empirical modeling rather than structural accounts of how decisions are formed. Traditional approaches to post-hoc explanation focus on accounting for outputs that a model has already produced~\citep{Mittelstadt2019ExplainingExplanations,Ribeiro2016LIME,Lundberg2017SHAP}. However, a scientific understanding of models also requires studying how internal mechanisms relate to patterns of behavior across architectures and phenomena, especially for behaviors that are not directly observed
in ordinary performance benchmark outcomes: in grokking, a model can memorize the training set long before validation performance abruptly improves~\citep{Power2022Grokking}; in adversarial transfer, perturbations optimized on a source model can retain decision effects on target models~\citep{papernot2017practical}.

Two common approaches seek to explain such phenomena. One derives theoretical
accounts from simplified models, such as linear explanations of adversarial
vulnerability~\citep{Goodfellow2014} and solvable linear models of
grokking~\citep{Levi2024LinearGrokking}.
However, exact results for linear models or idealized fully connected networks do not by themselves account for the full range of behavior in modern architectures. Modern neural networks are complex systems whose structural interactions may give rise to collective patterns absent from those simplified models. Another approach characterizes internal structures associated with model
behavior. Mechanistic interpretability methods provide detailed accounts
of computational components and their interactions, as in Fourier analysis
of the circuits learned for modular addition~\citep{Nanda2023Progress}.
These analyses often depend on task-specific structures, \rev{while
developing broader explanatory theories~\citep{pmlr-v267-jeffares25a}
or common progress measures across phenomena remains challenging.
Some attempts to develop more general indicators utilize existing
concepts, such as using local intrinsic dimensionality (LID) to characterize
representation geometry across
samples~\citep{Ma2018LID,ansuini2019intrinsic,Ruppik2025LID}.
Alongside these efforts, recent work calls for developing a new,
precise and reusable vocabulary for understanding
AI~\citep{hewitt2025vocabulary}.
Despite substantial progress in circuit discovery~\citep{ameisen2025circuit} of existing decisions,
whether the \textit{structure of attributed contributions
supporting model decisions} could characterize the broader model behaviors remains fundamentally open. Moreover, we ask whether we can formalize this structure into a new common observable that links microscopic computation structure to diverse macroscopic phenomena.}

In classical algorithm analysis and network science, measures
such as graph conductance~\citep{graphconductance} and
modularity~\citep{modularity} provide common structural
descriptors across networks.
However, the behavior of deep neural models is closely tied to the
tasks they perform. Constructing a common structural observable
therefore requires a principled abstraction that preserves the
decision-relevant meaning of internal contributions across tasks
and architectures. The resulting measure should remain well-defined
and consistently interpretable across these settings, while admitting desirable mathematical properties and ensuring computational feasibility.

\begin{wrapfigure}{r}{0.38\textwidth}
    \centering
    \vspace{-1em}
    \includegraphics[width=\linewidth]{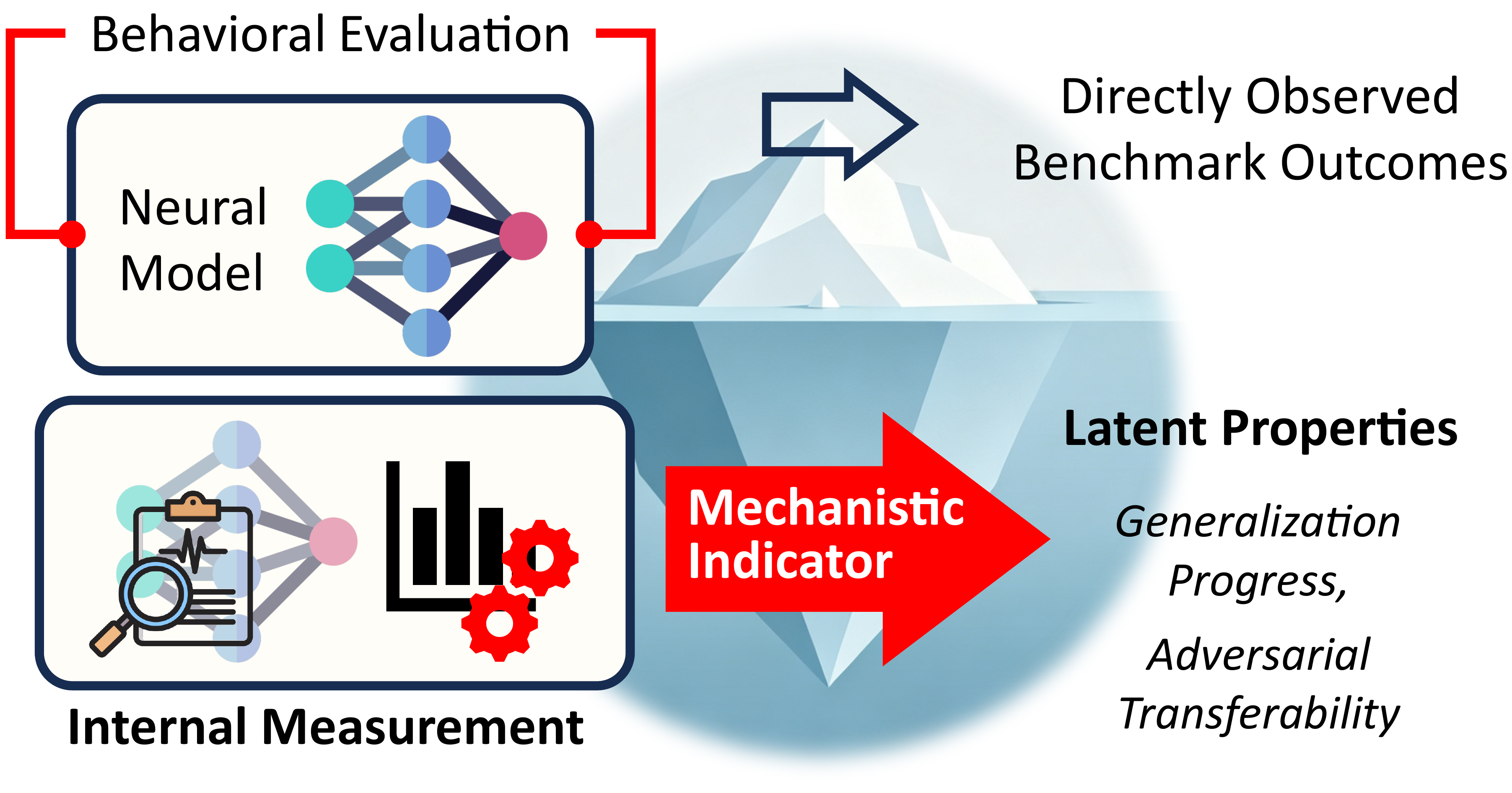}
    \vspace{-1.5em}
    \caption{Internal attribution organization provides indicators of grokking progress and adversarial transfer.}
    \vspace{-0.5em}
    \label{fig:intro_overview}
\end{wrapfigure}

We introduce \textbf{Attribution Vergence}, a framework that quantifies
the effective \textit{vergence} of attributed contributions under feature
aggregation. Our \emph{Aggregation Node Formulation} aligns native computations across
attention and convolution, with the \textit{attribution
preservation} property grounding the measurement to a well-formed attribution problem.
We establish an axiomatic \emph{Attribution Compatibility Conditions}, covering integrated gradient-based and Owen-Shapley axiomatic attribution, as a formal bridge connecting attribution rules with structural measurement, and show the information-theoretic connection, invariance, stability, and computational tractability\footnote{Code implementation is in \url{https://github.com/Attribution-Vergence/toolkits}.}.

To test the indicative ability illustrated in Figure~\ref{fig:intro_overview}, we evaluate the framework on four algorithmic grokking tasks and six generative adversarial transfer directions using held-out seeds and image subsets.
The Attribution Vergence profile achieves larger mean responses than prior general-case analysis tools, \rev{and attains response strengths comparable to task-specific Fourier progress measures without requiring detailed circuit knowledge.}
The response gains of the proposed formulation \rev{and the stability to different attribution choices} are also validated.
\rev{The profiles reveal source-model adversarial transfer indicators shared across targets, and help formulate \textbf{new hypotheses} about underlying computational mechanisms that could be validated through routing interventions, showing the \textbf{mechanism indication} capability.}
Our main contributions are:
\begin{itemize}[leftmargin=1.5em]
    \setlength{\itemsep}{0.25em}
    \setlength{\parskip}{0pt}
    \setlength{\parsep}{0pt}
    \setlength{\topsep}{0.25em}
\item \textbf{Measurement Framework.}
We introduce Attribution Vergence as a measure of the organization of
attributed contributions under aggregation.
The \textit{Aggregation Node Formulation} applies this measurement to modules across attention and convolution, yielding structural profiles under a common principle for studying relations between internal organization and model behavior.

\item \textbf{Theoretical Foundations and Axiomatic Grounding.}
Building on the \textit{Aggregation Node Formulation},  we ground Attribution
Vergence through attribution preservation and axiomatic \textit{Attribution Compatibility Conditions}. We establish an information-theoretic entropy interpretation, signed extremal bounds, coordinate invariance and stability guarantees, and execution schedules with formal time and memory bounds relative to a training step.

\item \textbf{Empirical indicators and structural findings.}
As a novel macroscopic observable of internal aggregation, the Attribution Vergence profile yields stronger mean behavioral responses than prior general-case analysis tools across grokking and adversarial transfer. \rev{
Its structural profiles uncover source-layer transfer indicators shared across targets and help formulate intervention-validated hypotheses about underlying computational mechanisms during grokking.}
\end{itemize}

\section{Preliminaries}
\label{sec:attribution_preliminaries}

\paragraph{Feature attribution.}
Given a neural network and a scalar objective $F(x)$ of its final output,
feature attribution assigns contributions to input features to account
for an observed output or its change relative to a reference. \textit{Shapley attribution} treats features as
players in a cooperative game, with a value function $v(U)$ specifying
the model score for each feature coalition $U$. For a fixed value function,
Efficiency, Symmetry, Dummy, and Linearity uniquely determine the Shapley
allocation~\citep{Shapley1953}. The Owen value extends this allocation to games with prescribed
player groups~\citep{Owen1977Unions}, with hierarchical extensions
applied to image feature attribution~\citep{rashid2026shapbpt}.
\textit{Integrated Gradients} (IG), motivated by the continuous extension of Shapley Value, assigns contributions to input features by integrating their gradients along the straight path
from a baseline to the observed input~\citep{Sundararajan2017}.
The objective, reference, and intervention or path specify the attribution.
Appendix~\ref{sec:background} gives a more detailed mathematical background.

\rev{Attribution is not limited to the inputs.} Let $\mathcal G=(\mathcal V,\mathcal E)$ denote the network's computation
graph, whose nodes are operations and whose edges carry activation tensors.
Internal attribution assigns contributions to selected activation coordinates
with respect to the scalar output $F$. Neuron Conductance extends IG to internal activations~\citep{Dhamdhere2018}, producing a signed internal attribution field $\tS$ for each internal representation.

\vspace{-0.5em}
\paragraph{Behavioral phenomena and interpretations.}
\textit{Grokking} exhibits delayed generalization after
memorization~\citep{Power2022Grokking}. To explore its mechanism, researchers track Fourier
circuit formation in modular addition~\citep{Nanda2023Progress}, compare
the efficiency of memorizing and generalizing circuits
\citep{Varma2023CircuitEfficiency}, and relate representation-space mean local intrinsic
dimension and parameter-space regularization influences to learning progress~\citep{Ruppik2025LID,Eichin2026ExPLAIND}.
\textit{Adversarial transfer} carries perturbation effects from a source
model to target models~\citep{papernot2017practical}. Prior work improves
transfer by suppressing interactions among input perturbation
units~\citep{Wang2021Unified} and amplifying intermediate representation
displacements~\citep{Huang2019ILA}. Extended background is provided in Appendix~\ref{sec:background}.
These phenomena motivate us to construct measurements of attribution organization as a model learns or its inputs are perturbed, connecting internal contributions to generalization and transfer behavior.

\section{The Attribution Vergence Measurement Framework}
\label{sec:mca}

Feature aggregation is a recurring operation in neural computation.
Attention combines contributions from source tokens, convolution combines
local input contributions, and affine projections combine activation
coordinates. We quantify the effective \textit{vergence} of attributed
contributions under these operations.
Appendix~\ref{app:notation} summarizes the notation.

\rev{
Our method is drawn on information-theoretic views of complexity and
research on computational models.
Complexity has been studied from the information perspective and from the computational perspective.
The former concerns the difficulty of transmitting data in a communication
model, as characterized by Shannon entropy~\citep{shannon1948mathematical}, while the latter concerns the
difficulty of solving a problem in a computational model~\citep{arora2009computational}.
Information-perspective complexity has also been applied to prove the computational complexity problems~\citep{chakrabarti2001informational}, and has been extended to networks to indicate their structural properties~\citep{dehmer2011history, li2016structural}.
Another line of research introduces computational models into measures
of data complexity, including Kolmogorov complexity~\citep{Kolmogorov01011968}, and the recently developed \textit{Epiplexity}~\citep{finzi2026entropy}.
We explore an alternative direction by introducing information measures to the algorithm instances in computational models, specifically neural computation graphs, to measure the complexity of attributed circuits and indicate their properties.
This direction is less explored since the classical algorithms themselves are well formalized and have fewer interpretation problems.
The computational model also serves as a formalization tool for axiomatic attribution and an analysis tool for computational tractability in our framework.
}

\subsection{Formulation}
\label{sec:attribution_vergence_framework}

A common measurement across modules requires a consistent attribution
interpretation of the contributions being compared.
Shapley Flow and Recursive Shapley develop attribution methods for
assigning and propagating credit on graphs
\citep{Wang2021ShapleyFlow,Singal2021RecursiveShapley}.
By contrast, our formulation focuses on specifying a common attribution
problem for native aggregation operations across modules.

\paragraph{Aggregation Operator and Attribution Semantics.}
\label{sec:aggregation_and_reduction}
We formalize this correspondence at the level of the computation graph
$\mathcal G$, and model a native aggregation process in $\mathcal G$ as an \textit{aggregation node} $a$, which is a multi-input, single-output computation node. For each neural module, an architecture-specific coordinate mapping instantiates the \textit{Aggregation Node Formulation} and its corresponding attribution-space \textit{Aggregation Operator} $\mathbb A$ acting on a route-indexed pre-aggregation attribution field $\tS$.
This formulation establishes a structure of attribution problem that supports attribution preservation across aggregation: for Neuron Conductance, $\mathbb A[\tS]$ recovers output Conductance, while grouped Owen attribution recovers output Shapley values, as established in Theorem~\ref{thm:attribution_preservation_main}.

\begin{bboxdef}{Aggregation Node Formulation}{aggregation_operator_main}
Let $a\in\mathcal V$ be an aggregation node that combines route-indexed feature inputs into a single output tensor $\tO\in\mathbb R^d$ according to their associated routing weights $w_{y,z}$. Let $\mathcal Y=\{1,\ldots,d\}$ index the unreduced output coordinates $y$, and let $\mathcal Z=\{1,\ldots,K\}$ index the reduced routing coordinates $z$. Each $(y,z)$ defines an input edge
$e_{y,z}:=(e^w_{y,z},e^X_{y,z})$, whose constituent incoming graph edges
carry $w_{y,z}(\xi)$ and $\tX_{y,z}(\xi)$, respectively, for network input $\xi$. Let $\tS_{y,z}$ be an internal attribution of each edge $e_{y,z}$, forming an attribution field $\tS\in\mathbb R^{d\times K}$. The node computation and corresponding attribution-space Aggregation Operator $\mathbb A[\tS]$ are defined by:
\begin{equation}
\label{eq:aggregation_operator}
    \tO_y(\xi)=\sum_{z=1}^{K}w_{y,z}(\xi)\tX_{y,z}(\xi), \quad
    \tS_{y,z}\longleftrightarrow e_{y,z}, \quad
    \mathbb A[\tS]=\sum_{z=1}^{K}\tS_{:,z}\in\mathbb R^d.
\end{equation}
\end{bboxdef}
\begin{figure}[h]
    \centering
        \includegraphics[width=\textwidth]{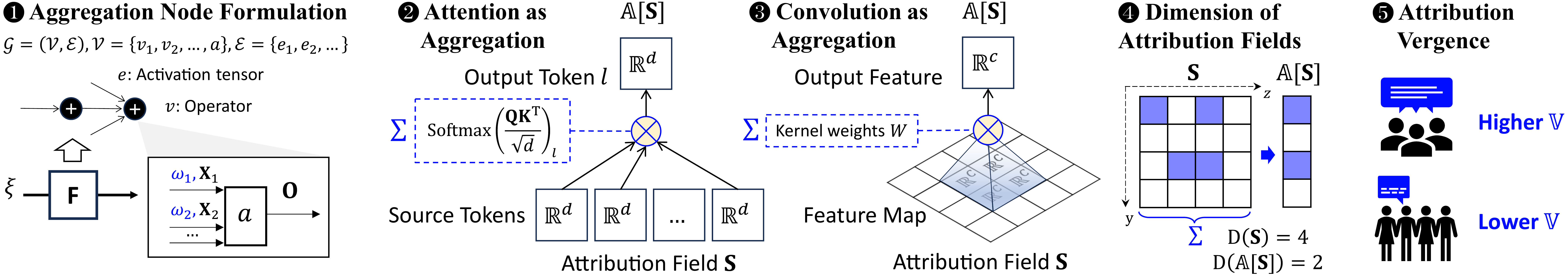}
    \vspace{-1em}
    \caption{Aggregation, as a shared form of information processing across modules, reorganizes attributed contributions from $\tS$ into $\mathbb A[\tS]$. Our measurement is based on the aggregation node formulation $a$ on the computation graph $\mathcal G$, measuring the change in effective dimensionality $\mathrm{D}$.}
    \label{fig:mca_overview}
    \vspace{-0.5em}
\end{figure}

\begin{theorem}[Attribution Preservation under Aggregation (Informal)]
\label{thm:attribution_preservation_main}
Let $F$ be a scalar objective of the network's final output, and let
$\tS$ assign attribution to the input edges of selected aggregation
operations. Under matched attribution contexts (attribution path $\gamma$ or output-coordinate game $\bar v$), aggregation preserves
the corresponding output attribution:
\begin{equation}
\mathbb A[\tS]_y=
\begin{cases}
\operatorname{Cond}_y(F;\gamma),
& \tS \text{ is the input-edge Neuron Conductance field},\\[2pt]
\phi_y(\bar v),
& \tS \text{ sums Owen credits grouped by output}.
\end{cases}
\end{equation}
Formal conditions and proofs are given in
Corollary~\ref{cor:aggregation_cut_continuous} and
Theorem~\ref{thm:owen_aggregation_closure}.
\end{theorem}

\begin{wrapfigure}{r}{0.3\textwidth}
    \centering
    \vspace{-1.5em}
    \includegraphics[width=\linewidth]{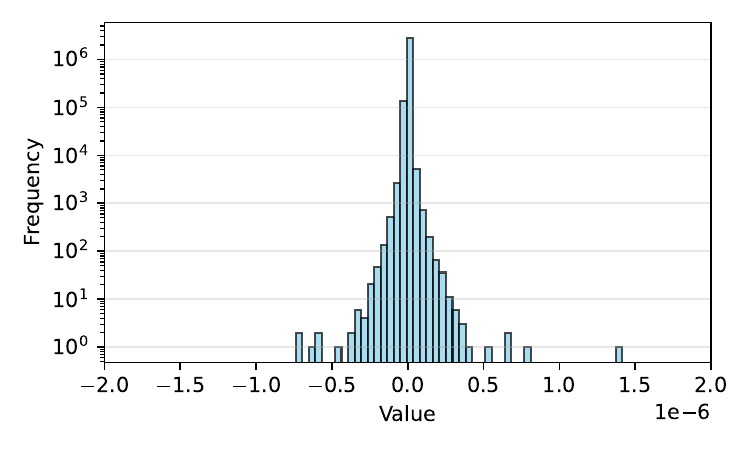}
    \vspace{-2em}
    \caption{Distribution of $\tS$.}
    \vspace{-0.5em}
    \label{fig:attribution_lognormal}
\end{wrapfigure}
\paragraph{Measuring the Change of Effective Dimensionality.}
\label{sec:effective_dimensionality_def}
We characterize attribution organization through effective dimensionality, which accounts for how contributions are distributed across coordinates.
To measure the effective dimensionality of attribution $\tS$
(distribution shown in Figure~\ref{fig:attribution_lognormal}),
we adapt the inverse collision probability $1/{\sum_i p(i)^2}$ of normalized absolute attribution (Definition~\ref{def:effective_dimensionality}).
Related constructions appear in
effective party counts~\citep{laakso1979effective} and sparsity measures~\citep{hoyer2004non}. Entropy and sparsity \rev{statistics have also been used to characterize the complexity of} attribution when evaluating
explanation quality~\citep{entropyevalattribution, sparsityevalattribution}.

\begin{definition}[Effective Dimensionality]
\label{def:effective_dimensionality}
For a nonzero vector $\vv=(\vv_i)_{i=1}^d\in\mathbb R^d$, define its absolute-mass distribution by $p_{|\vv|}(i)=|\vv_i|/\|\vv\|_1$.  Its effective dimensionality is the exponential of the order-$2$ R\'enyi entropy $H_2(p_{|\vv|})$~\citep{Renyi1961}:
\begin{equation}
    \mathrm D(\vv)
    =2^{H_2(p_{|\vv|})}
    =\frac{1}{\sum_{i=1}^d p_{|\vv|}(i)^2}
    =\frac{\|\vv\|_1^2}{\|\vv\|_2^2}.
\end{equation}
\end{definition}
If $k$ coordinates have equal nonzero magnitudes, as an example in Figure~\ref{fig:mca_overview}, $\mathrm D(\vv)=k$,
more mass-concentrated attribution yields a smaller effective count.
Its expression through first and second moments also supports the
analysis and computation developed in the next subsection.
To measure how a neural aggregation node reorganizes the attribution, we introduce \textbf{Attribution Vergence} as the logarithmic change in effective dimensionality from $\tS$ to $\mathbb A[\tS]$, quantifying the effective vergence of attributed contributions.

\begin{bboxdef}{Attribution Vergence}{attribution_vergence_main}
For a non-degenerate attribution field $\tS$ and aggregation operator $\mathbb{A}$, flattening over $(y,z)$ gives $\mathrm D(\tS):=(\sum_z\|\tS_{:,z}\|_1)^2/\sum_z\|\tS_{:,z}\|_2^2$, and \textbf{Attribution Vergence} is defined as the signed logarithmic effective-dimensionality ratio:
\begin{equation}
\label{eq:attribution_vergence_definition}
    \mathbb{V}_{\mathbb{A}}(\tS) := \log_2 \mathrm{D}(\tS) - \log_2 \mathrm{D}(\mathbb{A}[\tS]).
\end{equation}
\end{bboxdef}

Unlike a \textit{divergence}, which is conventionally non-negative, $\mathbb{V}_{\mathbb{A}}$ can be positive, zero, or negative, respectively corresponding to a decrease, preservation, or increase in effective dimensionality under aggregation.  Non-negative $\tS$ satisfy $\mathbb{V}_{\mathbb{A}}(\tS)\ge0$, whereas signed fields admit all three cases (See Theorem~\ref{thm:info_theoretic_bounds_main} in the next subsection).  We therefore use the neutral term \textit{Vergence} to denote this signed dimensional change without implying a non-negative \textit{divergence}.

\paragraph{Architecture Mappings and Attribution Compatibility.}
As shown in Figure~\ref{fig:mca_overview}, attention, convolution, and linear projections instantiate this
formulation through their native coordinate mappings. Each attention
output token and head, convolution output position, or linear projection
at a token defines an aggregation node. These mappings identify the
input and output edges on which attribution is evaluated
(Appendix~\ref{app:architecture_as_aggregation}).
We further introduce \textbf{Attribution Compatibility Conditions} (Definition~\ref{def:attribution_compatibility_conditions} in Appendix)
to formalize the requirements on the paired attribution rules.
Motivated by the \textit{Owen axioms}, we retain Linearity and Null response,
restrict Symmetry to matched attribution problems, and replace global
Efficiency with local Aggregation consistency. Together, these conditions formalize the preservation established above and connect transformations of the attribution
problem to the measurement invariances analyzed in the next subsection.

\subsection{Analysis of Attribution Vergence}
\label{sec:invariance}

Building on the aggregation formulation, we first establish what Attribution Vergence measures and how signed
contributions affect its range. We then characterize the transformations
that preserve its value, its sensitivity to attribution error, and the computational
cost of evaluating profiles across multiple aggregation nodes, with the corresponding algorithmic implementation induced. The logical roadmap of the analysis is shown in Figure~\ref{fig:proof_dependency_overview} in Appendix~\ref{app:proof_v2}.
\paragraph{Coordinate-Positioning Entropy Interpretation and Signed Bounds}
\label{sec:information_identity_main}
Since $\mathrm D(\cdot)$ is defined by R\'enyi effective dimensionality,
$\log_2\mathrm D(\tS)=H_2(p)$ naturally holds the information-theoretic interpretation: by definition, it measures the \textit{uncertainty in selecting an activation coordinate based on the attribution density that defines $p$ on the joint coordinate space $\mathcal Y \times \mathcal Z$}.  %
Intuitively, larger values indicate greater routing-source heterogeneity\rev{, and  since the coordinate range of $\tS$ is restricted to a single network layer, we identify it as a characterization of the \textbf{Local Complexity}.
For a component-wise non-negative $\tS$, the following theorem shows that $\mathbb V_{\mathbb A}(\tS)$ exactly quantifies the reduction of Entropy, or the local complexity,} induced by reducing the route coordinate $Z$.
The proof is in Appendix~\ref{app:coordinate_positioning_entropy_identity} by showing $\mathbb A$ is marginalization over $Z$ in this case.

\begin{theorem}[Coordinate-Positioning Entropy Interpretation]
\label{thm:coordinate_positioning_entropy_identity_main}
Suppose $\tS\ne0$ and every pre-aggregation attribution entry is component-wise non-negative:
$\tS_{y,z}\ge0$ for all $(y,z)$. Then
\begin{equation}
    p(Y=y,Z=z)=\frac{\tS_{y,z}}{\sum_{z',y'}\tS_{y',z'}},
    \quad
    \mathbb V_{\mathbb A}(\tS)=H_2(Y,Z)-H_2(Y).
\end{equation}
\end{theorem}

$H_2(Y,Z)-H_2(Y)$ is a form of conditional R{\'e}nyi entropy~\citep{conditional_renyi_entropy}.
In the signed case, opposite-sign contributions can cancel under $\mathbb A$, so the
absolute-mass distribution induced by $\mathbb A[\tS]$ is generally not the $Y$-marginal of that induced by $\tS$.
In this case, $\mathbb V_{\mathbb A}(\tS)$ measures the difference
in effective dimensionality before and after aggregation,
accounting for both attribution distribution and cancellation.
Whether $\tS$ is component-wise non-negative also affects the range of
$\mathbb V_{\mathbb A}$; nevertheless, the quantity remains bounded, as stated
in the following theorem. The proof and endpoint cases are in Appendix~\ref{app:information_theoretic_bounds}. In the signed case, the edge cases hold when the dominant or non-dominant items in $\tS$ during the summation in $\mathbb{A}$ are canceled. Note that $\mathbb V_{\mathbb A}(\tS) = 0$ if $K = 1$.

\begin{theorem}[Lower and Upper Bounds]
\label{thm:info_theoretic_bounds_main}
For a signed non-degenerate field $\tS$ with $K>1$ and $d\ge1$, the bound of $\mathbb V_{\mathbb A}$ and its component-wise non-negative refinement are:
\begin{equation}
        \min\{0,1-\log_2d\}
    \le\mathbb V_{\mathbb A}(\tS)
    \le\log_2(Kd); \qquad
    \tS_{y,z}\ge0\implies
    0\le\mathbb V_{\mathbb A}(\tS)
    \le\log_2K.
\end{equation}
\end{theorem}

\paragraph{Measurement Invariances and Stability}
\label{sec:universal_stability_main}
A structural measurement should not change when attribution units change
or inactive coordinates are padded. The following result specifies these
invariances under a specified coordinate mapping.
\begin{theorem}[Representation Invariances under a Fixed Coordinate Mapping]
\label{thm:universal_stability_main}
Attribution Vergence $\mathbb V_{\mathbb A}$ satisfies \textbf{(i) attribution-scale invariance:} $\mathbb V_{\mathbb A}(c\tS)=\mathbb V_{\mathbb A}(\tS)$ for $c\ne0$; \textbf{(ii) padding immunity:} Axes of $\tS$ with $\tS_{:,z}=0$ or $\tS_{y,:}=0$ can be added or removed with $\mathbb V_{\mathbb A}$ unchanged; and \textbf{(iii) duplication invariance:} for $r\in\mathbb N_{+}$ and $a\ne0$, let $C_r^a$ duplicate every unreduced coordinate $r$ times with common scale $a$. If $\tS'=C_r^a\tS$ and $\mathbb A'[\tS']=C_r^a\mathbb A[\tS]$, then $\mathbb V_{\mathbb A'}(\tS')=\mathbb V_{\mathbb A}(\tS)$.
\end{theorem}
The proof is given in Appendix~\ref{app:stability_analysis}.
Both $\log_2\mathrm D(\tS)$ and $\log_2\mathrm D(\mathbb A[\tS])$
satisfy attribution-scale invariance and padding immunity. Under the
duplication in (iii), however, each increases by $\log_2 r$.
Applying this to the attribution framework, under the \emph{Attribution Compatibility Conditions} (Definition~\ref{def:attribution_compatibility_conditions}), $\mathbb V_{\mathbb A}$ is invariant under \textbf{(1)} rescaling of the value function, \textbf{(2)} extension of model activations with inactive routes or output coordinates and \textbf{(3)} matched replication of activation coordinates at the aggregation node.
On the other hand, the estimation of the attribution field $\tS$ may induce error. The following result further gives a conditional stability bound.

\begin{theorem}[Perturbation Stability]
\label{thm:perturbation_stability_main}
For a perturbation field $\epsilon$, flatten the pre-aggregation fields over $(y,z)$ and let $\eta$ denote the largest relative perturbation in the $L_1$ and $L_2$ norms. If $\eta<1$, then
\begin{equation}
\begin{aligned}
    \left|\mathbb V_{\mathbb A}(\tS+\epsilon)-\mathbb V_{\mathbb A}(\tS)\right|
    \le 4\log_2\frac{1+\eta}{1-\eta},  \quad
    \eta=\max_{p\in\{1,2\}}
    \left\{
        \frac{\|\epsilon\|_p}{\|\tS\|_p},
        \frac{\|\mathbb A[\epsilon]\|_p}{\|\mathbb A[\tS]\|_p}
    \right\}. \quad (\tS , \mathbb A[\tS] \not= 0)
\end{aligned}
\end{equation}
\end{theorem}

\paragraph{Attribution Instantiation and Computation.}
We instantiate $\tS$ by \textit{decomposing} the Neuron Conductance of each
aggregation output $\tO_y$ across the input edges of the corresponding aggregation node $a$. Along the chosen
attribution path $\gamma$, $\tS_{y,z} = \int_\gamma \partial F/\partial\tO_y \cdot \mathrm d ( w_{y,z}\tX_{y,z} ) $. Paired with the corresponding output Conductance, this construction satisfies the Attribution Compatibility Conditions
(Theorem~\ref{thm:conductance_attribution_compatibility}).
To provide a measurement profile for the entire network, we therefore analyze the time and memory required to compute these
attribution fields and their measurements across $N_{\mathrm{node}}$
aggregation nodes by connecting with the computation in model training.

\begin{theorem}[Attribution Vergence Complexity over Multiple Aggregation Nodes (Informal)]
\label{thm:main_streaming_quotient_complexity}
Let $T_{\mathrm{step}}$ and $\mathrm{Mem}_{\mathrm{step}}$ denote the time and peak memory of one ordinary forward/backward step on the same model, batch, and precision. Consider $N_{\mathrm{node}}$ probed aggregation nodes and an IG path divided into $n$ path-discretization intervals. Under the execution and storage conditions formalized in Appendix~\ref{app:multi_site_complexity}, the discretized statistics can be evaluated in
\begin{equation}
    T_{\mathrm{total}}=O(nT_{\mathrm{step}}),
    \quad
    \mathrm{Mem}_{\mathrm{peak}}
    =O(\min\{n,N_{\mathrm{node}}\}\mathrm{Mem}_{\mathrm{step}}).
\end{equation}
\end{theorem}

The analysis bridges the single training step costs and the measurement costs by reusing $\mathcal G$. For measurement, one forward/backward pass supplies the IG step of all probed aggregation nodes.
However, additional storage is required since the $w_{y,z}, \tX_{y,z}$ across different nodes may correspond to shared intermediate activations during training, but represent distinct routing operations during measurement.
As a step forward, streaming nodewise IG and caching pathwise graph states exchange the $N_{\mathrm{node}}$ and $n$ storage axes, yielding the stated time--memory bound. The formal theorem and proof are in Appendix~\ref{app:multi_site_complexity}, and the corresponding multi-head-attention, convolution, and MLP measurement algorithms are given in Appendix~\ref{app:algorithm_implementation_pseudocode}.
For module-level reduction, we average local $\log_2 \mathrm D(\tS)$, $\log_2 \mathrm D(\mathbb A[\tS])$, and $\mathbb{V}_{\mathbb A}$ values with weights $\|\mathbb A[\tS]\|_1$, which gives greater weight to nodes with larger post-aggregation attribution mass, reducing the influence of low-mass nodes that can be more sensitive to attribution errors, following Theorem~\ref{thm:perturbation_stability_main} (reduction details appear in Appendix~\ref{app:algorithm_implementation_pseudocode}).

\section{Experiments}
\label{sec:experiments}
Given attribution settings, the \textit{Attribution Vergence} framework produces a measurement on each neural module, resulting in a structural profile of attribution organization.
We evaluate the measurement in grokking and adversarial transfer through three
questions: \ding{182} \textbf{Behavioral responsiveness (RQ1).} How strongly
does the proposed measurement respond to the studied behavioral properties,
and what gains does the framework's formulation provide?
\rev{
\ding{183} \textbf{Robustness (RQ2).} How robust are measurement rankings
and behavioral responses under different attribution baselines, objectives,
and paths?
}
\ding{184} \textbf{Attribution organization (RQ3).} What task- and
property-dependent patterns does the measurement of microscopic attribution
organization reveal in grokking and adversarial transfer?

\subsection{Experimental Settings and Statistical Protocol}
\label{sec:experimental_protocol}
\begin{figure}[t]
    \centering
    \begin{minipage}[c]{0.24\textwidth}
        \centering
        \includegraphics[width=\linewidth]{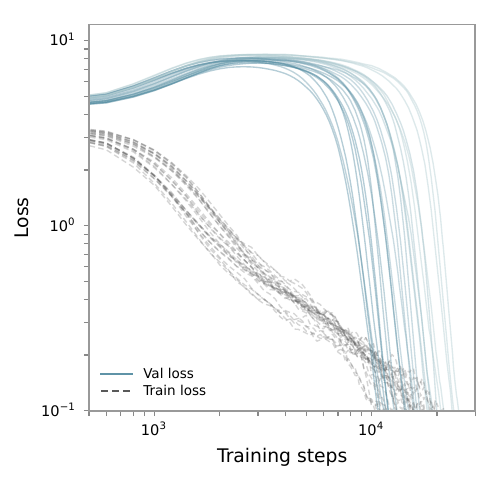}
    \end{minipage}\hfill
    \begin{minipage}[c]{0.74\textwidth}
        \centering
        \includegraphics[width=\linewidth]{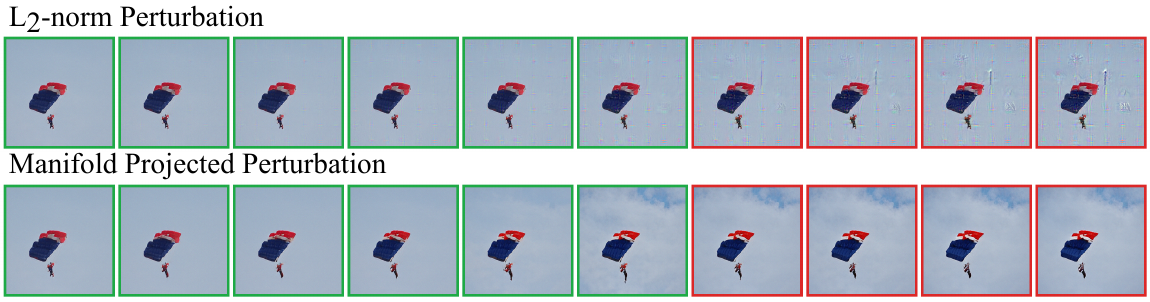}
        \vspace{0.2em}
    \end{minipage}
    \vspace{-1.25em}
    \caption{Illustration of phenomena studied in experiments.
    Left (Grokking): The validation loss drop is delayed compared to the training loss. Training configurations produce different validation-loss
    trajectories.
    Right (Adversarial): Green and red denote correct and incorrect classifications by vision encoders. Perturbations with different constraint structures exhibit different transferability.}
    \vspace{-1em}
    \label{fig:adversarial_partial_design}
\end{figure}

\paragraph{Statistical protocol.}
Each setting specifies the property, measurement sites, response correlation statistic
$\operatorname{CorrStat}$, analysis groups, and data split.
To assess whether a measure reflects a property, we select the site with
the strongest response separately within each group and data fold:
\begin{equation}
\mathrm{site}^*=\operatorname*{arg\,max}_{\mathrm{site}}
\left|\operatorname{CorrStat}
\bigl(\text{property},\mathrm{measure}^{(\mathrm{site})};
\text{selection data}\bigr)\right|.
\end{equation}
In each fold, we fix the selected site and recompute its response on held-out data,
separating selection from evaluation~\citep{CawleyTalbot2010}.
We average response magnitudes over the designated partitions and analysis
groups.

\paragraph{Grokking setting.}\label{sec:grokking_results}
The construction of the grokking model and task is based on~\citep{Ruppik2025LID}.
\ding{182}~\textbf{Measures:}
We measure eight Attention and MLP profile coordinates in a two-block
Transformer over 100 trajectories: four tasks \textit{Add P97, S5 Product, S5 Conjugation, and S5 Sandwich}, five configurations varying learning rate and training
fraction per task, and five seeds per configuration.
Profiles are estimated from a fixed subset of \textbf{training samples} ($1024$ samples for the main experiment).
Prior-work analysis baselines are representation LID~\citep{Ruppik2025LID} and regularization importance from \cite{Eichin2026ExPLAIND}.
\ding{183}~\textbf{Analysis groups \& data splits:}
Tasks define the analysis groups.
For each task, two seeds select sites and the remaining three evaluate
them, and all ten seed partitions are evaluated and averaged.
Each side pools trajectories across all five configurations.
\ding{184}~\textbf{Properties:}
We examine training phase,
training accuracy, and validation accuracy as properties.
The five phases are underfitting, memorization, transition, generalization,
and complete accuracy, defined by training and validation accuracies.
\ding{185}~\textbf{Response statistics:}
For phase, $\operatorname{CorrStat}$ is the \textit{one-way ANOVA
effect size} $\eta^2$; for accuracy, it is \textit{absolute Spearman
correlation} $|\rho|$ or \textit{squared Pearson correlation} $R^2$.
Appendix~\ref{app:grokking_details_setup} specifies the settings.

\paragraph{Adversarial-transfer setting.}\label{sec:adversarial_results}
\ding{182}~\textbf{Construction:}
We study a flow-matching instantiation of generative semantic
attacks~\citep{zhang2024constructing} on vision encoders. A perturbation is
optimized at position $t_p$ on a learned trajectory and transported by the
remaining flow, controlling the form of constraint as shown in Figure~\ref{fig:adversarial_partial_design}. Generator identity $G$, budget $\epsilon$ and momentum $\beta$ vary this construction.
ViT-B/32, ViT-L/14, and ConvNeXt-L each serve as
source model for the other two targets. Each source has 120 configurations with $G$ spanning Pixel Mean Flow
(PMF)~\citep{lu2026onestep}, Representation Autoencoder
(RAE)~\citep{zheng2026diffusion}, and Scalable Interpolant Transformer
(SiT)~\citep{ma2024sit}. Each configuration contains 100 generated clean--adversarial pairs,
ten per ImageNette-10 class. Clean endpoints are generator-specific
and remain fixed across $t_p$, $\epsilon$, and $\beta$.
\rev{Each clean reference image defines both the
perturbation effect being studied and its attribution.}
\ding{183}~\textbf{Measures:}
We measure \textbf{source-model} attention or depthwise-convolution
sites and compare against a grid interaction measure
$\widehat I_{\text{grid}}$ adapted from
\citet{Wang2021Unified} and intermediate feature displacement
(IFD) constructed from the loss in~\citep{Huang2019ILA}.
\ding{184}~\textbf{Groups and splits:}
We evaluate generation responses within each source model and transfer
responses within each source$\to$target direction. We average 10,000 random
class-balanced 50/50 partitions, exchanging selection and evaluation halves
within each partition. Configuration means are computed separately on each side.
\ding{185}~\textbf{Properties \& responses statistics:}
$\operatorname{CorrStat}$ is ANOVA $\eta^2$ for generator identity $G$,
and $|\rho|$ or $R^2$ for injection position $t_p$.
Target responses use partial $|\rho|$ or partial $R^2$ with correct-class image--text similarity, controlling source similarity.
Appendix~\ref{app:exp_setup} provides the full settings.

\subsection{Results}
\label{sec:experimental_results}

\begin{table}[t]
\centering
\scriptsize
\setlength{\tabcolsep}{4pt}
\caption{Property responses in grokking and adversarial transfer. Bold marks the largest response for each statistic. $\mathbb{V}_\mathbb{A}$ has the largest mean phase, validation, and target responses.}
\label{tab:experiment_profile_main}
\vspace{-0.5em}
\newsavebox{\mainResponseTableBox}
\sbox{\mainResponseTableBox}{%
\begin{tabular}{clcccccccccc}
\toprule
 & Task & \multicolumn{5}{c}{Grokking} & \multicolumn{5}{c}{Adversarial transfer} \\[-1pt]
\cmidrule(l{1pt}r{3pt}){3-7}\cmidrule(l{3pt}r{1pt}){8-12}
\addlinespace[2.6pt]
 & \tikz[remember picture,baseline=(prop1.base)]\node[inner sep=0pt,outer sep=0pt] (prop1) {Property}; & \tikz[remember picture,baseline=(prop2.base)]\node[inner sep=0pt,outer sep=0pt] (prop2) {Phase type}; & \multicolumn{2}{c}{\tikz[remember picture,baseline=(prop3.base)]\node[inner sep=0pt,outer sep=0pt] (prop3) {Train acc.};} & \multicolumn{2}{c}{\tikz[remember picture,baseline=(prop4.base)]\node[inner sep=0pt,outer sep=0pt] (prop4) {Val. acc.};} & \multicolumn{3}{c}{\tikz[remember picture,baseline=(prop5.base)]\node[inner sep=0pt,outer sep=0pt] (prop5) {Generation config.};} & \multicolumn{2}{c}{\tikz[remember picture,baseline=(prop6.base)]\node[inner sep=0pt,outer sep=0pt] (prop6) {Target response};} \\[3pt]
 & \tikz[remember picture,baseline=(corr1.base)]\node[inner sep=0pt,outer sep=0pt] (corr1) {Correlation Stat.}; & \tikz[remember picture,baseline=(corr2.base)]\node[inner sep=0pt,outer sep=0pt] (corr2) {$\eta^2$}; & \tikz[remember picture,baseline=(corr3.base)]\node[inner sep=0pt,outer sep=0pt] (corr3) {$|\rho|$}; & \tikz[remember picture,baseline=(corr4.base)]\node[inner sep=0pt,outer sep=0pt] (corr4) {$R^2$}; & \tikz[remember picture,baseline=(corr5.base)]\node[inner sep=0pt,outer sep=0pt] (corr5) {$|\rho|$}; & \tikz[remember picture,baseline=(corr6.base)]\node[inner sep=0pt,outer sep=0pt] (corr6) {$R^2$}; & \tikz[remember picture,baseline=(corr7.base)]\node[inner sep=0pt,outer sep=0pt] (corr7) {$\eta^2_G$}; & \tikz[remember picture,baseline=(corr8.base)]\node[inner sep=0pt,outer sep=0pt] (corr8) {$|\rho|_{t_p}$}; & \tikz[remember picture,baseline=(corr9.base)]\node[inner sep=0pt,outer sep=0pt] (corr9) {$R^2_{t_p}$}; & \tikz[remember picture,baseline=(corr10.base)]\node[inner sep=0pt,outer sep=0pt] (corr10) {Partial $|\rho|$}; & \tikz[remember picture,baseline=(corr11.base)]\node[inner sep=0pt,outer sep=0pt] (corr11) {Partial $R^2$}; \\[5pt]
\midrule
\multirow{7}{*}{\rotatebox[origin=c]{90}{Measure}} & IFD~\citep{Huang2019ILA} & \textemdash & \textemdash & \textemdash & \textemdash & \textemdash & 0.387 & 0.401 & 0.163 & 0.661 & 0.497 \\
 & $\widehat I_{\text{grid}}$~\citep{Wang2021Unified} & \textemdash & \textemdash & \textemdash & \textemdash & \textemdash & 0.416 & 0.220 & 0.058 & 0.298 & 0.152 \\
 & LID~\citep{Ruppik2025LID} & 0.614 & 0.715 & 0.427 & 0.693 & 0.511 & \textemdash & \textemdash & \textemdash & \textemdash & \textemdash \\
 & Reg. Importance~\citep{Eichin2026ExPLAIND} & 0.575 & 0.744 & \textbf{0.591} & 0.745 & 0.522 & \textemdash & \textemdash & \textemdash & \textemdash & \textemdash \\
 & $\log_2\mathrm D(\tS)$ (Ours) & 0.761 & 0.778 & 0.377 & 0.791 & 0.662 & 0.492 & 0.592 & 0.368 & 0.816 & 0.612 \\
 & $\log_2\mathrm D(\mathbb A[\tS])$ (Ours) & 0.612 & 0.693 & 0.303 & 0.757 & 0.527 & 0.642 & 0.553 & 0.324 & 0.772 & 0.571 \\
 & $\mathbb V_{\mathbb A}(\tS)$ (Ours) & \textbf{0.819} & \textbf{0.812} & 0.404 & \textbf{0.826} & \textbf{0.769} & \textbf{0.645} & \textbf{0.711} & \textbf{0.420} & \textbf{0.853} & \textbf{0.622} \\
\bottomrule
\end{tabular}%
\begin{tikzpicture}[remember picture,overlay]
\node[fit=(prop2)(prop3)(prop4)(prop5)(prop6)(corr2)(corr3)(corr4)(corr5)(corr6)(corr7)(corr8)(corr9)(corr10)(corr11),inner xsep=0pt,inner ysep=2.5pt] (headerbounds) {};
\node[fit=(prop2)(corr2),inner xsep=3pt,inner ysep=0pt] (groupbounds2) {};
\path[rounded corners=2pt,fill=black,fill opacity=.06,draw=none] ([yshift=1pt]groupbounds2.west |- headerbounds.north) rectangle (groupbounds2.east |- headerbounds.south);
\node[fit=(prop3)(corr3)(corr4),inner xsep=3pt,inner ysep=0pt] (groupbounds3) {};
\path[rounded corners=2pt,fill=black,fill opacity=.06,draw=none] ([yshift=1pt]groupbounds3.west |- headerbounds.north) rectangle (groupbounds3.east |- headerbounds.south);
\node[fit=(prop4)(corr5)(corr6),inner xsep=3pt,inner ysep=0pt] (groupbounds4) {};
\path[rounded corners=2pt,fill=black,fill opacity=.06,draw=none] ([yshift=1pt]groupbounds4.west |- headerbounds.north) rectangle (groupbounds4.east |- headerbounds.south);
\node[fit=(prop5)(corr7)(corr8)(corr9),inner xsep=3pt,inner ysep=0pt] (groupbounds5) {};
\path[rounded corners=2pt,fill=black,fill opacity=.06,draw=none] ([yshift=1pt]groupbounds5.west |- headerbounds.north) rectangle (groupbounds5.east |- headerbounds.south);
\node[fit=(prop6)(corr10)(corr11),inner xsep=3pt,inner ysep=0pt] (groupbounds6) {};
\path[rounded corners=2pt,fill=black,fill opacity=.06,draw=none] ([yshift=1pt]groupbounds6.west |- headerbounds.north) rectangle (groupbounds6.east |- headerbounds.south);
\end{tikzpicture}%
}%
\ifdim\wd\mainResponseTableBox>\textwidth
  \resizebox{\textwidth}{!}{\usebox{\mainResponseTableBox}}%
\else
  \usebox{\mainResponseTableBox}%
\fi
\vspace{-0.5em}
\end{table}

\begin{table}[t]
\centering
\scriptsize
\setlength{\tabcolsep}{2.5pt}
\caption{\rev{On S5 Product and S5 Conjugation, $\mathbb V_{\mathbb A}$ achieves responses to phase type and validation accuracy comparable to those of task-specific Fourier-based Gini statistics, with reduced reliance on detailed knowledge of circuit mechanisms.}}
\label{tab:grokking_fourier_gini_responses}
\vspace{-1em}
\resizebox{\linewidth}{!}{%
\begin{tabular}{l*{12}{c}}
\toprule
\multirow{2}{*}{Response} & \multicolumn{3}{c}{Add P97} & \multicolumn{3}{c}{S5 Product} & \multicolumn{3}{c}{S5 Conjugation} & \multicolumn{3}{c}{S5 Sandwich} \\
\cmidrule(lr){2-4}\cmidrule(lr){5-7}\cmidrule(lr){8-10}\cmidrule(lr){11-13}
 & $\mathbb V_{\mathbb A}$ & \shortstack{Mod97 Fourier\\Gini ($W_{\mathrm{in}}$)} & \shortstack{Mod97 Fourier\\Gini ($W_{\mathrm{out}}$)} & $\mathbb V_{\mathbb A}$ & \shortstack{S5 Fourier\\Gini ($W_{\mathrm{in}}$)} & \shortstack{S5 Fourier\\Gini ($W_{\mathrm{out}}$)} & $\mathbb V_{\mathbb A}$ & \shortstack{S5 Fourier\\Gini ($W_{\mathrm{in}}$)} & \shortstack{S5 Fourier\\Gini ($W_{\mathrm{out}}$)} & $\mathbb V_{\mathbb A}$ & \shortstack{S5 Fourier\\Gini ($W_{\mathrm{in}}$)} & \shortstack{S5 Fourier\\Gini ($W_{\mathrm{out}}$)} \\
\midrule
Phase $\eta^2$ & 0.748 & 0.512 & \textbf{0.892} & 0.914 & \textbf{0.929} & 0.908 & \textbf{0.707} & 0.508 & 0.687 & 0.897 & 0.920 & \textbf{0.944} \\
Train Acc. $|\rho|$ & 0.614 & \textbf{0.618} & 0.554 & 0.526 & 0.524 & \textbf{0.637} & 0.705 & 0.566 & \textbf{0.746} & 0.741 & 0.770 & \textbf{0.786} \\
Train Acc. $R^2$ & \textbf{0.405} & 0.143 & 0.242 & \textbf{0.329} & 0.060 & 0.072 & 0.160 & 0.133 & \textbf{0.288} & \textbf{0.258} & 0.175 & 0.248 \\
Val. Acc. $|\rho|$ & 0.817 & 0.830 & \textbf{0.976} & 0.823 & 0.818 & \textbf{0.858} & 0.826 & 0.755 & \textbf{0.845} & 0.892 & 0.916 & \textbf{0.952} \\
Val. Acc. $R^2$ & 0.705 & 0.506 & \textbf{0.902} & \textbf{0.885} & 0.882 & 0.854 & \textbf{0.693} & 0.517 & 0.660 & 0.847 & \textbf{0.966} & 0.939 \\
\bottomrule
\end{tabular}%
}
\vspace{-1em}
\end{table}

\paragraph{Behavioral responses and comparison (RQ1).} \ding{182} \textbf{Comparison of analysis tools from prior work.}
As shown in Table~\ref{tab:experiment_profile_main},
for grokking, $\mathbb V_\mathbb A(\tS)$ has
larger mean phase and validation accuracy responses than LID and \textit{Reg. Importance}, despite exhibiting a weaker $R^2$ correlation with training accuracy, which demonstrates that $\mathbb V_\mathbb A(\tS)$ serves as an effective indicator of grokking progress rather than training accuracy.
For Val. Acc., $\mathbb V_\mathbb A(\tS)$'s mean $R^2$ reaches $0.769$,
compared with $0.511$ for LID and $0.522$ for \textit{Reg. Importance}.
The mean phase and validation advantages of $\mathbb V_\mathbb A(\tS)$ also persist across different numbers of measured samples
$N=64,256,1024$ (Table~\ref{tab:grokking_sampling_stability}).
For adversarial transfer, it exceeds both
$\widehat I_{\mathrm{grid}}$ and IFD in all five mean responses.
In particular, its average transferability correlation (source-controlled target similarity) reaches $0.853$ in partial $|\rho|$ and $0.622$ in partial $R^2$,
compared with $0.661$ and $0.497$, respectively, for IFD.
\ding{183} \textbf{Gains from the framework formulation.}
Both $\log_2\mathrm D(\tS)$ and $\mathbb V_\mathbb A(\tS)$ have stronger mean
responses than $\log_2\mathrm D(\mathbb A[\tS])$ for grokking phase and
validation accuracy, injection position, and target transfer. The logical
route field made accessible by our formalization and computation thus
provides organization information that the aggregated output summary alone
does not express as strongly. By comparing the input-side and output-side
measurements, $\mathbb V_{\mathbb A}(\tS)$ further strengthens mean
responses: $\mathbb V_{\mathbb A}(\tS)$ has higher mean responses than
$\log_2\mathrm D(\tS)$ across all ten evaluated response properties.
More variants of formulation are also compared in Appendix~\ref{app:renyi_order_comparison}.
Task-, architecture-, and direction-specific analyses appear in
Appendix~\ref{app:grokking_results_details} for Grokking and~\ref{app:adv_image_holdout} for Adversarial Transfer.
\rev{
\ding{184} \textbf{Comparison with task-specific progress measures.}
Earlier studies of modular-addition grokking~\citep{Nanda2023Progress}
and subsequent work on group operations, including $S_5$~\citep{Chughtai2023Universality},
identify generalizing circuits and use this mechanistic understanding
to construct progress measures. \citet{Nanda2023Progress} also discuss
progress measures that require less human understanding of detailed
mechanisms. Table~\ref{tab:grokking_fourier_gini_responses} shows that
$\mathbb V_{\mathbb A}(\tS)$ achieves \textit{Val. Acc.} and \textit{Phase Type} responses
comparable to the task-specific Fourier statistics using a common construction, especially S5 Product and Conjugation, thereby addressing the need for progress
indicators with reduced reliance on detailed circuit knowledge.
}

\begin{wrapfigure}{r}{0.6\textwidth}
    \centering
    \vspace{-0.7\baselineskip}
    \includegraphics[width=\linewidth]{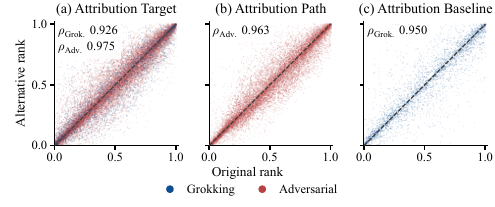}
    \captionsetup{font=footnotesize}
    \vspace{-2em}
    \caption{Ranking similarity across attribution choices.
    Rankings are broadly consistent across targets, paths,
    and the baselines.}
    \label{fig:attribution_choice_ranks}
    \vspace{-0.5\baselineskip}
\end{wrapfigure}

\vspace{-0.5em}
\paragraph{Robustness (RQ2).}
Figure~\ref{fig:attribution_choice_ranks} compares measurement rankings
under different \textbf{attribution targets} (\textit{detailed in Appendix~\ref{app:adversarial_attribution_choices} and Appendix~\ref{app:grokking_attribution_choices}}), \textbf{paths} (\textit{straight or generator trajectory}), and \textbf{baselines} (\textit{zero embedding or mean embedding in Grokking}).
These variations maintain comparable property responses for Val. Acc.
and Adv. Transfer, with the straight path yielding an even higher
response for Adv. Transfer. For other properties, such as generator
identity $G$ and generation parameters $t_p$, responses are stronger along
the generator trajectory. Grokking experiments with fewer measurement
samples (Appendix~\ref{app:grokking_results_details}) and experiments
with different numbers of integration steps
(Appendix~\ref{app:integration_precision}) further demonstrate the
robustness of the measurement. This robustness benefits from the
perturbation stability of $\mathbb V_{\mathbb A}$
(Theorem~\ref{thm:perturbation_stability_main}) and the weighting
scheme designed on this basis.

\FloatBarrier

\begin{figure}[h]
    \centering
    \vspace{-0.5em}
    \includegraphics[width=\textwidth]{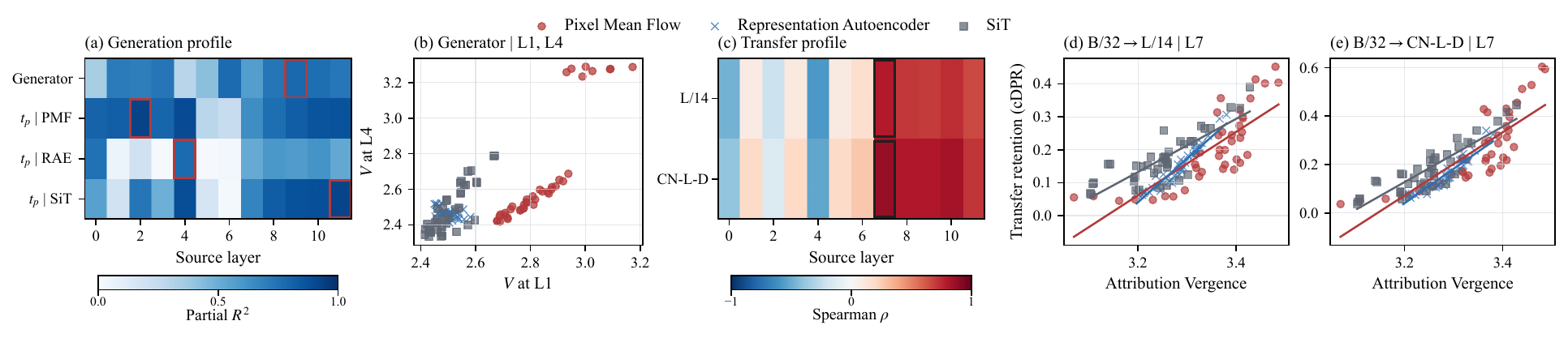}
    \vspace{-2em}
    \caption{Generation and adversarial transfer in ViT-B. (a) Generation response profiles; outlined cells mark selected maximal response sites. (b) Generator organization in the L1--L4 $\mathbb{V}_\mathbb{A}$ plane; (c) Transfer response profiles; (d,e) Associations with transfer retention for ViT-L and ConvNeXt.
    }
    \label{fig:adv_vitb_profile_scatter_heatmap}
    \vspace{-0.5em}
\end{figure}

\vspace{-0.5em}
\paragraph{Generator-dependent attribution organization (RQ3).}
For ViT-B, within-generator $t_p$ responses peak at L2 for PMF,
L4 for RAE, and L11 for SiT, while joint L1--L4 measurements show
distinct generator-associated distributions (Figure~\ref{fig:adv_vitb_profile_scatter_heatmap}). Across all three source models, PMF produces pronounced early-layer
$t_p$ responses, consistent with its operation directly in pixel space
rather than the latent spaces used by RAE and SiT
(Figure~\ref{fig:adv_additional_source_profiles}).
Meanwhile, different targets share a transfer-response peak within
each source, where greater $\mathbb V_{\mathbb A}(\tS)$ accompanies
stronger transfer (Figure~\ref{fig:adv_vitb_profile_scatter_heatmap}c--e).
As a scalar indicator of generative adversarial transfer, $\mathbb V_{\mathbb A}(\tS)$
also exhibits stronger mean source-controlled responses than injection position $t_p$ or
momentum $\beta$ individually (Tables~\ref{tab:adv_target_sites_v2}
and~\ref{tab:adv_parameter_paired}; Appendix~\ref{app:paired_response_comparisons}).
These results suggest that \textbf{attribution organization responds
to different perturbation properties at different layers}, and the transfer-retention peaks are distinct from the generation-response peaks.
\citet{Wang2021Unified} link several conventional transfer attacks to
reduced Shapley interactions among input perturbations.
In our experiments, the positive association between $\mathbb V_{\mathbb A}$ and transfer concerns attribution organization within source-model aggregation operations.
Complex semantic features shared across models may require combinations
of distributed microscopic contributions.
Generative perturbations that engage these combinations could therefore produce misleading evidence shared across models, with higher $\mathbb V_{\mathbb A}$ reflecting more effective input attribution dimensions relative to those present in the aggregated output.
Together with the shared source-layer peak, these observations suggest that transferable adversarial features in generative perturbations engage a common organization of attributed contributions in the source model.

\begin{figure}[t]
    \centering
    \includegraphics[width=\linewidth]{figures/Exp_Mech_Analysis.pdf}
    \vspace{-1em}
\caption{\textbf{Left:} Across training on Add P97 and S5 Product, Attention L0
$\mathbb V_{\mathbb A}$ correlates with both validation accuracy and Fourier Gini,
tracking circuit formation after training accuracy saturates yet changing in opposite
directions across the two tasks. \textbf{Center:} Mechanistic conjecture indicated by
Layer-0 Attention $\mathbb V_{\mathbb A}$: additive within-head operand merging on
commutative Add P97 ($\mathbb V_{\mathbb A}\uparrow$) versus ordered, role-preserving
transport across heads on non-commutative S5 Product ($\mathbb V_{\mathbb A}\downarrow$).
\textbf{Right:} Stage-wise net-direction shifts on last-token sites from fitting
(First$\to$Train95) to generalization (Train95$\to$Val99) motivate the
\textit{Task-dependent Local Complexity Reorganization} hypothesis.
}
    \label{fig:grokking_dynamic_indicators}
    \vspace{-1em}
\end{figure}

\rev{

\vspace{-0.5em}
\paragraph{From attribution profiles to circuit hypotheses (RQ3).}
To discover mechanistic knowledge beyond behavioral correlation, we use
$\mathbb V_{\mathbb A}$ not only to track generalization progress, but also to formulate
concrete circuit hypotheses that can be tested through interventions.
We first focus on the following phenomena indicated by $\mathbb V_{\mathbb A}$: comparing Attention L0
$\mathbb V_{\mathbb A}$ against Fourier concentration reveals a sharp cross-task
divergence (Figure~\ref{fig:grokking_dynamic_indicators}, left). As Fourier Gini rises,
Attention L0 $\mathbb V_{\mathbb A}$ correlates positively on commutative Add P97 (reaching
$+0.89$ with embedding Gini) yet negatively across all three non-commutative S5 tasks
(Appendix~\ref{app:grokking_additional_validation}).

To translate this divergence into a testable mechanism, we decompose $\mathbb V_{\mathbb A}$
based on the bound analysis of Theorem~\ref{thm:info_theoretic_bounds_main}
(Appendix~\ref{app:grokking_local_reorganization}), locating the primary divergence in how
total attribution is distributed across input tokens. This motivates a circuit conjecture of
\textbf{within-head operand merging} in Add P97 versus \textbf{role-preserving operand
transport} across heads in S5 Product (Figure~\ref{fig:grokking_dynamic_indicators}, center).
Direct attention interventions test both predictions. On Add P97, enforcing within-head
operand merging yields lower validation loss than all six cross-head operand separation partitions
across five seeds ($30/30$ comparisons). On S5 Product, only the nearest separation
aligned with the learned head roles preserves $100\%$ validation accuracy and attains lower
loss than within-head operand merging ($5/5$ seeds), whereas all five role-mismatched
partitions degrade loss relative to within-head operand merging. Moreover, swapping the attribution-identified operand attention weights
($a\leftrightarrow b$) in the final seed-0 S5 Product model drops $ab$ accuracy from
$100\%$ to $6.34\%$ while raising agreement with the reversed product $ba$ from $5.93\%$
to $72.61\%$, confirming that hypotheses formulated from $\mathbb V_{\mathbb A}$ guide
effective functional interventions.

Placing these Layer-0 circuits across the full network exposes stage-dependent
reorganization across layers (Figure~\ref{fig:grokking_dynamic_indicators}, right;
Figure~\ref{fig:grokking_vergence_phase_portrait}).
Before training accuracy reaches $95\%$ (Train95), last-token $\mathbb V_{\mathbb A}$
predominantly increases across both Attention and MLP layers. During subsequent
generalization to $99\%$ validation accuracy (Train95--Val99), however, Add P97 splits into
Attention increases against MLP decreases, whereas S5 tasks invert Attention L0 from
fitting-stage increases to unanimous decreases ($72/72$) alongside widespread MLP reductions.
As $\log_2 \mathrm{D}(\tS)$ characterizes the entropy of the
local attribution distribution, these findings extend the
nonlinear compression account of
grokking~\citep{Liu2023GrokkingCompression} and motivate the
\textbf{Task-dependent Local Complexity Reorganization hypothesis}
(Appendices~\ref{app:grokking_additional_validation}
and~\ref{app:grokking_local_reorganization}):
generalization redistributes computational complexity across
modules according to the algebraic structure of the task,
and the need to coordinate this redistribution contributes
to prolonged memorization.
}

\section{Conclusion}
\label{sec:conclusion}
We introduce Attribution Vergence as a common, computable measurement
of attribution organization under feature aggregation. Experiments support response gains from the formulation and relative measurement, while revealing shared source indicators of generative adversarial transfer and reorganization across layers during algorithmic grokking. Overall, the framework discovers a novel observable and provides a measurement tool toward a scientific understanding of AI models. Limitations and potential future work are discussed in Appendix~\ref{sec:limitations_future_work}.

\subsection*{Acknowledgments}
This work is supported by the National Cyber Security-National Science and Technology Major Project (2025ZD1503702) and the National Natural Science Foundation of China (Grant No. 62506347, Grant No. 62525601, Grant No. 62476018, and Grant No. T2588101).  We also thank the reviewers for their valuable feedback.

\subsection*{AI use statement}
\textbf{Method parts}. The following parts were constructed by human authors without using generative AI tools: formulation, theorem proposal, proof sketch initiation, experiment task construction, algorithm construction, organization of the main paper and the appendix. The following parts were discussed with LLMs and finalized by the authors: experimental statistical protocols, proofs of the upper and lower bounds (the extreme cases were constructed by human, and the bound extension was then refined with LLM). We adapted the feedbacks from PAT automated pre-submission feedback to refine the experiment and retrieving related works. We checked LLM feedback for potential plagiarism through a manual literature survey, and we verified the proof using Lean.

\textbf{Execution parts}. The following parts have been implemented by human authors with LLM checks \& feedback: Detailed construction of formalization \& axioms. Algorithm implementation and coding architecture design. Experiment arrangement and settings instantiation. Writing of the main paper. The following parts are partially implemented by LLMs with human author \& LLM checks: Experiment script coding. Algorithm implementation refinement. Experiments execution. Proof writing. Polishing the Main Paper and writing the Appendices. We have reviewed all AI-assisted work and code.

We take responsibility for the final content of this work, including text or artifacts produced with the aid of generative AI.

\bibliography{references}
\bibliographystyle{iclr2027/iclr2027_conference}

\newpage

\begingroup
\setcounter{tocdepth}{2}
\setstretch{1}
\setlength{\parskip}{3pt}
\makeatletter
\renewcommand{\l@section}[2]{%
    \addpenalty{-\@highpenalty}%
    \vskip 6pt%
    {\bfseries\@dottedtocline{1}{0em}{1.8em}{#1}{#2}}}
\renewcommand{\l@subsection}{\@dottedtocline{2}{1.8em}{2.8em}}
\makeatother
\tableofcontents
\endgroup

\newpage
\appendix
\counterwithin{table}{section}
\counterwithin{figure}{section}
\renewcommand{\theHtable}{\theHsection.\arabic{table}}
\renewcommand{\theHfigure}{\theHsection.\arabic{figure}}
\renewcommand{\topfraction}{0.9}
\renewcommand{\bottomfraction}{0.9}
\renewcommand{\textfraction}{0.05}
\renewcommand{\floatpagefraction}{0.85}
\setcounter{topnumber}{3}
\setcounter{bottomnumber}{3}
\setcounter{totalnumber}{5}
\section{Notation}
\label{app:notation}

\begingroup
\footnotesize
\begin{longtable}{@{}p{0.17\textwidth}p{0.62\textwidth}p{0.14\textwidth}@{}}
    \toprule
    \textbf{Symbol} & \textbf{Description} & \textbf{Ref.} \\
    \midrule
    \endfirsthead
    \toprule
    \textbf{Symbol} & \textbf{Description} & \textbf{Ref.} \\
    \midrule
    \endhead
    \midrule
    \multicolumn{3}{r}{Continued on next page} \\
    \endfoot
    \bottomrule
    \endlastfoot

    \multicolumn{3}{l}{\textit{Aggregation Node Formulation}} \\*
    $F$ & Scalar objective of the network's final output. & Sec.~\ref{sec:attribution_preliminaries} \\
    $\mathcal G=(\mathcal V,\mathcal E)$, $a$ & Computation graph and an aggregation node. & Def.~\ref{def:aggregation_node_detailed} \\
    $\mathcal Y$, $d$ & Unreduced output-coordinate set and its size $d=|\mathcal Y|$. & Def.~\ref{def:aggregation_operator_main} \\
    $\mathcal Z$, $K$ & Routing-coordinate set and its size $K=|\mathcal Z|$. & Def.~\ref{def:aggregation_operator_main} \\
    $w_{y,z}$, $\tX_{y,z}$, $\tO_y$ & Routing weight, feature input and output. & Def.~\ref{def:aggregation_operator_main} \\
    $e_{y,z}$ & Logical input edge for output $y$ and route $z$. & Def.~\ref{def:aggregation_node_detailed} \\
    $\tS\in\mathbb R^{d\times K}$ & Signed input-edge attribution field, with credit $\tS_{y,z}$ assigned to $e_{y,z}$. & Def.~\ref{def:aggregation_operator_main} \\
    $\mathbb A$ & Attribution-space aggregation operator, $\mathbb A[\tS]_y=\sum_z\tS_{y,z}$. & Def.~\ref{def:aggregation_operator_main} \\

    \midrule
    \multicolumn{3}{l}{\textit{Attribution, Games, and Compatibility}} \\*
    $\mathrm{IG}_i(x)$ & Integrated Gradients attribution of input feature $i$. & App.~\ref{sec:background} \\
    $\operatorname{Cond}(F;\gamma,\tO_y)$ & Neuron Conductance of output coordinate $\tO_y$ along attribution path $\gamma$. & Thm.~\ref{thm:attribution_preservation_main} \\
    $\mathcal N_y$, $\mathcal N$, $\mathcal P$ & Constituent-edge group for output $y$, full player set, and routing partition. & Def.~\ref{def:antichain_attribution_games} \\
    $v$, $\bar v$ & Input-edge and output-coordinate games for objective $F$. & Def.~\ref{def:antichain_attribution_games} \\
    $\phi_i(v)$ & Shapley allocation to player $i$ in game $v$. & App.~\ref{sec:background} \\
    $\operatorname{Ow}_e(v,\mathcal P)$ & Owen allocation to constituent edge $e$ under partition $\mathcal P$. & Thm.~\ref{thm:owen_aggregation_closure} \\
    $\tS^F_{\mathrm{post},y}$ & Independently specified attribution to output coordinate $y$. & Def.~\ref{def:attribution_compatibility_conditions} \\

    \midrule
    \multicolumn{3}{l}{\textit{Effective Dimensionality and Attribution Vergence}} \\*
    $p_{|\vv|}(i)$ & Normalized absolute attribution mass $|\vv_i|/\|\vv\|_1$. & Def.~\ref{def:effective_dimensionality} \\
    $H_2(p)$ & Base-$2$ R\'enyi entropy of order two. & Def.~\ref{def:effective_dimensionality} \\
    $\mathrm D(\vv)$ & Effective dimensionality $\|\vv\|_1^2/\|\vv\|_2^2$, for $\vv\ne0$. & Def.~\ref{def:effective_dimensionality} \\
    $\mathrm D(\tS)$, $\mathrm D(\mathbb A[\tS])$ & Effective dimensionalities before and after aggregation. & Def.~\ref{def:attribution_vergence_main} \\
    $\mathbb V_{\mathbb A}(\tS)$ & Attribution Vergence $\log_2\mathrm D(\tS)-\log_2\mathrm D(\mathbb A[\tS])$. & Def.~\ref{def:attribution_vergence_main} \\

    \midrule
    \multicolumn{3}{l}{\textit{Computational Complexity}} \\*
    $n$, $N_{\mathrm{node}}$ & Numbers of integration intervals and probed aggregation nodes. & App.~\ref{app:multi_site_complexity} \\
    $T_{\mathrm{step}}$, $\mathrm{Mem}_{\mathrm{step}}$ & Work and peak storage of one forward--reverse execution. & Def.~\ref{def:forward_reverse_graph_execution} \\

    \midrule
    \multicolumn{3}{l}{\textit{Experimental Responses}} \\*
    $\rho$, $|\rho|$ & Spearman rank correlation and its magnitude. & App.~\ref{app:grokking_details_setup} \\
    $R^2$, partial $R^2$ & Squared Pearson correlation and squared Pearson partial correlation. & App.~\ref{app:grokking_linear_controls} \\
    $\eta^2$ & One-way ANOVA effect size for phase or generator identity. & Sec.~\ref{sec:experimental_protocol} \\
    $G$, $t_p$ & Generator identity and perturbation injection position. & Sec.~\ref{sec:adversarial_results} \\
    $\epsilon$, $\beta$ & Attack budget and optimizer momentum coefficient. & App.~\ref{app:exp_setup} \\
    $\mathrm{sim}_S$, $\mathrm{sim}_T$ & Mean source and target correct-class image--text similarities. & App.~\ref{app:adv_layerwise_results} \\
    $\mathrm{cDPR}$ & Conditional Directional Preservation Ratio for transfer retention. & Eq.~\ref{eq:cdpr} \\
\end{longtable}
\endgroup

\section{Background and Related Work}
\label{sec:background}

This section positions Attribution Vergence relative to prior work on delayed generalization and adversarial transferability, and then reviews the attribution and information-theoretic foundations used by our framework.

\subsection{Key Phenomena Studied}

\paragraph{Grokking}\label{par:background_grokking}
Grokking describes a long-delayed transition in which a model can remain fitted to its training set for an extended interval before it acquires a solution that generalizes~\cite{Power2022Grokking}. This gap between abrupt behavior and gradual learning has prompted accounts based on structured representations and phase diagrams~\cite{Liu2022GrokkingTheory}, circuit efficiency~\cite{Varma2023CircuitEfficiency}, nonlinear compression~\cite{Liu2023GrokkingCompression}, and lazy-to-rich feature learning~\cite{Kumar2024LazyRich}. More directly, the reverse engineering of small Transformers by \cite{Nanda2023Progress} reveals Fourier-based circuits and continuous progress measures spanning memorization, circuit formation, and cleanup in modular addition. \cite{Ruppik2025LID} use local intrinsic dimension (LID)~\cite{LID} to characterize dataset-level hidden-representation geometry with a task-independent statistic.
Attribution Vergence complements task-specific circuit recovery and dataset-level representation geometry by measuring target-conditioned attribution reorganization at aggregation nodes with a computation-graph-grounded, aggregation-relative observable.

\paragraph{Adversarial Transfer}\label{par:background_adversarial_transfer}
An adversarial example $x_{\mathrm{adv}}=x+\delta$ changes a model's prediction while keeping $\delta$ small under a norm or perceptual constraint~\cite{Szegedy2013,Goodfellow2014}. Transferability occurs when a perturbation optimized on a source model also affects held-out target models, enabling practical black-box attacks~\cite{papernot2017practical}. Research has therefore followed a chain from the vulnerable signal to the shared structure that makes it transferable. Non-robust features~\cite{Ilyas2019} and superposition~\cite{Stevinson2025Superposition} describe what perturbations may exploit in learned representations, whereas adversarial subspaces~\cite{Tramer2017Space},
gradient alignment~\cite{Demontis2019Transfer}, and the
manifold attack model~\cite{Chen2023TransferTheory}
provide complementary geometric accounts of transferability.

Related to internal mechanism and attribution, the Intermediate Level Attack of \cite{Huang2019ILA} improves black-box transfer by amplifying a source-model intermediate-feature displacement and gives a source-only procedure for choosing the attacked layer. Attribution-based approaches use input Shapley interactions to analyze and enhance families of transfer attacks~\cite{Wang2021Unified}, or use Grad-CAM-derived attention to construct transferable attacks~\cite{Wang2021DAS}. Building on these findings about intermediate features, output deviations, and attribution structure, we measure how target-conditioned decision credit reorganizes at an internal aggregation node.
Recent generative semantic attacks move beyond perturbations whose final form is restricted to a fixed $L_p$ ball~\cite{zhang2024constructing}. Our experiments instantiate this direction with flow-matching trajectories, while related diffusion-based adversarial attacks suggest that transport through learned generative structure can offer a potential advantage for cross-model transfer~\cite{hu2025exploring}. Our source-model statistic is fixed before any target evaluation. The target is held out during perturbation generation and source-profile computation and enters only through post-hoc transfer-retention or target-similarity evaluation.

\subsection{Mathematical Background of Shapley Value and R\'enyi Entropy}

\paragraph{Shapley Value and Linearity Axioms}
The formal quest for model interpretability often seeks to distribute the outcome of a machine learning system among its input features. This credit-assignment problem maps directly to cooperative game theory, where a characteristic function $v:2^N\to\mathbb R$ evaluates the payoff of a coalition of features $S\subseteq N$. The Shapley value~\cite{Shapley1953} is the unique allocation satisfying Efficiency, Symmetry, Dummy, and Linearity, where Linearity combines Additivity and scalar homogeneity:
\begin{equation}
    \phi_i(v) = \sum_{S \subseteq N \setminus \{i\}} \frac{|S|! (|N| - |S| - 1)!}{|N|!} \left[ v(S \cup \{i\}) - v(S) \right]
\end{equation}
Efficiency guarantees that the attributions recover the total payoff difference, $\sum_{i\in N}\phi_i(v)=v(N)-v(\emptyset)$, whereas Linearity states that $\phi_i(av+bw)=a\phi_i(v)+b\phi_i(w)$. The former supplies attribution completeness and the latter permits attributed decision credit to be combined without changing its accounting semantics.

\paragraph{Graph-Based and Compositional Attribution}
Graph structure has previously been incorporated into attribution through several complementary formulations. Neural networks have been treated as structural causal models for interventional attribution~\cite{Chattopadhyay2019CausalAttribution}. Shapley Flow assigns credit to edges of a directed acyclic graph and characterizes a graph-level extension of the Shapley axioms~\cite{Wang2021ShapleyFlow}, while Recursive Shapley Value describes how source effects propagate through graphical models under flow-based axioms~\cite{Singal2021RecursiveShapley}. DeepLIFT propagates reference-relative contributions through neural layers~\cite{Shrikumar2017DeepLIFT}, and G-DeepSHAP propagates local attributions through a series of models while enforcing layerwise Efficiency~\cite{Chen2022GDeepSHAP}.
Building on these graph-based and compositional approaches, the Aggregation Node Formulation uses the computation graph to define a local multiply--add aggregation node, distinguishes shared activation tensors from distinct aggregation-node input edges, and assigns decision credit as input-edge attribution.

\paragraph{R\'enyi Entropy, Collision Entropy, and Effective Hash Dimension}
For a discrete probability distribution $p$, the R\'enyi entropy of order $\alpha\ne1$ is~\cite{Renyi1961}
\begin{equation}
    H_\alpha(p)=\frac{1}{1-\alpha}\log_2\left(\sum_i p_i^\alpha\right).
\end{equation}
At $\alpha=2$, the inner sum has an operational collision meaning: for independent draws $X,X'\sim p$,
\begin{equation}
    C_2(p):=\Pr[X=X']=\sum_i p_i^2,
    \qquad
    H_2(p)=-\log_2 C_2(p).
\end{equation}
Thus the exponential $N_{\mathrm{eff}}^{(2)}(p):=2^{H_2(p)}=1/\sum_i p_i^2$ is the effective number of equally occupied states.

The same identity gives an equivalent hashing interpretation. A uniform hash into $M$ buckets has pairwise collision probability $1/M$~\cite{CarterWegman1979}; hence
\begin{equation}
    b_{\mathrm{eff}}(p):=-\log_2 C_2(p)=H_2(p),
    \qquad
    M_{\mathrm{eff}}(p):=2^{b_{\mathrm{eff}}(p)}=N_{\mathrm{eff}}^{(2)}(p).
\end{equation}
We call $b_{\mathrm{eff}}$ the \emph{effective hash dimension}: it is the number of ideal uniform hash bits that would produce the same two-sample collision rate, while $M_{\mathrm{eff}}$ is the corresponding effective bucket count. This is an equivalent-bit semantics, not a claim that a fractional $b_{\mathrm{eff}}$ is a literal hash width or a geometric rank. Compared with Shannon entropy, the order-$2$ quantity places greater weight on dominant coordinates, matching our goal of measuring how attribution mass is organized across active coordinates.

\subsection{Mechanistic Attribution of Deep Networks}

\paragraph{Integrated Gradients and Path Completeness}
Exact discrete Shapley attribution is combinatorially expensive in high-dimensional neural networks. Integrated Gradients (IG)~\cite{Sundararajan2017} instead integrates feature gradients along a straight path from a baseline $x'$ to the input $x$:
\begin{equation}
    \mathrm{IG}_i(x)=(x_i-x_i')\int_0^1
    \frac{\partial F(x'+\alpha(x-x'))}{\partial x_i}\,\mathrm d\alpha.
\end{equation}
The path integral preserves completeness, $\sum_i\mathrm{IG}_i(x)=F(x)-F(x')$, providing the accounting semantics needed to compare the pre-aggregation attribution field with the post-aggregation attribution field. Complementary work analyzes the axiomatic scope and input sensitivity of IG and gives an efficient method for identifying internal neurons that contribute to specified regions of an IG attribution map~\cite{pmlr-v162-lundstrom22a}.

\paragraph{Internal-Coordinate and Edge Attribution}
Neuron Conductance~\cite{Dhamdhere2018} lifts path attribution from input features to internal activation coordinates. Let $y=h(x)$ be an internal representation and $F(x)=g(h(x))$ the subsequent network branch. The conductance of coordinate $j$ follows from the chain rule along the same input path:
\begin{equation}
    \mathrm{Cond}_j(x)=\int_0^1
    \frac{\partial g(h(x'+\alpha(x-x')))}{\partial h_j}
    \frac{\partial h_j(x'+\alpha(x-x'))}{\partial\alpha}\,\mathrm d\alpha.
\end{equation}
It therefore provides path-wise attribution accounting over internal coordinates. Layer-wise Relevance Propagation (LRP) redistributes a prediction backward through the network under layerwise conservation rules~\cite{samek2021explaining}, and AttnLRP adapts this family of rules to attention blocks in Transformers~\cite{Achtibat2024AttnLRP}. Grad-CAM~\cite{Selvaraju2017} localizes class evidence using a single-point spatial average of gradients, $\alpha_k^c=Z^{-1}\sum_{i,j}\partial Y^c/\partial\tA_{i,j}^k$, while Neuron Conductance provides path-integrated completeness accounting
over internal activation coordinates.

At the level of internal computational connections, EAP-IG attributes a task loss to graph edges~\cite{hanna2024have}. For an edge $u\to v$, its score has the form $(z_u'-z_u)^\top\overline{\nabla_{a_v}L}$: the change from the clean sender output to the corrupted sender output is paired with the loss gradient at the receiver, averaged along an interpolation path from corrupted to clean inputs. Conductance integrates the product of an output sensitivity and the activation coordinate's path velocity, $(\partial g/\partial h_j)(\partial h_j/\partial\alpha)$, and thereby decomposes the path-wise output difference. EAP-IG estimates the effect of edge patching through gradients
averaged along an interpolation path, while Grad-CAM localizes
relevant feature maps. These methods provide complementary attribution objects: activation coordinates for Conductance, feature maps for Grad-CAM, and computational edges for EAP-IG.

\paragraph{Mechanism-Level Macroscopic Indicators}
Beyond localizing individual activation coordinates or connections, prior work constructs quantitative summaries of internal organization. Layer-wise and pixel-wise information discarding measures how much input information a representation loses and makes comparisons across layers~\cite{Ma2022InformationDiscarding}. ACDC extracts task-relevant circuit edges by automated causal intervention~\cite{Conmy2023ACDC}, while recent benchmarks standardize circuit and causal-variable localization with compactness-aware scores~\cite{pmlr-v267-mueller25a}. Parametric knowledge traces assess whether unlearning removes internally encoded concepts~\cite{hong-etal-2025-intrinsic}, and Circuit-guided Unlearning Difficulty converts EAP-IG circuit similarities into a continuous, sample-level difficulty score~\cite{cheng-etal-2026-mechanistic}. These quantities target representation information, circuit recovery, concept probes, or task-specific reference circuits, and circuit-faithfulness scores can vary substantially with the ablation design~\cite{miller2024transformer}. Attribution Vergence complements them with a summary of target-conditioned attribution organization at an aggregation node, using a common measurement rule instantiated through architecture-specific coordinate mappings.

\paragraph{Computation-Graph Cost Accounting}
Reverse-mode automatic differentiation obtains adjoints for intermediate variables of a scalar computation graph in a shared reverse sweep~\cite{Baydin2018AD}; the classical Baur--Strassen result gives a constant-overhead precedent for gradients of arithmetic straight-line programs~\cite{Baur1983PartialDerivatives}. Applying this shared-sweep principle at each attribution-path state, our conditional complexity statement additionally charges each route-indexed attribution materialization volume to its native aggregation-node work.

\section{Detailed Mathematical Proofs of Attribution Vergence}
\label{app:proof_v2}

Figure~\ref{fig:proof_dependency_overview} summarizes the proof dependencies. Solid arrows denote direct dependencies, and dashed arrows denote conceptual grounding.

\begin{center}
    \centering
    \vspace{-1em}
    \resizebox{\textwidth}{!}{%
    \begin{tikzpicture}[
        >=stealth,
        proofbox/.style={
            rectangle,
            draw=black,
            fill=white,
            line width=0.7pt,
            drop shadow={
                shadow xshift=1.6pt,
                shadow yshift=-1.2pt,
                opacity=0.3
            },
            minimum width=3.25cm,
            minimum height=0.80cm,
            text width=3.05cm,
            inner ysep=1.5pt,
            align=center,
            font=\scriptsize
        },
        direct/.style={->, draw=black, line width=0.7pt},
        background/.style={->, draw=black, dashed, line width=0.7pt}
    ]
        \node[
            proofbox,
            minimum width=4.45cm,
            minimum height=0.55cm,
            text width=4.25cm,
            inner ysep=0.5pt
        ] (aggregation) at (4.15,1.15)
            {Aggregation Node Formulation {\tiny (Def.~\ref{def:aggregation_node_detailed})}};
        \node[proofbox] (shapley) at (0,0.2)
            {Shapley and Owen Axioms {\tiny (Def.~\ref{def:shapley_owen_axioms})}};
        \node[proofbox] (reduced) at (0,-1.0)
            {Attribution Compatibility\\Conditions {\tiny (Def.~\ref{def:attribution_compatibility_conditions})}};

        \node[proofbox] (semantics) at (4.15,0.2)
            {Attribution Preservation\\Theorem {\tiny (Thm.~\ref{thm:owen_aggregation_closure})}};
        \node[proofbox] (conductance) at (4.15,-1.0)
            {Input-edge Conductance Compatibility  {\tiny (Thm.~\ref{thm:conductance_attribution_compatibility})}};

        \node[proofbox] (vergence) at (8.3,0.2)
            {Attribution Vergence Definition {\tiny (Def.~\ref{def:attribution_vergence_main})}};
        \node[proofbox] (complexity) at (8.3,-1.0)
            {Multi-Node Complexity \\ {\tiny (Thm.~\ref{thm:main_streaming_quotient_complexity})}};

        \node[proofbox] (entropy) at (12.45,1.0)
            {Entropy Identity and Signed Bounds {\tiny (Thms.~\ref{thm:coordinate_positioning_entropy_identity_main}
             and~\ref{thm:info_theoretic_bounds_main})}};
        \node[proofbox] (stability) at (12.45,0)
            {Perturbation Stability \\ {\tiny (Thm.~\ref{thm:perturbation_stability_main})}};
        \node[proofbox] (invariance) at (12.45,-1.0)
            {Fixed-Mapping Invariances \\{\tiny (Thm.~\ref{thm:universal_stability_main})}};

        \draw[direct] (shapley.east) -- ++(0.45,0) |- (semantics.west);
        \draw[direct] (reduced.east) -- (conductance.west);
        \draw[direct] (aggregation.south) --  (semantics.north);
        \draw[direct] (aggregation.east) -- ++(1.2,0) -| (vergence.north);
        \draw[background] (semantics.east) -- (vergence.west);
        \draw[background] (shapley.south) -- (reduced.north);
        \draw[background] (semantics.south) -- (conductance.north);

        \draw[direct] (conductance.east) -- (complexity.west);
        \draw[direct] (vergence.south) -- (complexity.north);

        \coordinate (rightbranch) at ($(vergence.east)+(0.45,0)$);
        \draw[draw=black, line width=0.7pt]
            (vergence.east) -- (rightbranch);
        \draw[direct]
             (rightbranch) |- (entropy.west);
        \draw[direct]
             (rightbranch) |- (stability.west);
        \draw[direct]
             (rightbranch) |- (invariance.west);
        \draw[direct] (reduced.south) -- ++(0,-0.20) -| (invariance.south);
    \end{tikzpicture}%
    }
    
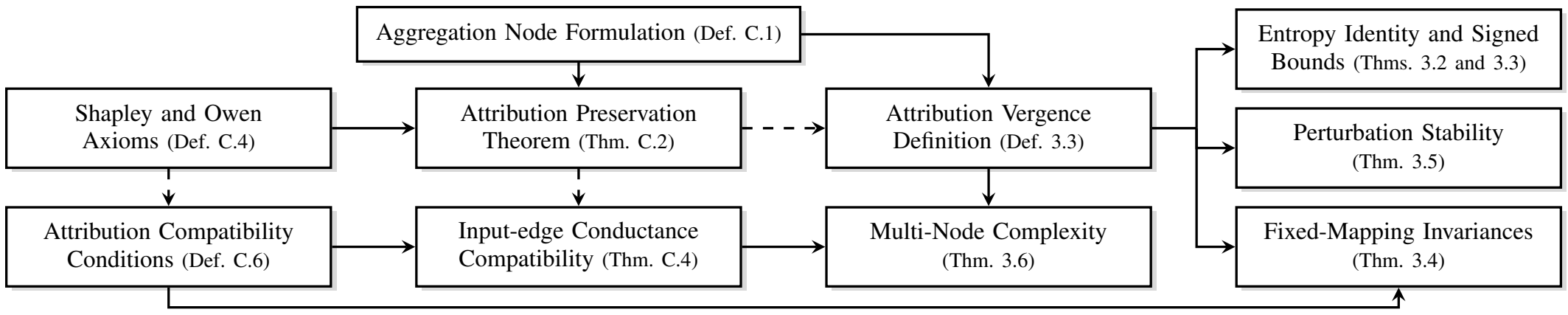
\captionof{figure}{Attribution closure grounds the measurement; invariances, stability, and complexity characterize its mathematical and computational behavior.}
    \label{fig:proof_dependency_overview}
\end{center}

This appendix proves the Aggregation Node Formulation used in the main text.
Each field entry $\tS_{y,z}$ is assigned to the input edge $e_{y,z}$
jointly specified by the routing-weight input $w_{y,z}$ and the feature-tensor
input $\tX_{y,z}$. Each
column $\tS_{:,z}$ collects the coordinatewise
assignments associated with route $z$.

\subsection{Pre-Aggregation Attribution Fields}
\label{app:setup}

\begin{figure}[h]
    \centering
        \includegraphics[width=0.3\textwidth]{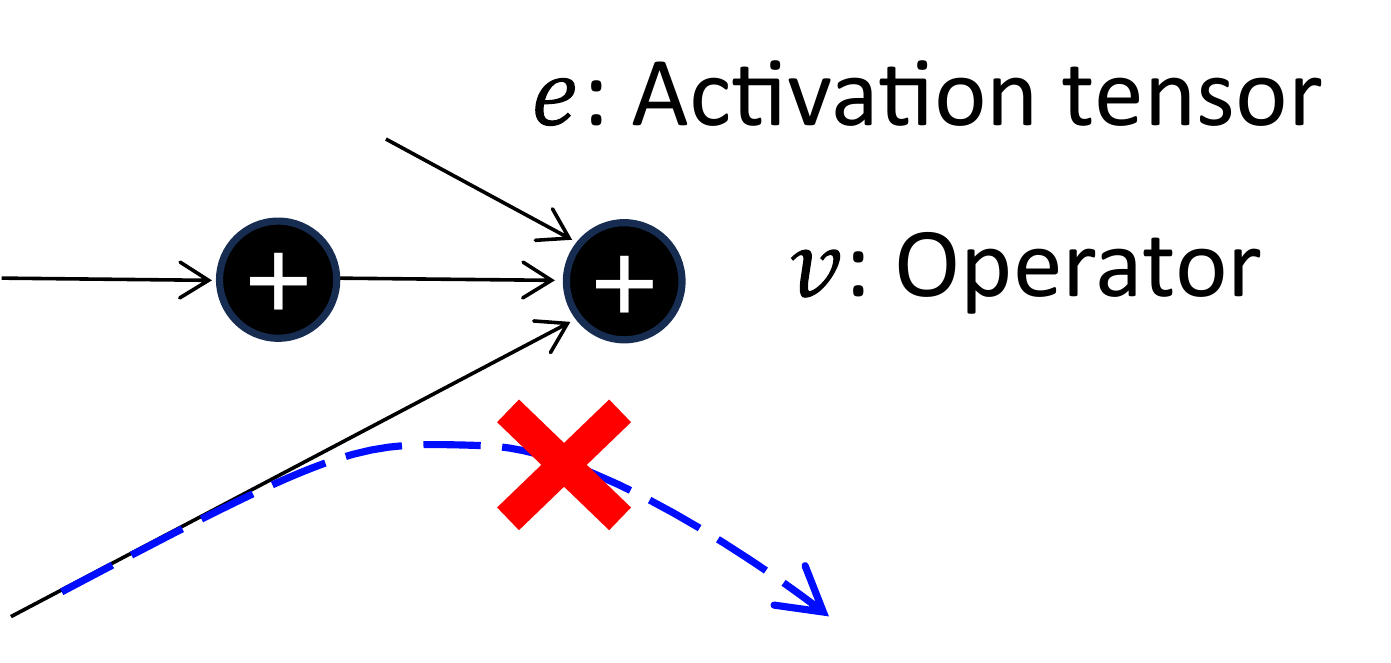}
    \caption{We assign distinct attribution fields to the input edges of the aggregation nodes. The single-exit structure of graph edges supports the properties of the attribution node.}
    \label{fig:input_edge_distinction}
\end{figure}

Throughout this appendix, $F=\rho\circ f$ is a scalar objective function of the
neural network's final output. For an internal intervention $I$, $F(I)$
is evaluated by executing the intervened network under the given
external context. The network parameters, external inputs, and stochastic
choices are fixed across coalition evaluations; affected downstream
operations are recomputed.
\begin{definition}[Computation Graph and Aggregation Node]
\label{def:aggregation_node_detailed}
Fix a scalar value function $F$, a baseline intervention, and a directed acyclic
computation graph $\mathcal G[F]=(\mathcal V,\mathcal E)$ with individually
identified edges. Each input edge identifies a distinct use of an upstream
tensor. An intervention changes the value supplied through that edge,
while other uses of the tensor remain unchanged. Distinct input edges
remain distinct when their values coincide or share storage or tensor views.
Let $a\in\mathcal V$ be a tensor-valued multiply--add aggregation node, let
$\mathcal Y=\{1,\ldots,d\}$ be its unreduced output coordinates, and let
$\mathcal Z=\{1,\ldots,K\}$ index its designated computational routes.  For every
$(y,z)\in\mathcal Y\times\mathcal Z$, the node receives a routing-weight input
$w_{y,z}$ and a feature-tensor input $\tX_{y,z}$, carried by the incoming graph
edges $e^w_{y,z}$ and $e^X_{y,z}$, respectively. For every route-indexed
coordinate $(y,z)$, the Aggregation Node Formulation defines an
aggregation-node input edge $e_{y,z}$, jointly specified by a routing-weight
input and a feature-tensor input. Set
$e_{y,z}:=(e^w_{y,z},e^X_{y,z})$. Multiplication is an internal primitive of
the node, while $e^w_{y,z}$ and $e^X_{y,z}$ remain its constituent incoming
graph edges. Their association with the unreduced and reduced coordinates
defines the node's coordinate mapping and its edge-level granularity.
For every network input $\xi$, the node computes
\begin{equation}
\label{eq:dynamic_routed_contraction}
    \tO_y(\xi)
    =
    \sum_{z=1}^{K}
    w_{y,z}(\xi)\tX_{y,z}(\xi),
    \qquad y\in\mathcal Y.
\end{equation}
Each output coordinate $\tO_y$ corresponds to one logical output edge $e^O_y$;
all downstream uses receive the value assigned to that edge.
The reduction acts on $z$ while preserving $y$.  The routing weights may
depend jointly on the complete network input $\xi$, so the definition includes
dynamic and coupled routing.  Reuse of an upstream tensor is represented by
distinct incoming graph edges at the aggregation node and therefore
by distinct input edges, as illustrated in Figure~\ref{fig:input_edge_distinction}.
\end{definition}
\begin{definition}[Pre-Aggregation Input-Edge Attribution Assignment]
\label{def:admissible_signed_attribution_field}
\label{def:aggregation_operator_formal}
Fix an aggregation node from
Definition
~\ref{def:aggregation_node_detailed}.  A route-indexed pre-aggregation attribution field
$\tS\in\mathbb R^{d\times K}$ is admissibly assigned when every field entry is
assigned to the corresponding input edge:
\begin{equation}
\label{eq:graph_aligned_attribution_field}
    \tS_{y,z}
    \longleftrightarrow e_{y,z}
    \equiv
    \bigl(e^w_{y,z},e^X_{y,z}\bigr)
    \equiv
    \bigl(w_{y,z},\tX_{y,z}\bigr),
    \qquad
    (y,z)\in\mathcal Y\times\mathcal Z.
\end{equation}
Thus $\tS_{y,z}$ is the signed input-edge attribution of $e_{y,z}$ and jointly
accounts for its routing-weight and feature-tensor inputs at coordinate pair
$(y,z)$. Distinct incoming graph edges specify distinct input edges and receive
distinct field entries even when they are views of the same upstream tensor.

The associated attribution-space Aggregation Operator reduces the routing
coordinate:
\begin{equation}
    \mathbb A[\tS]_y=\sum_{z=1}^K \tS_{y,z},
    \qquad
    \mathbb A[\tS]=\sum_{z=1}^K \tS_{:,z}\in\mathbb R^d.
\end{equation}
For $\mathbb V_{\mathbb A}(\tS)$, we additionally require
$\tS\ne0$ and $\mathbb A[\tS]\ne0$ whenever either quantity occurs in a
denominator or logarithm.
\end{definition}

\subsubsection{Input and Output Games}

\begin{definition}[Input and Output Attribution Games]
\label{def:antichain_attribution_games}
Let $\mathcal Y$ index all unreduced output coordinates of the selected
aggregation nodes, with distinct indices across nodes. Each constituent
edge $e^w_{y,z}$ or $e^X_{y,z}$ is a player controlling the value
supplied through that edge. The pair $e_{y,z}=(e^w_{y,z},e^X_{y,z})$
remains the coordinate of the measured attribution field. All controlled
input edges are distinct, and other uses of shared tensors remain unchanged. Define
\begin{equation}
    \mathcal N_y=\{e^w_{y,z},e^X_{y,z}:z\in\mathcal Z\},\qquad
    \mathcal N=\bigcup_{y\in\mathcal Y}\mathcal N_y,\qquad
    \mathcal P=\{\mathcal N_y:y\in\mathcal Y\}.
\end{equation}
Here $\mathcal Z=\{1,\ldots,K\}$ is a common route index set.
Fix baseline and target states for every input player. For
$U\subseteq\mathcal N$, let $I_U$ set players in $U$ to target and all
others to baseline under a fixed external context. For
$s\in\{\mathrm{baseline},\mathrm{target}\}$, write
$\tO_y^s=\sum_z w_{y,z}^s\tX_{y,z}^s$.
For $D\subseteq\mathcal Y$, let $J_D$ set the value $\tO_y$ on each selected output edge $e^O_y$
to $\tO_y^{\mathrm{target}}$ when $y\in D$ and to
$\tO_y^{\mathrm{baseline}}$ otherwise. Both interventions evaluate the
same final network objective. Define
\begin{equation}
    v(U)=F(I_U)-F(I_{\varnothing}),\qquad
    \bar v(D)=F(J_D)-F(J_{\varnothing}),
\end{equation}
where $v:2^{\mathcal N}\to\mathbb R$ and
$\bar v:2^{\mathcal Y}\to\mathbb R$.
\end{definition}
\subsubsection{Shapley and Owen Attribution Axioms}

\begin{definition}[Shapley and Owen Attribution Axioms]
\label{def:shapley_owen_axioms}
Let $v:2^{\mathcal N}\to\mathbb R$ satisfy $v(\varnothing)=0$.
For a partition $\mathcal P=\{\mathcal N_y:y\in\mathcal Y\}$,
write $\phi_i(v,\mathcal P)$ for a player's allocation. For ordinary Shapley attribution, we omit $\mathcal P$ and write $\phi_i(v)$. Both attribution
schemes satisfy the following requirements.
\begin{enumerate}
    \item \textbf{Efficiency.}
    $\sum_{i\in\mathcal N}\phi_i(v,\mathcal P)=v(\mathcal N)$.
    \item \textbf{Linearity.} For games on the same player set and fixed
    partition,
    $\phi_i(c_1v+c_2w,\mathcal P)=c_1\phi_i(v,\mathcal P)+c_2\phi_i(w,\mathcal P)$.
    \item \textbf{Null player.} If $v(U\cup\{i\})=v(U)$ for every
    $U\subseteq\mathcal N\setminus\{i\}$, then $\phi_i(v,\mathcal P)=0$.
\end{enumerate}
Players $i,j$ are symmetric in $v$ when
$v(U\cup\{i\})=v(U\cup\{j\})$ for every
$U\subseteq\mathcal N\setminus\{i,j\}$.
The Shapley rule requires \emph{Symmetry}: all such players receive
equal allocations. The Owen rule imposes two symmetry requirements:
\begin{enumerate}
    \item \textbf{Symmetry within unions.} Symmetric players belonging
    to the same $\mathcal N_y$ receive equal allocations.
    \item \textbf{Coalitional symmetry.} Define the quotient game
    $v_{\mathcal P}(D)=v(\bigcup_{y\in D}\mathcal N_y)$ on $\mathcal Y$.
    If $y,y'$ are symmetric players in $v_{\mathcal P}$, then
    \begin{equation}
        \sum_{i\in\mathcal N_y}\phi_i(v,\mathcal P)
        =\sum_{i\in\mathcal N_{y'}}\phi_i(v,\mathcal P).
    \end{equation}
\end{enumerate}
The common requirements with Symmetry characterize the Shapley value
$\phi_i(v)$~\citep{Shapley1953}; with the two symmetry requirements for
unions, they characterize the Owen value
$\operatorname{Ow}_i(v,\mathcal P)$~\citep{Owen1977Unions}.
For an unnormalized payoff, the rules apply after subtracting its
empty-coalition value.
\end{definition}

The Shapley value averages marginal contributions over all player
permutations. The Owen value first orders the groups and then the players
within each group, uniformly, so each group appears consecutively. Its
quotient-game property equates a group's total allocation to its Shapley
value in the quotient game~\citep{Owen1977Unions}.

\subsubsection{Owen-to-Shapley Closure}
\label{app:owen_aggregation_closure}

Graph-based attribution assigns credit to edges and propagates effects
through graphical models~\citep{Wang2021ShapleyFlow,Singal2021RecursiveShapley};
attribution propagation also applies to composed model pipelines
\citep{Chen2022GDeepSHAP}.
Here the routing partition connects the input allocation to the Shapley allocation of the output game.
\begin{lemma}[Correspondence of Input-Group and Output Games]
\label{lem:aggregation_game_correspondence}
For the games in Definition~\ref{def:antichain_attribution_games},
\begin{equation}
\label{eq:owen_intervention_matching}
    v\!\left(\bigcup_{y\in D}
      \{e^w_{y,z},e^X_{y,z}:z\in\mathcal Z\}\right)
    =\bar v(D),\qquad D\subseteq\mathcal Y.
\end{equation}
\end{lemma}
\begin{proof}
Fix a selected aggregation node $a\in\mathcal V$ and constituent
input edges $e^w_{y,z},e^X_{y,z}\in\mathcal E$ entering $a$.
By Definition~\ref{def:aggregation_node_detailed}, an intervention
changes only the values supplied through these edges,
other uses of the upstream tensors remain unchanged.
Since $e^w_{y,z},e^X_{y,z}$ share a same tail $a$,  every directed path carrying this change to $F$ must pass through $a$ and one of its logical output edges.
Since $\mathcal Y$ includes all output coordinates of every selected
aggregation node, $\{e^O_y:y\in\mathcal Y\}$ intersects every path
by which the input interventions can affect $F$.

Under $I_{\bigcup_{y\in D}\mathcal N_y}$, all constituent-edge players
in each selected group switch together, so both the weight and feature
values take their target states. The native aggregation gives
\begin{equation}
    \tO_y(I_{\bigcup_{y\in D}\mathcal N_y})=
    \begin{cases}
      \sum_z w_{y,z}^{\mathrm{target}}\tX_{y,z}^{\mathrm{target}}
        =\tO_y^{\mathrm{target}},&y\in D,\\
      \sum_z w_{y,z}^{\mathrm{baseline}}\tX_{y,z}^{\mathrm{baseline}}
        =\tO_y^{\mathrm{baseline}},&y\notin D.
    \end{cases}
\end{equation}
Hence $I_{\bigcup_{y\in D}\mathcal N_y}$ and $J_D$ assign identical values to every
$e^O_y$. These edges intercept all effects of the input interventions,
Under the same fixed game configuration,
evaluating the remaining operations in
$\mathcal G[F]$ therefore gives
$F(I_{\bigcup_{y\in D}\mathcal N_y})=F(J_D)$.
Taking $D=\varnothing$ also gives
$F(I_{\varnothing})=F(J_{\varnothing})$; subtracting these equalities
proves $v(\bigcup_{y\in D}\mathcal N_y)=\bar v(D)$.
\end{proof}

\begin{theorem}[Owen-to-Shapley Closure under Aggregation]
\label{thm:owen_aggregation_closure}
Under Lemma~\ref{lem:aggregation_game_correspondence}, define the
attribution of each paired input edge by
\begin{equation}
\label{eq:paired_owen_field}
    \tS_{y,z}=\operatorname{Ow}_{e^w_{y,z}}(v,\mathcal P)
             +\operatorname{Ow}_{e^X_{y,z}}(v,\mathcal P).
\end{equation}
Then
\begin{equation}
\label{eq:owen_aggregation_closure}
    \mathbb A[\tS]_y
    =\sum_{z\in\mathcal Z}\tS_{y,z}
    =\phi_y(\bar v),\qquad y\in\mathcal Y.
\end{equation}
\end{theorem}
\begin{proof}
By the quotient-game property of the Owen value~\citep{Owen1977Unions},
$\sum_{e\in\mathcal N_y}\operatorname{Ow}_e(v,\mathcal P)
=\phi_y(v_{\mathcal P})$
Since $v_{\mathcal P}=\bar v$ by
Lemma~\ref{lem:aggregation_game_correspondence}, we obtain
\begin{equation}
    \mathbb A[\tS]_y
    =\sum_{z\in\mathcal Z}\tS_{y,z}
    =\sum_{e\in\mathcal N_y}\operatorname{Ow}_e(v,\mathcal P)
    =\phi_y(\bar v).
\end{equation}
\end{proof}

\subsubsection{Attribution Compatibility Conditions}

We formulate two local requirements alongside Linearity and Null response.
Symmetry is restricted to attribution problems with matched interventions,
references, routing groups, and paths. Aggregation consistency requires
incoming credits to recover independently specified output attribution
across the aggregation operation. This local conservation requirement concerns
a different comparison from Efficiency, which fixes the total allocation
to the payoff difference of a complete game. First we define \textit{Intervention Equivalence} for the restricted Symmetry definition.

\begin{definition}[Intervention Equivalence of Attribution Problems]
\label{def:attribution_intervention_equivalence}
Consider attribution problems on $\mathcal G[F]$ and
$\mathcal G'[F']$, each with specified input edges, a baseline, target
states, and an intervention context. A coordinate is null if changing
the values carried by its input edges leaves the objective unchanged throughout the specified
intervention domain, or if its baseline and target input-edge values
coincide and remain constant along any specified attribution path.

After omitting any added or removed null coordinates, let $\tau$ be a
bijection between the specified aggregation-node input edges. The relation
\begin{equation}
    \tau(e_{y,z})=e'_{y',z'},
    \qquad
    e_{y,z}=(e^w_{y,z},e^X_{y,z}),\quad
    e'_{y',z'}=(e'{}^w_{y',z'},e'{}^X_{y',z'})
\end{equation}
defines the correspondence between attribution coordinates $(y,z)$ and
$(y',z')$ through their assigned graph edges. It matches the two constituent
input edges in the displayed order. Each complete specified player set and
its intervention context are matched together.
The induced bijection $\widehat\tau$ on constituent edges satisfies
$\widehat\tau(e^w_{y,z})=e'{}^w_{y',z'}$ and
$\widehat\tau(e^X_{y,z})=e'{}^X_{y',z'}$.

The two attribution problems are \emph{intervention-equivalent under $\tau$}
when their allowed interventions correspond in both directions, their
baseline and target assignments match, and every corresponding pair
$I,I'$ satisfies
\begin{equation}
\label{eq:attribution_intervention_equivalence}
\begin{aligned}
    \bigl(I'(e'{}^w_{y',z'}),I'(e'{}^X_{y',z'})\bigr)
    &=\bigl(I(e^w_{y,z}),I(e^X_{y,z})\bigr),\\
    F'(I')&=F(I).
\end{aligned}
\end{equation}
For games with independent constituent-edge players, the allowed
interventions include every coalition of these players, including
mixed baseline--target states within each pair.
Here the objective $F$ is evaluated in the corresponding specified context, including inputs $\xi$ and labels.
When attribution paths $\gamma,\gamma'$ are
specified, the corresponding input-edge values also agree at every path
parameter $\alpha$. For differentiable path attribution, the intervention
domain includes independent variations of the values on matched input edges in a
neighborhood of each path state, with the remaining context matched at
that state.

An \emph{intervention symmetry} is such a correspondence from an attribution
problem to itself. This relation concerns the specified graph edges and
their intervention responses and permits different intermediate graph
operations.
When routing groups are compared, their index sets include only nonempty groups of matched coordinates.
\end{definition}

\begin{definition}[Attribution Compatibility Conditions]
\label{def:attribution_compatibility_conditions}
\label{def:reduced_attribution_axioms}
For fixed reference choices, routing groups, and a path when applicable,
consider paired rules $F\mapsto(\tS^F,\tS^F_{\mathrm{post}})$ for the
same scalar network-output objective $F$. The input field assigns credit
to specified edges; the output field is independently specified by the
corresponding attribution rule on output coordinates. The pair is
compatible with aggregation when:
\begin{enumerate}
    \item \textbf{Linearity.} For downstream objectives $F_1,F_2$ and
    scalars $c_1,c_2$,
    \begin{equation}
        \tS^{c_1F_1+c_2F_2}=c_1\tS^{F_1}+c_2\tS^{F_2}.
    \end{equation}
    \item \textbf{Dummy/Null response.} A coordinate that is null under
    Definition~\ref{def:attribution_intervention_equivalence} receives zero
    attribution: $\tS^F_{y,z}=0$.
    \item \textbf{Reduced symmetry and consistency.} For two attribution
    problems that are intervention-equivalent under $\tau$ in
    Definition~\ref{def:attribution_intervention_equivalence}, let their
    corresponding routing groups be
    \begin{equation}
        \mathcal N_y=\{e^w_{y,z},e^X_{y,z}:z\in\mathcal Z\},
        \qquad
        \mathcal N'_{y'}=\{e'{}^w_{y',z'},e'{}^X_{y',z'}:z'\in\mathcal Z'\}.
    \end{equation}
    If
    \begin{equation}
        \exists\,\text{a bijection }\sigma:\mathcal Y\to\mathcal Y'
        \quad\text{s.t.}\quad
        \{\widehat\tau(e):e\in\mathcal N_y\}=\mathcal N'_{\sigma(y)}
        \quad\forall y\in\mathcal Y,
    \end{equation}
    then, for every pair $\tau(e_{y,z})=e'_{y',z'}$,
    \begin{equation}
    \label{eq:reduced_intervention_consistency}
        \tS^{F'}_{y',z'}=\tS^F_{y,z}.
    \end{equation}
    \item \textbf{Aggregation consistency.} Under the specified aggregation
    mapping and matched reference semantics,
    \begin{equation}
    \label{eq:attribution_aggregation_consistency}
        \mathbb A[\tS^F]_y=\tS^F_{\mathrm{post},y}.
    \end{equation}
\end{enumerate}
Classical Shapley symmetry compares coalition marginal contributions.
Within a single attribution problem, reduced symmetry additionally matches the
intervention responses, reference states, routing groups, and any
attribution paths. These stronger matching conditions restrict when
equal attribution is required, weakening the symmetry constraint on the
attribution rule. Consistency extends the equality to two matched problems.
The graph and attribution protocols are implicit in the paired fields.
Global completeness additionally requires the specified coordinates to
account for the full objective change.
\end{definition}

\begin{theorem}[Compatibility of Shapley and Owen Attribution Fields]
\label{thm:shapley_owen_attribution_compatibility}
Under the conditions of Lemma~\ref{lem:aggregation_game_correspondence},
define the input and output attribution fields by
\begin{equation}
\begin{aligned}
    \tS_{y,z}
    &=\operatorname{Ow}_{e^w_{y,z}}(v,\mathcal P)
      +\operatorname{Ow}_{e^X_{y,z}}(v,\mathcal P),\\
    \tS_{\mathrm{post},y}&=\phi_y(\bar v).
\end{aligned}
\end{equation}
The pair satisfies all four Attribution Compatibility Conditions in
Definition~\ref{def:attribution_compatibility_conditions}.
Replacing the two input Owen allocations with ordinary Shapley
allocations also yields an input field satisfying the first three conditions.
\end{theorem}
\begin{proof}
The induced coalition payoff is linear in the downstream objective, so
Linearity of either the Owen or ordinary Shapley rule, followed by addition of the two
constituent allocations, gives Linearity of the field. If a paired
coordinate is null throughout the independent intervention domain, varying
either constituent value leaves the objective unchanged. If both values
are fixed at their baseline states, their inclusion likewise changes no
coalition payoff. Each constituent is therefore a null player, and both
allocations vanish.

For consistency, first match problems with no added or removed null
players. Intervention equivalence gives identical payoffs for corresponding
coalitions of constituent edges. The induced bijection $\widehat\tau$
maps player permutations bijectively and
preserves every corresponding marginal contribution. Averaging over all
permutations proves Shapley consistency. For Owen attribution, $\sigma$
also matches the groups. Thus $\widehat\tau$ maps the permutations with consecutive
groups bijectively, preserving their probabilities and marginal
contributions. Averaging gives equal corresponding constituent
allocations for both rules. Adding the two allocations in each matched
pair proves consistency of $\tS$.

Adding a null paired coordinate introduces two null players.
Adding null players preserves the uniform relative order of the original
players in the Shapley average. In the Owen average, adding null players
within a group preserves the uniform relative order of its original
members, and adding a group of null players preserves the uniform relative
order of the original groups. Null players contribute no marginal change
in either case. Removing null players reverses these arguments. Hence both
rules satisfy Eq.~\ref{eq:reduced_intervention_consistency} for the specified
correspondences, including null extensions.

For the stated Owen input field, Theorem~\ref{thm:owen_aggregation_closure}
gives $\mathbb A[\tS]_y=\phi_y(\bar v)=\tS_{\mathrm{post},y}$.
This establishes Aggregation consistency and hence all four conditions
for the paired fields.
\end{proof}

\subsubsection{Conductance: Compatibility and Local Closure}
\begin{theorem}[Compatibility of the Input-Edge Neuron Conductance Field]
\label{thm:conductance_attribution_compatibility}
Fix an aggregation node $a$ in the directed acyclic graph of
Definition~\ref{def:aggregation_node_detailed}, a scalar network-output
objective $F$, and a differentiable attribution path
$\vx(\alpha)=\gamma(\alpha)$ with integrable attribution derivatives.
Let $q_{y,z}=w_{y,z}\tX_{y,z}$ denote the local multiplication output
entering $\tO_y=\sum_zq_{y,z}$. Define the paired attribution fields by
\begin{equation}
\label{eq:conductance_field_definition}
\begin{aligned}
    \tS^F_{y,z}
    &=\int_0^1\frac{\partial F}{\partial q_{y,z}}
       \frac{\mathrm dq_{y,z}}{\mathrm d\alpha}\,\mathrm d\alpha
     =\int_0^1\frac{\partial F}{\partial\tO_y}
       \frac{\mathrm d(w_{y,z}\tX_{y,z})}{\mathrm d\alpha}\,\mathrm d\alpha,\\
    \tS^F_{\mathrm{post},y}
    &=\operatorname{Cond}(F;\gamma,\tO_y)
     =\int_0^1\frac{\partial F}{\partial\tO_y}
       \frac{\mathrm d\tO_y}{\mathrm d\alpha}\,\mathrm d\alpha.
\end{aligned}
\end{equation}
All quantities are evaluated along $\gamma$. The derivative with respect
to $q_{y,z}$ concerns its specific internal use in the aggregation sum.
The input field decomposes Neuron Conductance~\citep{Dhamdhere2018}
across the specified input edges. The pair satisfies all four conditions
in Definition~\ref{def:attribution_compatibility_conditions}.
\end{theorem}
\begin{proof}
Within node $a$, the multiplication output $q_{y,z}$ enters only the
sum defining $\tO_y$. Its effects on $F$ pass through the logical output
edge $e^O_y$, and acyclicity excludes feedback into $a$. Holding other
local route coordinates fixed, the chain rule gives
\begin{equation}
\label{eq:conductance_route_output_gradient}
    \frac{\partial F}{\partial q_{y,z}}
    =\frac{\partial F}{\partial\tO_y}
      \frac{\partial\tO_y}{\partial q_{y,z}}
    =\frac{\partial F}{\partial\tO_y}.
\end{equation}
This establishes the two expressions for $\tS^F_{y,z}$ in
Eq.~\ref{eq:conductance_field_definition}.

For Linearity, differentiation is linear in the downstream objective:
\begin{equation}
    \frac{\partial(c_1F_1+c_2F_2)}{\partial\tO_y}
    =
    c_1\frac{\partial F_1}{\partial\tO_y}
    +
    c_2\frac{\partial F_2}{\partial\tO_y}.
\end{equation}
Substituting this identity into the path integral gives
$\tS^{c_1F_1+c_2F_2}=c_1\tS^{F_1}+c_2\tS^{F_2}$.

For Dummy/Null response, view the values on the two constituent input edges
as independent intervention coordinates. The local chain rule gives
\begin{equation}
\label{eq:conductance_input_port_chain_rule}
    \frac{\partial F}{\partial\tO_y}
    \frac{\mathrm d}{\mathrm d\alpha}[w_{y,z}\tX_{y,z}]
    =\frac{\partial F}{\partial w_{y,z}}
      \frac{\mathrm dw_{y,z}}{\mathrm d\alpha}
     +\frac{\partial F}{\partial\tX_{y,z}}
      \frac{\mathrm d\tX_{y,z}}{\mathrm d\alpha}.
\end{equation}
The derivatives on the right are with respect to the independently
addressable incoming graph edges. If their states cannot affect the objective
throughout the intervention domain, both partial derivatives vanish along
the path. If their states are fixed, both path derivatives vanish.
In either case the Conductance integral is zero.

For Reduced symmetry and consistency, suppose
$\tau(e_{y,z})=e'_{y',z'}$. Intervention equivalence gives identical
objective functions of the corresponding input-edge values in a
neighborhood of each matched path state. Their partial derivatives agree,
and the matched input-edge paths have identical derivatives. Applying
Eq.~\ref{eq:conductance_input_port_chain_rule} on each graph therefore gives
\begin{equation}
\label{eq:reduced_weak_symmetry_path}
    \frac{\partial F'}{\partial\tO'_{y'}}
    \frac{\mathrm d}{\mathrm d\alpha}[w'_{y',z'}\tX'_{y',z'}]
    =\frac{\partial F}{\partial\tO_y}
    \frac{\mathrm d}{\mathrm d\alpha}[w_{y,z}\tX_{y,z}].
\end{equation}
Integrating over $\alpha$ yields
$\tS^{F'}_{y',z'}=\tS^F_{y,z}$, as required. An intervention symmetry within
one problem gives equality of the exchanged entries as a special case.

For Aggregation consistency, finite summation along the common path gives
\begin{equation}
\begin{aligned}
    \mathbb A[\tS^F]_y
    &=\int_0^1\frac{\partial F}{\partial\tO_y}
       \frac{\mathrm d}{\mathrm d\alpha}
       \left[\sum_z w_{y,z}\tX_{y,z}\right]\,\mathrm d\alpha\\
    &=\int_0^1\frac{\partial F}{\partial\tO_y}
       \frac{\mathrm d\tO_y}{\mathrm d\alpha}\,\mathrm d\alpha
     =\tS^F_{\mathrm{post},y}.
\end{aligned}
\end{equation}
For dynamic routing, the product derivative includes both
$w_{y,z}\,\mathrm d\tX_{y,z}$ and $\tX_{y,z}\,\mathrm dw_{y,z}$.
Thus the paired fields satisfy all four conditions.
\end{proof}

\begin{corollary}[Local Neuron Conductance Closure]
\label{cor:aggregation_cut_continuous}
Under Theorem~\ref{thm:conductance_attribution_compatibility},
\begin{equation}
    \mathbb A[\tS^F]_y=\operatorname{Cond}(F;\gamma,\tO_y).
\end{equation}
\end{corollary}
This is the Aggregation consistency established in the theorem.

The preceding results specify compatible attribution constructions. We now
describe how the common aggregation coordinates represent native modules.

\subsubsection{Architecture-Specific Coordinate Mappings}
\label{app:architecture_as_aggregation}

\begin{definition}[Architecture Coordinate-Mapping Rules]
\label{def:architecture_coordinate_mapping_rules}
The architecture-specific coordinate mappings use the following node and
coordinate assignments.
\begin{enumerate}
    \item \textbf{Attention.} For a fixed head $h$, every output token $q$
    defines one aggregation node. Within that node, $y=r$ indexes the
    output/value coordinate, the routing coordinate $z=k$ indexes the
    source-token position, and $\tS_{r,k}^{(q,h)}$ is assigned to the input edge jointly
    specified by $\tA_{q,k}^{(h)}$ and $\tV_{k,r}^{(h)}$.
    \item \textbf{Convolution.} Every output position $u$ defines one
    aggregation node. Within that node, $y=o$ indexes the output channel, the
    routing coordinate $z=(c,\delta)$ indexes the input channel $c$ and kernel
    offset $\delta$, and $\tS_{o,(c,\delta)}^{(u)}$ is assigned to the
    input edge jointly specified by $\tW_{o,c,\delta}$ and
    $\tX_{c,u+\delta}$.
    \item \textbf{Position-wise MLP.}  Every token position $t$ of an affine
    projection defines one node.  The unreduced coordinate is the output
    activation coordinate $y=o$, the route coordinate is the input activation
    coordinate $z=i$, and
    $\tS_{o,i}^{(t)}$ is assigned to the input edge jointly specified
    by $\tW^{\mathrm{mlp}}_{o,i}$ and $\tH_{t,i}$. The bias is fixed context.
\end{enumerate}
\begin{figure}[h]
    \centering
        \includegraphics[width=0.6\textwidth]{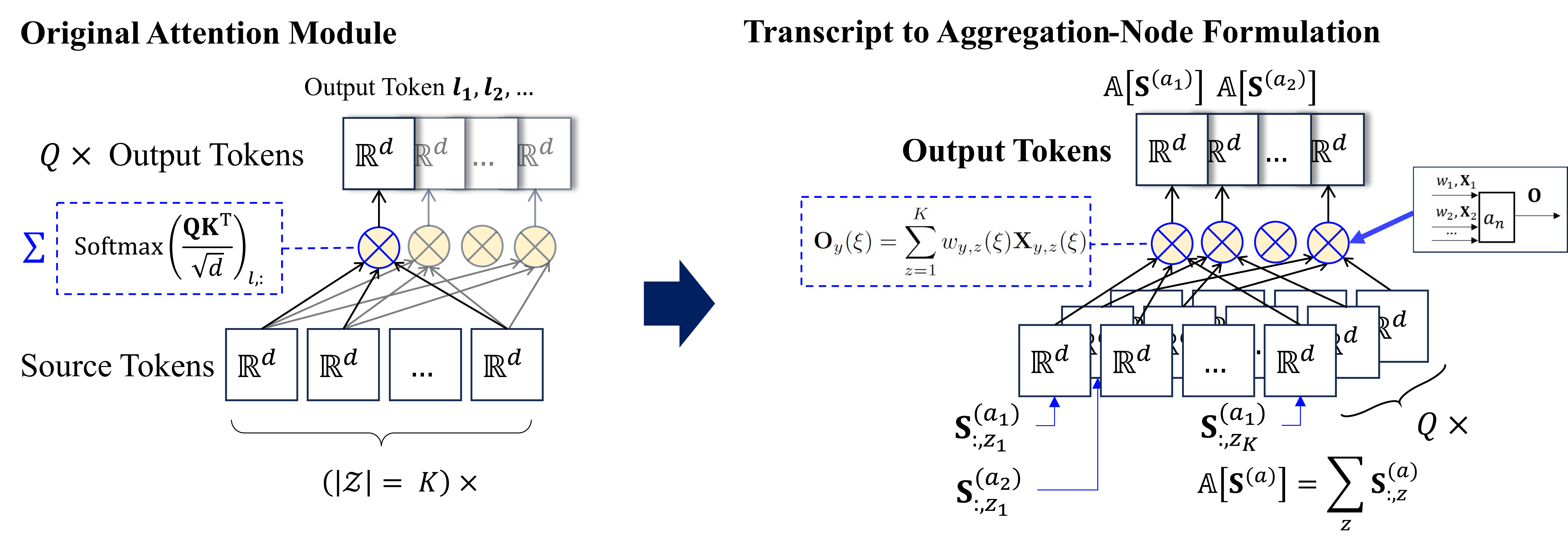}
    \caption{Illustration of the mapping from the view of the classical Attention module and aggregation node on the computation graph. Each source token is decomposed into $Q$ attribution fields, and the attention module is transcribed into $Q$ aggregation nodes.}
    \label{fig:attention_transcription}
\end{figure}

Any additive bias is treated as a constant context independent of inputs and interventions, and is excluded from the route set.
The routed aggregation therefore gives the corresponding output minus this fixed bias.
Regarding routing dynamics, parameter weights in convolution and position-wise MLP projections remain fixed during evaluation ($\frac{\mathrm d w}{\mathrm d \alpha}=0$), so only activation inputs vary along the path.
In contrast, multi-head self-attention employs input-dependent dynamic routing, where attention routing weights $w_{y,z}(\alpha)$ vary simultaneously with value activations $\tX_{y,z}(\alpha)$ along the path, with the attribution integrand natively accounting for both product-rule derivative components.
\end{definition}

\begin{theorem}[Architecture Modules as Aggregation-Node Compositions]
\label{thm:architecture_mapping_realization}
Under Definition~\ref{def:architecture_coordinate_mapping_rules}, fixed-head
attention, convolution, and position-wise affine MLP modules are compositions
of aggregation nodes satisfying Definitions
~\ref{def:aggregation_node_detailed}
and~\ref{def:aggregation_operator_formal}.  At every constituent node, the
induced attribution-space operator is
$\mathbb A[\tS]_y=\sum_z\tS_{y,z}$.
\end{theorem}
\begin{proof}
We apply the coordinate assignments in
Definition~\ref{def:architecture_coordinate_mapping_rules} to the native
operations below. In each case, the pair $(w_{y,z},\tX_{y,z})$ specifies
the input edge carrying attribution $\tS_{y,z}$, and
$\mathbb A[\tS]_y=\sum_z\tS_{y,z}$ follows from
Definition~\ref{def:aggregation_operator_formal}. Distinct uses of a shared
physical tensor remain distinct incoming graph edges under this assignment.

\emph{Attention.}
Fix a head $h$ with $Q$ output tokens, $L$ source tokens, and value width
$d_h$. For input $\xi$, each output token $q$ computes
\begin{equation}
\label{eq:attention_original_node}
    \operatorname{Attn}_{q}^{(h)}
    \bigl(\tA_{q,:}^{(h)}(\xi),\tV^{(h)}(\xi)\bigr)_r
    =\tO_{q,r}^{(h)}(\xi)
    =\sum_{k=1}^{L}\tA_{q,k}^{(h)}(\xi)\tV_{k,r}^{(h)}(\xi),
    \qquad r=1,\ldots,d_h.
\end{equation}
Taking $y=r$ and $z=k$, set
\begin{equation}
\label{eq:attention_graph_aligned_field}
    \tX_{r,k}^{(q,h)}(\xi)=\tV_{k,r}^{(h)}(\xi),
    \qquad
    w_{r,k}^{(q,h)}(\xi)=\tA_{q,k}^{(h)}(\xi).
\end{equation}
This reduces the source-token coordinate and leaves the value coordinate unreduced.
The input dependence of attention weights, including their coupled softmax
computation, remains part of the dynamic routing.

\emph{Convolution.}
For input channels $c=1,\ldots,C_{\mathrm{in}}$, output channels
$o=1,\ldots,C_{\mathrm{out}}$, and kernel offsets $\delta\in\Delta$, each
output position $u$ computes
\begin{equation}
\label{eq:conv_original_node}
    \operatorname{Conv}_{u}(\tW,\tX)_o
    =\tY_{o,u}
    =\vb^{\mathrm{conv}}_o+
      \sum_{c=1}^{C_{\mathrm{in}}}\sum_{\delta\in\Delta}
      \tW_{o,c,\delta}\tX_{c,u+\delta}.
\end{equation}
Taking $y=o$ and $z=(c,\delta)$, set
\begin{equation}
\label{eq:conv_graph_aligned_field}
    \tX_{o,(c,\delta)}^{(u)}=\tX_{c,u+\delta},
    \qquad w_{o,(c,\delta)}^{(u)}=\tW_{o,c,\delta}.
\end{equation}
Subtracting the fixed bias gives the required aggregation with static
routing weights. The node index $u$ distinguishes uses of overlapping
input patches.

\emph{MLP.}
For a position-wise affine projection with input width $d_{\mathrm{in}}$
and output width $d_{\mathrm{out}}$, each token $t$ computes
\begin{equation}
\label{eq:mlp_affine_node}
    \operatorname{MLP}_{t}\bigl(\tW^{\mathrm{mlp}},\tH_t(\xi)\bigr)_o
    =\tM_{t,o}(\xi)
    =\vb^{\mathrm{mlp}}_o+
      \sum_{i=1}^{d_{\mathrm{in}}}\tW^{\mathrm{mlp}}_{o,i}\tH_{t,i}(\xi),
    \qquad o=1,\ldots,d_{\mathrm{out}}.
\end{equation}
Taking $y=o$ and $z=i$, set
\begin{equation}
\label{eq:mlp_graph_aligned_field}
    \tX^{(t)}_{o,i}(\xi)=\tH_{t,i}(\xi),
    \qquad w^{(t)}_{o,i}=\tW^{\mathrm{mlp}}_{o,i}.
\end{equation}
Subtracting the fixed bias again gives the required aggregation.
Collecting nodes over $(h,q)$, $u$, or $t$ reconstructs the corresponding
module output. The fixed-bias and independent-batch conventions are those
of Definition~\ref{def:architecture_coordinate_mapping_rules}.
\end{proof}

\subsection{Representation Invariances under a Fixed Coordinate Mapping}
\label{app:stability_analysis}

Aggregation consistency grounds the interpretation of the paired fields.
The invariance results below depend on the first three compatibility
conditions and the stated transformations of those fields.
Linearity connects objective scaling to attribution scaling. For an
extension by null coordinates that preserves intervention equivalence,
Reduced symmetry and consistency preserve the original entries, while
Dummy/Null response gives zero on added entries. The norm identities below
then establish the corresponding measurement invariances.

\begin{lemma}[Aggregation Compatibility under Matched Routing Groups]
\label{lem:aggregation_reduced_axioms}
Suppose $F\mapsto\tS^F$ satisfies the first three conditions in
Definition~\ref{def:attribution_compatibility_conditions}.
Aggregation preserves Linearity, zero contributions from null entries,
and consistency between corresponding unreduced-coordinate groups. In particular,
for a correspondence as in Definition~\ref{def:attribution_compatibility_conditions},
\begin{equation}
    \mathbb A'[\tS^{F'}]_{\sigma(y)}=\mathbb A[\tS^F]_y.
\end{equation}
\end{lemma}
\begin{proof}
Linearity follows by distributing the finite aggregation sum over a linear
combination of fields. Null entries contribute zero. Under $\tau$, each
summand in an unreduced-coordinate group matches one in its corresponding group, with
any extra null entries equal to zero. Reindexing therefore gives
\begin{equation}
    \mathbb A'[\tS^{F'}]_{\sigma(y)}
    =\sum_{z'\in\mathcal Z'}\tS^{F'}_{\sigma(y),z'}
    =\sum_{z\in\mathcal Z}\tS^F_{y,z}
    =\mathbb A[\tS^F]_y.
\end{equation}
\end{proof}
\begin{lemma}[Scale Invariance]
\label{lem:scale_invariance}
$\mathbb V_{\mathbb A}(\tS)$ is invariant when all $\tS_{:,z}$ are multiplied by a
common nonzero scalar.  For an attribution rule satisfying Linearity in
Definition~\ref{def:attribution_compatibility_conditions}, this includes rescaling the
downstream objective by that scalar.
\end{lemma}
\begin{proof}
When the scaling is induced by $F\mapsto cF$, Linearity gives
$\tS^{cF}=c\tS^F$.  It therefore suffices to verify the following algebraic
field-scaling identity.
For $c\ne0$, linearity of the aggregation sum gives
\begin{equation}
    \mathbb A[c\tS]=c\mathbb A[\tS].
\end{equation}
Both effective-dimensionality values are homogeneous of degree zero:
\begin{equation}
    \mathrm D(c\tS)=\mathrm D(\tS),
    \qquad
    \mathrm D(c\mathbb A[\tS])=\mathrm D(\mathbb A[\tS]).
\end{equation}
Their logarithmic ratio is therefore unchanged.
\end{proof}

\begin{lemma}[Padding Immunity]
\label{lem:padding_immunity}
Extending a fixed field by zero routes or zero unreduced coordinates, or
removing such coordinates, leaves $\mathbb V_{\mathbb A}(\tS)$ unchanged. For a
rule satisfying the first three conditions in
Definition~\ref{def:attribution_compatibility_conditions}, this
includes graph extensions by null coordinates that preserve intervention
equivalence and the original aggregation assignments.
\end{lemma}
\begin{proof}
For a graph extension satisfying the stated conditions, intervention
consistency preserves the original entries and Dummy/Null response assigns
zero to the added entries. Thus $\tS^+$ is $\tS$ with zero padding, and
$\mathbb A^+[\tS^+]$ is $\mathbb A[\tS]$ with at most zero padding.
For $p\in\{1,2\}$,
\begin{equation}
    \|\tS^+\|_p=\|\tS\|_p,
    \qquad
    \|\mathbb A^+[\tS^+]\|_p=\|\mathbb A[\tS]\|_p.
\end{equation}
Both effective dimensionalities and their logarithmic ratio are unchanged.
Removing zero coordinates reverses this operation.
\end{proof}

\begin{lemma}[Duplication Invariance]
\label{lem:redundancy_invariance}
For $r\in\mathbb N_{+}$ and a common nonzero scale $a$, let $C_r^a$ duplicate
every unreduced coordinate $r$ times. Suppose the transformed pre-aggregation attribution field and aggregation
operator satisfy
\begin{equation}
    \tS'=C_r^a\tS,
    \qquad
    \mathbb A'[\tS']=C_r^a\mathbb A[\tS].
\end{equation}
Then
\begin{equation}
    \mathbb V_{\mathbb A'}(\tS')=\mathbb V_{\mathbb A}(\tS).
\end{equation}
\end{lemma}
\begin{proof}
For any nonzero vector $x$, direct summation gives
\begin{equation}
    \|C_r^ax\|_1=r|a|\|x\|_1,
    \qquad \|C_r^ax\|_2^2=ra^2\|x\|_2^2,
    \qquad \mathrm D(C_r^ax)=r\,\mathrm D(x).
\end{equation}
The same identities apply to the flattened field $\tS$. The two matched
transformation conditions therefore give
\begin{equation}
    \mathbb V_{\mathbb A'}(\tS')
    =\log_2\frac{r\,\mathrm D(\tS)}{r\,\mathrm D(\mathbb A[\tS])}
    =\mathbb V_{\mathbb A}(\tS).
\end{equation}
\end{proof}

One graph construction realizing this field transformation makes $r$
independent copies of the original attribution problem, with matched
baselines, paths, and aggregation assignments. Write $F^{(j)}$ for the
objective acting on copy $j$, and set $F'=a\sum_{j=1}^r F^{(j)}$.
For each $F^{(j)}$, the other copies have null attribution coordinates.
Intervention consistency preserves the original field in copy $j$, and
Linearity gives $a\tS$ in each copy for the combined objective. When the
copies remain distinct unreduced coordinates, this yields
$\tS'=C_r^a\tS$ and
$\mathbb A'[\tS']=C_r^a\mathbb A[\tS]$.
Choosing $a=1/r$ also preserves the objective value along the copied paths.

\begin{theorem}[Representation Invariances under a Fixed Coordinate Mapping]
\label{thm:universal_stability}
For a rule satisfying the first three conditions in
Definition~\ref{def:attribution_compatibility_conditions}, $\mathbb V_{\mathbb A}(\tS)$ is
invariant under objective scaling and under null-coordinate graph extensions
that preserve intervention equivalence and the original aggregation
assignments. It is also algebraically invariant under zero-field padding
and the matched duplication in
Lemma~\ref{lem:redundancy_invariance}.
\end{theorem}
\begin{proof}
The three conclusions are Lemmas~\ref{lem:scale_invariance},
\ref{lem:padding_immunity}, and \ref{lem:redundancy_invariance}.
\end{proof}

\subsection{$\mathbb V_{\mathbb A}(\tS)$ Complexity over Multiple Aggregation Nodes}
\label{app:multi_site_complexity}

Consider distinct aggregation nodes
$a_1,\ldots,a_{N_{\mathrm{node}}}\in\mathcal V$,
where $a_i$ has feature dimension $d_i$ and routing size $K_i$.
Evaluating their attribution fields along a common path requires
computations across both nodes and integration steps
(Figure~\ref{fig:input_edge_distinction}).
The central challenge is to share the required computations while
controlling the storage of intermediate tensors and attribution fields.
\begin{figure}[h]
    \centering
        \includegraphics[width=0.6\textwidth]{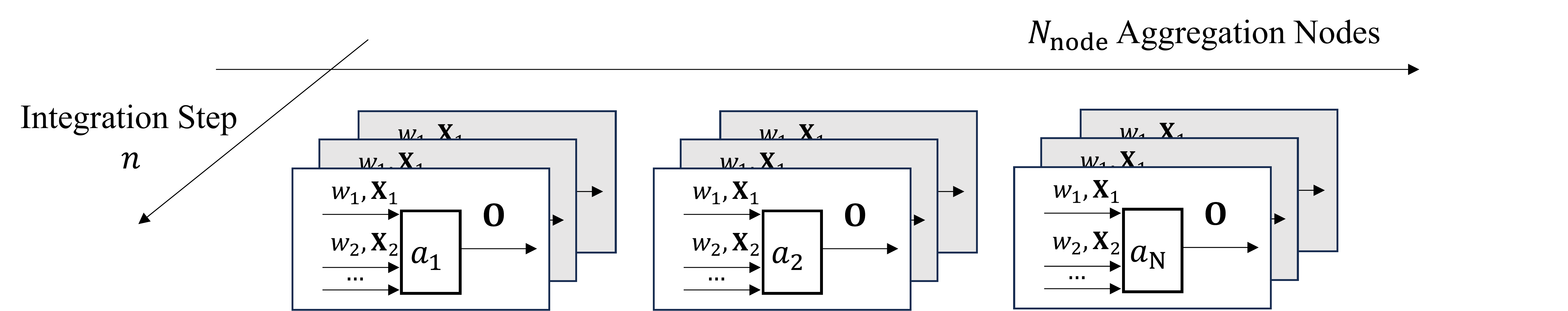}
    \caption{Computing attribution fields across aggregation nodes and
integration steps. The same underlying weight $w$ or feature tensor $\tX$ may be reused by multiple aggregation nodes $a$, but each node requires a separate attribution field. This creates different storage requirements for the training process and the node-specific attribution fields.}
    \label{fig:computation_problem}
\end{figure}

Our complexity analysis resuse the computation-graph model on $\mathcal G$ that counts scalar operations and peak tensor storage during a forward--reverse
execution. We use the standard reverse-mode automatic differentiation on a computation graph~\cite{Baydin2018AD}.
Assumption~\ref{ass:execution_faithful_graph} specifies how graph operations correspond to the actual computation and relates the cost of attribution updates to the forward--reverse execution cost.

\begin{definition}[Forward--Reverse Computation-Graph Execution]
\label{def:forward_reverse_graph_execution}
For a network input $\xi$, one forward--reverse execution of
$\mathcal G[F]=(\mathcal V,\mathcal E)$ computes the scalar objective and the
forward edge tensors, and returns their reverse-mode adjoints:
\begin{equation}
\label{eq:forward_reverse_graph_output}
    \left(
        F(\xi),
        \{\tX_e(\xi)\}_{e\in\mathcal E},
        \{\nabla_{\tX_e}F(\xi)\}_{e\in\mathcal E}
    \right).
\end{equation}
Let $c(v)\ge0$ be the scalar work of node $v$.  The work and peak scalar
storage of this execution are
\begin{equation}
\label{eq:graph_execution_cost}
    T_{\mathrm{step}}
    =\Theta\!\left(\sum_{v\in\mathcal V}c(v)\right),
    \qquad
    \mathrm{Mem}_{\mathrm{step}}
    =\max_{\tau}
      \sum_{\substack{\tX\ \mathrm{live}\\\mathrm{at}\ \tau}}
      \operatorname{size}(\tX).
\end{equation}
The tensor families in Eq.~\ref{eq:forward_reverse_graph_output} form the
logical execution trace; the peak-storage term in
Eq.~\ref{eq:graph_execution_cost} counts its simultaneously live physical
tensors.  When the graph is represented explicitly, its node and edge records
require structural storage
\begin{equation}
\label{eq:explicit_graph_description_memory}
    \mathrm{Mem}_{\mathrm{graph}}
    =\Theta\!\left(|\mathcal V|+|\mathcal E|\right).
\end{equation}
This structural description is separate from the live-tensor storage
$\mathrm{Mem}_{\mathrm{step}}$; the latter is determined by the execution
frontier in Eq.~\ref{eq:graph_execution_cost}.
\end{definition}

\begin{assumption}[Execution-Faithful Computation Graph]
\label{ass:execution_faithful_graph}
The nodes and edge tensors of $\mathcal G[F]=(\mathcal V,\mathcal E)$ coincide,
up to constant-cost partitions and tensor views, with the operations and
tensor uses in the actual forward and reverse-mode execution. The graph is
reduced relative to the forward map, the required reverse-mode adjoints, and
the specified coordinate mapping: deleting or identifying a remaining node or
edge changes at least one of these objects. Every remaining edge is accessed
by its target operation in the
forward or reverse execution.  Consequently, the execution admits the
edge-access charging condition
\begin{equation}
\label{eq:execution_faithful_edge_cost}
    |\mathcal E|
    =O\!\left(\sum_{v\in\mathcal V}c(v)\right)
    =O(T_{\mathrm{step}}).
\end{equation}
For the probed aggregation nodes, physical execution work is assigned through disjoint partitions or a uniformly bounded-overlap cover: there is a constant
$\kappa=O(1)$, independent of $n$, $N_{\mathrm{node}}$, and the model
dimensions, such that
\begin{equation}
\label{eq:bounded_overlap_site_charging}
    \sum_{i=1}^{N_{\mathrm{node}}}c(a_i)
    \le
    \kappa\sum_{v\in\mathcal V}c(v).
\end{equation}
Uniformly over the model dimensions,
\begin{equation}
\label{eq:execution_faithful_node_cost}
    d_iK_i=O(c(a_i)),\qquad i=1,\ldots,N_{\mathrm{node}}.
\end{equation}
The execution in Definition~\ref{def:forward_reverse_graph_execution} supplies
the output-side gradients, and forming all route-indexed attribution updates at node
$a_i$ costs $O(d_iK_i)$.  The scalar volume of any attribution-required subset
of one forward--reverse execution trace is $O(T_{\mathrm{step}})$.
\end{assumption}

\begin{theorem}[$\mathbb V_{\mathbb A}(\tS)$ Complexity over Multiple Aggregation Nodes]
\label{thm:streaming_multi_site_quotient_complexity}
Under Assumption~\ref{ass:execution_faithful_graph}, suppose the local physical
tensors needed at one path state and every node-local pre-aggregation attribution field occupy
$O(\mathrm{Mem}_{\mathrm{step}})$ storage.  For
$N_{\mathrm{node}}\ge1$ probed aggregation nodes and the common attribution
path discretized into $n\ge1$ intervals, the discretized
statistics can be computed with
\begin{equation}
\label{eq:coarse_graph_complexity_bound}
\begin{aligned}
    T_{\mathrm{total}}
    &=O(nT_{\mathrm{step}}),\\
    \mathrm{Mem}_{\mathrm{peak}}
    &=O\!\left(
        \bigl(1+\min\{N_{\mathrm{node}},n\}\bigr)
        \mathrm{Mem}_{\mathrm{step}}
      \right)
     =O\!\left(
        \min\{N_{\mathrm{node}},n\}\mathrm{Mem}_{\mathrm{step}}
      \right).
\end{aligned}
\end{equation}
\end{theorem}
\begin{proof}
Because the $a_i$ are distinct nodes in the execution-faithful graph,
Assumption~\ref{ass:execution_faithful_graph} gives
\begin{equation}
\label{eq:total_routed_coordinate_work}
    \sum_i d_iK_i
    =O\!\left(\sum_i c(a_i)\right)
    =O\!\left(\kappa\sum_{v\in\mathcal V}c(v)\right)
    =O(T_{\mathrm{step}}).
\end{equation}
The second equality uses
Eq.~\ref{eq:bounded_overlap_site_charging}; disjoint physical partitions are
its special case $\kappa=1$.
Equation~\ref{eq:execution_faithful_edge_cost} also gives the coarse work lower
bound $T_{\mathrm{step}}=\Omega(|\mathcal E|)$: every active graph edge is
charged to an operation that consumes it. Graph-description
compression is accounted for by the reduced execution graph in the assumption,
whereas peak tensor storage continues to follow the live frontier in
Eq.~\ref{eq:graph_execution_cost}.
We evaluate the field in Eq.~\ref{eq:conductance_field_definition}
using a right-endpoint discretization along the common attribution path.
Let $\xi_0,\ldots,\xi_n$ be its $n+1$ path states.
By Eq.~\ref{eq:conductance_route_output_gradient}, the output gradient
supplies the sensitivity of each local route product. The numerical
increments and their accumulated approximation are therefore
\begin{align}
\label{eq:incremental_schedule_increment}
    \Delta\tS^{(i,j)}_{:,z}
    &=\nabla_{\tO^{(i)}}F(\xi_j)\odot
      \left[
        w^{(i)}_{:,z}(\xi_j)\tX^{(i)}_{:,z}(\xi_j)
        -w^{(i)}_{:,z}(\xi_{j-1})\tX^{(i)}_{:,z}(\xi_{j-1})
      \right],\\
\label{eq:complexity_ig_accumulation}
    \tS^{(i,n)}_{:,z}&=\sum_{j=1}^{n}\Delta\tS^{(i,j)}_{:,z},
    \qquad z=1,\ldots,K_i,
\end{align}
which is a right-endpoint discretization of the product path
$w^{(i)}_{:,z}\tX^{(i)}_{:,z}$.
At path state $\xi_j$, Definition~\ref{def:forward_reverse_graph_execution}
returns $F(\xi_j)$, the node tensors in
Eq.~\ref{eq:complexity_ig_accumulation}, and
$\nabla_{\tO^{(i)}}F(\xi_j)$ for every probed node in one execution of work
$T_{\mathrm{step}}$.  Accumulating Eq.~\ref{eq:complexity_ig_accumulation}
costs $O(\sum_i d_iK_i)$ per path state, and reducing the completed pre-aggregation
attribution fields costs another $O(\sum_i d_iK_i)$.  The total work is therefore
\begin{equation}
    O\!\left(n\left(T_{\mathrm{step}}+\sum_i d_iK_i\right)\right)
    =O(nT_{\mathrm{step}}),
\end{equation}
where the equality follows from
Eq.~\ref{eq:total_routed_coordinate_work}.

For the storage analysis, let $\mathcal C_j$ be the set of distinct physical
tensors required to recover all route-indexed increments at path state
$j$, and set
\begin{equation}
\label{eq:increment_recovery_memory}
    \mathrm{Mem}_{\{\Delta\tS\}}
    :=\max_{0\le j\le n}
      \sum_{\tX\in\mathcal C_j}\operatorname{size}(\tX).
\end{equation}
The execution-faithful volume condition and the storage premise of the theorem
give
\begin{equation}
\label{eq:proof_local_storage_bounds}
    \mathrm{Mem}_{\{\Delta\tS\}}=O(T_{\mathrm{step}}),
    \qquad
    \mathrm{Mem}_{\{\Delta\tS\}}=O(\mathrm{Mem}_{\mathrm{step}}),
    \qquad
    \max_i d_iK_i=O(\mathrm{Mem}_{\mathrm{step}}).
\end{equation}
Moreover,
$\sum_i d_iK_i=O(N_{\mathrm{node}}\mathrm{Mem}_{\mathrm{step}})$.
Tensor sharing is counted once in $\mathrm{Mem}_{\{\Delta\tS\}}$, whereas
route-indexed field accumulators remain indexed by logical route.
The schedules below implement path-state materialization across path
states and aggregation nodes.
To control the storage requirement, we use the \emph{Incremental} schedule and
the \emph{Cache} schedule.

The \emph{Incremental} schedule keeps one graph state and all nodewise route-indexed field accumulators, updating
\begin{equation}
\label{eq:incremental_schedule_update}
    \tS^{(i,0)}=0,
    \qquad
    \tS^{(i,j)}
    =\tS^{(i,j-1)}+\Delta\tS^{(i,j)},
    \qquad
    \substack{i=1,\ldots,N_{\mathrm{node}},\\j=1,\ldots,n}.
\end{equation}
Consequently,
\begin{align}
\label{eq:incremental_schedule_cost}
    T_{\mathrm{inc}}
    &=O\!\left(
      n\left(T_{\mathrm{step}}+\sum_i d_iK_i\right)
      +\sum_i d_iK_i
      \right)
      =O(nT_{\mathrm{step}}),\\
    \mathrm{Mem}_{\mathrm{inc}}
    &=O\!\left(
        \mathrm{Mem}_{\mathrm{step}}
        +\mathrm{Mem}_{\{\Delta\tS\}}
        +\sum_i d_iK_i
      \right).
\end{align}

The \emph{Cache} schedule stores the distinct physical tensors
$\mathcal C_0,\ldots,\mathcal C_n$ and reconstructs one nodewise field at a
time.  For node $a_i$, let $\mathcal C_{i,j}\subseteq\mathcal C_j$ collect its
local coefficient tensor $w^{(i)}(\xi_j)$, source tensor $\tX^{(i)}(\xi_j)$,
and, for $j\ge1$, output-side adjoint
$\nabla_{\tO^{(i)}}F(\xi_j)$.  The local tensors at two adjacent path states
recover the increment in Eq.~\ref{eq:incremental_schedule_increment}:
\begin{equation}
\label{eq:cache_schedule_local_recovery}
    \mathcal C_{i,j-1}\cup\mathcal C_{i,j}
    \longmapsto\Delta\tS^{(i,j)}.
\end{equation}
Summing these recovered increments as in Eq.~\ref{eq:complexity_ig_accumulation} reconstructs one complete nodewise field.
A shared physical tensor is stored once at each path state.  The graph cache
and one node-local pre-aggregation attribution field therefore give
\begin{align}
\label{eq:cache_schedule_cost}
    T_{\mathrm{cache}}
    &=O\!\left(
        nT_{\mathrm{step}}
        +n\mathrm{Mem}_{\{\Delta\tS\}}
        +n\sum_i d_iK_i
      \right)
      =O(nT_{\mathrm{step}}),\\
    \mathrm{Mem}_{\mathrm{cache}}
    &=O\!\left(
        \mathrm{Mem}_{\mathrm{step}}
        +n\mathrm{Mem}_{\{\Delta\tS\}}
        +\max_i d_iK_i
      \right).
\end{align}

Choosing the smaller schedule and applying
Eq.~\ref{eq:proof_local_storage_bounds} gives
\begin{align}
    \mathrm{Mem}_{\mathrm{peak}}
    &=O\!\left(
      \mathrm{Mem}_{\mathrm{step}}
      +\min\left\{
          \mathrm{Mem}_{\{\Delta\tS\}}+\sum_i d_iK_i,
          n\mathrm{Mem}_{\{\Delta\tS\}}+\max_i d_iK_i
        \right\}
      \right)\\
    &=O\!\left(
      \bigl(1+\min\{N_{\mathrm{node}},n\}\bigr)
      \mathrm{Mem}_{\mathrm{step}}
      \right)\\
    &=O\!\left(
      \min\{N_{\mathrm{node}},n\}\mathrm{Mem}_{\mathrm{step}}
      \right).
\end{align}
Together with the work bounds, this proves
Eq.~\ref{eq:coarse_graph_complexity_bound}.  Concrete route updates and
reconstruction procedures are given in
Appendix~\ref{app:algorithm_implementation_pseudocode}.
\end{proof}

\subsection{Perturbation Stability}
\label{app:self_correcting}

For a perturbation field $\epsilon$, define
\begin{equation}
\label{eq:appendix_relative_perturbation_eta}
\eta=
\max_{p\in\{1,2\}}
\left\{
    \frac{\|\epsilon\|_p}{\|\tS\|_p},
    \frac{\|\mathbb A[\epsilon]\|_p}{\|\mathbb A[\tS]\|_p}
\right\},
\end{equation}
where pre-aggregation attribution fields are flattened over $(y,z)$.

\begin{theorem}[Perturbation Stability]
\label{thm:self_correcting_stability}
Suppose $\eta<1$ in Eq.~\ref{eq:appendix_relative_perturbation_eta}. Then
\begin{equation}
    \left|\mathbb V_{\mathbb A}(\tS+\epsilon)-\mathbb V_{\mathbb A}(\tS)\right|
    \le
    4\log_2\frac{1+\eta}{1-\eta}
    =\frac{8}{\ln 2}\eta+O(\eta^3)
    =\Theta(\eta)
    \quad(\eta\to0).
\end{equation}
\end{theorem}
\begin{proof}
For each $p\in\{1,2\}$, the triangle and reverse-triangle inequalities give
\begin{equation}
    \|\tS\|_p-\|\epsilon\|_p
    \le \|\tS+\epsilon\|_p
    \le \|\tS\|_p+\|\epsilon\|_p.
\end{equation}
Linearity of aggregation gives $\mathbb A[\tS+\epsilon]=\mathbb A[\tS]+\mathbb A[\epsilon]$, and hence
\begin{equation}
    \|\mathbb A[\tS]\|_p-\|\mathbb A[\epsilon]\|_p
    \le \|\mathbb A[\tS+\epsilon]\|_p
    \le \|\mathbb A[\tS]\|_p+\|\mathbb A[\epsilon]\|_p.
\end{equation}
By Eq.~\ref{eq:appendix_relative_perturbation_eta}, both ratios therefore satisfy
\begin{equation}
    1-\eta
    \le \frac{\|\tS+\epsilon\|_p}{\|\tS\|_p}
    \le 1+\eta,
    \qquad
    1-\eta
    \le \frac{\|\mathbb A[\tS+\epsilon]\|_p}{\|\mathbb A[\tS]\|_p}
    \le 1+\eta.
\end{equation}
Expanding the change in $\mathbb V_{\mathbb A}(\tS)$ gives
\begin{align}
    \mathbb V_{\mathbb A}(\tS+\epsilon)-\mathbb V_{\mathbb A}(\tS)
    &=2\log_2\frac{\|\tS+\epsilon\|_1}{\|\tS\|_1}
      -2\log_2\frac{\|\tS+\epsilon\|_2}{\|\tS\|_2}\nonumber\\
    &\quad
      -2\log_2\frac{\|\mathbb A[\tS+\epsilon]\|_1}{\|\mathbb A[\tS]\|_1}
      +2\log_2\frac{\|\mathbb A[\tS+\epsilon]\|_2}{\|\mathbb A[\tS]\|_2}.
\end{align}
The preceding interval bounds each positive term by $2\log_2(1+\eta)$ and each negative term by $-2\log_2(1-\eta)$. Applying the same argument to the negative of the displayed difference yields
\begin{equation}
    \left|\mathbb V_{\mathbb A}(\tS+\epsilon)-\mathbb V_{\mathbb A}(\tS)\right|
    \le4\log_2\frac{1+\eta}{1-\eta},
\end{equation}
and the Taylor expansion
$\ln((1+\eta)/(1-\eta))=2\eta+\frac{2}{3}\eta^3+O(\eta^5)$
gives the stated asymptotic form.
\end{proof}

\subsection{Coordinate-Positioning Entropy Interpretation}
\label{app:coordinate_positioning_entropy_identity}

\begin{theorem}[Coordinate-Positioning Entropy Interpretation]
\label{thm:coordinate_positioning_entropy_identity}
If $\tS\ne0$ and $\tS_{y,z}\ge0$ for all $(y,z)$, then
\begin{equation}
    \mathbb V_{\mathbb A}(\tS)
    =
    H_2(Y,Z)-H_2(Y),
\end{equation}
where
\begin{equation}
    p(Y=y,Z=z)
    =
    \frac{\tS_{y,z}}{\sum_{y',z'}\tS_{y',z'}}.
\end{equation}
\end{theorem}
\begin{proof}
Because every pre-aggregation attribution entry is non-negative and the field is nonzero,
\begin{equation}
    \sum_{y,z}\tS_{y,z}>0.
\end{equation}
For each route,
\begin{equation}
    \sum_y\tS_{y,z}
    =\sum_y|\tS_{y,z}|
    =\|\tS_{:,z}\|_1.
\end{equation}
Summing over routes and then over unreduced coordinates gives the mass-conservation identities
\begin{equation}
    \sum_{y,z}\tS_{y,z}
    =\sum_z\|\tS_{:,z}\|_1
    =\sum_y\mathbb A[\tS]_y
    =\|\mathbb A[\tS]\|_1.
\end{equation}
It follows immediately that the proposed joint mass is normalized:
\begin{equation}
    \sum_{y,z}p(Y=y,Z=z)
    =\frac{\sum_{y,z}\tS_{y,z}}
           {\sum_{y',z'}\tS_{y',z'}}
    =1.
\end{equation}
Marginalizing over routes gives
\begin{equation}
    p(Y=y)
    =\sum_zp(Y=y,Z=z)
    =\frac{\sum_z\tS_{y,z}}{\sum_{y',z'}\tS_{y',z'}}
    =\frac{\mathbb A[\tS]_y}{\|\mathbb A[\tS]\|_1}.
\end{equation}
On every coordinate with $\mathbb A[\tS]_y>0$, the associated conditional route distribution is
\begin{equation}
    p(Z=z\mid Y=y)
    =\frac{p(Y=y,Z=z)}{p(Y=y)}
    =\frac{\tS_{y,z}}{\mathbb A[\tS]_y},
\end{equation}
and it sums to one over $z$.  Thus route aggregation is exactly marginalization of the same coordinate-positioning mass.

The joint collision probability is
\begin{align}
    \sum_{y,z}p(Y=y,Z=z)^2
    &=\frac{\sum_{y,z}\tS_{y,z}^2}
            {\left(\sum_{y',z'}\tS_{y',z'}\right)^2}=\frac{\sum_z\|\tS_{:,z}\|_2^2}
            {\left(\sum_z\|\tS_{:,z}\|_1\right)^2},
\end{align}
so
\begin{equation}
    H_2(Y,Z)
    =\log_2
      \frac{\left(\sum_z\|\tS_{:,z}\|_1\right)^2}
           {\sum_z\|\tS_{:,z}\|_2^2}
    =\log_2\mathrm D(\tS).
\end{equation}
Similarly,
\begin{align}
    \sum_yp(Y=y)^2
    &=\frac{\sum_y\mathbb A[\tS]_y^2}
            {\|\mathbb A[\tS]\|_1^2}
      =\frac{\|\mathbb A[\tS]\|_2^2}
             {\|\mathbb A[\tS]\|_1^2},
\end{align}
and hence
\begin{equation}
    H_2(Y)
    =\log_2\frac{\|\mathbb A[\tS]\|_1^2}
                    {\|\mathbb A[\tS]\|_2^2}
    =\log_2\mathrm D(\mathbb A[\tS]).
\end{equation}
Subtracting the two entropies gives
\begin{align}
    H_2(Y,Z)-H_2(Y)
    &=\log_2
      \frac{\|\mathbb A[\tS]\|_2^2}
           {\sum_z\|\tS_{:,z}\|_2^2}=\log_2\frac{\mathrm D(\tS)}{\mathrm D(\mathbb A[\tS])}
      =\mathbb V_{\mathbb A}(\tS),
\end{align}
where the second equality uses the common $L_1$ mass identity above.  This proves the chain-difference identity.
\end{proof}

\subsection{Lower and Upper Bounds}
\label{app:information_theoretic_bounds}

\begin{theorem}[Lower and Upper Bounds on $\mathbb V_{\mathbb A}(\tS)$]
\label{thm:info_theoretic_bounds}
For a non-degenerate field with $K$ routes and $d\ge1$ unreduced output
coordinates,
\begin{equation}
    \begin{cases}
        0, & K=1,\\
        \min\{0,1-\log_2d\}, & K\ge2
    \end{cases}
    \le
    \mathbb V_{\mathbb A}(\tS)
    \le\log_2(Kd).
\end{equation}
If $\tS_{y,z}\ge0$ component-wise, then
\begin{equation}
    0\le\mathbb V_{\mathbb A}(\tS)
    \le
    \log_2
    \frac{\left(\sum_z\|\tS_{:,z}\|_2\right)^2}
         {\sum_z\|\tS_{:,z}\|_2^2}
    \le\log_2K.
\end{equation}
\end{theorem}
\begin{proof}
\emph{Step 1: expand the four norm states.}
Definitions~\ref{def:effective_dimensionality} and
\ref{def:attribution_vergence_main} directly give
\begin{align}
    \mathbb V_{\mathbb A}(\tS)
    &=
    2\log_2
    \frac{\sum_z\|\tS_{:,z}\|_1}
         {\|\mathbb A[\tS]\|_1}
    +
    \log_2
    \frac{\|\mathbb A[\tS]\|_2^2}
         {\sum_z\|\tS_{:,z}\|_2^2}.
    \label{eq:appendix_four_log_states}
\end{align}

\emph{Step 2: prove the signed upper bound.}
For any nonzero $\vv\in\mathbb R^n$,
\begin{equation}
    \|\vv\|_1^2
    =\left(\sum_{i=1}^n|\vv_i|\right)^2
    \ge\sum_{i=1}^n|\vv_i|^2
    =\|\vv\|_2^2,
\end{equation}
while Cauchy--Schwarz gives
\begin{equation}
    \|\vv\|_1
    =\sum_{i=1}^n1\cdot|\vv_i|
    \le\sqrt n\left(\sum_{i=1}^n|\vv_i|^2\right)^{1/2}
    =\sqrt n\,\|\vv\|_2.
\end{equation}
Therefore
\begin{equation}
    1\le\mathrm D(\vv)=\frac{\|\vv\|_1^2}{\|\vv\|_2^2}\le n.
\end{equation}
The flattened pre-aggregation attribution field has $Kd$ coordinates, whereas
$\mathbb A[\tS]$ has $d$ coordinates.  Hence
\begin{equation}
    \mathrm D(\tS)\le Kd,
    \qquad
    \mathrm D(\mathbb A[\tS])\ge1.
\end{equation}
Consequently, the general outer estimate is
\begin{equation}
    \mathbb V_{\mathbb A}(\tS)
    =
    \log_2\frac{\mathrm D(\tS)}
                   {\mathrm D(\mathbb A[\tS])}
    \le\log_2(Kd)
    =\log_2K+\log_2d.
\end{equation}

\emph{Step 3: prove the signed lower bound.}
If $K=1$, then $\mathbb A[\tS]=\tS$ and
$\mathbb V_{\mathbb A}(\tS)=0$.  Hence it remains to consider $K\ge2$.
If $d=1$, the nonzero aggregated field is scalar, so
$\mathrm D(\mathbb A[\tS])=1$.  Since every nonzero field satisfies
$\mathrm D(\tS)\ge1$, it follows directly that
\begin{equation}
    \mathbb V_{\mathbb A}(\tS)\ge0
    =\min\{0,1-\log_2d\}.
\end{equation}
Hence it remains to consider $d\ge2$.

To approach the smallest ratio
$\mathrm D(\tS)/\mathrm D(\mathbb A[\tS])$,
$\mathrm D(\mathbb A[\tS])$ should approach its largest possible value $d$,
while $\mathrm D(\tS)$ remains as small as signed cancellation permits.
The limiting configuration therefore concentrates the dominant entries of
$\tS$ into one positive and one negative entry that cancel, while a vanishing
residual is distributed over the $d$ unreduced coordinates.  This gives the
candidate ratio $2/d$; the construction in Step~5 realizes this limit.

The proof bounds every pre-aggregation attribution field by this extremal pattern.  The motivation
is to make the squared sum $\sum_{y,z}\tS_{y,z}^2$ as large as possible:
for fixed $\sum_{y,z}|\tS_{y,z}|$ and $\mathbb A[\tS]$, this minimizes
$\mathrm D(\tS)$.  Coordinate-wise, for fixed
$\sum_z|\tS_{y,z}|$ and $\sum_z\tS_{y,z}$, the quantity
$\sum_z\tS_{y,z}^2$ is largest when the non-negative entries are concentrated
into one entry and the negative entries into another.  By scale invariance,
assume
\begin{equation}
    \sum_{y,z}|\tS_{y,z}|=1.
\end{equation}
For each $y$, adding and subtracting
$\sum_z|\tS_{y,z}|$ and
$\sum_z\tS_{y,z}=\mathbb A[\tS]_y$ gives
\begin{align}
    \sum_{z:\,\tS_{y,z}\ge0}\tS_{y,z}
    &=
    \frac12
    \left(
        \sum_z|\tS_{y,z}|+\mathbb A[\tS]_y
    \right), \qquad
    -\sum_{z:\,\tS_{y,z}<0}\tS_{y,z}
    =
    \frac12
    \left(
        \sum_z|\tS_{y,z}|-\mathbb A[\tS]_y
    \right).
\end{align}
All summands in the two sums on the left are non-negative.  Therefore
\begin{align}
    \sum_z\tS_{y,z}^2
    &=
    \sum_{z:\,\tS_{y,z}\ge0}\tS_{y,z}^2
    +
    \sum_{z:\,\tS_{y,z}<0}(-\tS_{y,z})^2 \nonumber \\
    & \le
    \left(
        \sum_{z:\,\tS_{y,z}\ge0}\tS_{y,z}
    \right)^2
    +
    \left(
        -\sum_{z:\,\tS_{y,z}<0}\tS_{y,z}
    \right)^2
    =
    \frac12
    \left[
        \left(\sum_z|\tS_{y,z}|\right)^2
        +
        \mathbb A[\tS]_y^2
    \right].
\end{align}
Summing over $y$ gives
\begin{equation}
\label{eq:signed_lower_energy_split}
    \sum_{y,z}\tS_{y,z}^2
    \le
    \frac12
    \left[
        \sum_y\left(\sum_z|\tS_{y,z}|\right)^2
        +
        \|\mathbb A[\tS]\|_2^2
    \right].
\end{equation}

The triangle inequality and the normalization imply
\begin{equation}
    0<\|\mathbb A[\tS]\|_1\le1,
    \qquad
    |\mathbb A[\tS]_y|
    \le\sum_z|\tS_{y,z}|.
\end{equation}
We bound the first term in Eq.~\ref{eq:signed_lower_energy_split} by
separating the strict and equality cases of this normalized $L_1$ relation.
\emph{Case (i): $\|\mathbb A[\tS]\|_1=1$.}
The non-negative quantities
$\sum_z|\tS_{y,z}|-|\mathbb A[\tS]_y|$ sum to zero and hence vanish for every
$y$.  Therefore the bound established in Case~(ii) below is attained with
equality.

\emph{Case (ii): $\|\mathbb A[\tS]\|_1<1$.}
In this case,
\begin{align}
    \sum_z|\tS_{y,z}|=
    \|\mathbb A[\tS]\|_1
    \frac{|\mathbb A[\tS]_y|}
         {\|\mathbb A[\tS]\|_1}\nonumber +
    \left(1-\|\mathbb A[\tS]\|_1\right)
    \frac{\sum_z|\tS_{y,z}|-|\mathbb A[\tS]_y|}
         {1-\|\mathbb A[\tS]\|_1}.
\end{align}
Collecting these identities over $y$ gives a convex combination of two
component-wise non-negative vectors with unit coordinate sum.  Each therefore
has squared Euclidean norm at most one.  Define the local function
\begin{equation}
    f(\vv)=\|\vv\|_2^2,
    \qquad \vv\in\mathbb R^d.
\end{equation}
Its Hessian is $\nabla^2f(\vv)=2\mI_d\succeq0$, so $f$ is convex.  Applying
the convexity inequality to the preceding decomposition, with coefficient
$\|\mathbb A[\tS]\|_1$, gives
\begin{align}
\label{eq:signed_lower_convexity}
    \sum_y\left(\sum_z|\tS_{y,z}|\right)^2
    &=
    f\!\left(
        \sum_z|\tS_{:,z}|
    \right)\nonumber\\
    &\le
    \|\mathbb A[\tS]\|_1
    f\!\left(
        \frac{|\mathbb A[\tS]|}
             {\|\mathbb A[\tS]\|_1}
    \right)\nonumber +
    \left(1-\|\mathbb A[\tS]\|_1\right)
    f\!\left(
        \frac{\sum_z|\tS_{:,z}|-|\mathbb A[\tS]|}
             {1-\|\mathbb A[\tS]\|_1}
    \right)\nonumber\\
    &\le
    \frac{\|\mathbb A[\tS]\|_2^2}
         {\|\mathbb A[\tS]\|_1}
    +1-\|\mathbb A[\tS]\|_1.
\end{align}

Combining Eqs.~\ref{eq:signed_lower_energy_split} and
\ref{eq:signed_lower_convexity} gives the preceding upper bound
\begin{equation}
\label{eq:signed_lower_preceding_upper_bound}
    \sum_{y,z}\tS_{y,z}^2
    \le
    \frac12
    \left[
        \frac{\|\mathbb A[\tS]\|_2^2}
             {\|\mathbb A[\tS]\|_1}
        +\|\mathbb A[\tS]\|_2^2
        +1-\|\mathbb A[\tS]\|_1
    \right].
\end{equation}
Next, we show that the upper bound in
Eq.~\ref{eq:signed_lower_preceding_upper_bound} is at most
$d\|\mathbb A[\tS]\|_2^2/(2\|\mathbb A[\tS]\|_1^2)$.
By Cauchy--Schwarz,
\begin{equation}
    \|\mathbb A[\tS]\|_2^2
    \ge
    \frac{\|\mathbb A[\tS]\|_1^2}{d}.
\end{equation}
Since $d\ge2$ and $0<\|\mathbb A[\tS]\|_1\le1$,
\begin{align}
    &\frac{d\|\mathbb A[\tS]\|_2^2}
           {\|\mathbb A[\tS]\|_1^2}
    -
    \left[
        \frac{\|\mathbb A[\tS]\|_2^2}
             {\|\mathbb A[\tS]\|_1}
        +\|\mathbb A[\tS]\|_2^2
        +1-\|\mathbb A[\tS]\|_1
    \right]\nonumber\\
    &\qquad=
    \frac{d-\|\mathbb A[\tS]\|_1-\|\mathbb A[\tS]\|_1^2}
         {\|\mathbb A[\tS]\|_1^2}
    \|\mathbb A[\tS]\|_2^2
    -(1-\|\mathbb A[\tS]\|_1)\nonumber\\
    &\qquad\ge
    \frac{\|\mathbb A[\tS]\|_1
          (d-1-\|\mathbb A[\tS]\|_1)}{d}
    \ge0.
\end{align}
Together with Eq.~\ref{eq:signed_lower_preceding_upper_bound}, this gives
\begin{equation}
    \sum_{y,z}\tS_{y,z}^2
    \le
    \frac{d\|\mathbb A[\tS]\|_2^2}
         {2\|\mathbb A[\tS]\|_1^2}.
\end{equation}
Restoring the common scale gives
\begin{equation}
\label{eq:signed_inner_product_coupling}
    \frac{\|\mathbb A[\tS]\|_2^2}
         {\sum_z\|\tS_{:,z}\|_2^2}
    \ge
    \frac2d
    \left(
        \frac{\|\mathbb A[\tS]\|_1}
             {\sum_z\|\tS_{:,z}\|_1}
    \right)^2.
\end{equation}
Combining the direct expansion in
Eq.~\ref{eq:appendix_four_log_states} with the coupled squared-$L_2$ estimate
in Eq.~\ref{eq:signed_inner_product_coupling} gives
\begin{align}
    \mathbb V_{\mathbb A}(\tS)
    &\ge
    2\log_2
    \frac{\sum_z\|\tS_{:,z}\|_1}
         {\|\mathbb A[\tS]\|_1}
    +
    \log_2
    \left[
        \frac2d
        \left(
            \frac{\|\mathbb A[\tS]\|_1}
                 {\sum_z\|\tS_{:,z}\|_1}
        \right)^2
    \right]\nonumber\\
    &=\log_2\frac2d
      =1-\log_2d.
    \label{eq:signed_lower_bound}
\end{align}

\emph{Step 4: refine the bound for non-negative pre-aggregation attribution entries.}
If $\tS_{y,z}\ge0$, direct summation gives
\begin{equation}
    \sum_z\|\tS_{:,z}\|_1=\|\mathbb A[\tS]\|_1,
\end{equation}
so the first logarithm in Eq.~\ref{eq:appendix_four_log_states} vanishes and
\begin{equation}
    \mathbb V_{\mathbb A}(\tS)
    =\log_2
      \frac{\|\sum_z\tS_{:,z}\|_2^2}
           {\sum_z\|\tS_{:,z}\|_2^2}.
\end{equation}
Every pairwise inner product is non-negative because both vectors are component-wise non-negative.  Hence
\begin{align}
    \left\|\sum_z\tS_{:,z}\right\|_2^2
    &=\sum_z\|\tS_{:,z}\|_2^2
      +2\sum_{z<z'}\langle \tS_{:,z},\tS_{:,z'}\rangle \ge\sum_z\|\tS_{:,z}\|_2^2.
\end{align}
The ratio inside the logarithm is at least one, proving $\mathbb V_{\mathbb A}(\tS)\ge0$.

For the upper bound, the triangle inequality gives
\begin{equation}
    \left\|\sum_z\tS_{:,z}\right\|_2
    \le\sum_z\|\tS_{:,z}\|_2.
\end{equation}
Therefore
\begin{align}
    \mathbb V_{\mathbb A}(\tS)
    &\le\log_2
      \frac{\left(\sum_z\|\tS_{:,z}\|_2\right)^2}
           {\sum_z\|\tS_{:,z}\|_2^2}
    \le\log_2K.
\end{align}
The last inequality follows directly from Cauchy--Schwarz:
\begin{equation}
    \left(\sum_z\|\tS_{:,z}\|_2\right)^2
    \le K\sum_z\|\tS_{:,z}\|_2^2.
\end{equation}
This proves the complete non-negative interval.

\emph{Step 5: illustrative signed constructions.}
For $K\ge2$, let
\begin{equation}
    \tS_{:,1}=[1+\epsilon,\epsilon,\ldots,\epsilon],
    \qquad
    \tS_{:,2}=[-1,0,\ldots,0],
    \qquad
    \tS_{:,z}=\vzero\quad (z\ge3),
    \qquad \epsilon>0.
\end{equation}
The pre-aggregation and post-aggregation effective-dimensionality values are
\begin{equation}
    \mathrm D(\tS)
    =
    \frac{(2+d\epsilon)^2}{2+2\epsilon+d\epsilon^2}
    \longrightarrow 2,
    \qquad
    \mathbb A[\tS]=[\epsilon,\ldots,\epsilon],
    \qquad
    \mathrm D(\mathbb A[\tS])=d.
\end{equation}
Consequently,
\begin{equation}
    \mathbb V_{\mathbb A}(\tS)
    \longrightarrow
    \log_2\frac{2}{d}
    =
    1-\log_2d.
\end{equation}
For $d\ge2$ this construction approaches the signed lower infimum
$1-\log_2d$; the limit is negative when $d>2$.  For $K=1$,
$\mathbb A[\tS]=\tS$ and hence $\mathbb V_{\mathbb A}(\tS)=0$.

For $K=2$, set
\begin{equation}
    \tS_{:,1}=[1,1,\ldots,1],
    \qquad
    \tS_{:,2}=[1,-1,\ldots,-1].
\end{equation}
Then
\begin{equation}
    \mathrm D(\tS)=2d,
    \qquad
    \mathbb A[\tS]=[2,0,\ldots,0],
    \qquad
    \mathrm D(\mathbb A[\tS])=1,
\end{equation}
and hence
\begin{equation}
    \mathbb V_{\mathbb A}(\tS)
    =
    1+\log_2d.
\end{equation}
This realizes the general signed upper bound at $K=2$.
\end{proof}

\section{Implementation of Attribution Vergence}
\label{app:algorithm_implementation_pseudocode}

This appendix specifies the module increments, field statistics, and two
storage schedules analyzed in Appendix~\ref{app:multi_site_complexity}.
The Cache schedule stores path states and reconstructs one node's field at
a time; the Incremental schedule accumulates selected fields along the path.
Across these schedules, the implementation uses the canonical tensor layout
\begin{equation}
\label{eq:impl_canonical_tensor_contract}
    \tS\in
    \mathbb R^{B\times R_1\times\cdots\times R_m
    \times Z_1\times\cdots\times Z_k
    \times Y_1\times\cdots\times Y_p},
    \qquad
    \mathbb A[\tS]\in
    \mathbb R^{B\times R_1\times\cdots\times R_m
    \times Y_1\times\cdots\times Y_p}.
\end{equation}
Here \(B\) is the sample axis, \(R\) contains axes indexing aggregation nodes, \(Z\)
contains route axes reduced by \(\mathbb A\), and \(Y\) contains unreduced output
coordinates. Each tuple of indices along the $R$ axes identifies an aggregation
node $a_i$. Effective dimensionalities are computed independently for each
sample $b$ and node $a_i$: the
pre-aggregation state is flattened only over \(Z\times Y\), and
the post-aggregation state only over \(Y\).  Neither the sample axis nor any
axis indexing aggregation nodes participates in an effective-dimensional coordinate.

\paragraph{Concrete aggregation nodes.}

Let $0=\alpha_0<\cdots<\alpha_n=1$ and $x_j=\gamma(\alpha_j)$, giving $n$
path-discretization intervals and $n+1$ path states.  The formulas below use
the right-endpoint Riemann--Stieltjes discretization of the product path
$w\tX$.  At each right-endpoint state, $F_j=F(x_j)$ is the scalar target.  For a probed aggregation
node $a_i$, the implementation needs the post-side gradient
$\vg^{(i,j)}:=\nabla_{\tO^{(i)}}F(\gamma(\alpha_j))$, the current and previous module
inputs, and the native routing coefficients at the same path points. We write
$\nu_{z,:}^{(i,j)}\in\mathbb R^{d_i}$ for the multiplicative coefficient
section that maps source section
$\tX_{z,:}^{(u(i),j)}$ to its route-indexed contribution
$\nu_{z,:}^{(i,j)}\odot\tX_{z,:}^{(u(i),j)}$ before the native sum over $z$.
Here $u(i)$ indexes the upstream input tensor feeding node $a_i$.
Each scalar attribution entry is bound coordinatewise to the input
edge jointly specified by $\nu_{z,y}^{(i,j)}$ and
$\tX_{z,y}^{(u(i),j)}$. Its forward contribution is
$\nu_{z,y}^{(i,j)}\tX_{z,y}^{(u(i),j)}$.
The exact right-endpoint product difference
gives
\begin{equation}
\label{eq:impl_path_dependent_routing_update}
\begin{aligned}
    \Delta \tS_{z,:}^{(i,j)}
    &=
    \vg^{(i,j)}\odot\left[
    \nu_{z,:}^{(i,j-1)}
    \odot\left(\tX_{z,:}^{(u(i),j)}-\tX_{z,:}^{(u(i),j-1)}\right)
    +
    \left(\nu_{z,:}^{(i,j)}-\nu_{z,:}^{(i,j-1)}\right)
    \odot\tX_{z,:}^{(u(i),j)}
    \right],\\
    \tS^{(i,n)}&=\sum_{j=1}^{n}\Delta \tS^{(i,j)}.
\end{aligned}
\end{equation}
The Aggregation Operator and pre-aggregation statistics are evaluated on the final
pre-aggregation attribution field $\tS^{(i,n)}$, with $\mathbb A^{(i)}[\tS^{(i,n)}]=\sum_z\tS_{z,:}^{(i,n)}$;
the coefficient $\nu_{z,:}^{(i,j)}$ is already absorbed into $\tS_{z,:}^{(i,n)}$ and is
not applied again. The first term in brackets attributes source-value
variation under the previous routing state; the second attributes routing
variation itself. For fixed-routing operators the second term is identically
zero. The formulas below specialize Eq.~\ref{eq:impl_path_dependent_routing_update}.
For partitions derived from Gauss--Legendre abscissae, those abscissae
specify the path states; the finite differences in
Eq.~\ref{eq:impl_path_dependent_routing_update} receive no additional
quadrature weights.

\paragraph{Multi-head attention aggregation nodes.}
For an input sequence of shape $B\times L\times D$, let $H$ be the number of
heads and $d_h=D/H$.  At path state $j$, the attention-weight tensor is
$\tA^{(j)}\in\mathbb{R}^{B\times H\times L\times L}$, with entries
$\tA^{(j)}_{b,h,q,k}$; the value tensor has entries $\tV^{(j)}_{b,k,h,r}$, and
the attention output is
\begin{equation}
    \tO^{(j)}_{b,h,q,r}=\sum_{k=1}^{L}\tA^{(j)}_{b,h,q,k}\tV^{(j)}_{b,k,h,r}.
\end{equation}
For aggregation node $(h,q)$ and source token $k$, the algorithmic routing coefficient is
$\nu_{b,k,r}^{(h,q,j)}=\tA^{(j)}_{b,h,q,k}$ for every unreduced value
coordinate $r$. The local increment is therefore
\begin{equation}
\label{eq:impl_attention_increment}
\begin{aligned}
    \Delta \tS^{(h,q,j)}_{b,k,r}
    &=
    \frac{\partial F_j}{\partial \tO^{(j)}_{b,h,q,r}}
    \left[
    \tA^{(j-1)}_{b,h,q,k}
    \left(\tV^{(j)}_{b,k,h,r}-\tV^{(j-1)}_{b,k,h,r}\right)
    +
    \left(\tA^{(j)}_{b,h,q,k}-\tA^{(j-1)}_{b,h,q,k}\right)
    \tV^{(j)}_{b,k,h,r}
    \right].
\end{aligned}
\end{equation}
The post-aggregation increment is
$\mathbb{A}^{(h,q)}_{\mathrm{attn}}[\Delta \tS^{(h,q,j)}]_{b,r}
=\sum_{k=1}^{L}\Delta \tS^{(h,q,j)}_{b,k,r}$. Summing the bracketed transition
over $k$ gives exactly $\tO^{(j)}_{b,h,q,r}-\tO^{(j-1)}_{b,h,q,r}$, so both changing
values and changing attention routes enter the Conductance field.
Vectorizing all local nodes gives
\(\tS_{b,h,q,k,r}\in\mathbb R^{B\times H\times L\times L\times d_h}\)
and
\(\mathbb A_{\mathrm{attn}}[\tS]_{b,h,q,r}
\in\mathbb R^{B\times H\times L\times d_h}\).  Thus \((h,q)\) index aggregation
nodes, \(k\) is the route coordinate, and \(r\) is the unreduced output
coordinate.  The implementation first computes one local statistic for every
\((b,h,q)\), over \((k,r)\) before aggregation and over \(r\) afterward.

\paragraph{General, grouped, and depthwise convolution aggregation nodes.}
For convolution operations expressed in standard channel-first coordinates,
\(\tX^{(j)}\in\mathbb R^{B\times C_{\mathrm{in}}\times H_{\mathrm{in}}
\times W_{\mathrm{in}}}\) and
\(\tY^{(j)}\in\mathbb R^{B\times C_{\mathrm{out}}\times H_{\mathrm{out}}
\times W_{\mathrm{out}}}\).  Let \(u=(u_1,u_2)\) be an output position,
\(\delta\in\mathcal K\) a kernel offset, and \(\pi(u,\delta)\) the corresponding
input position under the specified stride, dilation, and padding.  For grouped
convolution, let \(\mathcal C(o)\) be the input channels connected to output
channel \(o\).  The native operator is
\begin{equation}
    \tY^{(j)}_{b,o,u}
    =
    \vb_o+
    \sum_{c\in\mathcal C(o)}\sum_{\delta\in\mathcal K}
    \tW_{o,c,\delta}\tX^{(j)}_{b,c,\pi(u,\delta)}.
\end{equation}
The aggregation node is the output position \(u\), the unreduced output
coordinate is \(y=o\), and the route coordinate is \(z=(c,\delta)\).  Because
the convolution weights are fixed along the path,
Eq.~\ref{eq:impl_path_dependent_routing_update} becomes
\begin{equation}
\label{eq:impl_conv_increment}
    \Delta \tS^{(u,j)}_{b,(c,\delta),o}
    =
    \tW_{o,c,\delta}
    \frac{\partial F_j}{\partial \tY^{(j)}_{b,o,u}}
    \left(
    \tX^{(j)}_{b,c,\pi(u,\delta)}
    -
    \tX^{(j-1)}_{b,c,\pi(u,\delta)}
    \right),
    \qquad c\in\mathcal C(o),
\end{equation}
and
\begin{equation}
    \mathbb A^{(u)}_{\mathrm{conv}}[\Delta\tS^{(u,j)}]_{b,o}
    =
    \sum_{c\in\mathcal C(o)}\sum_{\delta\in\mathcal K}
    \Delta\tS^{(u,j)}_{b,(c,\delta),o}.
\end{equation}
The routing tensor implementation forms the intermediate tensor
\([B,C_{\mathrm{out}},H_{\mathrm{out}},W_{\mathrm{out}},Z]\), where
\(Z=(C_{\mathrm{in}}/G)|\mathcal K|\) for \(G\) groups, and canonicalizes it as
\([B,H_{\mathrm{out}},W_{\mathrm{out}},Z,C_{\mathrm{out}}]\).  Hence \(u\) indexes
the aggregation node, the packed input-channel--offset index is the route
coordinate, and output channel is unreduced.  The pre state is evaluated over
\(Z\times C_{\mathrm{out}}\), whereas the post state is evaluated over
\(C_{\mathrm{out}}\); the convolutional post field is therefore a channel
vector.

Depthwise convolution is the special case
\(G=C_{\mathrm{in}}=C_{\mathrm{out}}\) and \(\mathcal C(o)=\{o\}\).  Writing the
unreduced channel as \(c\), its canonical local field is
\(\tS^{(u)}_{b,\delta,c}\), its route coordinate is only \(\delta\), and
\begin{equation}
    \mathbb A^{(u)}_{\mathrm{conv}}[\tS^{(u)}]_{b,c}
    =\sum_{\delta\in\mathcal K}\tS^{(u)}_{b,\delta,c}.
\end{equation}
Thus depthwise convolution leaves the full output-channel vector unreduced, and its
post-aggregation effective dimensionality is not identically one.  In all cases,
the native kernel weight is already absorbed into the route-indexed attribution
field and is not applied again.

\paragraph{Position-wise affine MLP projection.}
Let the position-wise MLP hidden tensor after GELU and dropout be
$\tH^{(j)}\in\mathbb R^{B\times L\times d_{\mathrm{mlp}}}$, and let
$\tW^{(2)}\in\mathbb R^{d_{\mathrm{model}}\times d_{\mathrm{mlp}}}$ and
$\vb^{(2)}\in\mathbb R^{d_{\mathrm{model}}}$ be the fixed second-projection
parameters.  Its residual-stream update is
\begin{equation}
    \tM^{(j)}_{b,t,o}
    =
    \vb^{(2)}_o+
    \sum_{i=1}^{d_{\mathrm{mlp}}}
    \tW^{(2)}_{o,i}\tH^{(j)}_{b,t,i}.
\end{equation}
Each token position $t$ is one aggregation node, with unreduced coordinate
$y=o$ and route coordinate $z=i$.  The bias is fixed context and is not included
as a route.  For every $(b,t,i,o)$, the field coordinate is assigned to the
input edge jointly specified by $\tW^{(2)}_{o,i}$ and
$\tH_{b,t,i}$.  Because the routing coefficient
is fixed, the local increment is
\begin{equation}
\label{eq:impl_mlp_increment}
    \Delta\tS^{(t,j)}_{b,i,o}
    =
    \tW^{(2)}_{o,i}
    \frac{\partial F_j}{\partial\tM^{(j)}_{b,t,o}}
    \left(
        \tH^{(j)}_{b,t,i}-\tH^{(j-1)}_{b,t,i}
    \right),
    \qquad
    \mathbb A^{(t)}_{\mathrm{mlp}}[\Delta\tS^{(t,j)}]_{b,o}
    =
    \sum_i\Delta\tS^{(t,j)}_{b,i,o}.
\end{equation}
The batch index $b$ labels independent samples and is excluded from the
unreduced and route coordinates used by $\mathrm D$ and $\mathbb V$; $t$ remains
a local node index until the designated all-token or target-token reduction.
The vectorized position-wise layouts are therefore
\(\tS\in\mathbb R^{B\times L\times d_{\mathrm{mlp}}\times d_{\mathrm{model}}}\)
and
\(\mathbb A_{\mathrm{mlp}}[\tS]
\in\mathbb R^{B\times L\times d_{\mathrm{model}}}\).  More generally, for
fixed-routing linear layers, every non-batch prefix axis shared by its
input and output is treated as an axis indexing aggregation nodes, the input activation coordinate as
the route coordinate, and the output activation coordinate as the unreduced
output coordinate.

\paragraph{Computing statistics from local fields.}
After accumulating the full path, compute
$\|\tS_b^{(i,n)}\|_1$ and $\|\tS_b^{(i,n)}\|_2^2$
for each sample $b$ and node $a_i$.
The norms flatten the local route and unreduced coordinates according to
Eq.~\ref{eq:impl_canonical_tensor_contract}; convolution sums follow the
connected channel topology. $\mathbb A^{(i)}[\tS^{(i,n)}]$ sums only route coordinates.
These quantities give the local $\mathbb V_{\mathbb A}(\tS)$:
\begin{align}
\label{eq:impl_vergence_from_states_total}
    \mathbb{V}_{\mathbb{A}^{(i)}}(\tS^{(i,n)}_b)
    &=
    2\log_2
    \frac{\|\tS_b^{(i,n)}\|_1}
         {\|\mathbb{A}^{(i)}[\tS^{(i,n)}]_{b,:}\|_1}
    +
    \log_2
    \frac{\|\mathbb{A}^{(i)}[\tS^{(i,n)}]_{b,:}\|_2^2}
         {\|\tS_b^{(i,n)}\|_2^2}.
\end{align}

\paragraph{Many-node schedule.}
The Cache schedule stores the tensors needed by the module increments and
reconstructs one node's field at a time. Attention requires weights and
values at states $j=0,\ldots,n$, plus output gradients at $j=1,\ldots,n$.
Convolution requires input differences and output gradients; MLP projections
require hidden states at $j=0,\ldots,n$ and output gradients at $j=1,\ldots,n$.
Fixed weights remain available throughout. Each physical tensor shared by
multiple nodes is stored once per path state. All modules reconstruct their
fields by the sum in Eq.~\ref{eq:impl_path_dependent_routing_update}, with
increments from Eqs.~\ref{eq:impl_attention_increment},
\ref{eq:impl_conv_increment}, and~\ref{eq:impl_mlp_increment}, respectively.

\begin{algorithm}[h]
\caption{Cached Profile Computation across Aggregation Nodes}
\label{alg:many_site_nsite_greater_than_n}
\begin{algorithmic}
\Require Partition states $\vx_j=\gamma(\alpha_j)$ for $j=0,\ldots,n$; probed attention, convolution, and MLP nodes.
\Ensure Local attribution statistics and their module-level reductions.
\State Store baseline attention weights and values, convolution inputs, and MLP hidden states.
\For{$j=1,\ldots,n$}
    \State Run one forward/backward pass for $F_j$.
    \State Cache the tensors needed by the probed modules' increment formulas.
\EndFor
\For{each probed aggregation node $a_i$}
    \State Reconstruct $\tS^{(i,n)}$ by summing its module increments over $j$.
    \State Sum route coordinates to obtain $\mathbb A^{(i)}[\tS^{(i,n)}]$.
    \State Compute local norms and dimensional statistics by Eq.~\ref{eq:impl_vergence_from_states_total}.
    \State Record local statistics and $w_{b,i}$ as defined in Eq.~\ref{eq:impl_post_l1_reduction}.
\EndFor
\State Compute $\bar x_b$ and $\bar x$ by Eq.~\ref{eq:impl_post_l1_reduction}.
\end{algorithmic}
\end{algorithm}
\paragraph{Single-token MHAttention schedule.}
For a fixed query $q_\star$ and selected heads, the Incremental schedule
stores their accumulated fields and the routing and value tensors needed
at adjacent path states. Each increment follows
Eq.~\ref{eq:impl_attention_increment} with $q=q_\star$.
\begin{algorithm}[h]
\caption{Single-Token MHAttention $\mathbb V_{\mathbb A}(\tS)$ Statistics}
\label{alg:single_token_attention_nsite_less_than_n}
\begin{algorithmic}
\Require Query token $q_\star$, selected heads, partition states $\vx_j=\gamma(\alpha_j)$ for $j=0,\ldots,n$.
\Ensure $\mathbb{V}^{(h,q_\star)}_{\mathrm{attn}}$ for each selected head.
\For{each selected head $h$}
    \State Initialize $\tS^{(h,q_\star)}\gets 0$ and $\mathbb{A}^{(h,q_\star)}_{\mathrm{attn}}[\tS]\gets 0$. \Comment{store one token-level field}
\EndFor
\State Store the baseline attention row for $q_\star$ and values for all source tokens in the selected heads.
\For{$j=1,\ldots,n$}
    \State Run one forward/backward pass for $F_j$. \Comment{$O(T_{\mathrm{step}})$ time}
    \For{each selected head $h$}
        \State Form $\Delta \tS^{(h,q_\star,j)}$ by Eq.~\ref{eq:impl_attention_increment} with $q=q_\star$. \Comment{uses current tensors}
        \State $\tS^{(h,q_\star)}\gets\tS^{(h,q_\star)}+\Delta\tS^{(h,q_\star,j)}$.
        \State For each sample $b$, add $\sum_{k=1}^{L}\Delta\tS^{(h,q_\star,j)}_{b,k,:}$ to $\mathbb A^{(h,q_\star)}_{\mathrm{attn}}[\tS]_{b,:}$.
    \EndFor
    \State Update $(\tA^{(j-1)},\tV^{(j-1)})\gets(\tA^{(j)},\tV^{(j)})$.
\EndFor
\For{each selected head $h$}
    \State Compute the local norms and $\mathbb V_{\mathbb A}(\tS)$ from the final field by Eq.~\ref{eq:impl_vergence_from_states_total}.
\EndFor
\State If a module-level value is reported, apply
Eq.~\ref{eq:impl_post_l1_reduction} over the selected heads and then average samples.
\end{algorithmic}
\end{algorithm}

\paragraph{Complexity accounting.}
Under the execution and storage assumptions in
Appendix~\ref{app:multi_site_complexity}, both schedules require
$O(nT_{\mathrm{step}})$ work. Cache storage scales as
$O(n\mathrm{Mem}_{\mathrm{step}})$, while accumulating the selected fields
scales as $O(N_{\mathrm{node}}\mathrm{Mem}_{\mathrm{step}})$.
The smaller storage estimate guides the schedule choice. Norm statistics
are evaluated on the final accumulated fields without an additional norm
estimator; the path integral is approximated by the chosen discretization scheme.

\paragraph{Local-to-module reduction.}
The definitions and computations above apply to individual aggregation nodes.
A module contains aggregation nodes $a_1,\ldots,a_M$: head--query pairs in
attention, spatial positions in convolution, and token positions in an MLP.
We summarize their measurements as follows.

\begin{definition}[Module-level measurement]
\label{def:impl_module_measurement}
For sample $b$ and node $a_i$ in a module, let $x_{b,i}$ be the value of
\(\log_2\mathrm D(\tS)\), \(\log_2\mathrm D(\mathbb A[\tS])\), or
\(\mathbb V_{\mathbb A}(\tS)\), computed under
Eq.~\ref{eq:impl_canonical_tensor_contract}.
Define the module measurement $\bar x_b$ by weighting node values with
their post-aggregation attribution mass $w_{b,i}$, and average over
$B$ samples to obtain $\bar x$:
\begin{equation}
\label{eq:impl_post_l1_reduction}
    w_{b,i}=\left\|\mathbb A^{(i)}[\tS^{(i,n)}]_{b,:}\right\|_1,
    \qquad
    \bar x_b=\frac{\sum_{i:\,w_{b,i}>0} w_{b,i}x_{b,i}}{\sum_{i=1}^{M} w_{b,i}},
    \qquad
    \bar x=\frac{1}{B}\sum_{b=1}^{B}\bar x_b,
\end{equation}
with \(\bar x_b=0\) when $\sum_{i=1}^{M} w_{b,i}=0$.
Values $x_{b,i}$ are evaluated only where $w_{b,i}>0$.
\end{definition}

This weighting also reduces the influence of local values with small
$w_{b,i}$, including those affected by strong cancellation.
When $\sum_{i=1}^{M} w_{b,i}$ is bounded away from zero, input-field
perturbations small relative to this sum also produce small changes in
$w_{b,i}/\sum_{j=1}^{M}w_{b,j}$. Together with local perturbation control, this motivates the reduction as a stable module summary; its numerical sensitivity is examined in Appendix~\ref{app:integration_precision}.

\paragraph{Empirical validation.}
We benchmarked the single-sample, single-layer $\mathbb V_{\mathbb A}(\tS)$ computation
on a synthetic $224\times224$ input with a zero baseline and batch size one.
Timings were measured after warmup on an RTX 4090 GPU using PyTorch in eager mode. Its
endpoint-inclusive nonuniform path partitions were derived from Gauss--Legendre
abscissae; the $n=64$ run provides the finest-discretization reference in
Table~\ref{tab:vergence_scaling}.
Multi-layer costs across integration precisions are reported in
Table~\ref{tab:integration_precision_cost}.

\begin{table}[h]
    \centering
    \caption{Runtime, normalized peak memory, and path-discretization error for
    single-sample, single-layer MHAttention and depthwise convolution
    $\mathbb V_{\mathbb A}(\tS)$. The training-step baselines are
    $(T_{\mathrm{step}},\mathrm{Mem}_{\mathrm{step}})=(0.017512\text{ s},938.18\text{
    MiB})$ for ViT-B/32 and $(0.025703\text{ s},3218.94\text{ MiB})$ for
    ConvNeXt-Large-D.}
    \label{tab:vergence_scaling}
    \small
    \begin{tabular}{@{}llrrrr@{}}
        \toprule
        Probe & $n$ & Time (s) & $T/T_{\mathrm{step}}$ & $\mathrm{Mem}/\mathrm{Mem}_{\mathrm{step}}$ & Median relative error \\
        \midrule
        ViT-B/32 MHA & 4  & 0.1032 & 5.89  & 0.752 & 0.111627 \\
                     & 8  & 0.2040 & 11.65 & 0.800 & 0.089786 \\
                     & 16 & 0.3869 & 22.10 & 0.799 & 0.040141 \\
                     & 32 & 0.7306 & 41.72 & 0.816 & 0.007668 \\
                     & 64 & 1.4382 & 82.12 & 0.816 & 0.000000 \\
        \midrule
        ConvNeXt-Large-D DWConv & 4  & 0.1552 & 6.04  & 0.641 & 0.141101 \\
                          & 8  & 0.2899 & 11.28 & 0.645 & 0.075439 \\
                          & 16 & 0.5704 & 22.19 & 0.644 & 0.027974 \\
                          & 32 & 1.0179 & 39.60 & 0.646 & 0.008592 \\
                          & 64 & 1.9216 & 74.76 & 0.645 & 0.000000 \\
        \bottomrule
    \end{tabular}
\end{table}

The final column is the median coordinate-wise relative error defined by
Eq.~\ref{eq:impl_median_relative_error}:
\begin{equation}
\label{eq:impl_median_relative_error}
    E_n=\underset{k\in\Omega}{\operatorname{median}}
    \frac{|\mathbb{V}_{n,k}-\mathbb{V}_{64,k}|}{|\mathbb{V}_{64,k}|},
\end{equation}
where $k$ indexes entries of the single-layer $\mathbb V_{\mathbb A}(\tS)$ tensor. For ViT-B/32,
$\Omega$ is the non-zero support of the $n=64$ reference; for ConvNeXt-Large-D,
it is the full flattened tensor.

\section{Experimental Details: Grokking}
\label{app:grokking_details}

\subsection{Experimental Setup}
\label{app:grokking_details_setup}
\paragraph{Tasks and datasets.}
We study four finite algorithmic tasks.  Add P97 maps an ordered pair
$(a,b)\in\mathbb Z_{97}^2$ to $(a+b)\bmod 97$.  For the remaining tasks, let
$a,b\in S_5$ and define permutation composition by
$(a\circ b)(i)=a(b(i))$.  S5 Product, S5 Conjugation, and S5 Sandwich return
$a\circ b$, $(a\circ b)\circ a^{-1}$, and $(a\circ b)\circ a$, respectively.
Each example is presented as the four-token sequence $[a,\mathtt{o},b,=]$, and
the model predicts the result at the final position.  Add P97 contains all
$97^2=9{,}409$ ordered pairs, while each S5 task contains all
$(5!)^2=14{,}400$ ordered pairs.  For each seed, the complete set is randomly
ordered once using the dataset seed; the specified training fraction is a
prefix and the remaining pairs form a fixed validation split throughout the
trajectory.  The low/center/high training fractions
are $0.20/0.35/0.45$ for Add P97, $0.30/0.35/0.40$ for S5 Product,
$0.40/0.50/0.60$ for S5 Conjugation, and $0.40/0.45/0.50$ for S5 Sandwich.

\paragraph{Model and optimization.}
All tasks use the same two-block pre-norm Transformer with hidden size 128,
four attention heads of dimension 32, learned token and positional embeddings,
and dropout 0.1.  Each block has a $128\rightarrow512\rightarrow128$ GELU MLP;
a final layer normalization and linear classifier produce the tokenwise logits.
Each task contributes five configurations: a task-specific center, low and
high training fractions at the center learning rate, and low and high learning
rates at the center training fraction.  The corresponding low/center/high
learning rates are $5\!\times\!10^{-4}/10^{-3}/2\!\times\!10^{-3}$ for Add
P97, $8\!\times\!10^{-4}/10^{-3}/1.25\!\times\!10^{-3}$ for S5 Product, and
$1.6\!\times\!10^{-3}/2\!\times\!10^{-3}/2.5\!\times\!10^{-3}$ for both S5
Conjugation and S5 Sandwich.  Weight decay is fixed within task at 0.05, 0.5,
0.3, and 0.3, respectively.  Seeds 0--4 for every configuration give 100
training trajectories.  We use AdamW with $\beta=(0.9,0.98)$,
$\epsilon=10^{-6}$,
  batch size 512, a constant learning rate after 10 warm-up steps, and
  gradient-norm clipping at 1.0.  Each trajectory terminates at the smaller
of 60,000 steps and twice the first refined
$\mathrm{Val\ Acc}=99\%$ crossing.

\paragraph{Checkpoint construction.}
Validation accuracy is evaluated deterministically on the complete fixed
validation split.  We locate the first crossings at
$\mathrm{Train\ Acc},\mathrm{Val\ Acc}=10\%,20\%,\ldots,90\%,99\%$;
checkpoint replay and bisection refine each crossing to an integer step while
restoring the complete training state. Structural measurements start at
step 200 and are sampled every 200 optimizer steps. The main response
analysis uses the union of these
dense measurements and all reached threshold points; if a threshold event
coincides with a regular checkpoint step, the exact threshold evaluation is used.  At a threshold-only
step, the crossing-axis accuracy is taken from the replay record and the other
behavioral quantities are linearly interpolated on the dense trajectory.  All
training thresholds and all but three validation thresholds are observed; the
remaining $99\%$ validation events are treated as right-censored.
For trajectory visualizations, additional measurements every ten steps
through step 400 replace the early portion of the regular grid; this
visualization schedule is separate from the main response sample.

\paragraph{Attribution measurements and aggregation nodes.}
The formalization in Definition~\ref{def:aggregation_operator_main} decomposes
the attributed computation at a given node over its incoming computation-graph
edges, producing the route-indexed pre-aggregation attribution field
$\tS$ before those edges are combined by $\mathbb A$.  The scalar payoff for
an example with correct class $y^\star$ is the final-token logit margin
\begin{equation}
    F(x;y^\star)
    =f_{y^\star}(x)-\log\!\sum_{c\ne y^\star}\exp f_c(x).
\label{eq:grokking_attribution_function}
\end{equation}
The model input is represented as a one-hot tensor.  The endpoint $x^{(1)}$ is
the observed sequence, whereas the baseline $x^{(0)}$ sets operand positions
0 and 2 to zero and copies the observed operator and target-token marker vectors at
positions 1 and 3.  Thus only the two operand inputs vary along the path;
positional embeddings, model parameters, the operator token, and the final
$=$ token remain fixed.  This model-input intervention is distinct from the
module routes: every probed module retains all four contextualized source
positions.

The outer path is a single straight segment from $x^{(0)}$ to $x^{(1)}$.
We use 32 endpoint-transition intervals with endpoint-inclusive
Gauss--Legendre refinement. The attention and MLP increments follow
Eqs.~\ref{eq:impl_attention_increment} and~\ref{eq:impl_mlp_increment}.

We probe attention aggregation and the MLP output projection in
both blocks.  At an attention site, $(h,q)$ is the native local node, source
token $k$ is the route coordinate, and per-head activation coordinate $d$ is unreduced; the
local field therefore has axes $(k,d)$ at fixed $(b,h,q)$.  At an MLP site, the
captured input is the complete post-GELU/dropout tensor
$H\in\mathbb R^{B\times L\times512}$ and the output is the residual-stream
update in $\mathbb R^{B\times L\times128}$.  Token $q$ is the local node,
hidden unit $i$ is the route coordinate, output coordinate $o$ is unreduced,
and the projection bias is fixed context; the local field has axes $(i,o)$ at
fixed $(b,q)$, following Eq.~\ref{eq:impl_canonical_tensor_contract}.

Local statistics and their reduction follow
Eqs.~\ref{eq:impl_vergence_from_states_total}
and~\ref{eq:impl_post_l1_reduction}.
For attention, the all-token scope includes all head--query pairs and the
target-token scope includes heads at the final query position. For the MLP, these scopes
include all token nodes or only the final token. The two module types,
two layers, and two scopes form eight checkpoint-level profile coordinates.
The logarithmic dimensions are reduced directly, preserving their difference
as the averaged $\mathbb V_{\mathbb A}(\tS)$.

All attribution measurements use the training split.  Fixed, nested probes
$64\subset256\subset1024$ preserve sample IDs and order at every dense and
threshold checkpoint.  The primary results use $N=1024$; $N=64$ and 256 are
sampling sensitivity checks.  $\mathbb V_{\mathbb A}(\tS)$ is recomputed as
$\log_2\mathrm D(\tS)-\log_2\mathrm D(\mathbb A[\tS])$ throughout the
dense--threshold union.

\paragraph{LID external reference.}
As an external representation-geometry reference related to the LID analysis
of grokking~\citep{LID,Facco2017TwoNN,Ruppik2025LID}, we compute mean-local
TwoNN LID on contextual hidden states immediately after residual blocks 0 and 1
and before the final Transformer normalization.  The all-token scope uses
positions $\{0,1,2,3\}$ for each example, and the operand-position scope uses
$\{0,2\}$ after contextual mixing.  Crossing two blocks with two scopes gives
a four-site profile.  The primary estimator uses pointwise TwoNN fitted
with $k=64$ nearest neighbors without smoothing, evaluated on the same fixed
$N=1024$ training-example prefix and matched checkpoint trajectory
as the attribution profiles.

Global TwoNN on the same four residual-state sites is included as an estimator
and sample-size comparative baseline at $N=64,256,1024$.  Here $N$ always counts the fixed
training examples, rather than the number of token-state vectors.  Duplicate
hidden-state vectors are removed prior to estimator fitting.

\paragraph{ExPLAIND importance references.}
We also evaluate ExPLAIND regularization importance~\citep{Eichin2026ExPLAIND}, adapted to the
scalar payoff defined in Eq.~\ref{eq:grokking_attribution_function}.
\ding{182}~\textbf{Importance definition.}
At checkpoint $t$, let
$\Delta\theta_t=\theta_{t+1}-\theta_t$ denote the actual next optimizer
update and $\Delta\theta_t^{\mathrm{reg}}$ its AdamW weight-decay component.
For each parameter updated by AdamW,
$\Delta\theta_{t,i}^{\mathrm{reg}}=-\eta_{t,i}\lambda_i\theta_{t,i}$,
using the learning rate and weight decay of its optimizer parameter group
at that update; parameters skipped by the optimizer contribute zero.
For parameter group $\Theta_l$, we compute
\[
I^{\mathrm{reg}}_{t,l}
=\frac{1}{N}\sum_{x\in P_N}
\left|\sum_{i\in\Theta_l}\Delta\theta^{\mathrm{reg}}_{t,i}
\int_0^1\frac{\partial F_{\theta_t+u\Delta\theta_t}(x)}
{\partial\theta_i}\,du\right|.
\]
For the supplementary kernel-importance comparison, we replace
$\Delta\theta_t^{\mathrm{reg}}$ in the same expression with
$\Delta\theta_t^K=\Delta\theta_t-\Delta\theta_t^{\mathrm{reg}}$.
This component includes the effects of the optimizer's momentum and preconditioning.
\ding{183}~\textbf{Computation.}
For both components, the integral uses 32 Gauss--Legendre nodes along the simultaneous
parameter update. We sum parameter contributions within each group
before taking the absolute value for each probe and averaging probes.
Measurements use the same nested training probes and all 18,590 checkpoints
as the attribution profiles, with deterministic evaluation along the
parameter path.
\ding{184}~\textbf{Evaluation.}
We evaluate 8 candidate parameter groups: the embedding parameters,
the output-head parameters, and three separate groups within each of
the two Transformer blocks---attention, MLP, and normalization parameters.
Responses use the original checkpoint behavior at $t$ and the same
selection and resampling protocol as our method.

\paragraph{Phases and pooled property responses.}
\ding{182}~\textbf{Phase definitions.}
Phase labels are assigned in the following mutually exclusive order:
accurate when both accuracies equal $100\%$; generalized when both are at
least $95\%$ but the checkpoint is not accurate; memorized when training
accuracy is at least $95\%$ and validation accuracy is below $50\%$;
underfitting when training accuracy is below $95\%$; and transition otherwise.
\ding{183}~\textbf{Response statistics.}
For each task, two selection seeds contribute ten trajectories and
the remaining three seeds contribute fifteen evaluation trajectories.
Each evaluation uses one of the ten choices of two selection seeds. We pool
checkpoints within each side, assigning equal total weight to each
trajectory and equal weight to its checkpoints. Different tasks are
analyzed separately. Phase responsiveness is the weighted between-phase
sum of squares divided by the weighted total sum of squares of the
measure. Accuracy responsiveness is reported as
\begin{equation}
|\rho|
=\left|\operatorname{corr}_{w}
\bigl(\operatorname{rank}_{w}(\text{measure}),
      \operatorname{rank}_{w}(A)\bigr)\right|,
\qquad
R^2=\operatorname{corr}_{w}^{\,2}(\text{measure},A),
\end{equation}
where $A$ is training or validation accuracy and
$\operatorname{rank}_{w}$ is the weighted midrank. A tied value receives
the probability mass below its tie group plus half the mass of the group.
Uniform weights recover ordinary midranks up to an affine transformation.
The Pearson $R^2$ is the simple squared correlation,
equivalently the fit of a single-measure linear model with an intercept.
We report pooled responses because validation accuracy is often nearly monotonic within a training trajectory. In that setting, a within-trajectory Spearman response may only reflects whether the measure follows a monotonic ordering over training time. Pooling trajectories with different learning dynamics also evaluates the ordering of observations across runs,
helping distinguish association with validation accuracy from monotonic progress along an individual trajectory. We further examine temporal associations through the controls in
Appendix~\ref{app:grokking_linear_controls}.
\ding{184}~\textbf{Site selection and averaging.}
Each measure and response definition selects its own site on the
selection pool. We recompute the response at that frozen site in the
evaluation pool, average over all ten two-seed selection combinations,
and then give each task equal weight. Enumerating this finite partition
space removes Monte Carlo variation from seed-partition averaging.
\ding{185}~\textbf{Resampling.}
For uncertainty, 5,000
bootstrap draws resample the five configuration blocks within each task,
sharing configuration multiplicities across seeds, measures, sample sizes,
and response definitions. Each draw samples one of the ten seed partitions,
shared across tasks and measures, to retain the variability of a single
selection--evaluation split. The random stream is initialized
with seed 0.
Each draw recomputes pooled moments and weighted
ranks, reselects sites, and evaluates them on held-out seeds. Task-specific
intervals condition on the task. Overall intervals keep the four observed
tasks fixed and average their responses with equal weights in every draw.
The resulting distribution includes within-task configuration variation,
random seed-partition assignment, and changes in the selected site.
It provides a more demanding robustness assessment than fixing the
selection--evaluation split, while conditioning on the observed tasks,
trained runs, and measurement samples.
Tables report 95\% bootstrap percentile intervals for this resampling
procedure, interpreted as described in
Appendix~\ref{app:paired_response_comparisons}, with bold indicating the largest
point estimate rather than a significance decision. All draws are
estimable.

\subsection{Detailed Measurement-Profile Results}
\label{app:grokking_results_details}
Table~\ref{tab:grokking_task_details_v2} resolves the pooled phase,
training-accuracy, and validation-accuracy responses by task. We report
absolute Spearman and squared Pearson accuracy responses separately,
with matching resampling intervals.

\begin{table}[!htb]
\centering
\scriptsize
\setlength{\tabcolsep}{2pt}
\renewcommand{\arraystretch}{2.4}
\caption{Task-resolved pooled grokking responses. Entries give point estimates and 95\% resampling intervals; bold marks the largest displayed response within each task.}
\label{tab:grokking_task_details_v2}
\begin{tabular}{llcccccc}
\toprule
Group & Response & \shortstack{LID\\(mean-local)} & \shortstack{Reg.\\Importance} & \shortstack{Kernel\\Importance} & $\log_2\mathrm D(\tS)$ & $\log_2\mathrm D(\mathbb A[\tS])$ & $\mathbb V_{\mathbb A}(\tS)$ \\
\midrule
\rowcolor{black!5}
 & Phase $\eta^2$ & {\renewcommand{\arraystretch}{1}\begin{tabular}[c]{@{}c@{}}0.682\\{}[0.588, 0.784]\end{tabular}} & {\renewcommand{\arraystretch}{1}\begin{tabular}[c]{@{}c@{}}0.374\\{}[0.230, 0.819]\end{tabular}} & {\renewcommand{\arraystretch}{1}\begin{tabular}[c]{@{}c@{}}0.272\\{}[0.193, 0.558]\end{tabular}} & {\renewcommand{\arraystretch}{1}\begin{tabular}[c]{@{}c@{}}0.567\\{}[0.458, 0.789]\end{tabular}} & {\renewcommand{\arraystretch}{1}\begin{tabular}[c]{@{}c@{}}0.555\\{}[0.354, 0.701]\end{tabular}} & {\renewcommand{\arraystretch}{1}\begin{tabular}[c]{@{}c@{}}\textbf{0.724}\\{}[0.590, 0.860]\end{tabular}} \\
\rowcolor{black!5}
 & Train $|\rho|$ & {\renewcommand{\arraystretch}{1}\begin{tabular}[c]{@{}c@{}}0.830\\{}[0.746, 0.896]\end{tabular}} & {\renewcommand{\arraystretch}{1}\begin{tabular}[c]{@{}c@{}}0.575\\{}[0.400, 0.915]\end{tabular}} & {\renewcommand{\arraystretch}{1}\begin{tabular}[c]{@{}c@{}}0.656\\{}[0.464, 0.858]\end{tabular}} & {\renewcommand{\arraystretch}{1}\begin{tabular}[c]{@{}c@{}}0.673\\{}[0.460, 0.903]\end{tabular}} & {\renewcommand{\arraystretch}{1}\begin{tabular}[c]{@{}c@{}}0.590\\{}[0.312, 0.681]\end{tabular}} & {\renewcommand{\arraystretch}{1}\begin{tabular}[c]{@{}c@{}}\textbf{0.837}\\{}[0.746, 0.908]\end{tabular}} \\
\rowcolor{black!5}
 & Train $R^2$ & {\renewcommand{\arraystretch}{1}\begin{tabular}[c]{@{}c@{}}0.413\\{}[0.310, 0.531]\end{tabular}} & {\renewcommand{\arraystretch}{1}\begin{tabular}[c]{@{}c@{}}0.332\\{}[0.198, 0.795]\end{tabular}} & {\renewcommand{\arraystretch}{1}\begin{tabular}[c]{@{}c@{}}0.181\\{}[0.115, 0.463]\end{tabular}} & {\renewcommand{\arraystretch}{1}\begin{tabular}[c]{@{}c@{}}\textbf{0.666}\\{}[0.478, 0.780]\end{tabular}} & {\renewcommand{\arraystretch}{1}\begin{tabular}[c]{@{}c@{}}0.323\\{}[0.174, 0.487]\end{tabular}} & {\renewcommand{\arraystretch}{1}\begin{tabular}[c]{@{}c@{}}0.471\\{}[0.368, 0.671]\end{tabular}} \\
\rowcolor{black!5}
 & Val. $|\rho|$ & {\renewcommand{\arraystretch}{1}\begin{tabular}[c]{@{}c@{}}0.720\\{}[0.574, 0.893]\end{tabular}} & {\renewcommand{\arraystretch}{1}\begin{tabular}[c]{@{}c@{}}0.479\\{}[0.316, 0.872]\end{tabular}} & {\renewcommand{\arraystretch}{1}\begin{tabular}[c]{@{}c@{}}0.575\\{}[0.382, 0.857]\end{tabular}} & {\renewcommand{\arraystretch}{1}\begin{tabular}[c]{@{}c@{}}0.636\\{}[0.410, 0.890]\end{tabular}} & {\renewcommand{\arraystretch}{1}\begin{tabular}[c]{@{}c@{}}0.657\\{}[0.477, 0.793]\end{tabular}} & {\renewcommand{\arraystretch}{1}\begin{tabular}[c]{@{}c@{}}\textbf{0.801}\\{}[0.721, 0.921]\end{tabular}} \\
\rowcolor{black!5}
\multirow{-5}{*}{\shortstack[l]{\textbf{Add P97}}} & Val. $R^2$ & {\renewcommand{\arraystretch}{1}\begin{tabular}[c]{@{}c@{}}0.420\\{}[0.286, 0.765]\end{tabular}} & {\renewcommand{\arraystretch}{1}\begin{tabular}[c]{@{}c@{}}0.259\\{}[0.088, 0.706]\end{tabular}} & {\renewcommand{\arraystretch}{1}\begin{tabular}[c]{@{}c@{}}0.242\\{}[0.137, 0.560]\end{tabular}} & {\renewcommand{\arraystretch}{1}\begin{tabular}[c]{@{}c@{}}0.441\\{}[0.266, 0.766]\end{tabular}} & {\renewcommand{\arraystretch}{1}\begin{tabular}[c]{@{}c@{}}0.395\\{}[0.194, 0.589]\end{tabular}} & {\renewcommand{\arraystretch}{1}\begin{tabular}[c]{@{}c@{}}\textbf{0.686}\\{}[0.524, 0.870]\end{tabular}} \\
\addlinespace[2pt]
 & Phase $\eta^2$ & {\renewcommand{\arraystretch}{1}\begin{tabular}[c]{@{}c@{}}0.698\\{}[0.468, 0.771]\end{tabular}} & {\renewcommand{\arraystretch}{1}\begin{tabular}[c]{@{}c@{}}0.632\\{}[0.510, 0.741]\end{tabular}} & {\renewcommand{\arraystretch}{1}\begin{tabular}[c]{@{}c@{}}0.653\\{}[0.550, 0.831]\end{tabular}} & {\renewcommand{\arraystretch}{1}\begin{tabular}[c]{@{}c@{}}\textbf{0.926}\\{}[0.907, 0.942]\end{tabular}} & {\renewcommand{\arraystretch}{1}\begin{tabular}[c]{@{}c@{}}0.720\\{}[0.625, 0.783]\end{tabular}} & {\renewcommand{\arraystretch}{1}\begin{tabular}[c]{@{}c@{}}0.924\\{}[0.869, 0.952]\end{tabular}} \\
 & Train $|\rho|$ & {\renewcommand{\arraystretch}{1}\begin{tabular}[c]{@{}c@{}}0.577\\{}[0.414, 0.704]\end{tabular}} & {\renewcommand{\arraystretch}{1}\begin{tabular}[c]{@{}c@{}}\textbf{0.858}\\{}[0.779, 0.931]\end{tabular}} & {\renewcommand{\arraystretch}{1}\begin{tabular}[c]{@{}c@{}}0.846\\{}[0.790, 0.908]\end{tabular}} & {\renewcommand{\arraystretch}{1}\begin{tabular}[c]{@{}c@{}}0.824\\{}[0.779, 0.860]\end{tabular}} & {\renewcommand{\arraystretch}{1}\begin{tabular}[c]{@{}c@{}}0.813\\{}[0.773, 0.847]\end{tabular}} & {\renewcommand{\arraystretch}{1}\begin{tabular}[c]{@{}c@{}}0.802\\{}[0.753, 0.847]\end{tabular}} \\
 & Train $R^2$ & {\renewcommand{\arraystretch}{1}\begin{tabular}[c]{@{}c@{}}\textbf{0.663}\\{}[0.576, 0.741]\end{tabular}} & {\renewcommand{\arraystretch}{1}\begin{tabular}[c]{@{}c@{}}0.655\\{}[0.517, 0.742]\end{tabular}} & {\renewcommand{\arraystretch}{1}\begin{tabular}[c]{@{}c@{}}0.562\\{}[0.497, 0.645]\end{tabular}} & {\renewcommand{\arraystretch}{1}\begin{tabular}[c]{@{}c@{}}0.130\\{}[0.028, 0.207]\end{tabular}} & {\renewcommand{\arraystretch}{1}\begin{tabular}[c]{@{}c@{}}0.449\\{}[0.346, 0.537]\end{tabular}} & {\renewcommand{\arraystretch}{1}\begin{tabular}[c]{@{}c@{}}0.384\\{}[0.161, 0.568]\end{tabular}} \\
 & Val. $|\rho|$ & {\renewcommand{\arraystretch}{1}\begin{tabular}[c]{@{}c@{}}0.560\\{}[0.415, 0.714]\end{tabular}} & {\renewcommand{\arraystretch}{1}\begin{tabular}[c]{@{}c@{}}0.833\\{}[0.765, 0.917]\end{tabular}} & {\renewcommand{\arraystretch}{1}\begin{tabular}[c]{@{}c@{}}\textbf{0.847}\\{}[0.794, 0.908]\end{tabular}} & {\renewcommand{\arraystretch}{1}\begin{tabular}[c]{@{}c@{}}0.834\\{}[0.797, 0.879]\end{tabular}} & {\renewcommand{\arraystretch}{1}\begin{tabular}[c]{@{}c@{}}0.794\\{}[0.757, 0.846]\end{tabular}} & {\renewcommand{\arraystretch}{1}\begin{tabular}[c]{@{}c@{}}0.828\\{}[0.787, 0.872]\end{tabular}} \\
\multirow{-5}{*}{\shortstack[l]{\textbf{S5 Product}}} & Val. $R^2$ & {\renewcommand{\arraystretch}{1}\begin{tabular}[c]{@{}c@{}}0.568\\{}[0.446, 0.694]\end{tabular}} & {\renewcommand{\arraystretch}{1}\begin{tabular}[c]{@{}c@{}}0.538\\{}[0.418, 0.642]\end{tabular}} & {\renewcommand{\arraystretch}{1}\begin{tabular}[c]{@{}c@{}}0.635\\{}[0.543, 0.795]\end{tabular}} & {\renewcommand{\arraystretch}{1}\begin{tabular}[c]{@{}c@{}}0.888\\{}[0.859, 0.915]\end{tabular}} & {\renewcommand{\arraystretch}{1}\begin{tabular}[c]{@{}c@{}}0.638\\{}[0.555, 0.712]\end{tabular}} & {\renewcommand{\arraystretch}{1}\begin{tabular}[c]{@{}c@{}}\textbf{0.894}\\{}[0.832, 0.933]\end{tabular}} \\
\addlinespace[2pt]
\rowcolor{black!5}
 & Phase $\eta^2$ & {\renewcommand{\arraystretch}{1}\begin{tabular}[c]{@{}c@{}}0.420\\{}[0.133, 0.561]\end{tabular}} & {\renewcommand{\arraystretch}{1}\begin{tabular}[c]{@{}c@{}}0.618\\{}[0.451, 0.731]\end{tabular}} & {\renewcommand{\arraystretch}{1}\begin{tabular}[c]{@{}c@{}}0.354\\{}[0.183, 0.497]\end{tabular}} & {\renewcommand{\arraystretch}{1}\begin{tabular}[c]{@{}c@{}}\textbf{0.750}\\{}[0.607, 0.824]\end{tabular}} & {\renewcommand{\arraystretch}{1}\begin{tabular}[c]{@{}c@{}}0.565\\{}[0.413, 0.719]\end{tabular}} & {\renewcommand{\arraystretch}{1}\begin{tabular}[c]{@{}c@{}}0.742\\{}[0.665, 0.833]\end{tabular}} \\
\rowcolor{black!5}
 & Train $|\rho|$ & {\renewcommand{\arraystretch}{1}\begin{tabular}[c]{@{}c@{}}0.620\\{}[0.508, 0.751]\end{tabular}} & {\renewcommand{\arraystretch}{1}\begin{tabular}[c]{@{}c@{}}\textbf{0.774}\\{}[0.633, 0.917]\end{tabular}} & {\renewcommand{\arraystretch}{1}\begin{tabular}[c]{@{}c@{}}0.542\\{}[0.309, 0.688]\end{tabular}} & {\renewcommand{\arraystretch}{1}\begin{tabular}[c]{@{}c@{}}0.771\\{}[0.652, 0.847]\end{tabular}} & {\renewcommand{\arraystretch}{1}\begin{tabular}[c]{@{}c@{}}0.636\\{}[0.490, 0.763]\end{tabular}} & {\renewcommand{\arraystretch}{1}\begin{tabular}[c]{@{}c@{}}0.772\\{}[0.677, 0.848]\end{tabular}} \\
\rowcolor{black!5}
 & Train $R^2$ & {\renewcommand{\arraystretch}{1}\begin{tabular}[c]{@{}c@{}}0.363\\{}[0.302, 0.470]\end{tabular}} & {\renewcommand{\arraystretch}{1}\begin{tabular}[c]{@{}c@{}}\textbf{0.673}\\{}[0.554, 0.771]\end{tabular}} & {\renewcommand{\arraystretch}{1}\begin{tabular}[c]{@{}c@{}}0.636\\{}[0.531, 0.738]\end{tabular}} & {\renewcommand{\arraystretch}{1}\begin{tabular}[c]{@{}c@{}}0.328\\{}[0.227, 0.409]\end{tabular}} & {\renewcommand{\arraystretch}{1}\begin{tabular}[c]{@{}c@{}}0.275\\{}[0.150, 0.425]\end{tabular}} & {\renewcommand{\arraystretch}{1}\begin{tabular}[c]{@{}c@{}}0.331\\{}[0.263, 0.471]\end{tabular}} \\
\rowcolor{black!5}
 & Val. $|\rho|$ & {\renewcommand{\arraystretch}{1}\begin{tabular}[c]{@{}c@{}}0.642\\{}[0.271, 0.780]\end{tabular}} & {\renewcommand{\arraystretch}{1}\begin{tabular}[c]{@{}c@{}}\textbf{0.836}\\{}[0.702, 0.943]\end{tabular}} & {\renewcommand{\arraystretch}{1}\begin{tabular}[c]{@{}c@{}}0.619\\{}[0.383, 0.734]\end{tabular}} & {\renewcommand{\arraystretch}{1}\begin{tabular}[c]{@{}c@{}}0.804\\{}[0.686, 0.880]\end{tabular}} & {\renewcommand{\arraystretch}{1}\begin{tabular}[c]{@{}c@{}}0.757\\{}[0.568, 0.843]\end{tabular}} & {\renewcommand{\arraystretch}{1}\begin{tabular}[c]{@{}c@{}}0.793\\{}[0.690, 0.850]\end{tabular}} \\
\rowcolor{black!5}
\multirow{-5}{*}{\shortstack[l]{\textbf{S5 Conjugation}}} & Val. $R^2$ & {\renewcommand{\arraystretch}{1}\begin{tabular}[c]{@{}c@{}}0.439\\{}[0.184, 0.604]\end{tabular}} & {\renewcommand{\arraystretch}{1}\begin{tabular}[c]{@{}c@{}}\textbf{0.702}\\{}[0.497, 0.867]\end{tabular}} & {\renewcommand{\arraystretch}{1}\begin{tabular}[c]{@{}c@{}}0.422\\{}[0.244, 0.540]\end{tabular}} & {\renewcommand{\arraystretch}{1}\begin{tabular}[c]{@{}c@{}}0.623\\{}[0.533, 0.759]\end{tabular}} & {\renewcommand{\arraystretch}{1}\begin{tabular}[c]{@{}c@{}}0.576\\{}[0.409, 0.732]\end{tabular}} & {\renewcommand{\arraystretch}{1}\begin{tabular}[c]{@{}c@{}}0.667\\{}[0.538, 0.788]\end{tabular}} \\
\addlinespace[2pt]
 & Phase $\eta^2$ & {\renewcommand{\arraystretch}{1}\begin{tabular}[c]{@{}c@{}}0.655\\{}[0.582, 0.752]\end{tabular}} & {\renewcommand{\arraystretch}{1}\begin{tabular}[c]{@{}c@{}}0.676\\{}[0.607, 0.781]\end{tabular}} & {\renewcommand{\arraystretch}{1}\begin{tabular}[c]{@{}c@{}}0.647\\{}[0.602, 0.721]\end{tabular}} & {\renewcommand{\arraystretch}{1}\begin{tabular}[c]{@{}c@{}}0.802\\{}[0.671, 0.861]\end{tabular}} & {\renewcommand{\arraystretch}{1}\begin{tabular}[c]{@{}c@{}}0.607\\{}[0.483, 0.728]\end{tabular}} & {\renewcommand{\arraystretch}{1}\begin{tabular}[c]{@{}c@{}}\textbf{0.888}\\{}[0.865, 0.915]\end{tabular}} \\
 & Train $|\rho|$ & {\renewcommand{\arraystretch}{1}\begin{tabular}[c]{@{}c@{}}0.832\\{}[0.792, 0.877]\end{tabular}} & {\renewcommand{\arraystretch}{1}\begin{tabular}[c]{@{}c@{}}0.769\\{}[0.724, 0.912]\end{tabular}} & {\renewcommand{\arraystretch}{1}\begin{tabular}[c]{@{}c@{}}0.825\\{}[0.786, 0.873]\end{tabular}} & {\renewcommand{\arraystretch}{1}\begin{tabular}[c]{@{}c@{}}\textbf{0.846}\\{}[0.828, 0.869]\end{tabular}} & {\renewcommand{\arraystretch}{1}\begin{tabular}[c]{@{}c@{}}0.732\\{}[0.643, 0.770]\end{tabular}} & {\renewcommand{\arraystretch}{1}\begin{tabular}[c]{@{}c@{}}0.838\\{}[0.794, 0.867]\end{tabular}} \\
 & Train $R^2$ & {\renewcommand{\arraystretch}{1}\begin{tabular}[c]{@{}c@{}}0.270\\{}[0.210, 0.321]\end{tabular}} & {\renewcommand{\arraystretch}{1}\begin{tabular}[c]{@{}c@{}}0.703\\{}[0.597, 0.851]\end{tabular}} & {\renewcommand{\arraystretch}{1}\begin{tabular}[c]{@{}c@{}}\textbf{0.713}\\{}[0.645, 0.797]\end{tabular}} & {\renewcommand{\arraystretch}{1}\begin{tabular}[c]{@{}c@{}}0.383\\{}[0.323, 0.433]\end{tabular}} & {\renewcommand{\arraystretch}{1}\begin{tabular}[c]{@{}c@{}}0.164\\{}[0.089, 0.223]\end{tabular}} & {\renewcommand{\arraystretch}{1}\begin{tabular}[c]{@{}c@{}}0.429\\{}[0.269, 0.486]\end{tabular}} \\
 & Val. $|\rho|$ & {\renewcommand{\arraystretch}{1}\begin{tabular}[c]{@{}c@{}}0.849\\{}[0.789, 0.918]\end{tabular}} & {\renewcommand{\arraystretch}{1}\begin{tabular}[c]{@{}c@{}}0.831\\{}[0.793, 0.915]\end{tabular}} & {\renewcommand{\arraystretch}{1}\begin{tabular}[c]{@{}c@{}}0.833\\{}[0.804, 0.876]\end{tabular}} & {\renewcommand{\arraystretch}{1}\begin{tabular}[c]{@{}c@{}}\textbf{0.890}\\{}[0.848, 0.918]\end{tabular}} & {\renewcommand{\arraystretch}{1}\begin{tabular}[c]{@{}c@{}}0.820\\{}[0.725, 0.862]\end{tabular}} & {\renewcommand{\arraystretch}{1}\begin{tabular}[c]{@{}c@{}}0.881\\{}[0.839, 0.915]\end{tabular}} \\
\multirow{-5}{*}{\shortstack[l]{\textbf{S5 Sandwich}}} & Val. $R^2$ & {\renewcommand{\arraystretch}{1}\begin{tabular}[c]{@{}c@{}}0.619\\{}[0.558, 0.697]\end{tabular}} & {\renewcommand{\arraystretch}{1}\begin{tabular}[c]{@{}c@{}}0.589\\{}[0.531, 0.713]\end{tabular}} & {\renewcommand{\arraystretch}{1}\begin{tabular}[c]{@{}c@{}}0.583\\{}[0.540, 0.665]\end{tabular}} & {\renewcommand{\arraystretch}{1}\begin{tabular}[c]{@{}c@{}}0.695\\{}[0.610, 0.787]\end{tabular}} & {\renewcommand{\arraystretch}{1}\begin{tabular}[c]{@{}c@{}}0.497\\{}[0.238, 0.602]\end{tabular}} & {\renewcommand{\arraystretch}{1}\begin{tabular}[c]{@{}c@{}}\textbf{0.829}\\{}[0.792, 0.871]\end{tabular}} \\
\midrule
\rowcolor{black!5}
 & Phase $\eta^2$ & {\renewcommand{\arraystretch}{1}\begin{tabular}[c]{@{}c@{}}0.614\\{}[0.535, 0.669]\end{tabular}} & {\renewcommand{\arraystretch}{1}\begin{tabular}[c]{@{}c@{}}0.575\\{}[0.529, 0.713]\end{tabular}} & {\renewcommand{\arraystretch}{1}\begin{tabular}[c]{@{}c@{}}0.481\\{}[0.448, 0.591]\end{tabular}} & {\renewcommand{\arraystretch}{1}\begin{tabular}[c]{@{}c@{}}0.761\\{}[0.718, 0.822]\end{tabular}} & {\renewcommand{\arraystretch}{1}\begin{tabular}[c]{@{}c@{}}0.612\\{}[0.532, 0.672]\end{tabular}} & {\renewcommand{\arraystretch}{1}\begin{tabular}[c]{@{}c@{}}\textbf{0.819}\\{}[0.777, 0.864]\end{tabular}} \\
\rowcolor{black!5}
 & Train $|\rho|$ & {\renewcommand{\arraystretch}{1}\begin{tabular}[c]{@{}c@{}}0.715\\{}[0.650, 0.768]\end{tabular}} & {\renewcommand{\arraystretch}{1}\begin{tabular}[c]{@{}c@{}}0.744\\{}[0.696, 0.856]\end{tabular}} & {\renewcommand{\arraystretch}{1}\begin{tabular}[c]{@{}c@{}}0.717\\{}[0.653, 0.791]\end{tabular}} & {\renewcommand{\arraystretch}{1}\begin{tabular}[c]{@{}c@{}}0.778\\{}[0.720, 0.841]\end{tabular}} & {\renewcommand{\arraystretch}{1}\begin{tabular}[c]{@{}c@{}}0.693\\{}[0.610, 0.738]\end{tabular}} & {\renewcommand{\arraystretch}{1}\begin{tabular}[c]{@{}c@{}}\textbf{0.812}\\{}[0.766, 0.845]\end{tabular}} \\
\rowcolor{black!5}
 & Train $R^2$ & {\renewcommand{\arraystretch}{1}\begin{tabular}[c]{@{}c@{}}0.427\\{}[0.382, 0.477]\end{tabular}} & {\renewcommand{\arraystretch}{1}\begin{tabular}[c]{@{}c@{}}\textbf{0.591}\\{}[0.543, 0.731]\end{tabular}} & {\renewcommand{\arraystretch}{1}\begin{tabular}[c]{@{}c@{}}0.523\\{}[0.486, 0.610]\end{tabular}} & {\renewcommand{\arraystretch}{1}\begin{tabular}[c]{@{}c@{}}0.377\\{}[0.318, 0.426]\end{tabular}} & {\renewcommand{\arraystretch}{1}\begin{tabular}[c]{@{}c@{}}0.303\\{}[0.241, 0.370]\end{tabular}} & {\renewcommand{\arraystretch}{1}\begin{tabular}[c]{@{}c@{}}0.404\\{}[0.348, 0.492]\end{tabular}} \\
\rowcolor{black!5}
 & Val. $|\rho|$ & {\renewcommand{\arraystretch}{1}\begin{tabular}[c]{@{}c@{}}0.693\\{}[0.611, 0.768]\end{tabular}} & {\renewcommand{\arraystretch}{1}\begin{tabular}[c]{@{}c@{}}0.745\\{}[0.706, 0.857]\end{tabular}} & {\renewcommand{\arraystretch}{1}\begin{tabular}[c]{@{}c@{}}0.719\\{}[0.654, 0.804]\end{tabular}} & {\renewcommand{\arraystretch}{1}\begin{tabular}[c]{@{}c@{}}0.791\\{}[0.729, 0.860]\end{tabular}} & {\renewcommand{\arraystretch}{1}\begin{tabular}[c]{@{}c@{}}0.757\\{}[0.688, 0.803]\end{tabular}} & {\renewcommand{\arraystretch}{1}\begin{tabular}[c]{@{}c@{}}\textbf{0.826}\\{}[0.795, 0.868]\end{tabular}} \\
\rowcolor{black!5}
\multirow{-5}{*}{\shortstack[l]{\textbf{Mean}}} & Val. $R^2$ & {\renewcommand{\arraystretch}{1}\begin{tabular}[c]{@{}c@{}}0.511\\{}[0.435, 0.627]\end{tabular}} & {\renewcommand{\arraystretch}{1}\begin{tabular}[c]{@{}c@{}}0.522\\{}[0.470, 0.660]\end{tabular}} & {\renewcommand{\arraystretch}{1}\begin{tabular}[c]{@{}c@{}}0.470\\{}[0.432, 0.580]\end{tabular}} & {\renewcommand{\arraystretch}{1}\begin{tabular}[c]{@{}c@{}}0.662\\{}[0.617, 0.760]\end{tabular}} & {\renewcommand{\arraystretch}{1}\begin{tabular}[c]{@{}c@{}}0.527\\{}[0.437, 0.595]\end{tabular}} & {\renewcommand{\arraystretch}{1}\begin{tabular}[c]{@{}c@{}}\textbf{0.769}\\{}[0.718, 0.835]\end{tabular}} \\
\bottomrule
\end{tabular}
\end{table}

\paragraph{Tracking delayed generalization.}
Within every task, $\mathbb V_{\mathbb A}(\tS)$ has stronger phase and
validation responses than both LID and
$\log_2\mathrm D(\mathbb A[\tS])$.
Although this advantage does not extend to every training-accuracy response,
validation progress is central to grokking because generalization improves
after training accuracy has saturated. Although Reg. Importance has a
slightly higher validation $R^2$ response on S5 Conjugation,
$\mathbb V_{\mathbb A}(\tS)$ leads on the other three tasks and achieves
the strongest mean validation responses.
Even where $\log_2\mathrm D(\tS)$ leads in some
phase and validation rank responses by less than 0.012,
$\mathbb V_{\mathbb A}(\tS)$ has stronger mean phase and validation
responses, supporting its role in tracking delayed generalization.
The input-side dimension measures the effective diversity of microscopic
attribution contributions before aggregation. Locally,
$\mathbb V_{\mathbb A}(\tS)$ normalizes this diversity by the output-side
effective dimension through
$\log_2\!\left[\mathrm D(\tS)/\mathrm D(\mathbb A[\tS])\right]$,
measuring the degree of local attribution convergence.
Its stronger mean phase and validation responses support this
aggregation-relative measurement of organization during generalization.
Figure~\ref{fig:paired_response_differences} reports the paired intervals
for these mean differences.

\paragraph{Sample-size sensitivity.}
Table~\ref{tab:grokking_sampling_stability} applies the same pooled
protocol to $N=64,256,1024$. All measures use matched checkpoint support;
the sampled examples are nested prefixes of the same fixed order.
Phase and both accuracy responses are recomputed with independent
site selection at each sample size. The $N=1024$ rows reproduce the
pooled main-experiment results, and the same bootstrap draws are shared
across sample sizes. Both Mean-local and Global TwoNN are included.
At every sample size, $\mathbb V_{\mathbb A}(\tS)$ has stronger mean
phase and validation responses than both LID estimates and both importance
measures. Each of these
three $\mathbb V_{\mathbb A}(\tS)$ responses changes by less than 0.025 across the evaluated
sample sizes, supporting stable measurement of generalization-related
organization over this range.

\begin{table}[!htb]
\centering
\scriptsize
\setlength{\tabcolsep}{2pt}
\renewcommand{\arraystretch}{2.4}
\caption{Sample-size sensitivity under matched pooled evaluation. Entries give mean responses and 95\% resampling intervals.}
\label{tab:grokking_sampling_stability}
\begin{tabular}{llccccccc}
\toprule
Group & Response & \shortstack{LID\\(mean-local)} & \shortstack{LID\\(global)} & \shortstack{Reg.\\Importance} & \shortstack{Kernel\\Importance} & $\log_2\mathrm D(\tS)$ & $\log_2\mathrm D(\mathbb A[\tS])$ & $\mathbb V_{\mathbb A}(\tS)$ \\
\midrule
\rowcolor{black!5}
 & Phase $\eta^2$ & {\renewcommand{\arraystretch}{1}\begin{tabular}[c]{@{}c@{}}0.446\\{}[0.377, 0.545]\end{tabular}} & {\renewcommand{\arraystretch}{1}\begin{tabular}[c]{@{}c@{}}0.354\\{}[0.324, 0.496]\end{tabular}} & {\renewcommand{\arraystretch}{1}\begin{tabular}[c]{@{}c@{}}0.569\\{}[0.526, 0.707]\end{tabular}} & {\renewcommand{\arraystretch}{1}\begin{tabular}[c]{@{}c@{}}0.458\\{}[0.426, 0.561]\end{tabular}} & {\renewcommand{\arraystretch}{1}\begin{tabular}[c]{@{}c@{}}0.751\\{}[0.706, 0.817]\end{tabular}} & {\renewcommand{\arraystretch}{1}\begin{tabular}[c]{@{}c@{}}0.577\\{}[0.505, 0.642]\end{tabular}} & {\renewcommand{\arraystretch}{1}\begin{tabular}[c]{@{}c@{}}\textbf{0.806}\\{}[0.762, 0.855]\end{tabular}} \\
\rowcolor{black!5}
 & Train $|\rho|$ & {\renewcommand{\arraystretch}{1}\begin{tabular}[c]{@{}c@{}}0.632\\{}[0.559, 0.699]\end{tabular}} & {\renewcommand{\arraystretch}{1}\begin{tabular}[c]{@{}c@{}}0.442\\{}[0.400, 0.625]\end{tabular}} & {\renewcommand{\arraystretch}{1}\begin{tabular}[c]{@{}c@{}}0.738\\{}[0.692, 0.849]\end{tabular}} & {\renewcommand{\arraystretch}{1}\begin{tabular}[c]{@{}c@{}}0.705\\{}[0.647, 0.780]\end{tabular}} & {\renewcommand{\arraystretch}{1}\begin{tabular}[c]{@{}c@{}}0.776\\{}[0.719, 0.840]\end{tabular}} & {\renewcommand{\arraystretch}{1}\begin{tabular}[c]{@{}c@{}}0.673\\{}[0.594, 0.720]\end{tabular}} & {\renewcommand{\arraystretch}{1}\begin{tabular}[c]{@{}c@{}}\textbf{0.812}\\{}[0.772, 0.843]\end{tabular}} \\
\rowcolor{black!5}
 & Train $R^2$ & {\renewcommand{\arraystretch}{1}\begin{tabular}[c]{@{}c@{}}0.246\\{}[0.189, 0.297]\end{tabular}} & {\renewcommand{\arraystretch}{1}\begin{tabular}[c]{@{}c@{}}0.254\\{}[0.206, 0.321]\end{tabular}} & {\renewcommand{\arraystretch}{1}\begin{tabular}[c]{@{}c@{}}\textbf{0.586}\\{}[0.544, 0.710]\end{tabular}} & {\renewcommand{\arraystretch}{1}\begin{tabular}[c]{@{}c@{}}0.468\\{}[0.433, 0.542]\end{tabular}} & {\renewcommand{\arraystretch}{1}\begin{tabular}[c]{@{}c@{}}0.374\\{}[0.318, 0.419]\end{tabular}} & {\renewcommand{\arraystretch}{1}\begin{tabular}[c]{@{}c@{}}0.288\\{}[0.224, 0.351]\end{tabular}} & {\renewcommand{\arraystretch}{1}\begin{tabular}[c]{@{}c@{}}0.404\\{}[0.341, 0.488]\end{tabular}} \\
\rowcolor{black!5}
 & Val. $|\rho|$ & {\renewcommand{\arraystretch}{1}\begin{tabular}[c]{@{}c@{}}0.698\\{}[0.611, 0.754]\end{tabular}} & {\renewcommand{\arraystretch}{1}\begin{tabular}[c]{@{}c@{}}0.581\\{}[0.467, 0.666]\end{tabular}} & {\renewcommand{\arraystretch}{1}\begin{tabular}[c]{@{}c@{}}0.741\\{}[0.699, 0.851]\end{tabular}} & {\renewcommand{\arraystretch}{1}\begin{tabular}[c]{@{}c@{}}0.706\\{}[0.643, 0.790]\end{tabular}} & {\renewcommand{\arraystretch}{1}\begin{tabular}[c]{@{}c@{}}0.784\\{}[0.712, 0.854]\end{tabular}} & {\renewcommand{\arraystretch}{1}\begin{tabular}[c]{@{}c@{}}0.737\\{}[0.668, 0.787]\end{tabular}} & {\renewcommand{\arraystretch}{1}\begin{tabular}[c]{@{}c@{}}\textbf{0.812}\\{}[0.784, 0.861]\end{tabular}} \\
\rowcolor{black!5}
\multirow{-5}{*}{\shortstack[l]{\textbf{$N=64$}}} & Val. $R^2$ & {\renewcommand{\arraystretch}{1}\begin{tabular}[c]{@{}c@{}}0.417\\{}[0.340, 0.500]\end{tabular}} & {\renewcommand{\arraystretch}{1}\begin{tabular}[c]{@{}c@{}}0.303\\{}[0.236, 0.405]\end{tabular}} & {\renewcommand{\arraystretch}{1}\begin{tabular}[c]{@{}c@{}}0.521\\{}[0.467, 0.658]\end{tabular}} & {\renewcommand{\arraystretch}{1}\begin{tabular}[c]{@{}c@{}}0.448\\{}[0.412, 0.547]\end{tabular}} & {\renewcommand{\arraystretch}{1}\begin{tabular}[c]{@{}c@{}}0.645\\{}[0.604, 0.752]\end{tabular}} & {\renewcommand{\arraystretch}{1}\begin{tabular}[c]{@{}c@{}}0.504\\{}[0.412, 0.571]\end{tabular}} & {\renewcommand{\arraystretch}{1}\begin{tabular}[c]{@{}c@{}}\textbf{0.744}\\{}[0.694, 0.825]\end{tabular}} \\
\addlinespace[2pt]
 & Phase $\eta^2$ & {\renewcommand{\arraystretch}{1}\begin{tabular}[c]{@{}c@{}}0.578\\{}[0.540, 0.662]\end{tabular}} & {\renewcommand{\arraystretch}{1}\begin{tabular}[c]{@{}c@{}}0.429\\{}[0.372, 0.534]\end{tabular}} & {\renewcommand{\arraystretch}{1}\begin{tabular}[c]{@{}c@{}}0.577\\{}[0.527, 0.713]\end{tabular}} & {\renewcommand{\arraystretch}{1}\begin{tabular}[c]{@{}c@{}}0.476\\{}[0.444, 0.585]\end{tabular}} & {\renewcommand{\arraystretch}{1}\begin{tabular}[c]{@{}c@{}}0.757\\{}[0.721, 0.821]\end{tabular}} & {\renewcommand{\arraystretch}{1}\begin{tabular}[c]{@{}c@{}}0.606\\{}[0.522, 0.668]\end{tabular}} & {\renewcommand{\arraystretch}{1}\begin{tabular}[c]{@{}c@{}}\textbf{0.817}\\{}[0.777, 0.862]\end{tabular}} \\
 & Train $|\rho|$ & {\renewcommand{\arraystretch}{1}\begin{tabular}[c]{@{}c@{}}0.769\\{}[0.692, 0.820]\end{tabular}} & {\renewcommand{\arraystretch}{1}\begin{tabular}[c]{@{}c@{}}0.506\\{}[0.422, 0.618]\end{tabular}} & {\renewcommand{\arraystretch}{1}\begin{tabular}[c]{@{}c@{}}0.744\\{}[0.695, 0.854]\end{tabular}} & {\renewcommand{\arraystretch}{1}\begin{tabular}[c]{@{}c@{}}0.716\\{}[0.654, 0.790]\end{tabular}} & {\renewcommand{\arraystretch}{1}\begin{tabular}[c]{@{}c@{}}0.779\\{}[0.720, 0.842]\end{tabular}} & {\renewcommand{\arraystretch}{1}\begin{tabular}[c]{@{}c@{}}0.690\\{}[0.611, 0.735]\end{tabular}} & {\renewcommand{\arraystretch}{1}\begin{tabular}[c]{@{}c@{}}\textbf{0.814}\\{}[0.763, 0.845]\end{tabular}} \\
 & Train $R^2$ & {\renewcommand{\arraystretch}{1}\begin{tabular}[c]{@{}c@{}}0.446\\{}[0.367, 0.494]\end{tabular}} & {\renewcommand{\arraystretch}{1}\begin{tabular}[c]{@{}c@{}}0.336\\{}[0.261, 0.413]\end{tabular}} & {\renewcommand{\arraystretch}{1}\begin{tabular}[c]{@{}c@{}}\textbf{0.589}\\{}[0.544, 0.726]\end{tabular}} & {\renewcommand{\arraystretch}{1}\begin{tabular}[c]{@{}c@{}}0.512\\{}[0.474, 0.596]\end{tabular}} & {\renewcommand{\arraystretch}{1}\begin{tabular}[c]{@{}c@{}}0.380\\{}[0.323, 0.425]\end{tabular}} & {\renewcommand{\arraystretch}{1}\begin{tabular}[c]{@{}c@{}}0.297\\{}[0.233, 0.365]\end{tabular}} & {\renewcommand{\arraystretch}{1}\begin{tabular}[c]{@{}c@{}}0.406\\{}[0.348, 0.492]\end{tabular}} \\
 & Val. $|\rho|$ & {\renewcommand{\arraystretch}{1}\begin{tabular}[c]{@{}c@{}}0.777\\{}[0.721, 0.847]\end{tabular}} & {\renewcommand{\arraystretch}{1}\begin{tabular}[c]{@{}c@{}}0.494\\{}[0.436, 0.629]\end{tabular}} & {\renewcommand{\arraystretch}{1}\begin{tabular}[c]{@{}c@{}}0.744\\{}[0.704, 0.857]\end{tabular}} & {\renewcommand{\arraystretch}{1}\begin{tabular}[c]{@{}c@{}}0.716\\{}[0.653, 0.801]\end{tabular}} & {\renewcommand{\arraystretch}{1}\begin{tabular}[c]{@{}c@{}}0.793\\{}[0.731, 0.862]\end{tabular}} & {\renewcommand{\arraystretch}{1}\begin{tabular}[c]{@{}c@{}}0.756\\{}[0.689, 0.801]\end{tabular}} & {\renewcommand{\arraystretch}{1}\begin{tabular}[c]{@{}c@{}}\textbf{0.825}\\{}[0.793, 0.869]\end{tabular}} \\
\multirow{-5}{*}{\shortstack[l]{\textbf{$N=256$}}} & Val. $R^2$ & {\renewcommand{\arraystretch}{1}\begin{tabular}[c]{@{}c@{}}0.556\\{}[0.482, 0.661]\end{tabular}} & {\renewcommand{\arraystretch}{1}\begin{tabular}[c]{@{}c@{}}0.292\\{}[0.232, 0.432]\end{tabular}} & {\renewcommand{\arraystretch}{1}\begin{tabular}[c]{@{}c@{}}0.521\\{}[0.469, 0.660]\end{tabular}} & {\renewcommand{\arraystretch}{1}\begin{tabular}[c]{@{}c@{}}0.467\\{}[0.427, 0.573]\end{tabular}} & {\renewcommand{\arraystretch}{1}\begin{tabular}[c]{@{}c@{}}0.664\\{}[0.616, 0.760]\end{tabular}} & {\renewcommand{\arraystretch}{1}\begin{tabular}[c]{@{}c@{}}0.523\\{}[0.432, 0.590]\end{tabular}} & {\renewcommand{\arraystretch}{1}\begin{tabular}[c]{@{}c@{}}\textbf{0.764}\\{}[0.712, 0.832]\end{tabular}} \\
\addlinespace[2pt]
\rowcolor{black!5}
 & Phase $\eta^2$ & {\renewcommand{\arraystretch}{1}\begin{tabular}[c]{@{}c@{}}0.614\\{}[0.535, 0.669]\end{tabular}} & {\renewcommand{\arraystretch}{1}\begin{tabular}[c]{@{}c@{}}0.353\\{}[0.302, 0.469]\end{tabular}} & {\renewcommand{\arraystretch}{1}\begin{tabular}[c]{@{}c@{}}0.575\\{}[0.529, 0.713]\end{tabular}} & {\renewcommand{\arraystretch}{1}\begin{tabular}[c]{@{}c@{}}0.481\\{}[0.448, 0.591]\end{tabular}} & {\renewcommand{\arraystretch}{1}\begin{tabular}[c]{@{}c@{}}0.761\\{}[0.718, 0.822]\end{tabular}} & {\renewcommand{\arraystretch}{1}\begin{tabular}[c]{@{}c@{}}0.612\\{}[0.532, 0.672]\end{tabular}} & {\renewcommand{\arraystretch}{1}\begin{tabular}[c]{@{}c@{}}\textbf{0.819}\\{}[0.777, 0.864]\end{tabular}} \\
\rowcolor{black!5}
 & Train $|\rho|$ & {\renewcommand{\arraystretch}{1}\begin{tabular}[c]{@{}c@{}}0.715\\{}[0.650, 0.768]\end{tabular}} & {\renewcommand{\arraystretch}{1}\begin{tabular}[c]{@{}c@{}}0.533\\{}[0.429, 0.593]\end{tabular}} & {\renewcommand{\arraystretch}{1}\begin{tabular}[c]{@{}c@{}}0.744\\{}[0.696, 0.856]\end{tabular}} & {\renewcommand{\arraystretch}{1}\begin{tabular}[c]{@{}c@{}}0.717\\{}[0.653, 0.791]\end{tabular}} & {\renewcommand{\arraystretch}{1}\begin{tabular}[c]{@{}c@{}}0.778\\{}[0.720, 0.841]\end{tabular}} & {\renewcommand{\arraystretch}{1}\begin{tabular}[c]{@{}c@{}}0.693\\{}[0.610, 0.738]\end{tabular}} & {\renewcommand{\arraystretch}{1}\begin{tabular}[c]{@{}c@{}}\textbf{0.812}\\{}[0.766, 0.845]\end{tabular}} \\
\rowcolor{black!5}
 & Train $R^2$ & {\renewcommand{\arraystretch}{1}\begin{tabular}[c]{@{}c@{}}0.427\\{}[0.382, 0.477]\end{tabular}} & {\renewcommand{\arraystretch}{1}\begin{tabular}[c]{@{}c@{}}0.474\\{}[0.389, 0.547]\end{tabular}} & {\renewcommand{\arraystretch}{1}\begin{tabular}[c]{@{}c@{}}\textbf{0.591}\\{}[0.543, 0.731]\end{tabular}} & {\renewcommand{\arraystretch}{1}\begin{tabular}[c]{@{}c@{}}0.523\\{}[0.486, 0.610]\end{tabular}} & {\renewcommand{\arraystretch}{1}\begin{tabular}[c]{@{}c@{}}0.377\\{}[0.318, 0.426]\end{tabular}} & {\renewcommand{\arraystretch}{1}\begin{tabular}[c]{@{}c@{}}0.303\\{}[0.241, 0.370]\end{tabular}} & {\renewcommand{\arraystretch}{1}\begin{tabular}[c]{@{}c@{}}0.404\\{}[0.348, 0.492]\end{tabular}} \\
\rowcolor{black!5}
 & Val. $|\rho|$ & {\renewcommand{\arraystretch}{1}\begin{tabular}[c]{@{}c@{}}0.693\\{}[0.611, 0.768]\end{tabular}} & {\renewcommand{\arraystretch}{1}\begin{tabular}[c]{@{}c@{}}0.448\\{}[0.357, 0.561]\end{tabular}} & {\renewcommand{\arraystretch}{1}\begin{tabular}[c]{@{}c@{}}0.745\\{}[0.706, 0.857]\end{tabular}} & {\renewcommand{\arraystretch}{1}\begin{tabular}[c]{@{}c@{}}0.719\\{}[0.654, 0.804]\end{tabular}} & {\renewcommand{\arraystretch}{1}\begin{tabular}[c]{@{}c@{}}0.791\\{}[0.729, 0.860]\end{tabular}} & {\renewcommand{\arraystretch}{1}\begin{tabular}[c]{@{}c@{}}0.757\\{}[0.688, 0.803]\end{tabular}} & {\renewcommand{\arraystretch}{1}\begin{tabular}[c]{@{}c@{}}\textbf{0.826}\\{}[0.795, 0.868]\end{tabular}} \\
\rowcolor{black!5}
\multirow{-5}{*}{\shortstack[l]{\textbf{$N=1024$}}} & Val. $R^2$ & {\renewcommand{\arraystretch}{1}\begin{tabular}[c]{@{}c@{}}0.511\\{}[0.435, 0.627]\end{tabular}} & {\renewcommand{\arraystretch}{1}\begin{tabular}[c]{@{}c@{}}0.299\\{}[0.213, 0.444]\end{tabular}} & {\renewcommand{\arraystretch}{1}\begin{tabular}[c]{@{}c@{}}0.522\\{}[0.470, 0.660]\end{tabular}} & {\renewcommand{\arraystretch}{1}\begin{tabular}[c]{@{}c@{}}0.470\\{}[0.432, 0.580]\end{tabular}} & {\renewcommand{\arraystretch}{1}\begin{tabular}[c]{@{}c@{}}0.662\\{}[0.617, 0.760]\end{tabular}} & {\renewcommand{\arraystretch}{1}\begin{tabular}[c]{@{}c@{}}0.527\\{}[0.437, 0.595]\end{tabular}} & {\renewcommand{\arraystretch}{1}\begin{tabular}[c]{@{}c@{}}\textbf{0.769}\\{}[0.718, 0.835]\end{tabular}} \\
\bottomrule
\end{tabular}
\end{table}

\paragraph{Controls for training accuracy and time.}
\label{app:grokking_linear_controls}
We also report absolute Spearman partial correlations and squared Pearson
partial correlations with validation accuracy, controlling training
accuracy, time, or both. For Pearson, we regress the original measure and
validation accuracy separately on an intercept and the original control
values, using $\log t$ for time, then square the weighted correlation of
the residuals. For Spearman, the measure, validation accuracy, and
controls are first converted to weighted midranks; the same residual
calculation yields a signed coefficient whose absolute value is reported.
The rank analysis evaluates the ordering of validation progress without
requiring proportional changes on the original measurement scales.
It is invariant to strictly increasing transformations of the measure,
accuracy, and controls, while adjusting for linear associations among
their ranks.
In particular, $\operatorname{rank}_{w}(\log t)=\operatorname{rank}_{w}(t)$,
so the two time controls operate on different representations.

Site selection and evaluation use the same task-specific trajectory pools
and weighting as the main analysis, with an independent site search for
each measure and control definition. Ranks and residual fits are recomputed
in each pool. These statistics describe residual association. Squared partial Pearson measures
the fraction of residual validation variation explained by the added
measure; absolute partial Spearman measures the strength of the residual
rank association.

\begin{table}[!htb]
\centering
\scriptsize
\setlength{\tabcolsep}{2pt}
\renewcommand{\arraystretch}{2.4}
\caption{Validation responses after controlling training accuracy, logarithmic time, or both. Entries give means and 95\% resampling intervals.}
\label{tab:grokking_controls_all_measures}
\begin{tabular}{llcccccc}
\toprule
Group & Response & \shortstack{LID\\(mean-local)} & \shortstack{Reg.\\Importance} & \shortstack{Kernel\\Importance} & $\log_2\mathrm D(\tS)$ & $\log_2\mathrm D(\mathbb A[\tS])$ & $\mathbb V_{\mathbb A}(\tS)$ \\
\midrule
\rowcolor{black!5}
 & Training Acc & {\renewcommand{\arraystretch}{1}\begin{tabular}[c]{@{}c@{}}0.349\\{}[0.214, 0.453]\end{tabular}} & {\renewcommand{\arraystretch}{1}\begin{tabular}[c]{@{}c@{}}0.359\\{}[0.332, 0.555]\end{tabular}} & {\renewcommand{\arraystretch}{1}\begin{tabular}[c]{@{}c@{}}0.369\\{}[0.290, 0.486]\end{tabular}} & {\renewcommand{\arraystretch}{1}\begin{tabular}[c]{@{}c@{}}0.458\\{}[0.340, 0.584]\end{tabular}} & {\renewcommand{\arraystretch}{1}\begin{tabular}[c]{@{}c@{}}0.400\\{}[0.302, 0.480]\end{tabular}} & {\renewcommand{\arraystretch}{1}\begin{tabular}[c]{@{}c@{}}\textbf{0.482}\\{}[0.386, 0.563]\end{tabular}} \\
\rowcolor{black!5}
 & $\log t$ & {\renewcommand{\arraystretch}{1}\begin{tabular}[c]{@{}c@{}}0.402\\{}[0.258, 0.501]\end{tabular}} & {\renewcommand{\arraystretch}{1}\begin{tabular}[c]{@{}c@{}}0.478\\{}[0.367, 0.659]\end{tabular}} & {\renewcommand{\arraystretch}{1}\begin{tabular}[c]{@{}c@{}}0.460\\{}[0.352, 0.586]\end{tabular}} & {\renewcommand{\arraystretch}{1}\begin{tabular}[c]{@{}c@{}}0.493\\{}[0.317, 0.629]\end{tabular}} & {\renewcommand{\arraystretch}{1}\begin{tabular}[c]{@{}c@{}}0.439\\{}[0.292, 0.526]\end{tabular}} & {\renewcommand{\arraystretch}{1}\begin{tabular}[c]{@{}c@{}}\textbf{0.584}\\{}[0.396, 0.646]\end{tabular}} \\
\rowcolor{black!5}
\multirow{-3}{*}{\shortstack[l]{\textbf{Partial $|\rho|$}}} & Both & {\renewcommand{\arraystretch}{1}\begin{tabular}[c]{@{}c@{}}0.342\\{}[0.202, 0.439]\end{tabular}} & {\renewcommand{\arraystretch}{1}\begin{tabular}[c]{@{}c@{}}0.319\\{}[0.268, 0.543]\end{tabular}} & {\renewcommand{\arraystretch}{1}\begin{tabular}[c]{@{}c@{}}0.354\\{}[0.270, 0.494]\end{tabular}} & {\renewcommand{\arraystretch}{1}\begin{tabular}[c]{@{}c@{}}0.393\\{}[0.262, 0.549]\end{tabular}} & {\renewcommand{\arraystretch}{1}\begin{tabular}[c]{@{}c@{}}0.360\\{}[0.241, 0.441]\end{tabular}} & {\renewcommand{\arraystretch}{1}\begin{tabular}[c]{@{}c@{}}\textbf{0.486}\\{}[0.328, 0.568]\end{tabular}} \\
\addlinespace[2pt]
 & Training Acc & {\renewcommand{\arraystretch}{1}\begin{tabular}[c]{@{}c@{}}\textbf{0.762}\\{}[0.682, 0.834]\end{tabular}} & {\renewcommand{\arraystretch}{1}\begin{tabular}[c]{@{}c@{}}0.460\\{}[0.421, 0.612]\end{tabular}} & {\renewcommand{\arraystretch}{1}\begin{tabular}[c]{@{}c@{}}0.445\\{}[0.411, 0.565]\end{tabular}} & {\renewcommand{\arraystretch}{1}\begin{tabular}[c]{@{}c@{}}0.644\\{}[0.601, 0.739]\end{tabular}} & {\renewcommand{\arraystretch}{1}\begin{tabular}[c]{@{}c@{}}0.510\\{}[0.443, 0.582]\end{tabular}} & {\renewcommand{\arraystretch}{1}\begin{tabular}[c]{@{}c@{}}0.739\\{}[0.684, 0.809]\end{tabular}} \\
 & $\log t$ & {\renewcommand{\arraystretch}{1}\begin{tabular}[c]{@{}c@{}}\textbf{0.630}\\{}[0.492, 0.742]\end{tabular}} & {\renewcommand{\arraystretch}{1}\begin{tabular}[c]{@{}c@{}}0.351\\{}[0.321, 0.511]\end{tabular}} & {\renewcommand{\arraystretch}{1}\begin{tabular}[c]{@{}c@{}}0.303\\{}[0.261, 0.444]\end{tabular}} & {\renewcommand{\arraystretch}{1}\begin{tabular}[c]{@{}c@{}}0.504\\{}[0.438, 0.609]\end{tabular}} & {\renewcommand{\arraystretch}{1}\begin{tabular}[c]{@{}c@{}}0.289\\{}[0.200, 0.389]\end{tabular}} & {\renewcommand{\arraystretch}{1}\begin{tabular}[c]{@{}c@{}}0.606\\{}[0.517, 0.675]\end{tabular}} \\
\multirow{-3}{*}{\shortstack[l]{\textbf{Partial $R^2$}}} & Both & {\renewcommand{\arraystretch}{1}\begin{tabular}[c]{@{}c@{}}\textbf{0.699}\\{}[0.595, 0.791]\end{tabular}} & {\renewcommand{\arraystretch}{1}\begin{tabular}[c]{@{}c@{}}0.310\\{}[0.257, 0.489]\end{tabular}} & {\renewcommand{\arraystretch}{1}\begin{tabular}[c]{@{}c@{}}0.283\\{}[0.240, 0.422]\end{tabular}} & {\renewcommand{\arraystretch}{1}\begin{tabular}[c]{@{}c@{}}0.497\\{}[0.416, 0.581]\end{tabular}} & {\renewcommand{\arraystretch}{1}\begin{tabular}[c]{@{}c@{}}0.316\\{}[0.219, 0.396]\end{tabular}} & {\renewcommand{\arraystretch}{1}\begin{tabular}[c]{@{}c@{}}0.618\\{}[0.504, 0.666]\end{tabular}} \\
\bottomrule
\end{tabular}
\end{table}

\begin{figure}[!htb]
    \centering
    \includegraphics[width=\textwidth,height=0.65\textheight,keepaspectratio]{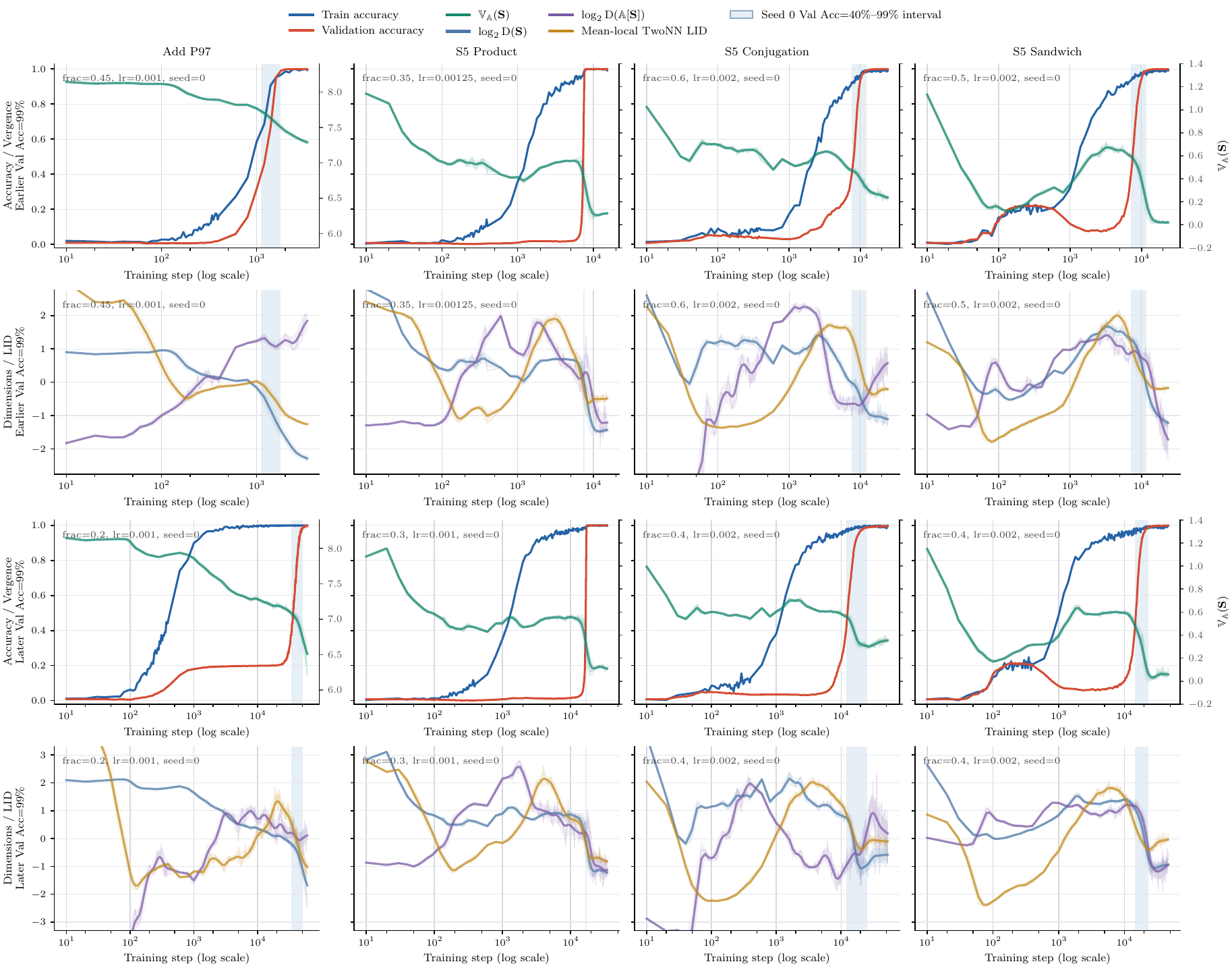}
    \caption{Behavioral and structural trajectories for the four tasks.
    $\mathbb V_{\mathbb A}(\tS)$ reveals internal changes after training accuracy has saturated.
    Each
    task shows configurations with earlier and later median validation-$99\%$
    crossings.  Upper rows overlay training/validation accuracy and
    $\mathbb V_{\mathbb A}(\tS)$; lower rows show the two dimensional terms and
    mean-local TwoNN LID.  All measurement curves use $N=1024$ training
    examples.  Curves use seed 0, and blue bands mark the Val40--Val99 interval.}
    \label{fig:grokking_vergence_lid_appendix}
\end{figure}

Although LID has the largest mean squared Pearson partial response
(Table~\ref{tab:grokking_controls_all_measures}),
$\mathbb V_{\mathbb A}(\tS)$ has the largest mean absolute Spearman
partial response under all three control sets: 0.482, 0.584, and 0.486
under training, time, and joint controls, respectively, compared with
0.349, 0.402, and 0.342 for LID.
This difference may reflect nonlinear components in the association
between $\mathbb V_{\mathbb A}(\tS)$ and validation accuracy after
adjustment for the specified controls.
Its corresponding squared Pearson partial responses are 0.739, 0.606,
and 0.618. Under all three control sets, its mean responses exceed those
of Reg. Importance and Kernel Importance for both statistics.
The consistently stronger residual rank association supports
$\mathbb V_{\mathbb A}(\tS)$ as an indicator of the ordering of validation progress beyond
the rank associations captured by training accuracy and time. This
complements the continued structural changes after training accuracy
saturates in Figure~\ref{fig:grokking_vergence_lid_appendix}, connecting
the observed internal evolution to validation progress across trajectories.

\paragraph{Trajectory views.}
Figure~\ref{fig:grokking_vergence_lid_appendix} shows that
$\mathbb V_{\mathbb A}(\tS)$ continues to change after training accuracy
has saturated in several trajectories, with marked changes accompanying
validation progress. Plotting behavior and sitewise measurements on the
same logarithmic training axis makes this internal evolution visible.

\paragraph{Phase-specific diagram.}
\label{app:grokking_two_site_trajectories}

We fit two-site phase-probability diagrams to the regular $N=1024$ trajectories,
combining early measurements through step 400 with later dense measurements
from the five configurations and five seeds of each task.  A phase is displayed
as dominant when its fitted probability reaches $50\%$; non-dominant regions
mix the fitted phase probabilities.

\begin{figure}[!htb]
    \centering
    \includegraphics[width=\textwidth,height=0.65\textheight,keepaspectratio]{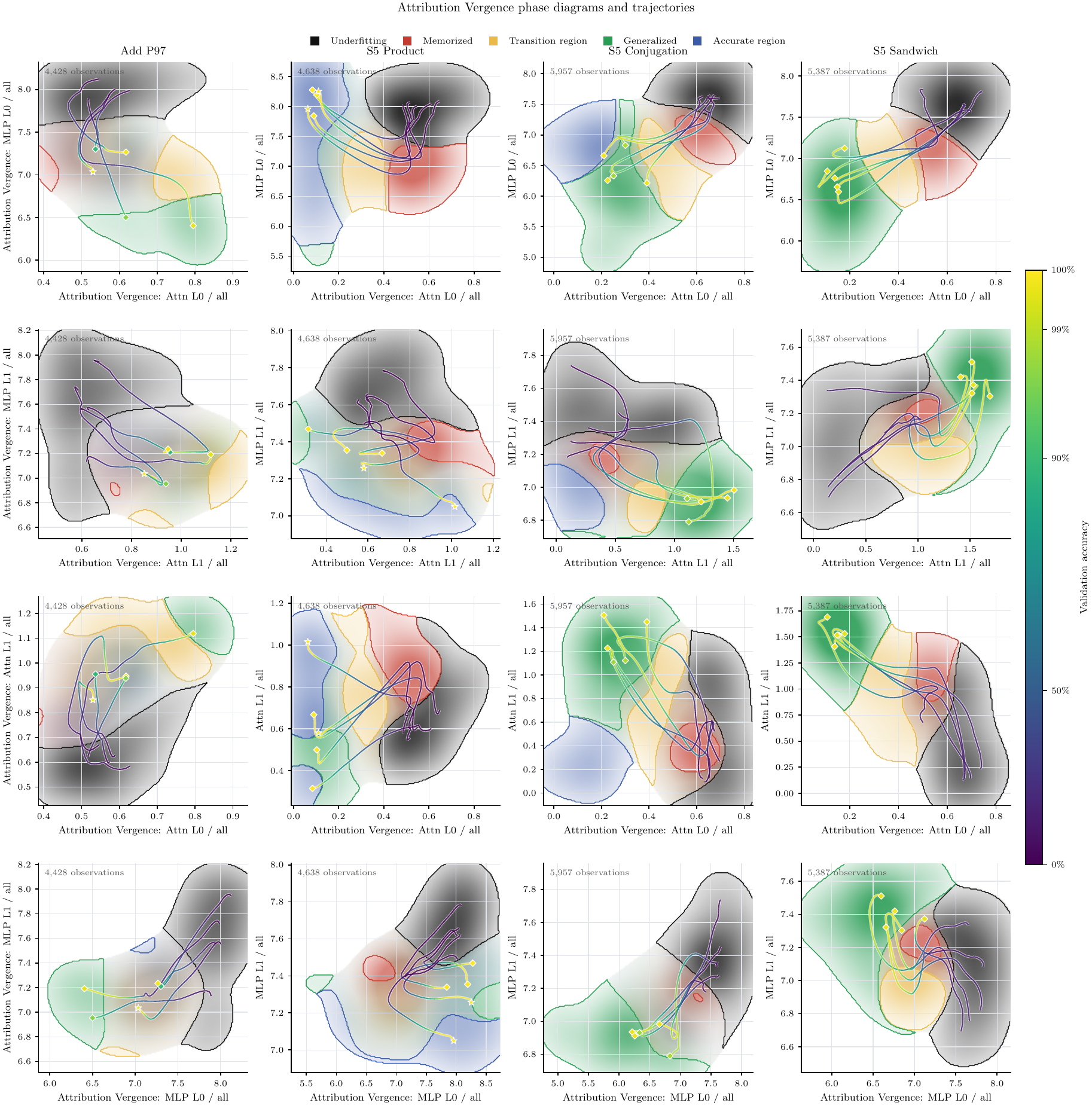}
    \caption{Empirical two-site $\mathbb V_{\mathbb A}(\tS)$ phase-probability diagrams and training
    trajectories across grokking stages.  Rows 1--2 pair Attention and MLP
    sites within layers 0 and 1; rows 3--4 pair layers 0 and 1 within Attention
    and MLP.  Each panel fits all 25 runs.  Pure colors and boundaries denote
    fitted phase probability at least $50\%$; non-dominant regions use
    probability-weighted mixtures, while low-support regions remain blank.
    Validation-colored curves select the center, low/high training-fraction,
    and low/high learning-rate configurations with seeds 0--4, respectively.
    Stars mark endpoints with $100\%$ training and validation accuracy;
    diamonds mark the remaining endpoints.}
    \label{fig:grokking_vergence_phase_portrait}
\end{figure}

Figure~\ref{fig:grokking_vergence_phase_portrait} exposes task-dependent
regions associated with memorization and generalization. The trajectories
bend or turn through these regions as attribution organization changes.
Together with the stage-level shifts reported in Section~\ref{sec:experimental_results},
these patterns raise the question of how memorization-associated organization may obstruct
the subsequent reorganization required for generalization.

\rev{
\subsection{Associations with Fourier Circuit Analysis}
\label{app:grokking_additional_validation}

\paragraph{Fourier concentration across the four tasks.}
\citet{Nanda2023Progress} track the emergence of Fourier
circuits in modular addition through the Gini coefficient
of Fourier-component norms. Larger values indicate that
a smaller set of components accounts for a greater share
of the total norm. We adapt this concentration statistic
to the four tasks studied here.

For nonnegative component norms $a_1,\ldots,a_m$ with positive total mass, define
\begin{equation}
\label{eq:empirical_fourier_gini}
    \mathrm{Gini}(a_1,\ldots,a_m)
    =\frac{\sum_{i=1}^{m}\sum_{j=1}^{m}|a_i-a_j|}
           {2m\sum_{i=1}^{m}a_i}.
\end{equation}
For Add P97, we compute Fourier Gini on the $L_2$ norms of the nonconstant real
Fourier components of the operand embedding and final classifier. For the S5
tasks, we project onto the orthogonal isotypic subspaces associated with $S_5$'s
seven irreducible representations and compute Gini on the Frobenius norms of the
six nontrivial blocks, with the permutation-to-token mapping following each
dataset's tokenization. Together, these statistics form the task-specific
progress measures reported in Table~\ref{tab:grokking_fourier_gini_responses}.

\paragraph{Cross-task correlation divergence across the four tasks.}
We examine how native attribution organization relates to Fourier concentration
and generalization dynamics across all four algorithmic tasks using eleven variables:
eight native-site $\mathbb V_{\mathbb A}$ measurements, Embedding Gini, Classifier Gini,
and validation accuracy. The eight native sites cover Attention and MLP in both Transformer blocks,
each measured over all tokens or the final token under the zero-embedding baseline,
correct-class log-odds target, 256 fixed training queries, and 16 integration intervals.
For each task, we pool checkpoints across all 25 runs and compute Spearman rank
correlations $\rho$ over their common valid observations, giving each checkpoint equal weight.

Figure~\ref{fig:grokking_signed_correlations} reveals opposite correlation signs
between commutative and non-commutative tasks (discussed in
Section~\ref{sec:experimental_results}). On modular addition (Add P97, over the
commutative group $\mathbb Z/97\mathbb Z$), first-layer Attention $\mathbb V_{\mathbb A}$
correlates strongly positively with both Gini statistics ($0.58$ to $0.89$) and
validation accuracy ($0.52$ to $0.79$), whereas its MLP sites correlate negatively
(reaching $-0.75$ with embedding Gini). In sharp contrast, across all three non-commutative S5
tasks (Product, Conjugation, Sandwich), first-layer Attention $\mathbb V_{\mathbb A}$
correlates strongly negatively with both Gini statistics ($-0.91$ to $-0.38$) and
validation accuracy ($-0.89$ to $-0.72$), consistently across all-token and final-token
measurements. These contrasting associations motivate the
\textbf{Task-dependent Local Complexity Reorganization hypothesis}, under which
generalization accompanies task-dependent shifts in local attribution organization across
computational sites. Appendix~\ref{app:grokking_local_reorganization} formulates and tests
the underlying circuit conjectures on Add P97 and S5 Product through exact decompositions
and targeted interventions.

\begin{figure}[!htb]
    \centering
    \includegraphics[width=\textwidth]{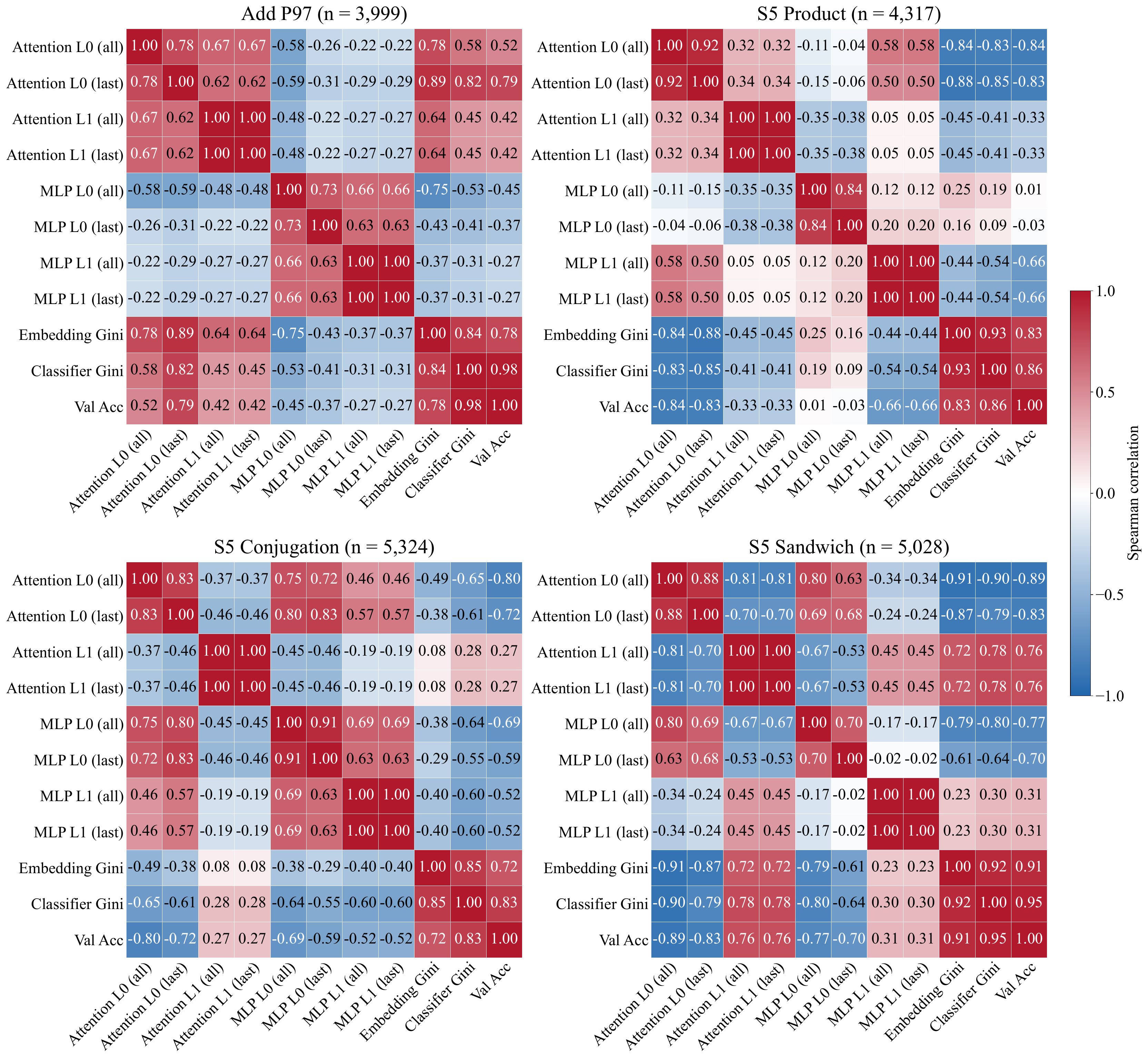}
    \caption{Spearman rank correlations among eight native-site
    $\mathbb V_{\mathbb A}$ measurements, two Fourier Gini statistics, and validation accuracy.
    Panels show Add P97, S5 Product, S5 Conjugation, and S5 Sandwich across the shared range $[-1,1]$.
    Each task evaluates matched checkpoints across 25 runs with equal
    weight per checkpoint and all eight sites fixed.}
    \label{fig:grokking_signed_correlations}
\end{figure}

\FloatBarrier

\subsection{Task-dependent Local Complexity Reorganization}
\label{app:grokking_local_reorganization}

Figure~\ref{fig:grokking_signed_correlations} demonstrates that while $\mathbb V_{\mathbb A}$
tracks learning progress across tasks, its association with validation accuracy and Fourier
concentration at Attention L0 exhibits opposite signs on Add P97 compared to the S5 tasks.
These diverging trajectories motivate examining task-dependent computational organizations.
To identify their mechanistic source, we decompose the local
attribution fields of Add P97 and S5 Product and test the resulting circuit hypotheses through
targeted functional interventions.

\paragraph{Exact decompositions from the bound analysis.}
The proof of Theorem~\ref{thm:info_theoretic_bounds} expands $\mathbb V_{\mathbb A}$ into
norm ratios and identifies an effective route participation number in its nonnegative bound.
Retaining the corresponding correction gives two exact decompositions for signed fields.

\begin{proposition}[Norm and Route Participation Decompositions]
\label{prop:grokking_route_decomposition}
Let $\tS$ and $\mathbb A[\tS]$ be nonzero, and let
$\boldsymbol v=(\|\tS_{:,z}\|_2)_{z=1}^K$, where $\tS_{:,z}$ denotes
the attribution vector on route $z$. Then
\begin{equation}
\label{eq:grokking_norm_decomposition}
\begin{aligned}
\mathbb V_{\mathbb A}(\tS)
&=\mathbb V_{\mathbb A}^{L_1}(\tS)
 -\mathbb V_{\mathbb A}^{L_2}(\tS),\\
\mathbb V_{\mathbb A}^{L_p}(\tS)
&=2\log_2\frac{\|\tS\|_p}{\|\mathbb A[\tS]\|_p},
\qquad p\in\{1,2\}.
\end{aligned}
\end{equation}
The route participation decomposition is
\begin{equation}
\label{eq:grokking_route_participation_decomposition}
\mathbb V_{\mathbb A}(\tS)
=\log_2\mathrm D(\boldsymbol v)
+2\log_2
\frac{\|\tS\|_1\|\mathbb A[\tS]\|_2}
{\|\mathbb A[\tS]\|_1\sum_z\|\tS_{:,z}\|_2}.
\end{equation}
\end{proposition}
\begin{proof}
Substituting $\mathrm D(\mathbf x)=\|\mathbf x\|_1^2/\|\mathbf x\|_2^2$
into the definition of $\mathbb V_{\mathbb A}$ gives
Eq.~\ref{eq:grokking_norm_decomposition}. Further,
\begin{equation}
\mathrm D(\boldsymbol v)
=\frac{\left(\sum_z\|\tS_{:,z}\|_2\right)^2}
       {\sum_z\|\tS_{:,z}\|_2^2}
=\frac{\left(\sum_z\|\tS_{:,z}\|_2\right)^2}{\|\tS\|_2^2}.
\end{equation}
Subtracting its logarithm from
Eq.~\ref{eq:grokking_norm_decomposition} yields
Eq.~\ref{eq:grokking_route_participation_decomposition}.
\end{proof}

The $L_1$ component $\mathbb V_{\mathbb A}^{L_1}$ measures relative absolute-mass loss
under signed cancellation, while the $L_2$ component $\mathbb V_{\mathbb A}^{L_2}$ measures
the Euclidean norm ratio. The second decomposition separates effective route participation
$\log_2\mathrm D(\boldsymbol v)$ from a shape correction determined by the $L_1/L_2$ ratios
of the fields. For nonnegative fields, the correction reduces to
$2\log_2(\|\mathbb A[\tS]\|_2/\sum_z\|\tS_{:,z}\|_2)\le0$, recovering the intermediate bound
$0\le\mathbb V_{\mathbb A}(\tS)\le\log_2\mathrm D(\boldsymbol v)\le\log_2K$.
Here, $\mathrm D(\boldsymbol v)$ measures how evenly the route attribution norms
$v_z=\|\tS_{:,z}\|_2$ are distributed across routes at a local aggregation site
(such as an individual Attention L0 head), with larger values reflecting more
balanced route participation. This notion of balance concerns route norms alone,
whereas directional alignment, sign cancellation, and coordinate dispersion enter
separately through the shape correction term. When the two operand routes
dominate, $\mathrm D(\boldsymbol v)$ approaches two as their attribution norms
become equal and approaches one as a single operand dominates, linking changes in
$\mathbb V_{\mathbb A}$ directly to how evenly the two operands contribute within
individual heads.

\paragraph{Locating the observed changes.}
We apply both identities at the final query of Attention L0 (Attention L0:last) using the first and final formal checkpoints
of the center configuration across seeds 0-4 for each task. Attribution uses 256 fixed
training queries, the zero-embedding baseline, the correct-class log-odds target, and 16 integration intervals. Each component uses the local post-aggregation attribution-mass weights ($\|\mathbb A[\tS]\|_1$), followed by equal averaging over queries and seeds, so the decompositions hold exactly for the reported means.

\begin{table}[!htb]
\centering
\small
\caption{Decompositions and route allocation at Attention L0:last.
Each task uses its center configuration, seeds 0--4, and the first and
final formal checkpoints. All quantities use the original local weights
and equal averaging over queries and seeds.
The $L_2$ component follows the subtraction convention in
Eq.~\ref{eq:grokking_norm_decomposition}.
The largest route share is $\max_z v_z/\sum_z v_z$, and operand
balance is $2v_av_b/(v_a^2+v_b^2)$, where $a,b$ index operand routes.
The rows describe two exact decompositions and additional route
statistics evaluated on the same local fields.}
\label{tab:grokking_route_decomposition}
\setlength{\tabcolsep}{5pt}
\begin{tabular}{lrrrr}
\toprule
& \multicolumn{2}{c}{Add P97} & \multicolumn{2}{c}{S5 Product} \\
\cmidrule(lr){2-3}\cmidrule(lr){4-5}
Quantity & First & Final & First & Final \\
\midrule
$\mathbb V_{\mathbb A}(\tS)$ & $0.5047$ & $0.8737$ & $0.5178$ & $0.0468$ \\
$\mathbb V_{\mathbb A}^{L_1}(\tS)$ & $0.5235$ & $0.7791$ & $0.5224$ & $0.0396$ \\
$\mathbb V_{\mathbb A}^{L_2}(\tS)$ & $0.0188$ & $-0.0945$ & $0.0047$ & $-0.0072$ \\
Route participation $\log_2\mathrm D(\boldsymbol v)$ & $0.5179$ & $0.8515$ & $0.5176$ & $0.0483$ \\
Shape correction & $-0.0132$ & $0.0222$ & $0.0001$ & $-0.0015$ \\
Largest route norm share & $0.7792$ & $0.6519$ & $0.7754$ & $0.9830$ \\
Operand norm balance & $0.4967$ & $0.7848$ & $0.4996$ & $0.0319$ \\
\bottomrule
\end{tabular}
\end{table}

Table~\ref{tab:grokking_route_decomposition} locates the primary divergence between the
two tasks in the $L_1$ cancellation component. Under the route participation
decomposition, changes in effective route participation $\log_2\mathrm D(\boldsymbol v)$
account for 90.4\% of the mean increase in $\mathbb V_{\mathbb A}$ on Add P97 and 99.7\%
of the mean decrease on S5 Product across the center configuration. Effective participation
increases across all five Add P97 seeds and decreases across all five S5 Product seeds.
These opposite participation trajectories motivate a concrete circuit hypothesis informed
by the distinct algebraic symmetry of each task.

\begin{tcolorbox}[
    enhanced, breakable,
    colback=white, colframe=bboxcolor,
    colbacktitle=bboxcolor, coltitle=white,
    fonttitle=\bfseries,
    title={Circuit Conjecture: Merging and Role-Preserving Transport in Layer-0 Attention},
    boxrule=0.6pt, arc=2pt,
    left=7pt, right=7pt, top=6pt, bottom=6pt
]
\textbf{Merging in Add P97.}
The cyclic-group characters $\chi_k(a)=\exp(2\pi i k a/97)$ satisfy
$\chi_k(a+b)=\chi_k(a)\chi_k(b)$, giving the two operands symmetric roles.
Building on the Fourier circuit account~\citep{Nanda2023Progress}, we conjecture that
the learned computation increasingly merges task-relevant operand contributions within
individual attention heads. More balanced local participation raises $\log_2\mathrm D(\boldsymbol v)$
toward one as the two operand routes dominate.

\medskip
\textbf{Role-preserving transport in S5 Product.}
Operand order matters in S5 Product, whose group representations satisfy
$\rho(ab)=\rho(a)\rho(b)$. For a stabilizer $H_i=\{g\in S_5:g(i)=i\}$, the coset
$gH_i$ identifies $g(i)$, and permutation composition acts through successive mappings
of these points. We conjecture that different heads selectively transport the two operands
while preserving their roles for subsequent ordered non-linear combination in downstream MLP and Attention blocks. Local participation per head then approaches a single route, whose limit yields $\mathbb V_{\mathbb A}=0$.
\end{tcolorbox}

We next test these conjectures with direct interventions on route participation and
operand assignment.

\paragraph{Direct interventions on route allocation.}
We intervene directly on the four heads of Attention L0 in the five final
center-configuration models of each task. For a fixed input and query, let
$\mathrm{Attn}_a^{(h)}$ and $\mathrm{Attn}_b^{(h)}$ denote head $h$'s attention
probabilities to operands $a$ and $b$, respectively. Define each head's operand
capacity and the cross-head operand totals by
\begin{equation}
\mathrm{Attn}_{\mathrm{total}}^{(h)}
=
\mathrm{Attn}_a^{(h)}+\mathrm{Attn}_b^{(h)},
\qquad
\mathrm{Attn}_a=\sum_h\mathrm{Attn}_a^{(h)},
\qquad
\mathrm{Attn}_b=\sum_h\mathrm{Attn}_b^{(h)},
\end{equation}
and write $\mathrm{Attn}_{\mathrm{total}}=\mathrm{Attn}_a+\mathrm{Attn}_b$ for
the total operand attention.

To enforce \textbf{within-head operand merging}, we preserve every head's operand capacity and align its operand
ratio with the global balance:
\begin{equation}
\label{eq:grokking_shared_route_intervention}
\left(
\widetilde{\mathrm{Attn}}_a^{(h)},
\widetilde{\mathrm{Attn}}_b^{(h)}
\right)
=
\mathrm{Attn}_{\mathrm{total}}^{(h)}
\left(
\frac{\mathrm{Attn}_a}{\mathrm{Attn}_{\mathrm{total}}},
\frac{\mathrm{Attn}_b}{\mathrm{Attn}_{\mathrm{total}}}
\right).
\end{equation}

Conversely, to enforce \textbf{cross-head operand separation}, we partition
the four heads into two disjoint two-head subsets, $H_a$ and $H_b$, which
preferentially absorb operands $a$ and $b$, respectively. Defining each subset's
total capacity by
\begin{equation}
\mathrm{Attn}_{\mathrm{total}}^{(H_a)}
=
\sum_{h\in H_a}\mathrm{Attn}_{\mathrm{total}}^{(h)},
\qquad
\mathrm{Attn}_{\mathrm{total}}^{(H_b)}
=
\sum_{h\in H_b}\mathrm{Attn}_{\mathrm{total}}^{(h)},
\end{equation}
each subset first receives as much of its preferred operand as its capacity
allows, with any remaining capacity filled by the other operand. For $h\in H_a$,
\begin{equation}
\label{eq:grokking_separated_route_intervention}
\begin{aligned}
\widetilde{\mathrm{Attn}}_a^{(h)}
&=
\mathrm{Attn}_{\mathrm{total}}^{(h)}
\min\!\left\{
1,\frac{\mathrm{Attn}_a}
        {\mathrm{Attn}_{\mathrm{total}}^{(H_a)}}
\right\},\\
\widetilde{\mathrm{Attn}}_b^{(h)}
&=
\mathrm{Attn}_{\mathrm{total}}^{(h)}
-\widetilde{\mathrm{Attn}}_a^{(h)};
\end{aligned}
\end{equation}
symmetrically, for $h\in H_b$,
\begin{equation}
\label{eq:grokking_separated_route_intervention_b}
\begin{aligned}
\widetilde{\mathrm{Attn}}_b^{(h)}
&=
\mathrm{Attn}_{\mathrm{total}}^{(h)}
\min\!\left\{
1,\frac{\mathrm{Attn}_b}
        {\mathrm{Attn}_{\mathrm{total}}^{(H_b)}}
\right\},\\
\widetilde{\mathrm{Attn}}_a^{(h)}
&=
\mathrm{Attn}_{\mathrm{total}}^{(h)}
-\widetilde{\mathrm{Attn}}_b^{(h)}.
\end{aligned}
\end{equation}
Both rules preserve each head's operand capacity $\mathrm{Attn}_{\mathrm{total}}^{(h)}$
and the cross-head operand totals ($\mathrm{Attn}_a$ and $\mathrm{Attn}_b$), while
leaving non-operand attention probabilities unchanged. Whenever
$\mathrm{Attn}_{\mathrm{total}}^{(H_a)}=\mathrm{Attn}_a$, separation yields pure
single-operand heads; otherwise, only the minimal residual mixing forced by
probability conservation remains. In boundary cases where
$\mathrm{Attn}_{\mathrm{total}}=0$, all reassigned operand probabilities are set
to zero, and a subset with zero capacity ($\mathrm{Attn}_{\mathrm{total}}^{(H_a)}=0$
or $\mathrm{Attn}_{\mathrm{total}}^{(H_b)}=0$) likewise receives zero operand
probability.

Across the ten models (five seeds per task), we evaluate all $\binom{4}{2}=6$
cross-head operand separation partitions, within-head operand merging, and the unperturbed
original model, yielding 80 conditions in total. Every intervention acts at
Attention L0's final query. For path attribution, we apply the intervention
throughout the integration path (differentiating path gradients through the
reallocation mapping) and recompute $\mathbb V_{\mathbb A}$,
$\log_2\mathrm D(\boldsymbol v)$, and operand balance under the same protocol as
above (256 training queries, zero baseline, log-odds target, 16 intervals, and
the same local weighting rule). In parallel, we evaluate validation accuracy and
cross-entropy loss under the same Attention L0 intervention on each task's
original validation split. Among the six cross-head operand separation partitions, we identify the
\textbf{nearest separation} as the one minimizing the $L_1$ distance between its
reassigned mean head-by-operand attention profile and the original model's mean
profile, testing whether alignment with the learned head roles is essential.

\begin{table}[!htb]
\centering
\caption{Direct route-allocation interventions at the final query of Attention L0,
averaged over five final models per task. Among the six cross-head operand separation
partitions, nearest separation selects the one minimizing the $L_1$ distance to
the original model's mean operand-attention profile. Balance denotes operand norm
balance, and Val Loss denotes validation cross-entropy. Local attribution
statistics ($\mathbb V_{\mathbb A}$, $\mathrm D(\boldsymbol v)$, and Balance) use
post-aggregation attribution-mass weighting within each condition, and the displayed
$\mathrm D(\boldsymbol v)$ averages local participation numbers rather than
their logarithms. For Val Acc and Val Loss within each task, bold marks the best
value (ties both bolded) and underlining marks the second-best, with higher Val
Acc and lower Val Loss preferred.}
\label{tab:grokking_route_allocation_interventions}
\small
\setlength{\tabcolsep}{3pt}
\begin{tabular}{lrrrrr}
\toprule
Condition & $\mathbb V_{\mathbb A}$ & $\mathrm D(\boldsymbol v)$ & Balance & Val Acc (\%) & Val Loss \\
\midrule
\multicolumn{6}{l}{\textbf{Add P97}} \\
Original & $0.8737$ & $1.8159$ & $0.7848$ & \textbf{99.9804} & \textbf{0.000862} \\
Within-head operand merging & $1.0113$ & $1.9809$ & $0.9454$ & \underline{99.9738} & \underline{0.001032} \\
Nearest separation & $0.1584$ & $1.1198$ & $0.0996$ & 99.8986 & 0.003703 \\
\midrule
\multicolumn{6}{l}{\textbf{S5 Product}} \\
Original & $0.0468$ & $1.0401$ & $0.0319$ & \textbf{100.0000} & \textbf{0.000174} \\
Within-head operand merging & $0.9468$ & $1.9813$ & $0.9647$ & 99.8162 & 0.020462 \\
Nearest separation & $0.0413$ & $1.0330$ & $0.0251$ & \textbf{100.0000} & \underline{0.000175} \\
\bottomrule
\end{tabular}
\end{table}

Table~\ref{tab:grokking_route_allocation_interventions} confirms that the interventions
systematically steer attribution organization toward their target structures. Within-head
operand merging raises the effective route participation number close to two and improves
operand balance in both tasks, whereas cross-head operand separation drives this participation number toward one and lowers
$\mathbb V_{\mathbb A}$. The accompanying functional responses decisively distinguish the two
circuit organizations. In Add P97, within-head operand merging achieves lower validation loss
than every cross-head operand separation condition across all five seeds (holding in 30 out of 30 pairwise
comparisons). In S5 Product, the nearest separation preserves 100\% validation accuracy and
attains lower loss than within-head operand merging across all five seeds. The remaining five
cross-head operand separation conditions yield higher loss than within-head operand merging in all 25 pairwise
comparisons, demonstrating that S5 Product's performance relies specifically on the canonical
head-role assignment acquired during training rather than arbitrary cross-head operand separation.
Notably, high validation accuracy persists even under the disfavored intervention in each
task ($99.90\%$ under nearest separation in Add P97 and $99.82\%$ under within-head
operand merging in S5 Product), even though cross-entropy loss degrades markedly. This
indicates that multiple computational pathways operate concurrently within the network,
sustaining predictions alongside the primary Attention L0 organization.

\paragraph{Operand-role exchange in S5 Product.}
Across all five S5 Product models (four L0 heads each), attribution indicates that
every model develops two heads for each operand, with the dominant operand accounting
for over 99.9\% of the sum of squared attribution norms across the two operand routes
in 19 of the 20 heads. Guided by these attribution-identified roles, we intervene
directly by \textbf{swapping the attention weights} between operands $a$ and $b$ at Attention
L0's final query in the final seed-0 model. This swap reduces validation accuracy on
$ab$ from 100\% to 6.34\% while raising agreement with the reversed product $ba$ from
5.93\% to 72.61\%. The resulting flip from $ab$ to $ba$ demonstrates that the head roles
identified by attribution translate into an effective functional intervention on the
model's ordered operand computation.

\paragraph{Circuit interpretation of local complexity reorganization.}
Together, the decompositions and interventions establish task-dependent circuit
preferences at Attention L0 (within-head operand merging for Add P97 versus
role-preserving cross-head operand separation for S5 Product) and confirm that attribution-identified head
roles guide effective interventions on ordered computation. These findings provide a
concrete circuit interpretation of the
\textbf{Task-dependent Local Complexity Reorganization hypothesis} introduced in
Appendix~\ref{app:grokking_additional_validation}.

\clearpage

}
\section{Experimental Details: Adversarial Transferability}
\label{app:exp_details}

This appendix provides the complete experimental configuration, computational methodology, and detailed statistical analyses supporting the adversarial transferability results presented in \Secref{sec:adversarial_results}.

\subsection{Experimental Setup}
\label{app:exp_setup}

\paragraph{Model architectures.}
We evaluate adversarial transfer across three source models and six directed
source--target pairs:
\begin{itemize}
    \item \textbf{Source models (white-box):} OpenAI CLIP ViT-B/32,
    OpenAI CLIP ViT-L/14, and OpenCLIP ConvNeXt-Large-DataComp
    (\texttt{convnext\_large\_d},
    \texttt{laion2b\_s26b\_b102k\_augreg}).
    \item \textbf{Target models (transfer evaluation):} for each source, the other
    two architectures are evaluated post hoc, producing six transfer
    directions.
\end{itemize}
Each model uses its released preprocessing pipeline and native evaluation
resolution.
The attack generator and every coordinate of the layerwise measurement profile use only the source
model. Target models enter after the adversarial examples and source
measurements have been fixed, through post-hoc transfer-retention and
target-similarity response analysis.

\paragraph{Perturbation configuration sets.}
The main sweep is the Cartesian product of three generators,
$\epsilon\in\{0.01,0.025,0.05,0.1\}$,
$\beta\in\{0,0.5\}$, and
$t_p\in\{0,0.2,0.4,0.6,0.8\}$, giving 120 manifold-constrained attack
configurations per source. Here $\beta$ is the momentum coefficient in the
adversarial optimizer. These configurations form a flow-matching-based
instantiation of recent generative semantic attacks: the perturbation is
introduced on a learned trajectory and transported by the remaining flow,
rather than being restricted in its final form to a fixed $L_p$ ball.  The three generator
families are Pixel Mean Flow (PMF), Representation Autoencoder (RAE), and
Scalable Interpolant Transformer (SiT).  The coordinate $t_p$ selects the
perturbation-injection position on the generative trajectory and
therefore controls how much subsequent generative transport acts on it; the
analysis does not impose a monotonic relation between $t_p$ and transfer.

\paragraph{Attack objective and updates.}
The attack minimizes correct-class image--text cosine similarity:
\begin{equation}
\label{eq:vlm_attack_objective}
    \mathcal L_{\mathrm{attack}}(x;y^\star)
    =\frac{\langle f_S(x),f_S^{\mathrm{text}}(y^\star)\rangle}
    {\|f_S(x)\|_2\,\|f_S^{\mathrm{text}}(y^\star)\|_2},
\end{equation}
where $f_S$ and $f_S^{\mathrm{text}}$ are the source image and text
encoders, and $y^\star$ is the correct class. Batch losses are averaged.
The update direction $g_k$ is the negative gradient of this loss with
respect to the optimized generator state, differentiated through the
approximate remaining flow and image decoder. Momentum satisfies
\begin{equation}
\label{eq:vlm_attack_momentum}
    m_1=g_1,\qquad
    m_k=\beta m_{k-1}+(1-\beta)g_k\quad(k\ge2).
\end{equation}

\paragraph{Sample generation and attribution paths.}
Each generator produces both the clean image and its adversarial counterpart.
Thus changing $G$ changes the clean-image distribution as well as the
perturbation-generation process. Within a generator, the clean endpoint
for each sample index remains fixed across $t_p$, $\epsilon$, and $\beta$.
Algorithm~\ref{alg:sample_generation_attribution_path} constructs the sample
pair and intermediate images defining the attribution path.
This construction connects attribution to a path induced by a generative
model~\citep{Zhang2026FlowShapley}. Here, state interpolation followed by
generative transport defines the path. The measurement depends jointly
on this path, the source model, and the attribution objective.

\begin{algorithm}[!htb]
\caption{Sample Generation and Attribution-Path Construction}
\label{alg:sample_generation_attribution_path}
\begin{algorithmic}
\Require Generator $G$, source model, class $y^\star$, generation seed, injection position $t_p$, momentum $\beta$, budget $\epsilon$.
\Ensure Clean--adversarial pair $(x^{(0)},x^{(10)})$ and intermediate images $x^{(1)},\ldots,x^{(9)}$.
\State Sample initial noise at $t=1$ using the generation seed.
\State Denoise from $1$ to $t_p$ conditioned on $y^\star$; denote the state by $z_{\mathrm{clean}}$.
\State Set $z_{\mathrm{adv}}\gets z_{\mathrm{clean}}$.
\For{$k=1,\ldots,10$}
    \State Compute $g_k$ through the approximate remaining flow and decoder using Eq.~\ref{eq:vlm_attack_objective}.
    \State Update $m_k$ using $\beta$ by Eq.~\ref{eq:vlm_attack_momentum}.
    \State $z_{\mathrm{adv}}\gets\operatorname{clip}_{\epsilon,z_{\mathrm{clean}}}\!\left(z_{\mathrm{adv}}+0.15\epsilon\,\frac{m_k}{\sqrt{\sum_i m_{k,i}^2/\dim(m_k)}}\right)$.
\EndFor
\For{$j=0,\ldots,10$}
    \State Set $z\gets(1-j/10)z_{\mathrm{clean}}+(j/10)z_{\mathrm{adv}}$.
    \State Denoise $z$ from $t_p$ to $0$ with the same conditioning and decode it as $x^{(j)}$.
\EndFor
\State Store the sample pair and ordered intermediate images for piecewise-linear attribution.
\end{algorithmic}
\end{algorithm}

The perturbation budget is imposed on the generator state using the
root-mean-square norm, $\|\delta\|_{\mathrm{RMS}}=\|\delta\|_2/\sqrt{d}$,
where $d$ is the number of state coordinates. The operator
$\operatorname{clip}_{\epsilon,z_{\mathrm{clean}}}$ projects onto
$\|z-z_{\mathrm{clean}}\|_{\mathrm{RMS}}\le\epsilon$, equivalently an
$L_2$ ball of radius $\epsilon\sqrt{d}$ at the injection state.

\paragraph{Analysis unit.}
Each configuration contains 100 generated clean--adversarial pairs, with
ten pairs per ImageNette-10 class. Class labels and sample indices are
aligned across configurations and generators, while image content is
generator specific. The sweep therefore contains 12,000 image pairs
per source. Raw class names are passed to each model's
tokenizer and text encoder without an additional prompt template.

\paragraph{Attribution settings.}
\ding{182}~\textbf{Attribution target.}
The attribution target is the source-model image-embedding displacement from the
clean image to the current path sample:
\begin{equation}
    \mathcal{L}_{\mathrm{attr}}(x_{\mathrm{cur}};x_{\mathrm{clean}})
    =
    \left\|
    f_S(x_{\mathrm{clean}})
    -
    f_S(x_{\mathrm{cur}})
    \right\|_2 .
\end{equation}
The complete measurement profiles are computed from the source model alone; target
measurements enter only in the subsequent association evaluation.
\ding{183}~\textbf{Path integration.}
For the stored path $x^{(0)},\ldots,x^{(10)}$, we further interpolate
between each adjacent pair of images and refine that segment independently
with the endpoint-inclusive Integrated-Gradients rule. The baseline setting
specifies $n=10$ integration intervals within each outer
segment. The Gauss--Legendre implementation retains both segment endpoints,
inserts the interior quadrature nodes, and deduplicates shared outer endpoints.
With $n$ intervals per segment, the complete path has $10n+1$ distinct
evaluation positions; the baseline therefore has 101 positions.
The integration precision analysis varies $n$ while keeping the stored trajectory fixed
(Appendix~\ref{app:integration_precision}).
\ding{184}~\textbf{Measurement sites.}
For ConvNeXt-Large-DataComp sources, we probe all 36 depthwise convolution
layers. For ViT-B/32 and ViT-L/14, we probe all 12 and 24 multi-head attention
layers, respectively.  At an attention layer, the canonical per-sample
pre-aggregation and post-aggregation attribution fields have shapes
$[H,Q,K,D]$ and $[H,Q,D]$: head and query are local sites, key is the route
coordinate, and the head-dimension activation coordinate is unreduced.  At a
ConvNeXt depthwise $7\times7$ convolution, the fields have shapes
$[H,W,49,C]$ and $[H,W,C]$: spatial output is local, the 49 kernel offsets are
routes, and the channel activation coordinate is unreduced.  The tensor-level
increments follow
Appendix~\ref{app:algorithm_implementation_pseudocode}.
For either architecture, local values are reduced to one layer value per
image using the weighted average in
Eq.~\ref{eq:impl_post_l1_reduction}.
The same local weights apply to $\mathbb V_{\mathbb A}(\tS)$ and both logarithmic dimensions.

\paragraph{Perturbation-interaction external reference.}
\label{app:adv_igrid_analysis}
We use a sampled grid bipartition-interaction reference based on the released
construction of \citet{Wang2021Unified}, adapted to the source-model utility
used here.  The players are
the cells of a $16\times16$ image grid $\mathcal{P}$. For each clean/adversarial
pair, we draw $B=32$ coalitions by sampling 32 cell identifiers with replacement;
repeated identifiers collapse to one binary mask.  We evaluate the
source-side semantic utility of the
full perturbation, the perturbation with $G_b$ removed, the perturbation
restricted to $G_b$, and the clean image. This gives
\begin{equation}
    \widehat I_{\mathrm{grid}}(\delta)=\frac{1}{B}\sum_{b=1}^{B}\left[u_S(\delta)-u_S(\delta_{\mathcal{P}\setminus G_b})-u_S(\delta_{G_b})+u_S(0)\right],
\end{equation}
where $u_S(\eta)=S_{\cos}(f_S(x),w_c^S)-S_{\cos}(f_S(x+\eta),w_c^S)$.
We average the raw signed $\widehat I_{\mathrm{grid}}$ over the same images
as the other measures in each selection or evaluation split. This CLIP-space
estimator enters both response statistics below. We evaluate the raw signed statistic:
$\widehat I_{\mathrm{grid}}$ measures input-level
combinatorial interaction, whereas $\mathbb V_{\mathbb A}(\tS)$ measures
effective-dimensional reorganization from a pre-aggregation attribution field
to post-aggregation attribution evidence at an aggregation site.

\paragraph{Intermediate feature displacement reference.}
\label{app:adv_ifd_reference}
Motivated by the feature-disruption perspective of
ILA~\citep{Huang2019ILA}, we compare with intermediate feature
displacement (IFD). For the flattened source feature $h_l(x)$ with
$d_l$ coordinates, we compute
\begin{equation}
\mathrm{IFD}_l=\frac{\|h_l(x_{\mathrm{adv}})-h_l(x)\|_2}{\sqrt{d_l}}.
\end{equation}
The features are the attention aggregation outputs before the output
projection in ViT and the depthwise-convolution outputs in ConvNeXt.
Each score is computed per image before configuration averaging.
IFD selects among the same 12, 24, or 36 source sites
with the same image partitions and configuration resampling as $\mathbb V_{\mathbb A}(\tS)$.
This endpoint displacement measure provides a comparison with feature
change magnitude under the source-similarity control.

\subsection{Measurement Profiles and Sitewise Response Analyses}
\label{app:adv_layerwise_results}

\paragraph{Measurement profile and analysis unit.}
For a statistic
$\mathrm{stat}$, the source-computed object is the complete layerwise
measurement profile
\begin{equation}
    \operatorname{MeasurementProfile}
    (\mathrm{stat};\text{configuration})
    =
    \bigl(\mathrm{stat}^{(\text{site})}(\text{configuration})\bigr)_{
        \text{site}\in\mathcal S}.
\end{equation}
$\mathbb V_{\mathbb A}(\tS)$, $\log_2\mathrm D(\tS)$, and
$\log_2\mathrm D(\mathbb A[\tS])$ use identical source observations and
candidate layers specified in the attribution settings above.
The external $\widehat I_{\mathrm{grid}}$ baseline has one
source-computed value per configuration and one candidate site.
In addition, for parameter comparison, we replace the internal measure with the adversarial generation parameter $t_p$ or $\beta$, which are designed to control the strength of manifold regularization or momentum regularization and are associated with transferability.

\paragraph{Generation-property responses.}
For generator identity $G$, the response is the one-way ANOVA effect size
$\eta^2$: the between-generator sum of squares divided by the total sum
of squares of the original measure. For numeric injection position $t_p$,
we report absolute Spearman correlation $|\rho|$ and squared Pearson
correlation $R^2$. These statistics are computed independently at each site.

\paragraph{Target responses.}
For each configuration, $\mathrm{sim}_S$ and $\mathrm{sim}_T$ are mean
correct-class image--text similarities in the source and target models.
We report absolute Spearman partial correlation and squared Pearson
partial correlation between each measure and $\mathrm{sim}_T$,
controlling $\mathrm{sim}_S$. Pearson residualizes the original values
on an intercept and source similarity; Spearman first ranks all three
variables separately within the selection and evaluation pools, then applies
the same residualization within each pool.
Target responses inform site selection only after the attack and source
measurements are fixed. These responses quantify associations with target
similarity after controlling for source similarity.

\paragraph{Descriptive profile and scatter protocol.}
Descriptive full-data profiles average all 100 images.
For the descriptive profiles, let $\Delta_{\mathcal M}$ denote the
clean-to-adversarial decrease in correct-class similarity. Transfer
retention is the Conditional Directional Preservation Ratio
\begin{equation}\label{eq:cdpr}
\mathrm{cDPR}=
\frac{\mathbb E[\Delta_{\mathrm{Target}}\mid\Delta_{\mathrm{Source}}>0]}
{\mathbb E[\Delta_{\mathrm{Source}}\mid\Delta_{\mathrm{Source}}>0]}.
\end{equation}
Generation profiles use rank partial $R^2$, controlling $\log_2\epsilon$,
$t_p$, and $\beta$ for $G$, and controlling $\log_2\epsilon$ and $\beta$
for $t_p$ within each generator. Transfer profiles show signed Spearman
correlations with cDPR across all 120 configurations. The highlighted
peaks are selected on this full configuration set. Shaded scatter bands
are pointwise intervals for the fitted mean regression line; these peaks
and bands are distinct from the held-out site selections and bootstrap
response intervals in the main analysis. Per-panel correlation tests
are descriptive and use no adjustment across the displayed layers.

\paragraph{Output-side reference and logical route measurements.}
The Conductance field at an aggregation output can be computed directly
on its physical output coordinates. Local closure identifies this field
with $\mathbb A[\tS]$, so its effective dimensionality is available without
recovering the full logical route field. The proposed formalization and
computation additionally make $\log_2\mathrm D(\tS)$ and Attribution
$\mathbb V_{\mathbb A}(\tS)$ accessible. Comparing these two metrics with the output-side
reference evaluates the empirical value of resolving contribution organization
before aggregation.

\paragraph{Image cross-fit protocol.}\label{app:adv_image_holdout}
\ding{182}~\textbf{Partitioning.}
We partition the 100 aligned sample indices into two class-balanced halves
of 50, with five indices per class in each half, using a random stream
initialized with seed 0.
Each generator contributes its own generated image pairs at these indices.
All records sharing a sample index stay on the same side across configurations,
generators, sources, targets, and measures.
\ding{183}~\textbf{Site selection and evaluation.}
One half selects sites and the other evaluates them; exchanging the
halves gives two folds. Each side recomputes
configuration means over its assigned images, ranks, nuisance residuals,
and response profiles.
Every measure and correlation statistic selects its own site on the
selection side and evaluates that frozen site on the other side.
\ding{184}~\textbf{Response averaging.}
We average the two fold responses within each partition, then average
10,000 independently drawn partitions for the point estimate.
The three sources receive equal weight
for generation and the six directions receive equal weight for transfer.
Generator identity varies within each source's configuration grid.

\paragraph{Configuration and partition variability.}
We use 10,000 configuration bootstrap replicates. Each replicate draws
40 $(t_p,\epsilon,\beta)$ cells with replacement, retaining all three
generators within each cell and sharing the draw across sources, targets,
measures, and folds. Within each replicate, we generate one new class-balanced
50/50 partition of the fixed generated pairs, repeat site selection and
evaluation in both directions, and average the two fold responses.
We then compute the fixed-group mean and subtract measures within the
shared draw to obtain paired differences. Intervals are the 2.5th and
97.5th percentiles of the corresponding replicate values.
All main-response aggregates have 10,000 valid replicates.
We report these as 95\% bootstrap percentile intervals for the
resampling procedure. They describe the spread of configuration-resampled,
single-partition responses, conditional on the observed generated pairs
and model set. They do not include fresh sampling from the image population
or model retraining. Their interpretation and the distinction from
confidence intervals for partition-averaged estimates are given in
Appendix~\ref{app:paired_response_comparisons}.

Tables~\ref{tab:adv_generation_sites_v2} and~\ref{tab:adv_target_sites_v2}
report the response means and intervals. Selection scores tied within
relative and absolute tolerances of $10^{-12}$ are resolved by the lowest
site index.

\begin{table}[!htb]
\centering
\scriptsize
\setlength{\tabcolsep}{3pt}
\renewcommand{\arraystretch}{2.4}
\caption{Source-resolved generation responses. Mean weights the three sources equally. Entries give responses and 95\% intervals.}
\label{tab:adv_generation_sites_v2}
\begin{tabular}{llccccc}
\toprule
Group & Response & $\widehat I_{\mathrm{grid}}$ & IFD & $\log_2\mathrm D(\tS)$ & $\log_2\mathrm D(\mathbb A[\tS])$ & $\mathbb V_{\mathbb A}(\tS)$ \\
\midrule
\rowcolor{black!5}
 & $G:\eta^2$ & {\renewcommand{\arraystretch}{1}\begin{tabular}[c]{@{}c@{}}0.582\\{}[0.495, 0.682]\end{tabular}} & {\renewcommand{\arraystretch}{1}\begin{tabular}[c]{@{}c@{}}0.379\\{}[0.309, 0.480]\end{tabular}} & {\renewcommand{\arraystretch}{1}\begin{tabular}[c]{@{}c@{}}0.293\\{}[0.198, 0.450]\end{tabular}} & {\renewcommand{\arraystretch}{1}\begin{tabular}[c]{@{}c@{}}\textbf{0.737}\\{}[0.684, 0.802]\end{tabular}} & {\renewcommand{\arraystretch}{1}\begin{tabular}[c]{@{}c@{}}0.671\\{}[0.512, 0.767]\end{tabular}} \\
\rowcolor{black!5}
 & $t_p:|\rho|$ & {\renewcommand{\arraystretch}{1}\begin{tabular}[c]{@{}c@{}}0.276\\{}[0.159, 0.380]\end{tabular}} & {\renewcommand{\arraystretch}{1}\begin{tabular}[c]{@{}c@{}}0.357\\{}[0.204, 0.571]\end{tabular}} & {\renewcommand{\arraystretch}{1}\begin{tabular}[c]{@{}c@{}}0.497\\{}[0.416, 0.686]\end{tabular}} & {\renewcommand{\arraystretch}{1}\begin{tabular}[c]{@{}c@{}}0.479\\{}[0.213, 0.681]\end{tabular}} & {\renewcommand{\arraystretch}{1}\begin{tabular}[c]{@{}c@{}}\textbf{0.780}\\{}[0.669, 0.826]\end{tabular}} \\
\rowcolor{black!5}
\multirow{-3}{*}{\shortstack[l]{\textbf{ViT-B/32}}} & $t_p:R^2$ & {\renewcommand{\arraystretch}{1}\begin{tabular}[c]{@{}c@{}}0.069\\{}[0.018, 0.146]\end{tabular}} & {\renewcommand{\arraystretch}{1}\begin{tabular}[c]{@{}c@{}}0.119\\{}[0.034, 0.317]\end{tabular}} & {\renewcommand{\arraystretch}{1}\begin{tabular}[c]{@{}c@{}}0.260\\{}[0.186, 0.455]\end{tabular}} & {\renewcommand{\arraystretch}{1}\begin{tabular}[c]{@{}c@{}}0.244\\{}[0.062, 0.456]\end{tabular}} & {\renewcommand{\arraystretch}{1}\begin{tabular}[c]{@{}c@{}}\textbf{0.346}\\{}[0.264, 0.403]\end{tabular}} \\
\addlinespace[2pt]
 & $G:\eta^2$ & {\renewcommand{\arraystretch}{1}\begin{tabular}[c]{@{}c@{}}0.209\\{}[0.136, 0.335]\end{tabular}} & {\renewcommand{\arraystretch}{1}\begin{tabular}[c]{@{}c@{}}0.421\\{}[0.354, 0.520]\end{tabular}} & {\renewcommand{\arraystretch}{1}\begin{tabular}[c]{@{}c@{}}0.579\\{}[0.392, 0.675]\end{tabular}} & {\renewcommand{\arraystretch}{1}\begin{tabular}[c]{@{}c@{}}\textbf{0.852}\\{}[0.819, 0.889]\end{tabular}} & {\renewcommand{\arraystretch}{1}\begin{tabular}[c]{@{}c@{}}0.449\\{}[0.277, 0.642]\end{tabular}} \\
 & $t_p:|\rho|$ & {\renewcommand{\arraystretch}{1}\begin{tabular}[c]{@{}c@{}}0.353\\{}[0.122, 0.549]\end{tabular}} & {\renewcommand{\arraystretch}{1}\begin{tabular}[c]{@{}c@{}}0.377\\{}[0.230, 0.593]\end{tabular}} & {\renewcommand{\arraystretch}{1}\begin{tabular}[c]{@{}c@{}}0.694\\{}[0.515, 0.808]\end{tabular}} & {\renewcommand{\arraystretch}{1}\begin{tabular}[c]{@{}c@{}}0.580\\{}[0.404, 0.749]\end{tabular}} & {\renewcommand{\arraystretch}{1}\begin{tabular}[c]{@{}c@{}}\textbf{0.698}\\{}[0.536, 0.797]\end{tabular}} \\
\multirow{-3}{*}{\shortstack[l]{\textbf{ViT-L/14}}} & $t_p:R^2$ & {\renewcommand{\arraystretch}{1}\begin{tabular}[c]{@{}c@{}}0.102\\{}[0.005, 0.280]\end{tabular}} & {\renewcommand{\arraystretch}{1}\begin{tabular}[c]{@{}c@{}}0.152\\{}[0.050, 0.351]\end{tabular}} & {\renewcommand{\arraystretch}{1}\begin{tabular}[c]{@{}c@{}}\textbf{0.481}\\{}[0.313, 0.613]\end{tabular}} & {\renewcommand{\arraystretch}{1}\begin{tabular}[c]{@{}c@{}}0.362\\{}[0.181, 0.524]\end{tabular}} & {\renewcommand{\arraystretch}{1}\begin{tabular}[c]{@{}c@{}}\textbf{0.481}\\{}[0.320, 0.601]\end{tabular}} \\
\addlinespace[2pt]
\rowcolor{black!5}
 & $G:\eta^2$ & {\renewcommand{\arraystretch}{1}\begin{tabular}[c]{@{}c@{}}0.457\\{}[0.378, 0.553]\end{tabular}} & {\renewcommand{\arraystretch}{1}\begin{tabular}[c]{@{}c@{}}0.360\\{}[0.297, 0.490]\end{tabular}} & {\renewcommand{\arraystretch}{1}\begin{tabular}[c]{@{}c@{}}0.603\\{}[0.528, 0.697]\end{tabular}} & {\renewcommand{\arraystretch}{1}\begin{tabular}[c]{@{}c@{}}0.336\\{}[0.270, 0.464]\end{tabular}} & {\renewcommand{\arraystretch}{1}\begin{tabular}[c]{@{}c@{}}\textbf{0.814}\\{}[0.697, 0.892]\end{tabular}} \\
\rowcolor{black!5}
 & $t_p:|\rho|$ & {\renewcommand{\arraystretch}{1}\begin{tabular}[c]{@{}c@{}}0.032\\{}[0.010, 0.211]\end{tabular}} & {\renewcommand{\arraystretch}{1}\begin{tabular}[c]{@{}c@{}}0.469\\{}[0.360, 0.621]\end{tabular}} & {\renewcommand{\arraystretch}{1}\begin{tabular}[c]{@{}c@{}}0.583\\{}[0.416, 0.745]\end{tabular}} & {\renewcommand{\arraystretch}{1}\begin{tabular}[c]{@{}c@{}}0.599\\{}[0.401, 0.753]\end{tabular}} & {\renewcommand{\arraystretch}{1}\begin{tabular}[c]{@{}c@{}}\textbf{0.656}\\{}[0.458, 0.753]\end{tabular}} \\
\rowcolor{black!5}
\multirow{-3}{*}{\shortstack[l]{\textbf{ConvNeXt-L}}} & $t_p:R^2$ & {\renewcommand{\arraystretch}{1}\begin{tabular}[c]{@{}c@{}}0.003\\{}[0.000, 0.046]\end{tabular}} & {\renewcommand{\arraystretch}{1}\begin{tabular}[c]{@{}c@{}}0.217\\{}[0.121, 0.381]\end{tabular}} & {\renewcommand{\arraystretch}{1}\begin{tabular}[c]{@{}c@{}}0.362\\{}[0.222, 0.558]\end{tabular}} & {\renewcommand{\arraystretch}{1}\begin{tabular}[c]{@{}c@{}}0.365\\{}[0.218, 0.562]\end{tabular}} & {\renewcommand{\arraystretch}{1}\begin{tabular}[c]{@{}c@{}}\textbf{0.433}\\{}[0.244, 0.540]\end{tabular}} \\
\midrule
 & $G:\eta^2$ & {\renewcommand{\arraystretch}{1}\begin{tabular}[c]{@{}c@{}}0.416\\{}[0.344, 0.510]\end{tabular}} & {\renewcommand{\arraystretch}{1}\begin{tabular}[c]{@{}c@{}}0.387\\{}[0.326, 0.490]\end{tabular}} & {\renewcommand{\arraystretch}{1}\begin{tabular}[c]{@{}c@{}}0.492\\{}[0.402, 0.593]\end{tabular}} & {\renewcommand{\arraystretch}{1}\begin{tabular}[c]{@{}c@{}}0.642\\{}[0.604, 0.703]\end{tabular}} & {\renewcommand{\arraystretch}{1}\begin{tabular}[c]{@{}c@{}}\textbf{0.645}\\{}[0.560, 0.735]\end{tabular}} \\
 & $t_p:|\rho|$ & {\renewcommand{\arraystretch}{1}\begin{tabular}[c]{@{}c@{}}0.220\\{}[0.131, 0.368]\end{tabular}} & {\renewcommand{\arraystretch}{1}\begin{tabular}[c]{@{}c@{}}0.401\\{}[0.273, 0.593]\end{tabular}} & {\renewcommand{\arraystretch}{1}\begin{tabular}[c]{@{}c@{}}0.592\\{}[0.487, 0.741]\end{tabular}} & {\renewcommand{\arraystretch}{1}\begin{tabular}[c]{@{}c@{}}0.553\\{}[0.349, 0.726]\end{tabular}} & {\renewcommand{\arraystretch}{1}\begin{tabular}[c]{@{}c@{}}\textbf{0.711}\\{}[0.593, 0.774]\end{tabular}} \\
\multirow{-3}{*}{\shortstack[l]{\textbf{Mean}}} & $t_p:R^2$ & {\renewcommand{\arraystretch}{1}\begin{tabular}[c]{@{}c@{}}0.058\\{}[0.013, 0.155]\end{tabular}} & {\renewcommand{\arraystretch}{1}\begin{tabular}[c]{@{}c@{}}0.163\\{}[0.071, 0.347]\end{tabular}} & {\renewcommand{\arraystretch}{1}\begin{tabular}[c]{@{}c@{}}0.368\\{}[0.260, 0.537]\end{tabular}} & {\renewcommand{\arraystretch}{1}\begin{tabular}[c]{@{}c@{}}0.324\\{}[0.159, 0.513]\end{tabular}} & {\renewcommand{\arraystretch}{1}\begin{tabular}[c]{@{}c@{}}\textbf{0.420}\\{}[0.312, 0.503]\end{tabular}} \\
\bottomrule
\end{tabular}
\end{table}

\begin{table}[!htb]
\centering
\scriptsize
\setlength{\tabcolsep}{0.8pt}
\renewcommand{\arraystretch}{2.4}
\caption{Direction-resolved target responses controlling source similarity. All responses are partial correlations; $t_p$ and $\beta$ are scalar measurement baselines. Mean weights the six directions equally. Entries give point estimates and 95\% resampling intervals.}
\label{tab:adv_target_sites_v2}
\begin{tabular}{llccccccc}
\toprule
Group & Response & $t_p$ & $\beta$ & $\widehat I_{\mathrm{grid}}$ & IFD & $\log_2\mathrm D(\tS)$ & $\log_2\mathrm D(\mathbb A[\tS])$ & $\mathbb V_{\mathbb A}(\tS)$ \\
\midrule
\rowcolor{black!5}
 & $|\rho|$ & {\renewcommand{\arraystretch}{1}\begin{tabular}[c]{@{}c@{}}0.743\\{}[0.647,0.788]\end{tabular}} & {\renewcommand{\arraystretch}{1}\begin{tabular}[c]{@{}c@{}}0.071\\{}[0.011,0.302]\end{tabular}} & {\renewcommand{\arraystretch}{1}\begin{tabular}[c]{@{}c@{}}0.190\\{}[0.046,0.331]\end{tabular}} & {\renewcommand{\arraystretch}{1}\begin{tabular}[c]{@{}c@{}}0.673\\{}[0.565,0.772]\end{tabular}} & {\renewcommand{\arraystretch}{1}\begin{tabular}[c]{@{}c@{}}0.720\\{}[0.631,0.797]\end{tabular}} & {\renewcommand{\arraystretch}{1}\begin{tabular}[c]{@{}c@{}}0.571\\{}[0.446,0.666]\end{tabular}} & {\renewcommand{\arraystretch}{1}\begin{tabular}[c]{@{}c@{}}\textbf{0.758}\\{}[0.628,0.845]\end{tabular}} \\
\rowcolor{black!5}
\multirow{-2}{*}{\shortstack[l]{\textbf{ViT-B/32$\rightarrow$}\\\textbf{ViT-L/14}}} & $R^2$ & {\renewcommand{\arraystretch}{1}\begin{tabular}[c]{@{}c@{}}0.509\\{}[0.399,0.594]\end{tabular}} & {\renewcommand{\arraystretch}{1}\begin{tabular}[c]{@{}c@{}}0.006\\{}[0.000,0.098]\end{tabular}} & {\renewcommand{\arraystretch}{1}\begin{tabular}[c]{@{}c@{}}0.050\\{}[0.005,0.126]\end{tabular}} & {\renewcommand{\arraystretch}{1}\begin{tabular}[c]{@{}c@{}}0.451\\{}[0.319,0.552]\end{tabular}} & {\renewcommand{\arraystretch}{1}\begin{tabular}[c]{@{}c@{}}0.512\\{}[0.409,0.596]\end{tabular}} & {\renewcommand{\arraystretch}{1}\begin{tabular}[c]{@{}c@{}}0.363\\{}[0.240,0.472]\end{tabular}} & {\renewcommand{\arraystretch}{1}\begin{tabular}[c]{@{}c@{}}\textbf{0.543}\\{}[0.366,0.648]\end{tabular}} \\
\addlinespace[2pt]
 & $|\rho|$ & {\renewcommand{\arraystretch}{1}\begin{tabular}[c]{@{}c@{}}0.761\\{}[0.664,0.804]\end{tabular}} & {\renewcommand{\arraystretch}{1}\begin{tabular}[c]{@{}c@{}}0.042\\{}[0.009,0.272]\end{tabular}} & {\renewcommand{\arraystretch}{1}\begin{tabular}[c]{@{}c@{}}0.079\\{}[0.018,0.223]\end{tabular}} & {\renewcommand{\arraystretch}{1}\begin{tabular}[c]{@{}c@{}}0.637\\{}[0.509,0.746]\end{tabular}} & {\renewcommand{\arraystretch}{1}\begin{tabular}[c]{@{}c@{}}0.759\\{}[0.668,0.815]\end{tabular}} & {\renewcommand{\arraystretch}{1}\begin{tabular}[c]{@{}c@{}}0.538\\{}[0.404,0.633]\end{tabular}} & {\renewcommand{\arraystretch}{1}\begin{tabular}[c]{@{}c@{}}\textbf{0.831}\\{}[0.685,0.896]\end{tabular}} \\
\multirow{-2}{*}{\shortstack[l]{\textbf{ViT-B/32$\rightarrow$}\\\textbf{ConvNeXt-L}}} & $R^2$ & {\renewcommand{\arraystretch}{1}\begin{tabular}[c]{@{}c@{}}0.527\\{}[0.433,0.602]\end{tabular}} & {\renewcommand{\arraystretch}{1}\begin{tabular}[c]{@{}c@{}}0.002\\{}[0.000,0.078]\end{tabular}} & {\renewcommand{\arraystretch}{1}\begin{tabular}[c]{@{}c@{}}0.007\\{}[0.000,0.051]\end{tabular}} & {\renewcommand{\arraystretch}{1}\begin{tabular}[c]{@{}c@{}}0.430\\{}[0.313,0.531]\end{tabular}} & {\renewcommand{\arraystretch}{1}\begin{tabular}[c]{@{}c@{}}0.507\\{}[0.398,0.590]\end{tabular}} & {\renewcommand{\arraystretch}{1}\begin{tabular}[c]{@{}c@{}}0.333\\{}[0.211,0.432]\end{tabular}} & {\renewcommand{\arraystretch}{1}\begin{tabular}[c]{@{}c@{}}\textbf{0.549}\\{}[0.395,0.657]\end{tabular}} \\
\addlinespace[2pt]
\rowcolor{black!5}
 & $|\rho|$ & {\renewcommand{\arraystretch}{1}\begin{tabular}[c]{@{}c@{}}0.754\\{}[0.686,0.785]\end{tabular}} & {\renewcommand{\arraystretch}{1}\begin{tabular}[c]{@{}c@{}}0.046\\{}[0.010,0.267]\end{tabular}} & {\renewcommand{\arraystretch}{1}\begin{tabular}[c]{@{}c@{}}0.390\\{}[0.204,0.528]\end{tabular}} & {\renewcommand{\arraystretch}{1}\begin{tabular}[c]{@{}c@{}}0.621\\{}[0.487,0.750]\end{tabular}} & {\renewcommand{\arraystretch}{1}\begin{tabular}[c]{@{}c@{}}0.735\\{}[0.641,0.799]\end{tabular}} & {\renewcommand{\arraystretch}{1}\begin{tabular}[c]{@{}c@{}}\textbf{0.832}\\{}[0.739,0.881]\end{tabular}} & {\renewcommand{\arraystretch}{1}\begin{tabular}[c]{@{}c@{}}0.788\\{}[0.634,0.845]\end{tabular}} \\
\rowcolor{black!5}
\multirow{-2}{*}{\shortstack[l]{\textbf{ViT-L/14$\rightarrow$}\\\textbf{ViT-B/32}}} & $R^2$ & {\renewcommand{\arraystretch}{1}\begin{tabular}[c]{@{}c@{}}0.497\\{}[0.408,0.565]\end{tabular}} & {\renewcommand{\arraystretch}{1}\begin{tabular}[c]{@{}c@{}}0.003\\{}[0.000,0.076]\end{tabular}} & {\renewcommand{\arraystretch}{1}\begin{tabular}[c]{@{}c@{}}0.158\\{}[0.048,0.276]\end{tabular}} & {\renewcommand{\arraystretch}{1}\begin{tabular}[c]{@{}c@{}}0.520\\{}[0.307,0.620]\end{tabular}} & {\renewcommand{\arraystretch}{1}\begin{tabular}[c]{@{}c@{}}0.537\\{}[0.430,0.644]\end{tabular}} & {\renewcommand{\arraystretch}{1}\begin{tabular}[c]{@{}c@{}}\textbf{0.591}\\{}[0.400,0.692]\end{tabular}} & {\renewcommand{\arraystretch}{1}\begin{tabular}[c]{@{}c@{}}0.544\\{}[0.364,0.671]\end{tabular}} \\
\addlinespace[2pt]
 & $|\rho|$ & {\renewcommand{\arraystretch}{1}\begin{tabular}[c]{@{}c@{}}0.768\\{}[0.686,0.796]\end{tabular}} & {\renewcommand{\arraystretch}{1}\begin{tabular}[c]{@{}c@{}}0.038\\{}[0.008,0.258]\end{tabular}} & {\renewcommand{\arraystretch}{1}\begin{tabular}[c]{@{}c@{}}0.299\\{}[0.131,0.430]\end{tabular}} & {\renewcommand{\arraystretch}{1}\begin{tabular}[c]{@{}c@{}}0.702\\{}[0.541,0.802]\end{tabular}} & {\renewcommand{\arraystretch}{1}\begin{tabular}[c]{@{}c@{}}0.774\\{}[0.637,0.820]\end{tabular}} & {\renewcommand{\arraystretch}{1}\begin{tabular}[c]{@{}c@{}}0.804\\{}[0.737,0.852]\end{tabular}} & {\renewcommand{\arraystretch}{1}\begin{tabular}[c]{@{}c@{}}\textbf{0.835}\\{}[0.721,0.871]\end{tabular}} \\
\multirow{-2}{*}{\shortstack[l]{\textbf{ViT-L/14$\rightarrow$}\\\textbf{ConvNeXt-L}}} & $R^2$ & {\renewcommand{\arraystretch}{1}\begin{tabular}[c]{@{}c@{}}0.538\\{}[0.469,0.588]\end{tabular}} & {\renewcommand{\arraystretch}{1}\begin{tabular}[c]{@{}c@{}}0.003\\{}[0.000,0.072]\end{tabular}} & {\renewcommand{\arraystretch}{1}\begin{tabular}[c]{@{}c@{}}0.105\\{}[0.020,0.203]\end{tabular}} & {\renewcommand{\arraystretch}{1}\begin{tabular}[c]{@{}c@{}}0.560\\{}[0.384,0.642]\end{tabular}} & {\renewcommand{\arraystretch}{1}\begin{tabular}[c]{@{}c@{}}0.572\\{}[0.488,0.661]\end{tabular}} & {\renewcommand{\arraystretch}{1}\begin{tabular}[c]{@{}c@{}}0.590\\{}[0.437,0.676]\end{tabular}} & {\renewcommand{\arraystretch}{1}\begin{tabular}[c]{@{}c@{}}\textbf{0.632}\\{}[0.507,0.718]\end{tabular}} \\
\addlinespace[2pt]
\rowcolor{black!5}
 & $|\rho|$ & {\renewcommand{\arraystretch}{1}\begin{tabular}[c]{@{}c@{}}0.754\\{}[0.681,0.795]\end{tabular}} & {\renewcommand{\arraystretch}{1}\begin{tabular}[c]{@{}c@{}}0.057\\{}[0.009,0.284]\end{tabular}} & {\renewcommand{\arraystretch}{1}\begin{tabular}[c]{@{}c@{}}0.380\\{}[0.167,0.510]\end{tabular}} & {\renewcommand{\arraystretch}{1}\begin{tabular}[c]{@{}c@{}}0.655\\{}[0.484,0.750]\end{tabular}} & {\renewcommand{\arraystretch}{1}\begin{tabular}[c]{@{}c@{}}0.963\\{}[0.921,0.970]\end{tabular}} & {\renewcommand{\arraystretch}{1}\begin{tabular}[c]{@{}c@{}}0.950\\{}[0.913,0.959]\end{tabular}} & {\renewcommand{\arraystretch}{1}\begin{tabular}[c]{@{}c@{}}\textbf{0.964}\\{}[0.931,0.973]\end{tabular}} \\
\rowcolor{black!5}
\multirow{-2}{*}{\shortstack[l]{\textbf{ConvNeXt-L$\rightarrow$}\\\textbf{ViT-B/32}}} & $R^2$ & {\renewcommand{\arraystretch}{1}\begin{tabular}[c]{@{}c@{}}0.446\\{}[0.311,0.562]\end{tabular}} & {\renewcommand{\arraystretch}{1}\begin{tabular}[c]{@{}c@{}}0.005\\{}[0.000,0.084]\end{tabular}} & {\renewcommand{\arraystretch}{1}\begin{tabular}[c]{@{}c@{}}0.248\\{}[0.114,0.350]\end{tabular}} & {\renewcommand{\arraystretch}{1}\begin{tabular}[c]{@{}c@{}}0.496\\{}[0.304,0.608]\end{tabular}} & {\renewcommand{\arraystretch}{1}\begin{tabular}[c]{@{}c@{}}\textbf{0.768}\\{}[0.661,0.822]\end{tabular}} & {\renewcommand{\arraystretch}{1}\begin{tabular}[c]{@{}c@{}}0.766\\{}[0.682,0.820]\end{tabular}} & {\renewcommand{\arraystretch}{1}\begin{tabular}[c]{@{}c@{}}0.741\\{}[0.638,0.805]\end{tabular}} \\
\addlinespace[2pt]
 & $|\rho|$ & {\renewcommand{\arraystretch}{1}\begin{tabular}[c]{@{}c@{}}0.722\\{}[0.640,0.774]\end{tabular}} & {\renewcommand{\arraystretch}{1}\begin{tabular}[c]{@{}c@{}}0.076\\{}[0.009,0.301]\end{tabular}} & {\renewcommand{\arraystretch}{1}\begin{tabular}[c]{@{}c@{}}0.448\\{}[0.229,0.575]\end{tabular}} & {\renewcommand{\arraystretch}{1}\begin{tabular}[c]{@{}c@{}}0.680\\{}[0.522,0.774]\end{tabular}} & {\renewcommand{\arraystretch}{1}\begin{tabular}[c]{@{}c@{}}\textbf{0.944}\\{}[0.893,0.958]\end{tabular}} & {\renewcommand{\arraystretch}{1}\begin{tabular}[c]{@{}c@{}}0.935\\{}[0.889,0.950]\end{tabular}} & {\renewcommand{\arraystretch}{1}\begin{tabular}[c]{@{}c@{}}0.940\\{}[0.895,0.958]\end{tabular}} \\
\multirow{-2}{*}{\shortstack[l]{\textbf{ConvNeXt-L$\rightarrow$}\\\textbf{ViT-L/14}}} & $R^2$ & {\renewcommand{\arraystretch}{1}\begin{tabular}[c]{@{}c@{}}0.403\\{}[0.263,0.530]\end{tabular}} & {\renewcommand{\arraystretch}{1}\begin{tabular}[c]{@{}c@{}}0.006\\{}[0.000,0.086]\end{tabular}} & {\renewcommand{\arraystretch}{1}\begin{tabular}[c]{@{}c@{}}0.341\\{}[0.191,0.446]\end{tabular}} & {\renewcommand{\arraystretch}{1}\begin{tabular}[c]{@{}c@{}}0.525\\{}[0.373,0.628]\end{tabular}} & {\renewcommand{\arraystretch}{1}\begin{tabular}[c]{@{}c@{}}0.775\\{}[0.665,0.834]\end{tabular}} & {\renewcommand{\arraystretch}{1}\begin{tabular}[c]{@{}c@{}}\textbf{0.785}\\{}[0.687,0.842]\end{tabular}} & {\renewcommand{\arraystretch}{1}\begin{tabular}[c]{@{}c@{}}0.719\\{}[0.618,0.795]\end{tabular}} \\
\midrule
\rowcolor{black!5}
 & $|\rho|$ & {\renewcommand{\arraystretch}{1}\begin{tabular}[c]{@{}c@{}}0.750\\{}[0.681,0.781]\end{tabular}} & {\renewcommand{\arraystretch}{1}\begin{tabular}[c]{@{}c@{}}0.055\\{}[0.019,0.278]\end{tabular}} & {\renewcommand{\arraystretch}{1}\begin{tabular}[c]{@{}c@{}}0.298\\{}[0.181,0.402]\end{tabular}} & {\renewcommand{\arraystretch}{1}\begin{tabular}[c]{@{}c@{}}0.661\\{}[0.557,0.744]\end{tabular}} & {\renewcommand{\arraystretch}{1}\begin{tabular}[c]{@{}c@{}}0.816\\{}[0.762,0.847]\end{tabular}} & {\renewcommand{\arraystretch}{1}\begin{tabular}[c]{@{}c@{}}0.772\\{}[0.711,0.807]\end{tabular}} & {\renewcommand{\arraystretch}{1}\begin{tabular}[c]{@{}c@{}}\textbf{0.853}\\{}[0.784,0.884]\end{tabular}} \\
\rowcolor{black!5}
\multirow{-2}{*}{\shortstack[l]{\textbf{Mean}}} & $R^2$ & {\renewcommand{\arraystretch}{1}\begin{tabular}[c]{@{}c@{}}0.486\\{}[0.397,0.555]\end{tabular}} & {\renewcommand{\arraystretch}{1}\begin{tabular}[c]{@{}c@{}}0.004\\{}[0.000,0.081]\end{tabular}} & {\renewcommand{\arraystretch}{1}\begin{tabular}[c]{@{}c@{}}0.152\\{}[0.079,0.222]\end{tabular}} & {\renewcommand{\arraystretch}{1}\begin{tabular}[c]{@{}c@{}}0.497\\{}[0.385,0.574]\end{tabular}} & {\renewcommand{\arraystretch}{1}\begin{tabular}[c]{@{}c@{}}0.612\\{}[0.547,0.669]\end{tabular}} & {\renewcommand{\arraystretch}{1}\begin{tabular}[c]{@{}c@{}}0.571\\{}[0.495,0.624]\end{tabular}} & {\renewcommand{\arraystretch}{1}\begin{tabular}[c]{@{}c@{}}\textbf{0.622}\\{}[0.539,0.687]\end{tabular}} \\
\bottomrule
\end{tabular}
\end{table}

The Mean blocks give the equally weighted source or direction averages;
their intervals are computed from these averages within each bootstrap
replicate. The tables also resolve the variation behind the averages.
Spatial organization is examined through the complete profiles
in Figure~\ref{fig:adv_additional_source_profiles}.
All intervals follow the paired-comparison protocol in
Appendix~\ref{app:paired_response_comparisons}.
A positive interval for an absolute correlation
does not by itself reject zero population correlation.

Injection position $t_p$ and momentum $\beta$ are also evaluated as scalar
measures in Table~\ref{tab:adv_target_sites_v2}, with the same source-similarity
control and image partitions.
These comparisons test whether an internal attribution measure
tracks transfer variation more strongly than either individual
generation parameter under a common source-similarity control.
The positive paired intervals support $\mathbb V_{\mathbb A}(\tS)$ as a stronger
scalar indicator in this comparison (Table~\ref{tab:adv_parameter_paired}).

\paragraph{Property dependence and aggregation granularity.}
Within every source and transfer-direction group,
$\mathbb V_{\mathbb A}(\tS)$ exceeds $\widehat I_{\text{grid}}$ in all
reported generation and target responses
(Tables~\ref{tab:adv_generation_sites_v2} and~\ref{tab:adv_target_sites_v2}).
Although $\log_2\mathrm D(\mathbb A[\tS])$ responds more strongly to $G$
in ViT-L/14, changing $G$ also changes the clean samples, so these
distinctions may already be expressed in the output attribution distribution.
The central variable $t_p$ instead probes generative transport within a
fixed generator and clean sample set. For this perturbation-specific
variation, $\mathbb V_{\mathbb A}(\tS)$ exceeds the output-side dimension
in both ViT-L/14 responses and gives the largest or tied-largest displayed
response in all six source-specific comparisons.
The transfer results further suggest a role for aggregation granularity.
Despite the component dimensions' larger partial $R^2$ in ConvNeXt,
$\mathbb V_{\mathbb A}(\tS)$ exhibits similarly strong rank associations, consistent with a
nonlinear relation that preserves the ordering of transfer strength.
Even for ViT-L/14 to ViT-B/32, where the output-side dimension has the
strongest response, $\mathbb V_{\mathbb A}(\tS)$ improves on
$\log_2\mathrm D(\tS)$ in both transfer statistics.
The output-side advantage may reflect fine-grained organization specific
to the larger source, with aggregated evidence more directly related to
features shared with the smaller target.
Across all six directions, $\mathbb V_{\mathbb A}(\tS)$ raises the minimum observed
response over either component: the minima are 0.758 versus 0.720 and
0.538 for partial $|\rho|$, and 0.543 versus 0.507 and 0.333 for partial
$R^2$, respectively. Since $\tS$ resolves contributions before aggregation
at a fine computational granularity, these observations motivate studying
ViT-L/14 on more abstract attribution graphs that organize microscopic
contributions into higher-level features.

\subsection{Source-dependent Attribution Organization}
\label{app:adv_descriptive_transfer}
\begin{figure}[!htb]
\centering
\includegraphics[width=\textwidth,height=0.65\textheight,keepaspectratio]{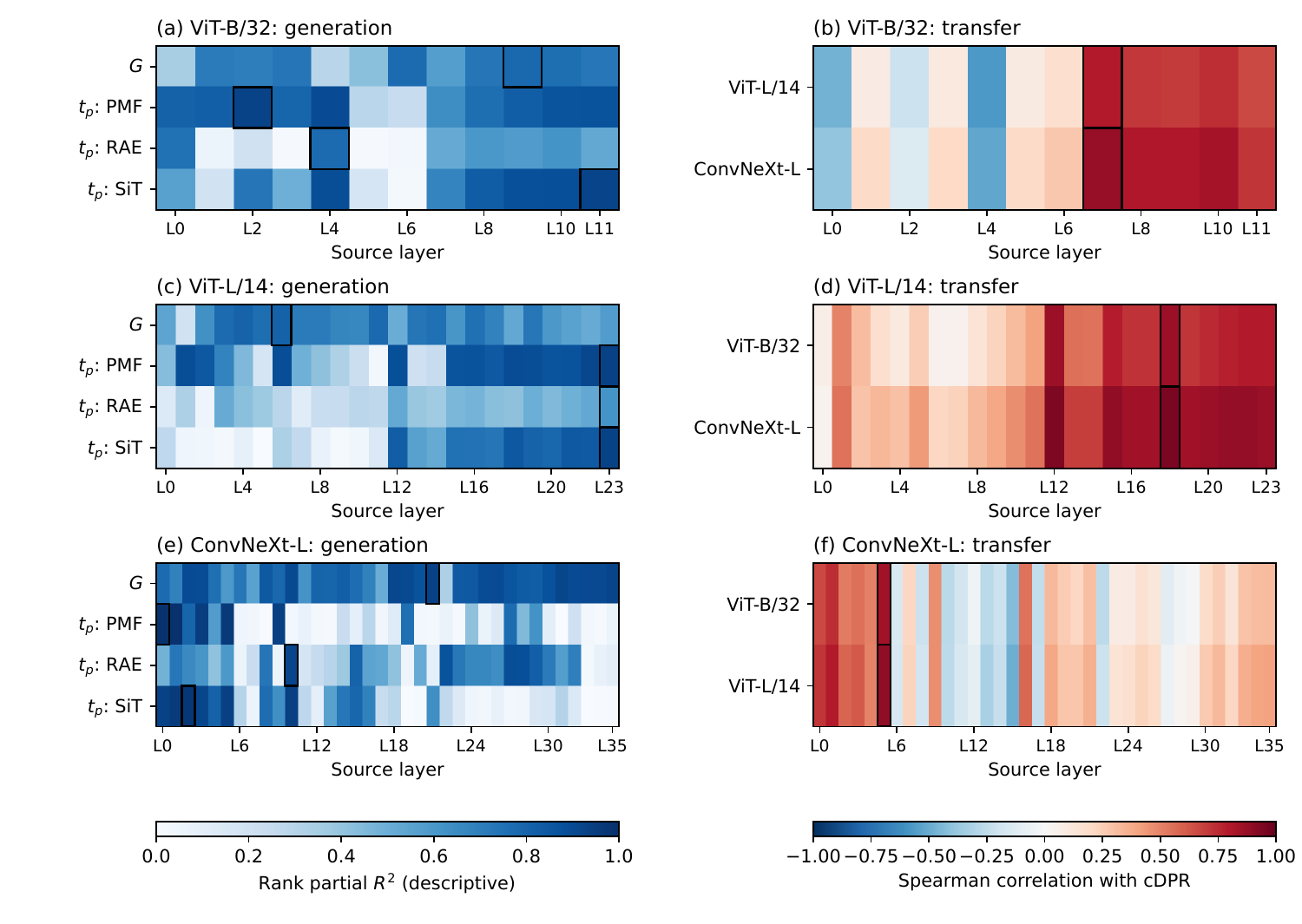}
\caption{Generation and transfer response profiles for ViT-B, ViT-L, and ConvNeXt.
Outlined cells mark maximal response magnitudes. The two targets share
a transfer-retention peak within each source, while generation responses
show source-dependent organization.}
\label{fig:adv_additional_source_profiles}
\end{figure}

Figure~\ref{fig:adv_additional_source_profiles} shows the generation and
transfer profiles for all three sources, including the ViT-B profiles
illustrated in Figure~\ref{fig:adv_vitb_profile_scatter_heatmap}.

Across all three source models, PMF produces pronounced $t_p$ responses
in early network modules; at the first measured site, its response exceeds
those of both RAE and SiT. This pattern is consistent with the different
spaces in which the generators evolve their denoising states: PMF operates
directly in image space, whereas RAE and SiT operate in latent spaces.
Changing $t_p$ in PMF may therefore alter perturbation features that engage
early source-model computations more directly. These profiles suggest
that the layers at which $\mathbb V_{\mathbb A}(\tS)$ responds depend on
the match between the generated perturbation features and the model's
aggregation operations.

Transfer responses reveal a complementary pattern. Within each source,
the two targets share a cDPR response peak: L7 in ViT-B, L18 in ViT-L,
and L5 in ConvNeXt. This shared location across targets of different
sizes or architectures suggests that adversarial features transferable
to multiple models may share a source-model level of attribution
convergence. Together, the generation and transfer profiles relate
feature-specific attribution organization to the source-model locations
associated with transferability.

\begin{figure}[!htb]
\centering
\includegraphics[width=\textwidth,height=0.65\textheight,keepaspectratio]{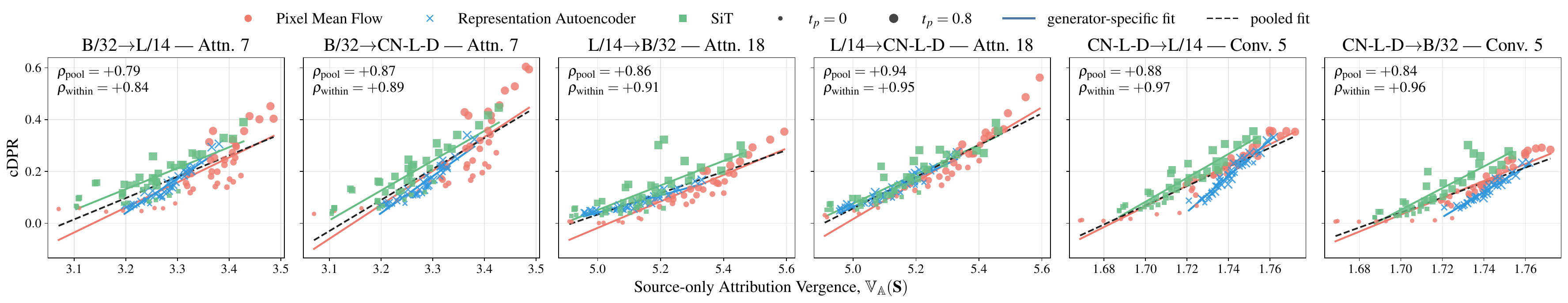}
\caption{Configuration-level $\mathbb V_{\mathbb A}(\tS)$ and transfer retention across six
directions. The scatter views complement the shared within-source
response peaks and reveal variation within generator families.}
\label{fig:adv_six_direction_descriptive_scatter}
\end{figure}

\begin{figure}[!htb]
\centering
\includegraphics[width=\textwidth,height=0.65\textheight,keepaspectratio]{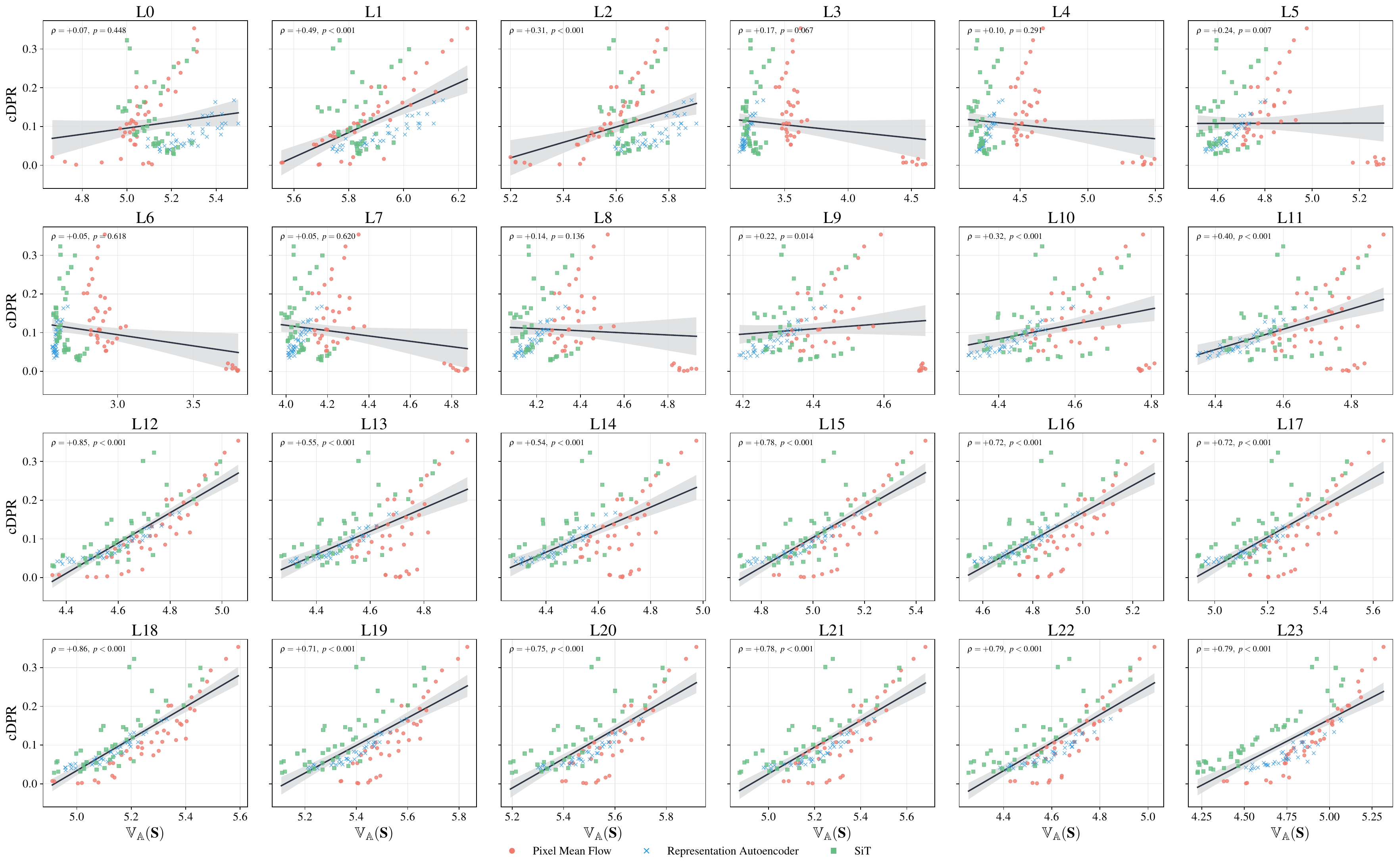}
\caption{Layerwise $\mathbb V_{\mathbb A}(\tS)$ and cDPR for ViT-L as source and ViT-B as target.
Transfer-retention associations are concentrated in deeper attention layers.
Correlations and regression lines describe the displayed configurations.}
\label{fig:adv_vitl_layerwise_scatter}
\end{figure}

\begin{figure}[!htb]
\centering
\includegraphics[width=\textwidth,height=0.65\textheight,keepaspectratio]{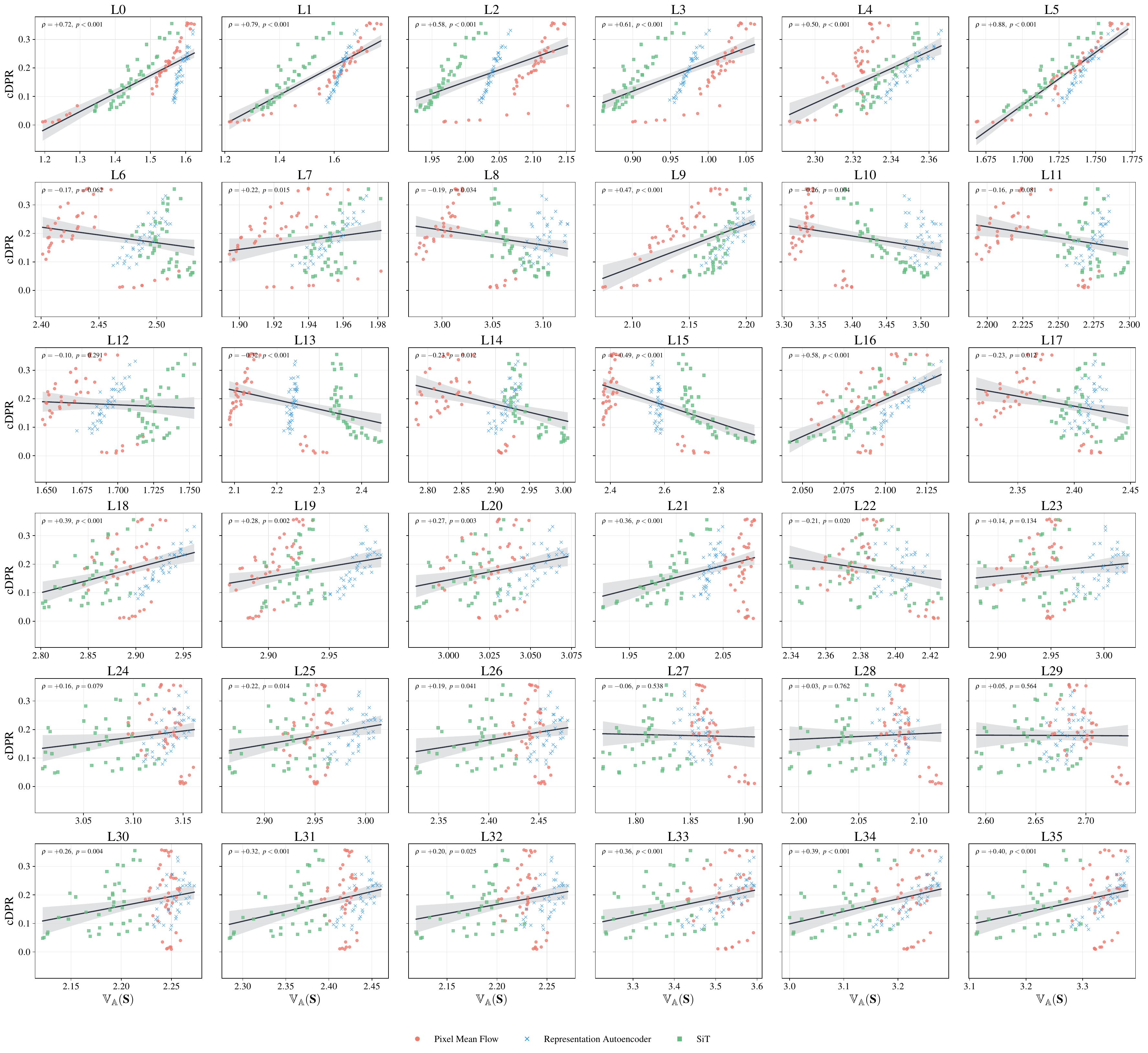}
\caption{Layerwise $\mathbb V_{\mathbb A}(\tS)$ and cDPR for ConvNeXt as source and ViT-L as target.
The early depthwise layers show the clearest positive transfer-retention
associations.}
\label{fig:adv_convnext_layerwise_scatter}
\end{figure}

\paragraph{Configuration-level scatter views.}
Figure~\ref{fig:adv_six_direction_descriptive_scatter} shows the corresponding
configuration-level associations at source layers L7, L18, and L5.
Figures~\ref{fig:adv_vitl_layerwise_scatter} and~\ref{fig:adv_convnext_layerwise_scatter}
display all measured layers for the other two source architectures.
These views show how configuration-level variation in
$\mathbb V_{\mathbb A}(\tS)$ relates to transfer retention and generator identity.

\section{Paired Comparisons of Property Responses}
\label{app:paired_response_comparisons}

\begin{figure}[!htb]
    \centering
    \includegraphics[width=\textwidth,height=0.65\textheight,keepaspectratio]{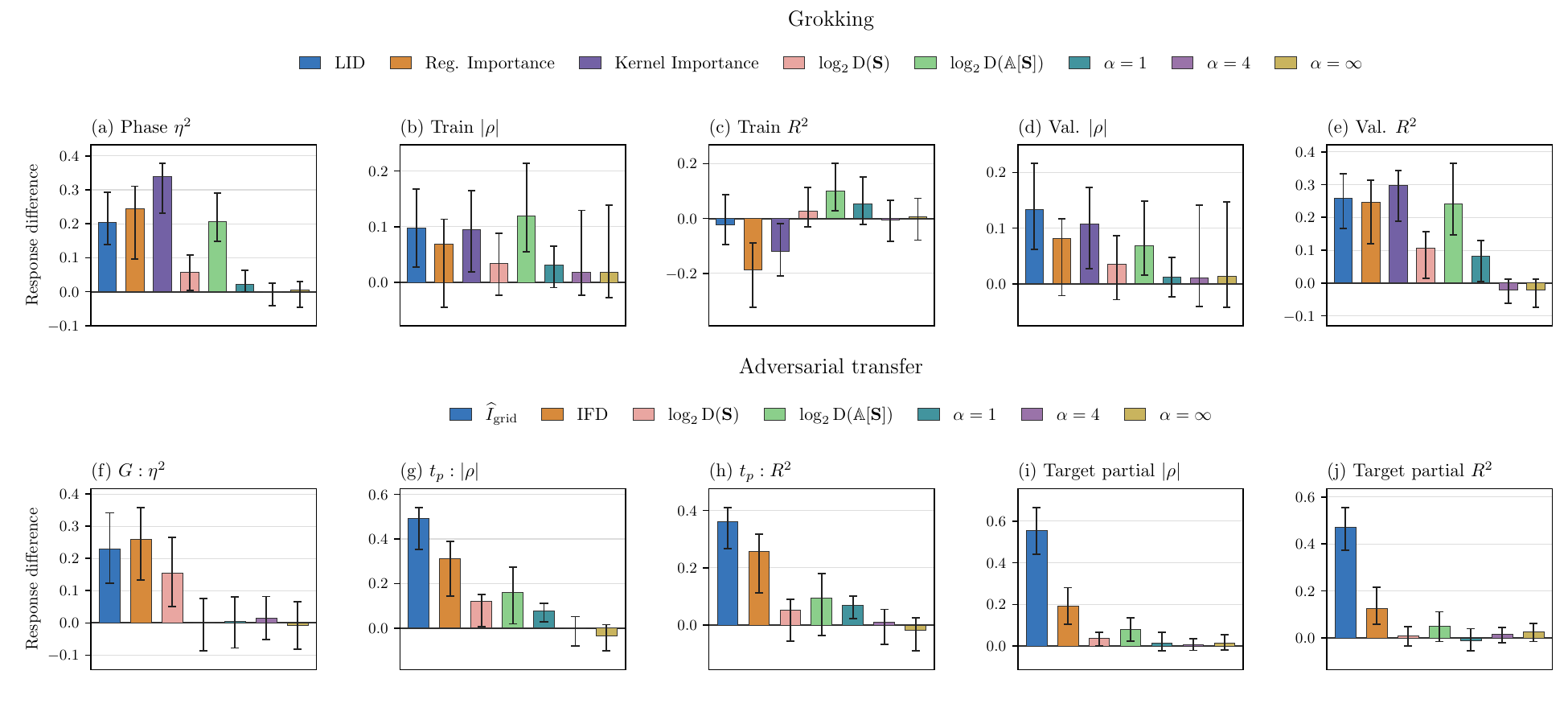}
    \caption{Paired differences in mean property responses, computed as
    order-$2$ $\mathbb V_{\mathbb A}(\tS)$ minus each reference. Error bars show
    95\% bootstrap percentile intervals; positive differences favor $\mathbb V_{\mathbb A}(\tS)$.
    The top row shows grokking and the bottom row adversarial transfer.
    Each row has its own reference legend. Grokking includes ExPLAIND
    regularization and kernel importance. Adversarial comparisons also
    include intermediate feature displacement (IFD).
    $\mathbb V_{\mathbb A}(\tS)$ improves several responses
    over the reference measures and Shannon entropy; paired intervals
    against orders 4 and $\infty$ include zero for every property.}
    \label{fig:paired_response_differences}
\end{figure}

Using the protocols in Appendices~\ref{app:grokking_details}
and~\ref{app:exp_details}, Figure~\ref{fig:paired_response_differences} compares order-$2$ $\mathbb V_{\mathbb A}(\tS)$ with the reference measures and alternative R\'enyi orders.
For each property, we subtract the reference response from the $\mathbb V_{\mathbb A}(\tS)$
response within each shared bootstrap replicate, then form the interval
from the resulting mean differences. Each comparison follows the
observation sets, group weights, and repeated site selection specified in
the corresponding experimental protocol, with image partitions defined in
Appendix~\ref{app:adv_image_holdout}.
The intervals are individual 95\% bootstrap percentile
intervals without adjustment for multiple comparisons.

\paragraph{Interpretation of the resampling intervals.}
The analysis challenges each comparison across configuration resampling,
random partition assignment, and the resulting site-selection variation.
They are not standard bootstrap confidence intervals for the repeated-partition average. However, retaining these sources of variation provides a more demanding robustness assessment than conditioning on a fixed partition. For a fixed dataset,
a single random partition and repeated partition averaging have the same
expectation over partitions, but different variability; configuration
resampling can also shift the mean relative to the original point estimate.
The reported intervals summarize the central 95\% of the resampled
single-partition responses or paired differences.
A paired interval entirely above zero supports a robust advantage
under this configuration-and-partition resampling protocol.

Alternative R\'enyi orders are defined in
Appendix~\ref{app:renyi_order_comparison}.

\paragraph{Gains over prior analysis tools.}
For grokking, Figure~\ref{fig:paired_response_differences} shows entirely
positive paired intervals against mean-local TwoNN LID for phase,
training rank, and both validation responses; the training $R^2$
interval includes zero. Although training $R^2$ favors both importance
measures, $\mathbb V_{\mathbb A}(\tS)$ has higher mean responses for the
other four properties, with entirely positive intervals against Kernel
Importance. Against Reg. Importance, the phase and validation $R^2$
intervals are entirely positive, while the two rank-response intervals
include zero. These comparisons support the sensitivity of
$\mathbb V_{\mathbb A}(\tS)$ to generalization progress.

For adversarial transfer, all five mean-response differences against
each of $\widehat I_{\text{grid}}$ and IFD have entirely positive paired
intervals (Table~\ref{tab:paired_response_ci_counts}). Together, LID and
$\widehat I_{\text{grid}}$ account for nine positive intervals across ten
properties. Although some direction-specific comparisons with IFD
include zero, the mean advantages support attribution organization as
a stronger indicator of the studied properties than feature-displacement
magnitude alone.

\paragraph{Gains from the formulation and relative measurement.}
The component comparisons distinguish the benefit of recovering microscopic
contributions from that of measuring their convergence under aggregation.
For $\log_2\mathrm D(\tS)-\log_2\mathrm D(\mathbb A[\tS])$,
four paired response intervals are positive: grokking phase and validation
$R^2$, adversarial injection-position $R^2$, and target rank response.
Although the generator-identity comparison favors the output-side summary,
these gains support the value of the pre-aggregation field recovered by
the proposed formulation and computation.
$\mathbb V_{\mathbb A}(\tS)$ further improves on $\log_2\mathrm D(\tS)$:
all ten mean differences are positive, with intervals entirely above zero
for grokking phase and validation $R^2$, generator identity, and
injection-position rank response. Relative to the output-side summary,
$\mathbb V_{\mathbb A}(\tS)$ has seven positive intervals and no negative
intervals. Thus, the paired comparisons support both access to microscopic
attribution organization and the additional benefit of measuring it
relative to the aggregation output.

Table~\ref{tab:paired_response_ci_counts} classifies intervals using
unrounded endpoints: positive and negative intervals lie entirely above
and below zero, respectively. Intervals including zero are further
separated by the sign of the unrounded difference between the reported
mean-response point estimates. These two columns distinguish the
direction of the average difference without implying an entirely
positive or negative interval. Component and R\'enyi-order comparisons
each cover ten responses. LID, Reg. Importance, and Kernel Importance
each cover five grokking responses; the
interaction and IFD references each cover five adversarial responses. Each
parameter comparison covers the two target-response statistics.
\begin{table}[!htb]
\centering
\scriptsize
\setlength{\tabcolsep}{5pt}
\renewcommand{\arraystretch}{1.15}
\caption{Counts of paired 95\% resampling intervals by sign. $\mathbb V_{\mathbb A}(\tS)$ has positive intervals for all five adversarial responses against each of the interaction and feature-displacement references. Within Includes zero, Mean denotes the unrounded difference between the reported mean-response point estimates, rather than the bootstrap mean. The nonzero Negative entries, from top to bottom, correspond to adversarial generator identity $G$ ($\eta^2$) (row 3); grokking training accuracy ($R^2$) (row 5); grokking training accuracy ($R^2$) (row 6); adversarial injection position $t_p$ ($R^2$) (row 14); adversarial generator identity $G$ ($\eta^2$) (row 15); adversarial generator identity $G$ ($\eta^2$) (row 16). Rows count data rows only.}
\label{tab:paired_response_ci_counts}
\begin{tabular}{lrrrrr}
\toprule
Paired difference & Positive & \multicolumn{2}{c}{Includes zero} & Negative & Total \\
\cmidrule(lr){3-4}
 & & Mean $>0$ & Mean $<0$ & & \\
\midrule
$\mathbb V_{\mathbb A}(\tS)-\log_2\mathrm D(\tS)$ & 4 & 6 & 0 & 0 & 10 \\
$\mathbb V_{\mathbb A}(\tS)-\log_2\mathrm D(\mathbb A[\tS])$ & 7 & 3 & 0 & 0 & 10 \\
$\log_2\mathrm D(\tS)-\log_2\mathrm D(\mathbb A[\tS])$ & 4 & 5 & 0 & 1 & 10 \\
\midrule
$\mathbb V_{\mathbb A}(\tS)$ minus LID & 4 & 0 & 1 & 0 & 5 \\
$\mathbb V_{\mathbb A}(\tS)$ minus Reg. Importance & 2 & 2 & 0 & 1 & 5 \\
$\mathbb V_{\mathbb A}(\tS)$ minus Kernel Importance & 4 & 0 & 0 & 1 & 5 \\
$\mathbb V_{\mathbb A}(\tS)-\widehat I_{\mathrm{grid}}$ & 5 & 0 & 0 & 0 & 5 \\
$\mathbb V_{\mathbb A}(\tS)$ minus IFD & 5 & 0 & 0 & 0 & 5 \\
\midrule
$\alpha=2$ minus $\alpha=1$ (Shannon) & 4 & 5 & 1 & 0 & 10 \\
$\alpha=2$ minus $\alpha=4$ & 0 & 6 & 4 & 0 & 10 \\
$\alpha=2$ minus $\alpha=\infty$ & 0 & 6 & 4 & 0 & 10 \\
\midrule
$\mathbb V_{\mathbb A}(\tS)-t_p$ & 2 & 0 & 0 & 0 & 2 \\
$\mathbb V_{\mathbb A}(\tS)-\beta$ & 2 & 0 & 0 & 0 & 2 \\
\midrule
$\mathbb V_{\mathbb A}(\tS)-\mathbb V_{\mathbb A}^{L_1}$ & 3 & 4 & 2 & 1 & 10 \\
$\mathbb V_{\mathbb A}(\tS)-\mathbb V_{\mathbb A}^{L_2}$ & 5 & 2 & 2 & 1 & 10 \\
$\mathbb V_{\mathbb A}^{L_1}-\mathbb V_{\mathbb A}^{L_2}$ & 5 & 2 & 2 & 1 & 10 \\
\bottomrule
\end{tabular}
\end{table}

Table~\ref{tab:adv_parameter_paired} compares $\mathbb V_{\mathbb A}(\tS)$ with injection
position and momentum as scalar measures under the same source control.
The four paired intervals are positive, indicating stronger mean transfer
responses than either individual parameter.
\begin{table}[htb]
\centering
\small
\caption{Paired mean response differences between $\mathbb V_{\mathbb A}(\tS)$ and individual generation parameters. All four intervals are positive.}
\label{tab:adv_parameter_paired}
\begin{tabular}{lcc}
\toprule
Reference & Partial $|\rho|$ difference & Partial $R^2$ difference \\
\midrule
$t_p$ & +0.102 [+0.052, +0.170] & +0.135 [+0.054, +0.225] \\
$\beta$ & +0.798 [+0.565, +0.848] & +0.617 [+0.507, +0.677] \\
\bottomrule
\end{tabular}
\end{table}

\subsection{R\'enyi Orders and Vergence Components}
\label{app:renyi_order_comparison}
Table~\ref{tab:renyi_responses} compares
orders $\alpha\in\{1,2,4,\infty\}$ on the same observations and candidate sites.
Each local entropy is computed from normalized absolute attribution mass,
and the local pre-aggregation minus post-aggregation entropy is reduced
with the same weights from Eq.~\ref{eq:impl_post_l1_reduction} for every order. Both experiments use
their full main-experiment observation sets. Each order selects its own
site for each property and statistic under the main held-out protocol.

\begin{table}[!htb]
\centering
\scriptsize
\setlength{\tabcolsep}{1pt}
\renewcommand{\arraystretch}{1.2}
\caption{Grokking and adversarial responses across R\'enyi orders and norm-based components. Order $\alpha=2$ gives $\mathbb V_{\mathbb A}(\tS)$; the last two rows give $\mathbb V_{\mathbb A}^{L_1}$ and $\mathbb V_{\mathbb A}^{L_2}$ from Eq.~\ref{eq:vergence_component_response_decomposition}. Entries give mean responses and 95\% resampling intervals. Bold marks the largest displayed mean within each column.}
\label{tab:renyi_responses}
\begin{tabular}{lcccccccccc}
\toprule
Measure & \multicolumn{5}{c}{Grokking} & \multicolumn{5}{c}{Adversarial transfer} \\
\cmidrule(lr){2-6}\cmidrule(lr){7-11}
 & Phase type & \multicolumn{2}{c}{Train acc.} & \multicolumn{2}{c}{Val. acc.} & \multicolumn{3}{c}{Generation config.} & \multicolumn{2}{c}{Target response} \\
 & $\eta^2$ & $|\rho|$ & $R^2$ & $|\rho|$ & $R^2$ & $\eta_G^2$ & $|\rho|_{t_p}$ & $R^2_{t_p}$ & Partial $|\rho|$ & Partial $R^2$ \\
\midrule
$\alpha=1$ & \shortstack{0.797\\{\fontsize{6}{7}\selectfont [0.738,0.844]}} & \shortstack{0.781\\{\fontsize{6}{7}\selectfont [0.743,0.817]}} & \shortstack{0.351\\{\fontsize{6}{7}\selectfont [0.273,0.448]}} & \shortstack{0.815\\{\fontsize{6}{7}\selectfont [0.772,0.856]}} & \shortstack{0.687\\{\fontsize{6}{7}\selectfont [0.634,0.785]}} & \shortstack{0.640\\{\fontsize{6}{7}\selectfont [0.570,0.719]}} & \shortstack{0.634\\{\fontsize{6}{7}\selectfont [0.521,0.713]}} & \shortstack{0.349\\{\fontsize{6}{7}\selectfont [0.248,0.441]}} & \shortstack{0.837\\{\fontsize{6}{7}\selectfont [0.751,0.879]}} & \shortstack{\textbf{0.633}\\{\fontsize{6}{7}\selectfont [0.538,0.705]}} \\[3pt]
$\alpha=2$ ($\mathbb V_{\mathbb A}$) & \shortstack{0.819\\{\fontsize{6}{7}\selectfont [0.777,0.864]}} & \shortstack{\textbf{0.812}\\{\fontsize{6}{7}\selectfont [0.766,0.845]}} & \shortstack{0.404\\{\fontsize{6}{7}\selectfont [0.348,0.492]}} & \shortstack{\textbf{0.826}\\{\fontsize{6}{7}\selectfont [0.795,0.868]}} & \shortstack{0.769\\{\fontsize{6}{7}\selectfont [0.718,0.835]}} & \shortstack{0.645\\{\fontsize{6}{7}\selectfont [0.560,0.735]}} & \shortstack{0.711\\{\fontsize{6}{7}\selectfont [0.593,0.774]}} & \shortstack{0.420\\{\fontsize{6}{7}\selectfont [0.312,0.503]}} & \shortstack{\textbf{0.853}\\{\fontsize{6}{7}\selectfont [0.784,0.884]}} & \shortstack{0.622\\{\fontsize{6}{7}\selectfont [0.539,0.687]}} \\[3pt]
$\alpha=4$ & \shortstack{\textbf{0.822}\\{\fontsize{6}{7}\selectfont [0.780,0.868]}} & \shortstack{0.795\\{\fontsize{6}{7}\selectfont [0.679,0.843]}} & \shortstack{0.410\\{\fontsize{6}{7}\selectfont [0.371,0.524]}} & \shortstack{0.816\\{\fontsize{6}{7}\selectfont [0.686,0.874]}} & \shortstack{0.790\\{\fontsize{6}{7}\selectfont [0.742,0.855]}} & \shortstack{0.630\\{\fontsize{6}{7}\selectfont [0.556,0.732]}} & \shortstack{0.713\\{\fontsize{6}{7}\selectfont [0.622,0.773]}} & \shortstack{0.408\\{\fontsize{6}{7}\selectfont [0.324,0.509]}} & \shortstack{0.844\\{\fontsize{6}{7}\selectfont [0.773,0.878]}} & \shortstack{0.605\\{\fontsize{6}{7}\selectfont [0.528,0.667]}} \\[3pt]
$\alpha=\infty$ & \shortstack{0.815\\{\fontsize{6}{7}\selectfont [0.783,0.868]}} & \shortstack{0.795\\{\fontsize{6}{7}\selectfont [0.672,0.844]}} & \shortstack{0.398\\{\fontsize{6}{7}\selectfont [0.363,0.511]}} & \shortstack{0.813\\{\fontsize{6}{7}\selectfont [0.678,0.875]}} & \shortstack{\textbf{0.791}\\{\fontsize{6}{7}\selectfont [0.749,0.860]}} & \shortstack{0.652\\{\fontsize{6}{7}\selectfont [0.586,0.749]}} & \shortstack{\textbf{0.746}\\{\fontsize{6}{7}\selectfont [0.651,0.801]}} & \shortstack{0.437\\{\fontsize{6}{7}\selectfont [0.352,0.535]}} & \shortstack{0.837\\{\fontsize{6}{7}\selectfont [0.758,0.871]}} & \shortstack{0.596\\{\fontsize{6}{7}\selectfont [0.517,0.658]}} \\[3pt]
\midrule
$\mathbb V_{\mathbb A}^{L_1}$ & \shortstack{0.715\\{\fontsize{6}{7}\selectfont [0.674,0.789]}} & \shortstack{0.791\\{\fontsize{6}{7}\selectfont [0.752,0.825]}} & \shortstack{0.398\\{\fontsize{6}{7}\selectfont [0.335,0.491]}} & \shortstack{0.788\\{\fontsize{6}{7}\selectfont [0.733,0.845]}} & \shortstack{0.710\\{\fontsize{6}{7}\selectfont [0.641,0.797]}} & \shortstack{0.717\\{\fontsize{6}{7}\selectfont [0.658,0.785]}} & \shortstack{0.730\\{\fontsize{6}{7}\selectfont [0.610,0.834]}} & \shortstack{\textbf{0.555}\\{\fontsize{6}{7}\selectfont [0.425,0.675]}} & \shortstack{0.798\\{\fontsize{6}{7}\selectfont [0.724,0.839]}} & \shortstack{0.495\\{\fontsize{6}{7}\selectfont [0.390,0.579]}} \\[3pt]
$\mathbb V_{\mathbb A}^{L_2}$ & \shortstack{0.519\\{\fontsize{6}{7}\selectfont [0.447,0.577]}} & \shortstack{0.564\\{\fontsize{6}{7}\selectfont [0.473,0.646]}} & \shortstack{\textbf{0.479}\\{\fontsize{6}{7}\selectfont [0.448,0.534]}} & \shortstack{0.551\\{\fontsize{6}{7}\selectfont [0.477,0.650]}} & \shortstack{0.335\\{\fontsize{6}{7}\selectfont [0.254,0.430]}} & \shortstack{\textbf{0.779}\\{\fontsize{6}{7}\selectfont [0.745,0.830]}} & \shortstack{0.661\\{\fontsize{6}{7}\selectfont [0.577,0.722]}} & \shortstack{0.432\\{\fontsize{6}{7}\selectfont [0.359,0.499]}} & \shortstack{0.760\\{\fontsize{6}{7}\selectfont [0.687,0.805]}} & \shortstack{0.573\\{\fontsize{6}{7}\selectfont [0.495,0.676]}} \\[3pt]
\bottomrule
\end{tabular}
\end{table}

The measurements constructed with $\alpha=4$ and $\alpha=\infty$ yield
property responses close to those of $\mathbb V_{\mathbb A}(\tS)$ at
$\alpha=2$. Although the higher orders have larger point responses for
some properties, their paired intervals against order 2 include zero
for all ten properties (Table~\ref{tab:paired_response_ci_counts}).
With comparable empirical responses, we adopt $\alpha=2$ for its established
foundation as an effective count and its connection to sparsity, together
with a direct collision-probability interpretation and moment-based
computation~\citep{Renyi1961,laakso1979effective,hoyer2004non}.
Relative to Shannon entropy, order 2 has positive paired difference
intervals for grokking phase, validation $R^2$, and both adversarial
injection-position responses.
Shannon-based responses may be more sensitive to numerous non-negligible
background contributions in the microscopic field. If these contributions
carry limited information about the property, they can weaken the response
of the resulting summary. Order 2 gives greater weight to dominant
contributions, providing a possible explanation for its stronger responses.

\paragraph{Norm-based components.}
The norm identities in the proof of
Theorem~\ref{thm:coordinate_positioning_entropy_identity}
also motivate a decomposition of Vergence. For a local field with
$\mathbb A[\tS]\ne0$,
\begin{equation}
\label{eq:vergence_component_response_decomposition}
\begin{aligned}
\mathbb V_{\mathbb A}^{L_p}(\tS)&=-2\log_2\frac{\|\mathbb A[\tS]\|_p}{\|\tS\|_p},\qquad p\in\{1,2\},\\[5pt]
\mathbb V_{\mathbb A}(\tS)&=\mathbb V_{\mathbb A}^{L_1}(\tS)-\mathbb V_{\mathbb A}^{L_2}(\tS).
\end{aligned}
\end{equation}
The $L_1$ component measures the relative absolute-mass loss caused by
sign cancellation. For nonnegative fields it vanishes, and
$-\mathbb V_{\mathbb A}^{L_2}(\tS)=H_2(Y,Z)-H_2(Y)$ gives the conditional
R\'enyi entropy difference. For signed fields, the $L_2$ component also
depends on cancellation through the aggregated squared norm.
We apply the same local weighting
and sample averaging to both components and select their sites independently.

Both components respond to the studied properties
(Table~\ref{tab:renyi_responses}). Although $\mathbb V_{\mathbb A}^{L_2}$ gives a stronger
generator-identity response and $\mathbb V_{\mathbb A}^{L_1}$ a stronger injection-position
$R^2$, the complete $\mathbb V_{\mathbb A}(\tS)$ has larger mean responses
than the respective components for 8/10 and 7/10 properties.
Its paired differences have 5 positive and 1 negative interval against
$\mathbb V_{\mathbb A}^{L_2}$, and 3 positive and 1 negative interval against
$\mathbb V_{\mathbb A}^{L_1}$ (Table~\ref{tab:paired_response_ci_counts}).
In particular, both target-transfer intervals against $\mathbb V_{\mathbb A}^{L_1}$
are positive. These results support the combined measurement for tracking
behavioral properties and motivate further study of how cancellation
and attribution geometry jointly shape these responses.
\rev{
\begin{table}[!htb]
\centering
\fontsize{8}{9.5}\selectfont
\setlength{\tabcolsep}{2pt}
\renewcommand{\arraystretch}{1.18}
\caption{\rev{Baseline and objective comparisons across grokking tasks on matched checkpoints of retrained models. All settings evaluate $\mathbb V_{\mathbb A}$ using 256 fixed training queries and 16 integration intervals, where $p$ denotes the correct-class probability, and Zero and Training mean denote the zero-operand and training-mean operand baselines, respectively. Within each task, $\Delta R^2$ reports the paired difference in validation $R^2$ relative to the zero-baseline log-odds setting, and the final block averages equally across the four tasks.}}
\label{tab:grokking_attribution_choices_full}
\resizebox{\linewidth}{!}{%
\begin{tabular}{@{}llcccccc@{}}
\toprule
Baseline & Objective & \shortstack{Phase type\\$\eta^2$} & \shortstack{Train Acc.\\$|\rho|$} & \shortstack{Train Acc.\\$R^2$} & \shortstack{Val. Acc.\\$|\rho|$} & \shortstack{Val. Acc.\\$R^2$} & \shortstack{Val. Acc.\\$\Delta R^2$} \\
\midrule
\multicolumn{8}{l}{\textbf{Add P97}} \\[3pt]
Zero & $\log\frac{p}{1-p}$ & \shortstack{0.748\\{[0.620, 0.866]}} & \shortstack{0.614\\{[0.447, 0.764]}} & \shortstack{0.405\\{[0.312, 0.534]}} & \shortstack{0.817\\{[0.725, 0.924]}} & \shortstack{0.705\\{[0.551, 0.875]}} & --- \\[3pt]
Training mean & $\log\frac{p}{1-p}$ & \shortstack{0.610\\{[0.529, 0.833]}} & \shortstack{0.620\\{[0.455, 0.770]}} & \shortstack{0.342\\{[0.265, 0.560]}} & \shortstack{0.710\\{[0.581, 0.917]}} & \shortstack{0.548\\{[0.351, 0.826]}} & \shortstack{-0.157\\{[-0.278, +0.006]}} \\[3pt]
Zero & $\log p$ & \shortstack{0.709\\{[0.594, 0.836]}} & \shortstack{0.611\\{[0.435, 0.770]}} & \shortstack{0.387\\{[0.320, 0.572]}} & \shortstack{0.803\\{[0.669, 0.889]}} & \shortstack{0.676\\{[0.439, 0.830]}} & \shortstack{-0.028\\{[-0.115, -0.001]}} \\[3pt]
\multicolumn{8}{l}{\textbf{S5 Product}} \\[3pt]
Zero & $\log\frac{p}{1-p}$ & \shortstack{0.914\\{[0.859, 0.950]}} & \shortstack{0.526\\{[0.446, 0.644]}} & \shortstack{0.329\\{[0.201, 0.514]}} & \shortstack{0.823\\{[0.524, 0.859]}} & \shortstack{0.885\\{[0.840, 0.928]}} & --- \\[3pt]
Training mean & $\log\frac{p}{1-p}$ & \shortstack{0.918\\{[0.862, 0.948]}} & \shortstack{0.558\\{[0.316, 0.696]}} & \shortstack{0.200\\{[0.058, 0.448]}} & \shortstack{0.802\\{[0.297, 0.883]}} & \shortstack{0.900\\{[0.855, 0.934]}} & \shortstack{+0.015\\{[-0.003, +0.035]}} \\[3pt]
Zero & $\log p$ & \shortstack{0.885\\{[0.799, 0.936]}} & \shortstack{0.628\\{[0.526, 0.728]}} & \shortstack{0.248\\{[0.074, 0.386]}} & \shortstack{0.848\\{[0.816, 0.877]}} & \shortstack{0.890\\{[0.813, 0.935]}} & \shortstack{+0.005\\{[-0.043, +0.037]}} \\[3pt]
\multicolumn{8}{l}{\textbf{S5 Conjugation}} \\[3pt]
Zero & $\log\frac{p}{1-p}$ & \shortstack{0.707\\{[0.595, 0.855]}} & \shortstack{0.705\\{[0.640, 0.790]}} & \shortstack{0.160\\{[0.090, 0.276]}} & \shortstack{0.826\\{[0.636, 0.915]}} & \shortstack{0.693\\{[0.514, 0.780]}} & --- \\[3pt]
Training mean & $\log\frac{p}{1-p}$ & \shortstack{0.701\\{[0.576, 0.855]}} & \shortstack{0.699\\{[0.631, 0.785]}} & \shortstack{0.216\\{[0.124, 0.287]}} & \shortstack{0.815\\{[0.612, 0.909]}} & \shortstack{0.669\\{[0.462, 0.764]}} & \shortstack{-0.025\\{[-0.074, +0.003]}} \\[3pt]
Zero & $\log p$ & \shortstack{0.784\\{[0.722, 0.864]}} & \shortstack{0.728\\{[0.581, 0.798]}} & \shortstack{0.171\\{[0.099, 0.268]}} & \shortstack{0.827\\{[0.682, 0.909]}} & \shortstack{0.825\\{[0.783, 0.885]}} & \shortstack{+0.132\\{[+0.077, +0.328]}} \\[3pt]
\multicolumn{8}{l}{\textbf{S5 Sandwich}} \\[3pt]
Zero & $\log\frac{p}{1-p}$ & \shortstack{0.897\\{[0.872, 0.924]}} & \shortstack{0.741\\{[0.681, 0.805]}} & \shortstack{0.258\\{[0.186, 0.312]}} & \shortstack{0.892\\{[0.863, 0.921]}} & \shortstack{0.847\\{[0.805, 0.886]}} & --- \\[3pt]
Training mean & $\log\frac{p}{1-p}$ & \shortstack{0.883\\{[0.851, 0.918]}} & \shortstack{0.723\\{[0.662, 0.796]}} & \shortstack{0.277\\{[0.177, 0.333]}} & \shortstack{0.882\\{[0.850, 0.909]}} & \shortstack{0.820\\{[0.776, 0.869]}} & \shortstack{-0.026\\{[-0.036, -0.014]}} \\[3pt]
Zero & $\log p$ & \shortstack{0.874\\{[0.836, 0.908]}} & \shortstack{0.755\\{[0.696, 0.819]}} & \shortstack{0.306\\{[0.232, 0.384]}} & \shortstack{0.808\\{[0.582, 0.849]}} & \shortstack{0.868\\{[0.832, 0.901]}} & \shortstack{+0.021\\{[-0.021, +0.065]}} \\[3pt]
\multicolumn{8}{l}{\textbf{Four-task mean}} \\[3pt]
Zero & $\log\frac{p}{1-p}$ & \shortstack{0.816\\{[0.777, 0.873]}} & \shortstack{0.647\\{[0.599, 0.700]}} & \shortstack{0.288\\{[0.242, 0.361]}} & \shortstack{0.840\\{[0.768, 0.882]}} & \shortstack{0.782\\{[0.729, 0.839]}} & --- \\[3pt]
Training mean & $\log\frac{p}{1-p}$ & \shortstack{0.778\\{[0.750, 0.856]}} & \shortstack{0.650\\{[0.573, 0.712]}} & \shortstack{0.259\\{[0.203, 0.340]}} & \shortstack{0.802\\{[0.677, 0.880]}} & \shortstack{0.734\\{[0.670, 0.813]}} & \shortstack{-0.048\\{[-0.085, -0.006]}} \\[3pt]
Zero & $\log p$ & \shortstack{0.813\\{[0.781, 0.859]}} & \shortstack{0.680\\{[0.619, 0.734]}} & \shortstack{0.278\\{[0.238, 0.356]}} & \shortstack{0.822\\{[0.757, 0.856]}} & \shortstack{0.815\\{[0.755, 0.860]}} & \shortstack{+0.032\\{[+0.001, +0.078]}} \\[3pt]
\bottomrule
\end{tabular}
}
\end{table}

\subsection{Attribution Choices and Measurement Robustness}
\label{app:configuration_ranking_similarity}

We examine whether the measurement and its responses to behavioral
properties depend on the choice of attribution baseline, target, and path.
All settings are evaluated on matched observations, which allows paired
comparisons.

\subsubsection{Grokking Baselines and Objectives}
\label{app:grokking_attribution_choices}
We retrain the four tasks under the same five training configurations and five
seeds, measuring all eight sites on matched model checkpoints with
256 fixed training queries and 16 integration intervals. The default setting
uses zero operand inputs as the baseline and correct-class log odds as
the objective. The two alternatives change one component at a time.
The baseline comparison replaces zero operand inputs with their mean
over a fixed set of 256 training operand pairs, retaining log odds.
The objective comparison replaces log odds with correct-class log
probability, retaining the zero baseline. Writing $p$ for the correct-class
probability, the objectives are $\log[p/(1-p)]$ and $\log p$.
Operator tokens, the final ``$=$'' token, positional embeddings, and the query's correct class remain fixed.

Table~\ref{tab:grokking_attribution_choices_full} separates Baseline and
Objective and reports each of the four tasks before their equal-weight mean.
The five behavioral responses are phase-type $\eta^2$, training-accuracy
$|\rho|$ and $R^2$, and validation-accuracy $|\rho|$ and $R^2$.
Paired validation-$R^2$ differences are evaluated relative to the default setting
within each task. Each setting and response statistic selects its site independently
using two of the five seeds and evaluates it on the remaining three; results
average over all $\binom{5}{2}=10$ such seed partitions. Each bootstrap iteration uses one shared partition
across settings.

Across individual tasks, switching attribution baselines and objectives
generally produces small differences in validation $R^2$, with only S5 Conjugation
under log probability showing a moderate increase ($\Delta R^2 = +0.132\;[+0.077, +0.328]$).
Overall, response shifts on the four-task average remain minimal.

\subsubsection{Adversarial Targets and Paths}
\label{app:adversarial_attribution_choices}

We recompute the native measurements for ViT-B/32 and ConvNeXt-Large
sources over the 120 adversarial attack configurations (formed by the factorial
combination of 3 diffusion generators, 4 perturbation budgets $\epsilon$,
2 momenta $\beta$, and 5 injection timesteps $t_p$) across 100 evaluation
images per configuration, with ViT-L/14 included among the targets. For every pair,
the two paths share the exact clean and adversarial endpoints. We compare
the generator-trajectory path with direct straight interpolation,
using the same model, preprocessing, and local-to-module reduction.
The generative path uses ten integration intervals in each of its ten
segments, while the straight path uses 32 intervals.
The three objectives are feature displacement,
$\|f_S(x_0)-f_S(x)\|_2$, correct-class similarity,
$e_{y^\star}^{\top}\hat f_S(x)$, and a fixed random linear projection objective,
$u^{\top}\hat f_S(x)$. The latter two use normalized image embeddings.
Each source's unit random vector is sampled with seed 0 and shared across
all its configurations and paths.

\begin{table}[!htb]
\centering
\caption{\rev{Source-controlled transfer responses and fixed-endpoint path comparisons by direction and attribution objective. The final two columns report paired straight-minus-generative differences. Sites are selected independently for each path using shared image cross-fitting over 120 configurations. Brackets give individual 95\% intervals from 10,000 shared configuration bootstrap iterations. The final block averages the four directions equally.}}
\label{tab:adversarial_absolute_transfer}
\label{tab:adversarial_fixed_endpoint_paths}
\fontsize{8}{9.5}\selectfont
\setlength{\tabcolsep}{2pt}
\renewcommand{\arraystretch}{1.2}
\resizebox{\linewidth}{!}{%
\begin{tabular}{@{}lcccccc@{}}
\toprule
\multirow{2}{*}{Objective} & \multicolumn{2}{c}{Partial $|\rho|$} & \multicolumn{2}{c}{Partial $R^2$} & \multicolumn{2}{c}{Straight $-$ Generative} \\
\cmidrule(lr){2-3}\cmidrule(lr){4-5}\cmidrule(l){6-7}
 & Generative & Straight & Generative & Straight & $\Delta|\rho|$ & $\Delta R^2$ \\
\midrule
\multicolumn{7}{l}{\textbf{ViT-B $\to$ ViT-L}} \\[3pt]
$\|f_S(x_0)-f_S(x)\|_2$ & \shortstack{0.758\\{[0.629, 0.846]}} & \shortstack{0.783\\{[0.646, 0.861]}} & \shortstack{0.542\\{[0.366, 0.648]}} & \shortstack{0.572\\{[0.416, 0.667]}} & \shortstack{+0.025\\{[-0.020, +0.100]}} & \shortstack{+0.029\\{[-0.006, +0.121]}} \\[3pt]
$e_{y^\star}^{\top}\hat f_S(x)$ & \shortstack{0.734\\{[0.598, 0.825]}} & \shortstack{0.737\\{[0.609, 0.825]}} & \shortstack{0.483\\{[0.337, 0.599]}} & \shortstack{0.518\\{[0.359, 0.625]}} & \shortstack{+0.002\\{[-0.044, +0.048]}} & \shortstack{+0.035\\{[-0.011, +0.109]}} \\[3pt]
$u^{\top}\hat f_S(x)$ & \shortstack{0.747\\{[0.604, 0.829]}} & \shortstack{0.747\\{[0.613, 0.826]}} & \shortstack{0.474\\{[0.334, 0.593]}} & \shortstack{0.499\\{[0.357, 0.607]}} & \shortstack{-0.00009\\{[-0.043, +0.041]}} & \shortstack{+0.025\\{[-0.013, +0.091]}} \\[3pt]
\multicolumn{7}{l}{\textbf{ViT-B $\to$ ConvNeXt}} \\[3pt]
$\|f_S(x_0)-f_S(x)\|_2$ & \shortstack{0.831\\{[0.685, 0.896]}} & \shortstack{0.824\\{[0.666, 0.891]}} & \shortstack{0.549\\{[0.395, 0.656]}} & \shortstack{0.534\\{[0.385, 0.647]}} & \shortstack{-0.006\\{[-0.065, +0.076]}} & \shortstack{-0.015\\{[-0.061, +0.047]}} \\[3pt]
$e_{y^\star}^{\top}\hat f_S(x)$ & \shortstack{0.803\\{[0.658, 0.876]}} & \shortstack{0.790\\{[0.651, 0.868]}} & \shortstack{0.537\\{[0.379, 0.644]}} & \shortstack{0.537\\{[0.379, 0.647]}} & \shortstack{-0.013\\{[-0.069, +0.022]}} & \shortstack{-0.00046\\{[-0.049, +0.052]}} \\[3pt]
$u^{\top}\hat f_S(x)$ & \shortstack{0.834\\{[0.677, 0.893]}} & \shortstack{0.821\\{[0.672, 0.886]}} & \shortstack{0.550\\{[0.394, 0.652]}} & \shortstack{0.553\\{[0.398, 0.653]}} & \shortstack{-0.013\\{[-0.081, +0.020]}} & \shortstack{+0.003\\{[-0.025, +0.055]}} \\[3pt]
\multicolumn{7}{l}{\textbf{ConvNeXt $\to$ ViT-B}} \\[3pt]
$\|f_S(x_0)-f_S(x)\|_2$ & \shortstack{0.964\\{[0.931, 0.973]}} & \shortstack{0.941\\{[0.875, 0.962]}} & \shortstack{0.741\\{[0.638, 0.805]}} & \shortstack{0.753\\{[0.629, 0.810]}} & \shortstack{-0.023\\{[-0.065, -0.00009]}} & \shortstack{+0.012\\{[-0.067, +0.071]}} \\[3pt]
$e_{y^\star}^{\top}\hat f_S(x)$ & \shortstack{0.961\\{[0.929, 0.971]}} & \shortstack{0.946\\{[0.874, 0.960]}} & \shortstack{0.726\\{[0.626, 0.794]}} & \shortstack{0.748\\{[0.641, 0.807]}} & \shortstack{-0.015\\{[-0.068, +0.002]}} & \shortstack{+0.021\\{[-0.052, +0.078]}} \\[3pt]
$u^{\top}\hat f_S(x)$ & \shortstack{0.955\\{[0.922, 0.966]}} & \shortstack{0.939\\{[0.847, 0.954]}} & \shortstack{0.700\\{[0.586, 0.771]}} & \shortstack{0.723\\{[0.613, 0.783]}} & \shortstack{-0.016\\{[-0.087, +0.002]}} & \shortstack{+0.023\\{[-0.042, +0.090]}} \\[3pt]
\multicolumn{7}{l}{\textbf{ConvNeXt $\to$ ViT-L}} \\[3pt]
$\|f_S(x_0)-f_S(x)\|_2$ & \shortstack{0.940\\{[0.895, 0.958]}} & \shortstack{0.927\\{[0.866, 0.950]}} & \shortstack{0.719\\{[0.618, 0.795]}} & \shortstack{0.765\\{[0.651, 0.820]}} & \shortstack{-0.013\\{[-0.051, +0.009]}} & \shortstack{+0.045\\{[-0.018, +0.092]}} \\[3pt]
$e_{y^\star}^{\top}\hat f_S(x)$ & \shortstack{0.938\\{[0.894, 0.957]}} & \shortstack{0.932\\{[0.869, 0.949]}} & \shortstack{0.714\\{[0.615, 0.790]}} & \shortstack{0.763\\{[0.663, 0.818]}} & \shortstack{-0.007\\{[-0.048, +0.011]}} & \shortstack{+0.049\\{[-0.004, +0.093]}} \\[3pt]
$u^{\top}\hat f_S(x)$ & \shortstack{0.933\\{[0.890, 0.953]}} & \shortstack{0.927\\{[0.853, 0.945]}} & \shortstack{0.680\\{[0.566, 0.760]}} & \shortstack{0.730\\{[0.630, 0.788]}} & \shortstack{-0.006\\{[-0.054, +0.010]}} & \shortstack{+0.050\\{[+0.012, +0.097]}} \\[3pt]
\multicolumn{7}{l}{\textbf{Four-direction mean}} \\[3pt]
$\|f_S(x_0)-f_S(x)\|_2$ & \shortstack{0.873\\{[0.805, 0.906]}} & \shortstack{0.869\\{[0.792, 0.904]}} & \shortstack{0.638\\{[0.544, 0.713]}} & \shortstack{0.656\\{[0.563, 0.727]}} & \shortstack{-0.004\\{[-0.032, +0.025]}} & \shortstack{+0.018\\{[-0.018, +0.055]}} \\[3pt]
$e_{y^\star}^{\top}\hat f_S(x)$ & \shortstack{0.859\\{[0.791, 0.893]}} & \shortstack{0.851\\{[0.783, 0.887]}} & \shortstack{0.615\\{[0.527, 0.690]}} & \shortstack{0.641\\{[0.555, 0.713]}} & \shortstack{-0.008\\{[-0.032, +0.011]}} & \shortstack{+0.026\\{[-0.008, +0.057]}} \\[3pt]
$u^{\top}\hat f_S(x)$ & \shortstack{0.867\\{[0.796, 0.898]}} & \shortstack{0.859\\{[0.785, 0.890]}} & \shortstack{0.601\\{[0.509, 0.678]}} & \shortstack{0.626\\{[0.540, 0.695]}} & \shortstack{-0.009\\{[-0.037, +0.009]}} & \shortstack{+0.025\\{[-0.002, +0.056]}} \\[3pt]
\bottomrule
\end{tabular}
}
\end{table}

\paragraph{Response comparison.} Table~\ref{tab:adversarial_absolute_transfer} reports the source-controlled
transfer responses and paired path differences for each direction and
their equal-weight mean. Sites are selected independently for each path.
Absolute responses and straight-minus-generative differences in partial
$|\rho|$ and partial $R^2$ are reported with bootstrap intervals.
The paired evaluations share class-balanced image partitions,
source-similarity controls, and configuration bootstrap resamples.
On the four-direction average, the straight-minus-generative differences
are small ($\Delta|\rho| \le 0.009$, $\Delta R^2 \le 0.026$).

\begin{table}[!htb]
\centering
\caption{\rev{Cross-path layer rankings and peak-response layers. Peaks coincide in 22 of 24 comparisons, comprising 10/12 for ViT-B and 12/12 for ConvNeXt. Rank $\rho$ is the Spearman correlation between the two paths' layerwise source-controlled response profiles. Peaks shows the layer number with maximized $\rho$. Bold peaks mark the two changed layer number, each of one layer.}}
\label{tab:adversarial_peak_response_layers}
\fontsize{8}{9.5}\selectfont
\setlength{\tabcolsep}{3pt}
\renewcommand{\arraystretch}{1.15}
\begin{tabular}{@{}lrrrrrr@{}}
\toprule
\multirow{2}{*}{Objective} & \multicolumn{3}{c}{Partial $|\rho|$ response} & \multicolumn{3}{c}{Partial $R^2$ response} \\
\cmidrule(lr){2-4}\cmidrule(l){5-7}
 & Rank $\rho$ & Generative peak & Straight peak & Rank $\rho$ & Generative peak & Straight peak \\
\midrule
\multicolumn{7}{l}{\textbf{ViT-B $\to$ ViT-L}} \\[3pt]
$\|f_S(x_0)-f_S(x)\|_2$ & 0.902 & 8 & 8 & 0.986 & 8 & 8 \\[3pt]
$e_{y^\star}^{\top}\hat f_S(x)$ & 0.951 & 10 & 10 & 0.965 & 8 & 8 \\[3pt]
$u^{\top}\hat f_S(x)$ & 0.958 & 11 & 11 & 0.937 & 8 & 8 \\[3pt]
\multicolumn{7}{l}{\textbf{ViT-B $\to$ ConvNeXt}} \\[3pt]
$\|f_S(x_0)-f_S(x)\|_2$ & 0.895 & \textbf{10} & \textbf{11} & 0.972 & 8 & 8 \\[3pt]
$e_{y^\star}^{\top}\hat f_S(x)$ & 0.972 & 10 & 10 & 0.986 & \textbf{9} & \textbf{8} \\[3pt]
$u^{\top}\hat f_S(x)$ & 0.965 & 10 & 10 & 0.993 & 8 & 8 \\[3pt]
\multicolumn{7}{l}{\textbf{ConvNeXt $\to$ ViT-B}} \\[3pt]
$\|f_S(x_0)-f_S(x)\|_2$ & 0.902 & 2 & 2 & 0.921 & 2 & 2 \\[3pt]
$e_{y^\star}^{\top}\hat f_S(x)$ & 0.897 & 2 & 2 & 0.918 & 2 & 2 \\[3pt]
$u^{\top}\hat f_S(x)$ & 0.786 & 2 & 2 & 0.876 & 2 & 2 \\[3pt]
\multicolumn{7}{l}{\textbf{ConvNeXt $\to$ ViT-L}} \\[3pt]
$\|f_S(x_0)-f_S(x)\|_2$ & 0.904 & 2 & 2 & 0.917 & 2 & 2 \\[3pt]
$e_{y^\star}^{\top}\hat f_S(x)$ & 0.909 & 2 & 2 & 0.931 & 2 & 2 \\[3pt]
$u^{\top}\hat f_S(x)$ & 0.730 & 2 & 2 & 0.873 & 2 & 2 \\[3pt]
\bottomrule
\end{tabular}
\end{table}

\paragraph{Peak layer comparison.} Table~\ref{tab:adversarial_peak_response_layers} compares cross-path
layer-response rankings and peak-response layers for all four directions,
three objectives, and two response statistics.

\paragraph{Results.} At the granular level of individual transfer directions (out of 24 direction--objective combinations),
only two comparisons yield 95\% paired intervals excluding zero. Specifically, for ConvNeXt $\to$ ViT-B
with feature displacement, the straight-minus-generative partial $|\rho|$ difference
is $-0.02255\;[-0.06516,-0.00009]$. For ConvNeXt $\to$ ViT-L
with the fixed random linear projection objective, the independently selected partial
$R^2$ difference is $+0.04951\;[+0.01250,+0.09741]$. In both cases, these
differences remain small relative to the substantial transfer responses in these settings
(partial $|\rho| \ge 0.92$, partial $R^2 \ge 0.68$), indicating that path choice does
not alter substantive transfer conclusions.

\begin{table}[!htb]
\centering
\fontsize{8}{9.5}\selectfont
\setlength{\tabcolsep}{2pt}
\renewcommand{\arraystretch}{1.18}
\caption{\rev{Within-generator transfer responses (partial $|\rho|$) averaged across the four transfer directions. Sites are selected on the generative path across all 120 configurations and frozen across settings. Evaluations cover the full 120-configuration grid (Pooled) alongside generator-specific 40-configuration subsets (PMF, RAE, SiT), with ranks and source-similarity residuals recomputed within each population. Brackets give 95\% bootstrap intervals from 10,000 resamples with image cross-fitting.}}
\label{tab:adversarial_within_generator_transfer}
\begin{tabular}{@{}llcccc@{}}
\toprule
Objective & Path & Pooled & PMF & RAE & SiT \\
\midrule
$\|f_S(x_0)-f_S(x)\|_2$ & Generative & \shortstack{0.873\\{[0.805, 0.906]}} & \shortstack{0.920\\{[0.848, 0.949]}} & \shortstack{0.944\\{[0.864, 0.953]}} & \shortstack{0.881\\{[0.773, 0.913]}} \\[3pt]
$\|f_S(x_0)-f_S(x)\|_2$ & Straight & \shortstack{0.868\\{[0.797, 0.903]}} & \shortstack{0.922\\{[0.850, 0.950]}} & \shortstack{0.953\\{[0.882, 0.960]}} & \shortstack{0.880\\{[0.770, 0.915]}} \\[3pt]
$e_{y^\star}^{\top}\hat f_S(x)$ & Generative & \shortstack{0.859\\{[0.791, 0.893]}} & \shortstack{0.925\\{[0.851, 0.954]}} & \shortstack{0.942\\{[0.865, 0.953]}} & \shortstack{0.891\\{[0.786, 0.921]}} \\[3pt]
$e_{y^\star}^{\top}\hat f_S(x)$ & Straight & \shortstack{0.854\\{[0.789, 0.888]}} & \shortstack{0.927\\{[0.856, 0.956]}} & \shortstack{0.950\\{[0.880, 0.959]}} & \shortstack{0.888\\{[0.781, 0.920]}} \\[3pt]
$u^{\top}\hat f_S(x)$ & Generative & \shortstack{0.867\\{[0.796, 0.898]}} & \shortstack{0.923\\{[0.849, 0.953]}} & \shortstack{0.946\\{[0.872, 0.955]}} & \shortstack{0.882\\{[0.771, 0.915]}} \\[3pt]
$u^{\top}\hat f_S(x)$ & Straight & \shortstack{0.861\\{[0.794, 0.890]}} & \shortstack{0.928\\{[0.858, 0.956]}} & \shortstack{0.952\\{[0.884, 0.960]}} & \shortstack{0.879\\{[0.770, 0.915]}} \\[3pt]
\bottomrule
\end{tabular}
\end{table}

\paragraph{Within-generator transfer responses.}
For each generator family, we recompute configuration means, ranks, and
source-similarity residuals over its 40 attack configurations (holding the
generator fixed while varying $\epsilon$, $\beta$, and $t_p$). Sites selected
from the pooled 120 configurations on the generative path remain frozen.
We reuse the shared image cross-fitting partitions and bootstrap resamples and average
the four directions equally. Table~\ref{tab:adversarial_within_generator_transfer}
reports all three objectives and both paths alongside the pooled responses.
Across the tested objectives and paths,
the within-generator mean partial $|\rho|$ ranges from $0.879$ to
$0.953$. The substantial responses in this
controlled setting show that the transfer associations \textbf{is stonger}
within generator families. This is resonable since general cross-grenerator  transfer indicator is more harder.

\subsubsection{Measurement Ranking Stability across Attribution Choices}

We compare the ordering of perturbation configurations under the
generator-trajectory and straight attribution paths. Across each source model,
objective, and layer, we evaluate the 120 adversarial attack configurations
(formed by the factorial combination of 3 diffusion generators, 4 perturbation budgets $\epsilon$,
2 momenta $\beta$, and 5 injection timesteps $t_p$). For each configuration, we first average
the module-level Attribution Vergence across the 100 evaluation images.
We then rank these 120 configuration averages separately under each path
(using midranks for ties) and normalize the ranks to $(0, 1]$.
Figure~\ref{fig:configuration_ranking_similarity} displays the paired
ranks for all measured layers. Colors identify the generator family, while
each panel reports the median and range of the layerwise Spearman rank
correlations $\rho$. Points concentrate near the diagonal, indicating that the
two paths yield similar orderings of perturbation configurations
(layerwise median correlations $\rho$ are reported in each panel).

\begin{figure}[!htb]
    \centering
    \includegraphics[width=\textwidth]{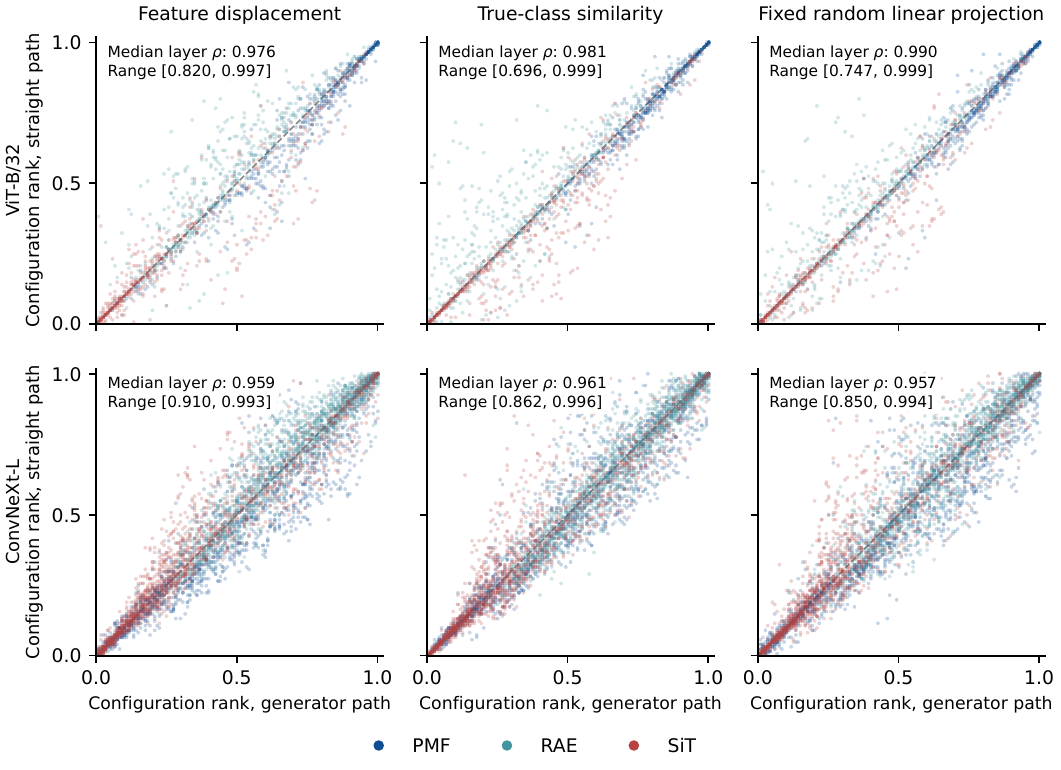}
    \caption{\rev{Cross-path ranking of perturbation configurations.
    Rows show ViT-B/32 and ConvNeXt-L; columns show feature displacement,
    true-class similarity, and fixed random linear projection objectives.
    Each point represents one of the 120 adversarial attack configurations
    at a given layer, plotted by its normalized rank in $(0, 1]$ under the
    paired paths. The dashed line denotes identical ranking.
    All 12 and 36 measured layers are included for the respective
    sources. For each configuration, Attribution Vergence is first averaged across
    the 100 evaluation images; layerwise Spearman rank correlations $\rho$ are then
    computed across these 120 configuration averages.}}
    \label{fig:configuration_ranking_similarity}
\end{figure}

\paragraph{Attribution-choice comparisons.}
Figure~\ref{fig:attribution_choice_ranks} extends the comparison to
attribution targets and baselines. Its ``Target'' panel compares log
probability with log odds under the Grokking zero baseline, and
correct-class similarity or the fixed random linear projection objective with feature
displacement in adversarial measurements. Each adversarial path is held
fixed for target comparisons. The ``Path'' panel includes both sources and
all three objectives. The ``Attribution Baseline'' panel compares the training-mean
baseline with the zero baseline under log odds.

Grokking ranks are computed within each task and site, combining
checkpoints and all eight sites. Adversarial ranks are computed over
the 120 configuration means within each source and layer, holding the
path or objective fixed as appropriate. All measured layers are included.
Average ranks handle ties, and ranks are normalized to $(0, 1]$ by group size.
The displayed correlations are medians of the groupwise Spearman coefficients $\rho$, reported separately for each setting or experimental population. For the Grokking baseline comparison, the median correlation is $0.950$ for the average baseline.

Overall, across the tested attribution choices, measurement rankings remain broadly, showing the robustness of the measuremt.

}
\subsection{Integration Precision and Computational Cost}
\label{app:integration_precision}
We vary integration precision while fixing the model state, examples,
attribution target, path endpoints, and stored outer path segments.
The adversarial precision analysis covers all 120 configurations for ViT-B at 20 fixed
sample indices, evaluating the corresponding generated pairs for each
generator. These indices are split into two class-balanced halves of ten
for selection and evaluation in both directions. Each pair has the stored ten-segment attribution path
described in Appendix~\ref{app:exp_setup}. We vary the further interpolation
within every segment using $n\in\{2,5,10,20,40\}$ integration intervals;
$n=10$ is the baseline. These settings give $10n+1$ evaluation positions
along the complete path. This evaluation therefore measures numerical refinement
of a fixed stored trajectory.
The grokking precision analysis covers 497 observed stage checkpoints from 100 runs,
with 1, 2, 4, 8, 16, 32, 64, and 128 integration intervals on its single straight
segment; 32 is the baseline. The step columns in the following tables
count intervals per outer segment in both settings.
Unreached stages are not replaced by successful runs.
The finest tested precision provides an approximate numerical reference.

\begin{figure}[!htb]
\centering
\includegraphics[width=0.7\textwidth,keepaspectratio]{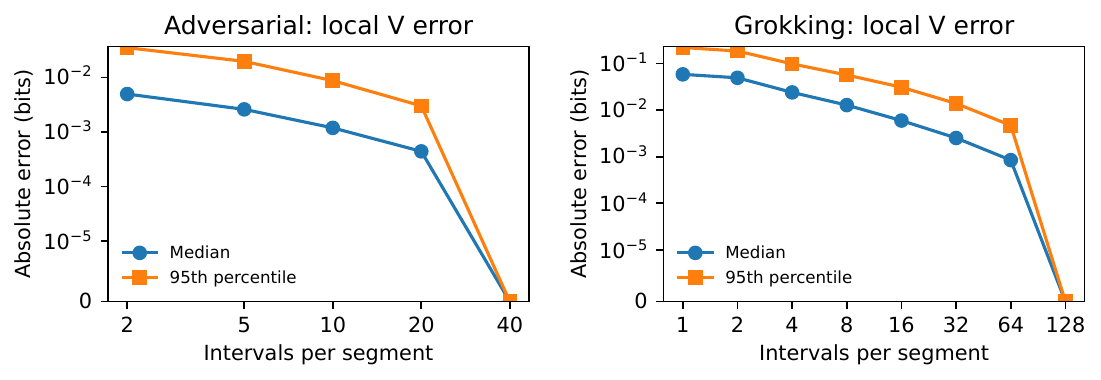}
\caption{Local $\mathbb V_{\mathbb A}(\tS)$ errors across integration precisions on fixed
adversarial and grokking evaluation subsets. Increasing precision reduces
typical errors relative to the finest tested setting.}
\label{fig:integration_precision}
\end{figure}

\begin{table}[!htb]
\centering
\scriptsize
\setlength{\tabcolsep}{3pt}
\caption{Integration accuracy and measured cost on the fixed audit subsets. Errors use the finest tested precision as a reference. Time is the sum of recorded job times; memory is peak GPU allocation.}
\label{tab:integration_precision_cost}
\begin{tabular}{llccccc}
\toprule
Group & Intervals/segment & Median error & 95th percentile & Max error & Job hours & GiB \\
\midrule
\rowcolor{black!5}
 & 2 & 0.00498 & 0.03531 & 0.59270 & 1.18 & 1.71 \\
\rowcolor{black!5}
 & 5 & 0.00261 & 0.01978 & 0.43276 & 1.01 & 3.17 \\
\rowcolor{black!5}
 & 10 & 0.00119 & 0.00877 & 0.24598 & 1.13 & 3.83 \\
\rowcolor{black!5}
 & 20 & 0.00044 & 0.00302 & 0.09359 & 1.46 & 4.52 \\
\rowcolor{black!5}
\multirow{-5}{*}{\textbf{Adversarial}} & 40 & 0.00000 & 0.00000 & 0.00000 & 1.90 & 5.59 \\
\addlinespace[3pt]
 & 1 & 0.05869 & 0.22138 & 0.74035 & 0.84 & 2.20 \\
 & 2 & 0.04949 & 0.18588 & 0.73010 & 0.92 & 1.94 \\
 & 4 & 0.02406 & 0.09845 & 0.67212 & 1.16 & 1.54 \\
 & 8 & 0.01284 & 0.05677 & 0.32026 & 1.25 & 1.67 \\
 & 16 & 0.00598 & 0.03109 & 0.16538 & 1.71 & 1.94 \\
 & 32 & 0.00253 & 0.01389 & 0.06977 & 2.63 & 2.07 \\
 & 64 & 0.00085 & 0.00471 & 0.02908 & 4.50 & 2.20 \\
\multirow{-8}{*}{\textbf{Grokking}} & 128 & 0.00000 & 0.00000 & 0.00000 & 8.17 & 2.20 \\
\bottomrule
\end{tabular}
\end{table}

\begin{table}[!htb]
\centering
\scriptsize
\setlength{\tabcolsep}{3pt}
\caption{Adversarial responses across integration precisions with balanced 10-image/10-image cross-fitting (a 50/50 split of the 20 fixed audit images). Bold identifies the baseline; site changes are relative to its selections.}
\label{tab:precision_responses_adversarial}
\begin{tabular}{lcccccc}
\toprule
Intervals/segment & $G: \eta^2$ & $t_p: |\rho|$ & $t_p: R^2$ & Target: $|\rho|$ & Target: $R^2$ & Site changes \\
\midrule
2 & 0.387 & 0.706 & 0.343 & 0.790 & 0.375 & 0.0\% \\
5 & 0.392 & 0.701 & 0.341 & 0.789 & 0.372 & 0.0\% \\
\textbf{10} & 0.396 & 0.701 & 0.341 & 0.783 & 0.371 & 0.0\% \\
20 & 0.399 & 0.702 & 0.341 & 0.767 & 0.370 & 5.0\% \\
40 & 0.399 & 0.703 & 0.341 & 0.765 & 0.370 & 5.0\% \\
\bottomrule
\end{tabular}
\end{table}

\begin{table}[!htb]
\centering
\scriptsize
\setlength{\tabcolsep}{3pt}
\caption{Grokking property responses across integration precisions on the fixed audit subset. Responses vary non-monotonically at low step counts and stabilize at finer settings. Sites are reselected at each precision; the final column averages changes from the 32-interval baseline over properties, tasks, and folds. Bold marks the baseline.}
\label{tab:precision_responses_grokking}
\begin{tabular}{lcccccc}
\toprule
Intervals/segment & Phase $\eta^2$ & Train $|\rho|$ & Train $R^2$ & Val. $|\rho|$ & Val. $R^2$ & Site changes \\
\midrule
1 & 0.769 & 0.518 & 0.454 & 0.801 & 0.652 & 46.0\% \\
2 & 0.773 & 0.523 & 0.450 & 0.827 & 0.740 & 40.0\% \\
4 & 0.734 & 0.531 & 0.522 & 0.802 & 0.704 & 23.0\% \\
8 & 0.726 & 0.523 & 0.504 & 0.822 & 0.740 & 10.5\% \\
16 & 0.718 & 0.529 & 0.513 & 0.811 & 0.733 & 7.5\% \\
\textbf{32} & 0.717 & 0.527 & 0.522 & 0.806 & 0.724 & 0.0\% \\
64 & 0.716 & 0.527 & 0.527 & 0.806 & 0.721 & 1.5\% \\
128 & 0.719 & 0.531 & 0.528 & 0.805 & 0.719 & 3.0\% \\
\bottomrule
\end{tabular}
\end{table}

At baseline precision, median absolute $\mathbb V_{\mathbb A}(\tS)$ errors are 0.00119
for adversarial measurements and 0.00253 for grokking; the corresponding
95th percentiles are 0.00877 and 0.01389. Response evaluation preserves
the configuration or trajectory structure of each evaluation subset and repeats
site selection at each precision
(Tables~\ref{tab:precision_responses_adversarial}
and~\ref{tab:precision_responses_grokking}). These subset responses assess numerical
sensitivity on the fixed evaluation subsets.
Our experiments primarily examine $\mathbb V_{\mathbb A}(\tS)$ computed
from sufficiently accurate approximations to the specified attribution
integrals. We therefore adopt relatively fine discretizations and assess
their numerical convergence. Increasing the grokking resolution from
32 to 128 intervals changes both validation responses by less than 0.005,
supporting the adopted setting.

Although very coarse discretizations produce larger measurement errors,
some exhibit strong behavioral responses: at two intervals, the grokking
validation rank response is 0.827, compared with 0.806 at 32 intervals,
while the median local error rises to 0.04949 .
This suggests that fewer integration steps may suffice for some
measurement applications, motivating further study of the
accuracy--cost trade-off and the computational structures underlying
these responses.
Table~\ref{tab:integration_precision_cost} reports tail errors and actual
multi-layer measurement costs, including the sum of recorded job times
and peak memory.

\section{Limitations and Future Work}
\label{sec:limitations_future_work}

$\mathbb V_{\mathbb A}(\tS)$ is defined relative to the model, attribution
objective, reference, path, and computational coordinates. Comparisons
across models therefore require explicit alignment of measurement sites
and coordinate mappings. The observed behavioral associations motivate
further investigation, with causal interpretations in broader domains requiring targeted
interventions.

Automating the construction of global measurement profiles is an
important next step. The current implementation specifies aggregation
nodes and coordinate mappings for selected module types. Extending this
procedure across a model's computational graph would enable systematic
coverage of its internal computations. This requires identifying
compatible aggregation nodes, organizing their measurements across
modules, and controlling the computational cost of profile construction.

Our two experimental settings address controlled aspects of two
foundational problems: learning algorithmic reasoning and maintaining
vision--language alignment under perturbations. Further validation
should examine whether the observed associations extend to realistic
tasks involving deception, hallucination, and robustness. Such studies
would assess whether the profiles provide useful indicators of these
behaviors across models, datasets, and deployment conditions.

\end{document}